\documentclass{article}

\PassOptionsToPackage{numbers, compress}{natbib}

\usepackage[main, final]{neurips_2026}

\usepackage[utf8]{inputenc} %
\usepackage[T1]{fontenc}    %
\usepackage{url}            %
\usepackage{booktabs}       %
\usepackage{array}          %
\usepackage{amsfonts}       %
\usepackage{nicefrac}       %
\usepackage{microtype}      %
\usepackage{xcolor}         %
\usepackage{amsmath, amsthm, amssymb}
\usepackage{placeins}        %
\usepackage{titletoc}        %
\titlecontents{section}[1.5em]{\addvspace{1.0ex}\bfseries}{\contentslabel[\thecontentslabel.]{1.5em}}{}{\hfill\contentspage}
\titlecontents{subsection}[3.4em]{\addvspace{0.1ex}}{\contentslabel{1.9em}}{}{\titlerule*[0.6pc]{.}\contentspage}
\usepackage{bm}
\newtheorem{lemma}{Lemma}
\newtheorem{proposition}{Proposition}
\newtheorem{corollary}{Corollary}
\usepackage{graphicx}
\usepackage{mwe}            %
\usepackage{enumitem}
\usepackage{algorithm}
\usepackage{algpseudocode}
\usepackage{hyperref}       %
\usepackage{textcomp}
\usepackage{multirow}
\usepackage{verbatim}

\newcommand{\methodfull}{Distributional Orientation Estimator}
\newcommand{\methodname}{DORE}

\newcommand{\ie}{\textit{i.e.}}
\newcommand{\eg}{\textit{e.g.}}

\title{Distributional Estimation of 3D Object Orientation}

\author{%
  Minjoon Kim \qquad Chunghyun Park \qquad Minsu Cho\thanks{Corresponding author.} \\ \\
  Pohang University of Science and Technology (POSTECH) \\
  \href{https://mjtrace.github.io/DORE/}{\textcolor[HTML]{38669F}{\texttt{https://mjtrace.github.io/DORE}}}
}
\date{April 2026}

\begin{document}

\maketitle

\begin{abstract}
The orientation of a 3D object relative to its canonical frame is often ambiguous: a symmetric object, for instance, admits multiple equally valid orientations that no single-output regressor can faithfully represent.
 Existing methods struggle to handle this ambiguity: they either predict a single orientation, enforce symmetry only under pre-defined group assumptions, or rely on costly test-time augmentation to make their predictions robust.
We propose a distributional approach that models 3D object orientation as a distribution over $SO(3)$, accommodating both finite and continuous groups without any group-specific architectural bias.
To this end, we develop an $SO(3)$-equivariant framework in which a truncated \mbox{Wigner-D} expansion encodes multiple valid orientations as a continuous, multi-modal distribution. %
On the ShapeNet benchmark, our method surpasses the prior state of the art across all categories under single-pass inference. Without test-time rotation augmentation, it also matches the accuracy of the prior state of the art with \mbox{50-vote} test-time augmentation to within 0.5 percentage points at roughly $12\times$ lower latency, showing that explicit distributional modeling is both accurate and efficient. %
\end{abstract}

\section{Introduction}

Many important tasks in 3D computer vision and robotics -- including shape recognition~\citep{wu2015shapenets,qi2017pointnet,qi2017pointnetpp,kuo2020mask2cad,uy2021joint}, CAD model registration~\citep{avetisyan2019scan2cad,gumeli2022roca}, and robotic manipulation~\citep{xiang2018posecnn,wang2019nocs,wang2019densefusion,brohan2023rt1} -- require objects to be placed in a canonical coordinate frame, a process known as canonicalization.
The task of 3D object orientation estimation aims to identify an object's orientation relative to its canonical frame, defined by three principal axes (up, front, and side), so that rotating the shape into this frame aligns each axis with its corresponding coordinate direction.
The canonical frames of objects are not intrinsic geometric quantities; rather, they reflect human judgments grounded in physical and functional considerations, which makes purely geometric approaches insufficient~\citep{scarvelis2025symmetry}. When a large dataset of canonically oriented shapes is available, however, orientation estimation can be naturally framed as a supervised learning problem~\citep{pang2022upright,scarvelis2025symmetry}.
Despite progress in 3D deep learning, estimating stable, consistent orientations across diverse categories remains an open problem.

Recent advances in equivariant learning have led to more reliable and consistent orientation estimation. 
$SO(3)$-equivariant orientation estimators~\citep{katzir2022shape,kim2023choir} build equivariance directly into the architecture, ensuring that predictions transform consistently under arbitrary rotations of the input. This structural guarantee eliminates the need for rotation augmentation to learn equivariance and yields more reliable estimates across diverse input poses. Yet these methods regress only a single \emph{characteristic orientation}~\citep{kim2023choir} per shape, which proves insufficient when the input shape admits multiple valid orientations.  
Many real-world objects are geometrically identical under several distinct rotations, giving rise to a set of equivalent orientations rather than a unique one. When this ambiguity stems from rotational symmetry, the set of equivalent orientations forms an orbit of the symmetry group. 
Recent work~\citep{scarvelis2025symmetry} assumes a fixed symmetry group and approximates equivariance through test-time augmentation. However, its fixed group and discrete output cannot represent symmetries outside the octahedral group or near-continuous rotational ambiguity.

To address the aforementioned limitations, we introduce \emph{\methodfull} (\methodname), a general framework for ambiguity-aware orientation estimation that is at once $SO(3)$-equivariant by construction and distributional in its output, covering finite and continuous symmetry groups within a single representation.
It builds $SO(3)$-equivariance into its architecture rather than approximating it, and thus inference does not require rotation augmentation.
It represents the orientation output as a continuous distribution over $SO(3)$ via its truncated Wigner-D expansion.
Since a band-limited Wigner-D expansion can approximate any square-integrable function on $SO(3)$, the representation fixes no symmetry group; rotational symmetry is the structured instance studied in this work.
To provide orbit supervision during training without manual annotation, we develop an automatic symmetry-labeling procedure that infers each shape's symmetry group from its geometry alone.
This supervision covers cyclic and dihedral groups $C_n$ and $D_n$ with $n \le 6$.

Our main contributions can be summarized as follows.
\begin{itemize}[leftmargin=*]
    \item We introduce \methodname{}, a general $SO(3)$-equivariant framework for ambiguity-aware orientation estimation that predicts multiple valid orientations as a continuous distribution over $SO(3)$ with no pre-defined symmetry group and no rotation augmentation at inference.

    \item We construct the supervision target by automatically labeling each shape's symmetry group and smoothing the orbit on $SO(3)$ with a heat kernel, which attenuates spectral truncation artifacts, and use the label statistics to choose each category's band limit $L_{\max}$ before training.

    \item On ShapeNet, under per-category training and single-pass inference, \methodname{} outperforms the state-of-the-art fixed-quotient method in all categories. Without rotation augmentation, full-density inference comes within $0.5$\,pp of the 50-vote accuracy of \citet{scarvelis2025symmetry} at $12\times$ lower latency.
\end{itemize}

\section{Related work}
\label{sec:related}

\paragraph{3D orientation and symmetry analysis.}
Canonical 3D orientation estimation must account for the multiple valid orientations of symmetric objects.
Upright-axis estimators~\citep{xian2019uprightnet,pang2022upright} recover only an up-axis from an image or point cloud.
Equivariant regressors such as VN-SPD~\citep{katzir2022shape} and CHOIR~\citep{kim2023choir}, both built on Vector Neurons~\citep{deng2021vector}, predict a full orientation but still return a single pose and thus cannot represent this ambiguity.
To address it, \citet{scarvelis2025symmetry} introduce a quotient-regression cascade tied to the octahedral group $O$, with equivariance approximated through random input rotations at test time.
This construction handles octahedrally consistent shapes but cannot represent $C_n$ or $D_n$ symmetry with $n>4$, icosahedral symmetry, or continuous rotational symmetry.
Complementary work~\citep{mitra2006partial,pauly2008discovering,gao2020prsnet,seo2022reflection} detects symmetry planes, axes, or rotation centers through transformation voting or learned prediction.
For these methods, symmetry is the output rather than a means of defining the equally valid orientations an estimator should predict.
\methodname{} addresses both representation and supervision: it is $SO(3)$-equivariant by construction, represents orientation without fixing a symmetry group, and automatically supervises orbits of $C_n$ and $D_n$ with $n \le 6$.

\paragraph{$SO(3)$-equivariant networks.}
Equivariant networks provide the architectural foundation for predicting orientations that transform consistently with the input.
Tensor Field Networks~\citep{thomas2018tensor} and $SE(3)$-Transformers~\citep{fuchs2020se3} construct equivariant message passing using spherical harmonics and Clebsch--Gordan coefficients.
Vector Neurons~\citep{deng2021vector} extend point-cloud backbones to 3D vector-valued features, supporting rotation-aware shape representation learning~\citep{park2024rist}.
e3nn~\citep{geiger2022e3nn} supports $O(3)$-equivariant modeling through steerable convolutions over irreducible representations.
Frame averaging~\citep{puny2022frame} takes a different approach, obtaining equivariance by symmetrizing a backbone over canonicalization frames.
Building on Vector Neurons and e3nn, \methodname{} uses an equivariant backbone and spectral head to predict a distribution over $SO(3)$.

\paragraph{Probability estimation on $SO(3)$.}
Predicting a distribution over $SO(3)$ allows orientation estimators to express multiple valid poses.
Existing approaches differ in how they represent this distribution.
\emph{Histogram} methods~\citep{poursaeed2020self,cai2021extreme} classify over fixed discrete sets of rotations or rotation angles, trading angular resolution against the size of the label space.
AQuaMaM~\citep{alcorn2023aquamam} instead factorizes the density autoregressively over unit-quaternion components, enabling likelihood-based training at the cost of sequential decoding.
\emph{Implicit} methods~\citep{murphy2021implicit,hofer2023hyperposepdf,liu2023delving} represent flexible densities using MLPs, hypernetworks, or normalizing flows, but require per-query evaluation, making dense evaluation and distribution-level losses expensive.
\emph{Parametric} methods~\citep{prokudin2018deep,mohlin2020probabilistic,gilitschenski2020deep,deng2022deep,yin2023laplace} use fixed-form distributions, including von Mises mixtures, matrix Fisher, Bingham, and Laplace-inspired forms.
A fixed number of components can limit the representation of high-order symmetries, while the infinite-mixture variant of \citet{prokudin2018deep} relies on sampling-based likelihood approximations.
\emph{Explicit Fourier} methods represent the density through Wigner-D coefficients predicted in a single forward pass.
Within this family, Image-to-Sphere~\citep{klee2023image} projects features of a non-equivariant 2D image encoder onto the sphere and applies $SO(3)$-equivariant layers, and thus the full model is not equivariant by construction.
\citet{lee2024equivariant} build on a similar architecture and train its Wigner-D coefficients against a single ground-truth pose in the frequency domain.
\methodname{} extends this distributional perspective to 3D point clouds, where symmetry yields an entire orbit of valid orientations.
Accordingly, supervision targets a heat-kernel-smoothed orbit distribution rather than a single pose, while both the backbone and spectral head remain $SO(3)$-equivariant.

\section{Problem statement and preliminaries}
\label{sec:preliminaries}

\subsection{Problem statement}
\label{sec:problem}

Given a point cloud $\mathbf{X}\in\mathbb{R}^{N\times 3}$ centered at the origin, 
we aim to estimate its \emph{characteristic orientation} $R^*\in SO(3)$~\citep{kim2023choir}, 
\ie, the rotation relative to a shared canonical frame, which, once canceled via $\mathbf{X}R^{*\top}$, consistently aligns point clouds of the same category regardless of their initial pose and intra-class variation.\footnote{Following prior work~\citep{deng2021vector,katzir2022shape,kim2023choir}, we adopt the right-multiplication convention throughout the paper, where a point cloud $\mathbf{X}\in\mathbb{R}^{N\times 3}$ is rotated by $R \in SO(3)$ as $\mathbf{X}R$.} 
Since the characteristic orientation is often ambiguous and not necessarily unique, 
we formulate the task as predicting a distribution over $SO(3)$ with density $f$
whose modes correspond to the characteristic orientations of $\mathbf{X}$, 
allowing a single prediction to capture all valid orientations. For example, if the canonicalized shape $\mathbf{P} = \mathbf{X}R^{*\top}$ is invariant under a nontrivial symmetry group $G \le SO(3)$, 
any rotation in the orbit $\{gR^* \mid g \in G\}$ yields 
the same canonicalized point cloud up to point permutation in principle and is thus equally valid. In this case, the modes of the predicted density $f$ should coincide with the members of this orbit.

\subsection{Preliminaries}
\label{sec:prelim}

\paragraph{Rotational symmetry groups.}
The symmetry group $G$ of an object can be finite or continuous.
Finite rotational groups comprise the cyclic ($C_n$), dihedral ($D_n$), tetrahedral ($T$), octahedral ($O$), and icosahedral ($I$) groups.
A continuous example is $SO(2)$, the group of rotations about a fixed axis.
We build each target density from a finite symmetry orbit, giving equal weight to its elements.

\paragraph{Harmonic analysis on $SO(3)$.}
Densities on $SO(3)$ admit a Fourier expansion in Wigner-D matrices.
For \mbox{$l=0,1,\ldots$}, these matrices realize the irreducible unitary representations of $SO(3)$.
Each map $D^l\colon SO(3)\to\mathbb{R}^{(2l+1)\times(2l+1)}$ satisfies \mbox{$D^l(gh)=D^l(g)D^l(h)$}~\citep{thomas2018tensor, geiger2022e3nn}.
With $\mu$ the normalized Haar measure on $SO(3)$, the Peter--Weyl expansion~\citep{cohen2018spherical} of $f\in L^2(SO(3))$ is
\begin{equation}
\label{eq:peter-weyl}
    f(R) = \sum_{l=0}^{\infty} (2l+1)\operatorname{tr}\bigl(H^l D^l(R)^\top\bigr),
    \quad
    H^l = \int_{SO(3)} f(R)\, D^l(R)\, d\mu(R),
\end{equation}
where $H^l \in \mathbb{R}^{(2l+1)\times(2l+1)}$ is the degree-$l$ Fourier
coefficient matrix.
Throughout, $\hat{H}^l$ denotes the predicted coefficients,
and we write the expansion truncated at $L_{\max}$
as the block-diagonal matrix
$H = \bigoplus_{l=0}^{L_{\max}} H^l$ with
$\sum_{l=0}^{L_{\max}}(2l+1)^2$ coefficients in total.

\paragraph{$SO(3)$-equivariance.}
We write right actions of $SO(3)$ on spaces $\mathcal{X}$ and $\mathcal{Y}$ as $x \cdot R$.
Under these actions, a map $h : \mathcal{X} \to \mathcal{Y}$ is $SO(3)$-equivariant if rotating its input rotates its output: $h(x \cdot R) = h(x) \cdot R$ for all $x \in \mathcal{X}$ and $R \in SO(3)$.
For Fourier coefficients, the relevant action is right multiplication by $D^l(R)$ at each degree $l$, which Sec.~\ref{sec:method:formulation} requires of our network.

\section{Proposed method}

\emph{\methodfull} (\methodname) predicts the orientation distribution of Sec.~\ref{sec:problem} with an $SO(3)$-equivariant network.
We first introduce the spectral representation of this distribution and its orbit-based target (Sec.~\ref{sec:method:formulation}).
We then describe the network that predicts it (Sec.~\ref{sec:method:network}), orientation inference (Sec.~\ref{sec:method:inference}), and the training objective (Sec.~\ref{sec:method:loss}).
Finally, we explain how automatic symmetry labels provide orbit supervision (Sec.~\ref{sec:method:sym_label}) and set the band limit (Sec.~\ref{sec:method:lsym}).

\subsection{Spectral representation of orientation distributions}
\label{sec:method:formulation}

Unlike a regressor that predicts a single rotation, our model can represent multiple valid orientations as modes of a density $f$ on $SO(3)$.
We retain the Wigner-D coefficients of $f$ up to degree $L_{\max}$ (Eq.~\eqref{eq:peter-weyl}).
Given the input cloud $\mathbf{X}$, our network predicts the coefficient matrix $h(\mathbf{X}) = \bigoplus_{l=0}^{L_{\max}} \hat{H}^l(\mathbf{X})$.
Rotating the input by $R\in SO(3)$ takes each characteristic orientation $gR^*$ to $gR^*R$.
The predicted coefficients must therefore satisfy the equivariance condition derived in Appendix~\ref{appendix:equivariance_proof},
\begin{equation}
\label{eq:equivariance}
    \hat{H}^l(\mathbf{X}R) = \hat{H}^l(\mathbf{X})\,D^l(R),
    \qquad 0\leq l\leq L_{\max}.
\end{equation}

\paragraph{Orbit-based target distribution.}
To supervise $f$, we build a target from the orbit, assuming that orientation ambiguity arises solely from symmetry and that each training shape has a finite symmetry group $G^*$, which we estimate from its canonical cloud $\mathbf{P}$ when annotations are unavailable (Sec.~\ref{sec:method:sym_label}).
We encode the orbit as a normalized mixture of Dirac deltas.
In the canonical frame ($R^* = I$),
\begin{equation}
\label{eq:target_density}
    f^*(R) = \frac{1}{|G^*|} \sum_{g \in G^*} \delta(g^{-1} R).
\end{equation}
For the observed cloud $\mathbf{X}=\mathbf{P}R^*$, the target density at $S\in SO(3)$ is $f^*(S R^{*-1})$.
By Proposition~\ref{prop:equivariance}, if $H^l$ is the degree-$l$ block of $f^*$ in the canonical frame, the block for $\mathbf{X}$ is $H^l D^l(R^*)$.

\paragraph{Band limit and heat-kernel smoothing.}
Truncating this target at $L_{\max}$ leaves $35$, $165$ and $455$ coefficients at
$L_{\max} = 2, 4, 6$, the bands used in Table~\ref{tab:success_chamfer}; Sec.~\ref{sec:method:lsym} chooses $L_{\max}$ from the symmetry labels of each class.
Truncation preserves unit mass but allows negative values, a trade-off quantified in Appendix~\ref{appendix:properness}.
Truncating Eq.~\eqref{eq:target_density} also introduces spectral ringing.
To attenuate it, we convolve $f^*$ with a heat kernel on $SO(3)$, multiplying each degree-$l$ block by $\kappa_l = \exp(-l(l+1)\sigma^2)$.
The resulting canonical target block $H^{*l}=\kappa_l H^l$ satisfies $\|H^{*l}\|_F \leq \sqrt{2l+1}\,\kappa_l$ (Appendix~\ref{appendix:model_training}).
Motivated by this bound, we project predicted coefficients into a bounded range with a ceiling no tighter than the target bound and learnable multiplicative rescaling per degree.
We conjecture that this output projection accelerates training convergence.

\begin{figure}[t]
    \centering
    \includegraphics[width=\linewidth]{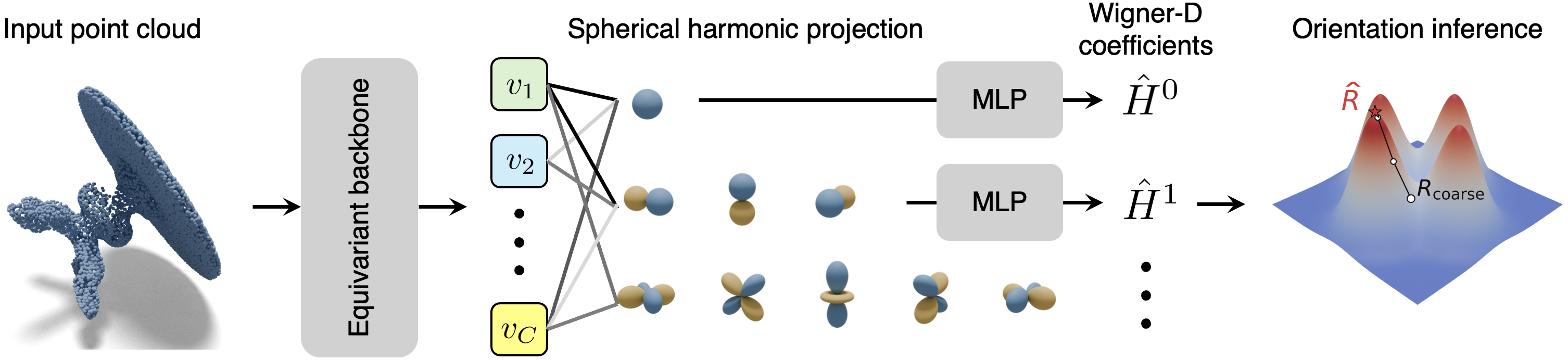}
    \caption{\textbf{Overview of \methodname{}.} A Vector Neurons~\citep{deng2021vector} backbone extracts $C$ equivariant features $\{v_c\}_{c=1}^{C}$. An e3nn~\citep{geiger2022e3nn} spectral head projects them through $Y^l(v_c)$ and block-wise MLPs to predict Wigner-D coefficients $\hat{H}^l$ (Sec.~\ref{sec:method:network}). A heat-kernel spectral bound guides the output projection (Sec.~\ref{sec:method:formulation}), and a Laplace--Beltrami-weighted loss supervises the coefficients (Sec.~\ref{sec:method:loss}). Grid search and Newton--Raphson refinement then recover the highest mode $\hat{R}$ of $f$ (Sec.~\ref{sec:method:inference}).}
    \label{fig:method_overview}
\end{figure}

\subsection{Equivariant coefficient prediction network}
\label{sec:method:network}
To satisfy Eq.~\eqref{eq:equivariance} by construction, our network combines a Vector Neurons (VN) backbone~\citep{deng2021vector} with a spectral head built on e3nn~\citep{geiger2022e3nn} (Figure~\ref{fig:method_overview}).
The backbone produces $C$ type-$1$ features per point, which equivariant mean pooling aggregates into $C$ global type-$1$ vectors.
The spectral head predicts Wigner-D coefficients through spherical harmonics and two equivariant linear layers separated by a Gate nonlinearity, with fewer channels at higher degrees.

\paragraph{Block-diagonal equivariance.}
The head converts the backbone's type-$1$ features into coefficients at each degree of the expansion. To do so, it first lifts each pooled vector $v_c$, which rotates as $v_c \mapsto v_c R$, to $\mathbf{z}^l_c = Y^l(v_c) \in \mathbb{R}^{2l+1}$ by spherical harmonic projection.
The lifted features then rotate by $D^l(R)$, since $Y^l(v_c R) = Y^l(v_c)\,D^l(R)$.
Within each degree, the linear layers act only on channel indices, whereas $D^l(R)$ acts only on irrep indices; the two operations therefore commute.
The Gate also preserves equivariance by rescaling each $l{\geq}1$ channel with the sigmoid of a rotation-invariant $l{=}0$ channel.
The second layer outputs $2l{+}1$ degree-$l$ channels, which form the rows of $\hat{H}^l$.
Thus each predicted block transforms by right multiplication with $D^l(R)$, as required by Eq.~\eqref{eq:equivariance} (Appendix~\ref{appendix:head_equivariance}).

\subsection{Orientation inference}
\label{sec:method:inference}

To evaluate the reconstructed density $f$ at a rotation $R$, we use Eq.~\eqref{eq:peter-weyl} with the predicted Wigner-D coefficients $\hat{H}^l$ for $0\leq l\leq L_{\max}$.
For non-trivial symmetries, the orbit target is multi-modal, and we thus seek the local maxima of $f$,
\begin{equation}
\label{eq:mode_set}
    \mathcal{M}_f = \bigl\{ R \in SO(3) :
        f(R) \geq f(R') \text{ for all } R' \text{ in some neighborhood of } R \bigr\}.
\end{equation}
For ideal $C_n$ and $D_n$ orbit targets ($n\geq2$), this set contains the valid orientations.
At $L_{\max}\geq n$, they are isolated maxima satisfying $\nabla_R f(R) = 0$ and $\nabla^2_R f(R) \prec 0$ on the tangent space.
For $2\leq L_{\max}<n$, the global maxima form one ridge for $C_n$ and two for $D_n$ (Appendix~\ref{appendix:inference}).
For top-1 evaluation, we seek the highest-density mode $\hat{R} = \operatorname*{argmax}_{R \in SO(3)} f(R)$.
We approximate it with a coarse grid search, then refine the best grid point using Newton--Raphson iterations on $SO(3)$.

\paragraph{Coarse mode search.}
The density $f(R)$ is linear in the flattened coefficient vector $c \in \mathbb{R}^{D}$ with $D = \sum_{l=0}^{L_{\max}}(2l+1)^2$.
Evaluating $f$ at a rotation $R_i$ thus reduces to a dot product $f(R_i) = w(R_i) \cdot c$, where $w(R_i) \in \mathbb{R}^{D}$ stacks
the scaled Wigner-D matrices at $R_i$.
We precompute a scoring matrix $W \in \mathbb{R}^{N_{\mathrm{grid}} \times D}$ over a
Hopf fibration grid of $N_{\mathrm{grid}} = 6{,}912$ points ($3{,}456$ distinct rotations).
A single matrix-vector product $\mathbf{f} = Wc$ thus evaluates all grid scores, and the highest-scoring candidate $R_{\mathrm{coarse}} = \operatorname*{argmax}_{R\in\{R_i\}} f(R)$ initializes the Newton--Raphson refinement described below.
Sharing the precomputed $W$ across samples makes this step inexpensive.

\paragraph{Newton--Raphson refinement.}
Starting from the highest-scoring grid point $R_{\mathrm{coarse}}$, Newton--Raphson iterations on $SO(3)$ aim to converge to a nearby local maximum of $f$.
At each iterate $R_t$, we parameterize local perturbations through the exponential map $R(\omega) = R_t \exp(\hat{\omega})$, with $\omega \in \mathbb{R}^3 \cong \mathfrak{so}(3)$.
The gradient and Hessian of $f$ at $\omega = 0$ are estimated by finite
differences along the Lie-algebra basis, and each Newton step
$\omega^* = -(\nabla^2 f)^{-1}\nabla f$ is clamped to a trust region
$\|\omega^*\| \leq 0.1$\,rad per iteration.
Appendix~\ref{appendix:inference} details the updates.

Default inference combines one forward pass with this mode search.
To reduce latency, we pipeline the GPU forward pass and CPU search across batches, searching one batch while predicting coefficients for the next.
The full density also supports inference beyond top-1 selection: a verifier can select among its peaks, and the linear dependence of $f$ on its coefficients lets densities from several inputs be combined by coefficient averaging (Sec.~\ref{sec:exp:averaging}; Appendix~\ref{appendix:averaging}).

\subsection{Training objective}
\label{sec:method:loss}
We train the network to regress the heat-kernel-smoothed target coefficients of Sec.~\ref{sec:method:formulation}.
For each training shape, we sample two random rotations $R_1, R_2$ and form the views
$\mathbf{X}_i = \mathbf{P} R_i$ with target coefficients $H^{*l}_i = H^{*l}D^l(R_i)$.
This closed-form transformation lets each rotated view inherit the symmetry label computed once before training (Sec.~\ref{sec:method:sym_label}).
Training-time rotation augmentation therefore requires neither repeated symmetry detection nor per-view annotation.
We regress the predicted blocks $\hat{H}^l_i=\hat{H}^l(\mathbf{X}_i)$ against their heat-kernel-smoothed targets with weights given by the corresponding Laplace--Beltrami eigenvalues on $SO(3)$:
\begin{equation}
\label{eq:loss_sup}
    \mathcal{L} = \mathcal{L}_{\mathrm{sup}}
    + \alpha\,\mathcal{L}_{\mathrm{equiv}},
    \qquad
    \mathcal{L}_{\mathrm{sup}} = \frac{1}{Z}
    \sum_{l=0}^{L_{\max}} w_l \, \mathcal{L}^{(l)}_{\mathrm{mse}},
    \quad
    \mathcal{L}^{(l)}_{\mathrm{mse}} = \frac{1}{2}\sum_{i=1}^{2}
    \|\hat{H}^l_i - H^{*l}_i\|_{\mathrm{rms}}^2,
\end{equation}
where $w_l = l(l+1)$ for $l \geq 1$ and $w_0 = 0$, $Z = \sum_l w_l$, and
$\|\cdot\|_{\mathrm{rms}}$ is the RMS over block entries.
These weights emphasize the higher-frequency coefficients that encode the orbit target's multi-modal structure.
Appendix~\ref{appendix:objective_analysis} analyzes the resulting distance and its sensitivity to the weights.
We also apply a soft equivariance-consistency regularizer $\mathcal{L}_{\mathrm{equiv}}$ with $\alpha = 0.05$ (Appendix~\ref{appendix:model_training}).

\subsection{Automatic symmetry labeling}
\label{sec:method:sym_label}

\begin{figure}[t]
    \centering
    \setlength{\tabcolsep}{2pt}
    \newlength{\beamcellwidth}\setlength{\beamcellwidth}{0.175\linewidth}
    \newcommand{\beamcell}[1]{\includegraphics[width=\beamcellwidth]{#1}}
    \begin{tabular}{*{5}{>{\centering\arraybackslash}m{\beamcellwidth}} l}
        \footnotesize Input
        & \footnotesize Iteration 0
        & \footnotesize Iteration 1
        & \footnotesize Iteration 2
        & \footnotesize Iteration 3
        & \\[2pt]
        \beamcell{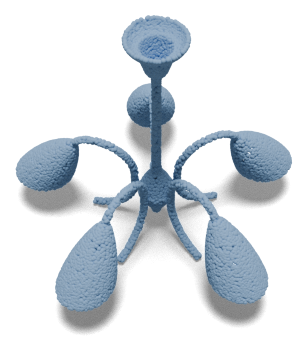}
        & \beamcell{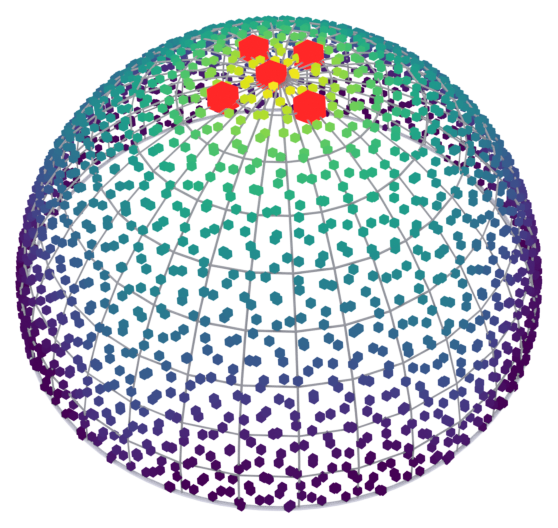}
        & \beamcell{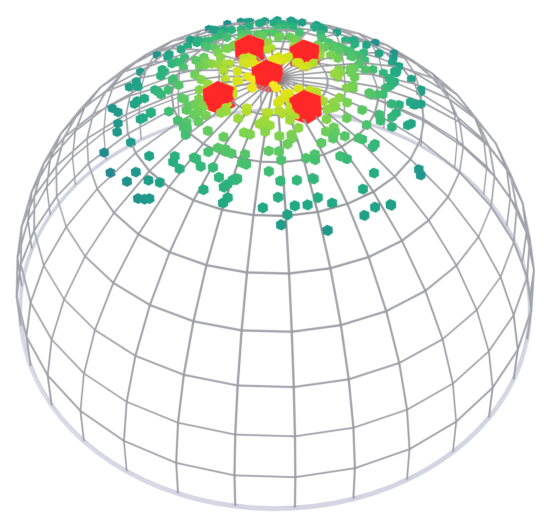}
        & \beamcell{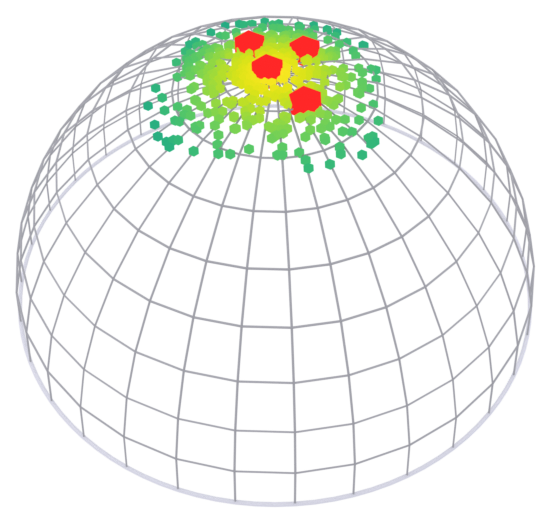}
        & \beamcell{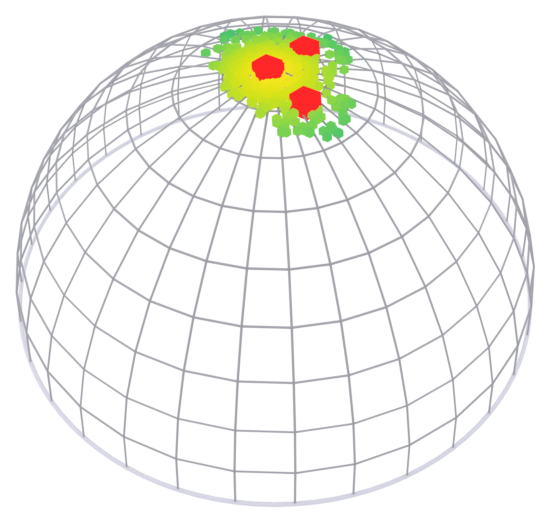}
        & \raisebox{-0.4\height}{\includegraphics[height=\beamcellwidth]{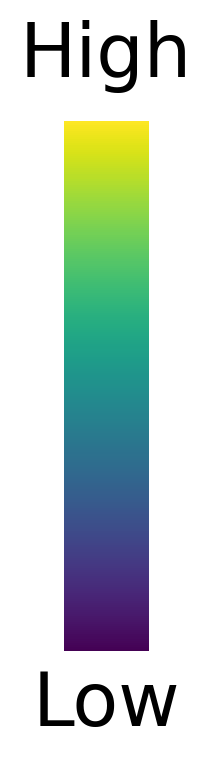}} \\
    \end{tabular}
    \caption{\textbf{Beam search over rotation axes.} Colors show the invariance score $S(C_n^a)$ for one order $n$ on the upper hemisphere (Eq.~\eqref{eq:sym_score}); yellow indicates higher scores. Starting from 2000 Fibonacci-lattice axes, the search repeatedly contracts around the top-$k$ candidates marked in red.}
    \label{fig:sym_labeling}
\end{figure}

The training objective requires a symmetry group $G^*$ for each shape, but ShapeNet~\citep{chang2015shapenet} and ModelNet40~\citep{wu2015shapenets} provide no such annotations.
We therefore estimate $G^*$ from geometry alone by measuring how nearly each candidate group $G$ leaves $\mathbf{P}$ unchanged.
We use a one-sided, unsquared ($p = 1$) Chamfer distance~\citep{fan2017point}.
Compared with squared distances, it gives large residuals less weight, and here it is equivalent to the symmetric distance at half the nearest-neighbor cost (Appendix~\ref{appendix:one_sided_equiv}):
\begin{equation}
\label{eq:sym_score}
    S(G) = \mathbb{E}_{g \sim \mathrm{Unif}(G)}
    \left[-d^{(1)}_{\mathbf{P}}\bigl(\mathbf{P}g\bigr)\right],
    \quad
    d^{(p)}_{X}(Y) = \frac{1}{|X|}\sum_{x \in X}\min_{y \in Y}\|x-y\|_2^p,
\end{equation}
so that larger scores favor $G$. The candidate set comprises cyclic and dihedral groups,
\begin{equation}
\label{eq:candidate_groups}
    \mathcal{G} = \bigcup_{n=2}^{6} \{ C_n^a \mid a \in \mathbb{RP}^2 \}
    \;\cup\;
    \bigcup_{n=2}^{6} \{ D_n^a \mid a \in \mathbb{RP}^2 \},
\end{equation}
where $C_n^a$ is the cyclic group of order $n$ about axis $a \in \mathbb{RP}^2$ (a unit vector up to sign).
The dihedral group $D_n^a$ has order $2n$ and additionally includes a flip about a direction $b \perp a$, identified in the post-check below.
We consider the identity $\{e\}$ separately below.

\paragraph{Beam search over rotation axes.}
For each cyclic order $n \in \{2,\dots,6\}$ we maximize $S(C_n^a)$ over
$a$ via a beam search, illustrated in Figure~\ref{fig:sym_labeling}.
We initialize the axes uniformly on a Fibonacci sphere lattice~\citep{gonzalez2010measurement}, then iteratively shrink the angular sampling radius around the best candidates to obtain $\hat{a}_n$.
To test whether this cyclic symmetry extends to a dihedral group, we evaluate $180^\circ$ flips about the $n$ candidate $C_2$ generators perpendicular to $\hat{a}_n$.
Detected flips add $D_n$ as a candidate.

\paragraph{Group selection with a size prior.}
If the highest raw score $\max_{G \in \mathcal{G}} S(G)$ falls below $\tau$, we assign $G^* = \{e\}$.
Otherwise, a log-size prior favors larger groups at equal scores because they impose more geometric constraints. With weight $\beta > 0$, we select
\begin{equation}
\label{eq:group_select}
    G^* = \operatorname*{argmax}\limits_{G \in \mathcal{G}}
    \bigl[\, S(G) + \beta \log |G| \,\bigr].
\end{equation}
Full pseudocode is in Appendix~\ref{appendix:sym_label}; hyperparameters and implementation details are in Appendix~\ref{appendix:model_training}.
We audit the labels on 200 random shapes in each of 13 classes, checking threshold calibration and geometric consistency, and report the label census (Appendices~\ref{appendix:sym_validation} and~\ref{appendix:sym_stats}).

\subsection{Symmetry-informed band selection}
\label{sec:method:lsym}

The $n$-fold orbit structure of $C_n$ or $D_n$ first becomes expressible at degree $l=n$ (Proposition~\ref{prop:first_degree}), but the $(2l+1)^2$ coefficients added at each degree can be difficult to estimate from few training shapes (Appendix~\ref{appendix:phone_seeds}).
\emph{Before training}, we use the labels from Sec.~\ref{sec:method:sym_label} to select the smallest band that represents all groups found in at least 2\% of a class's training shapes:
\begin{equation}
\label{eq:lsym}
    L_{\mathrm{sym}}
    = \max\,\bigl\{\, l(G) \;:\; p_G \geq 2\% \,\bigr\},
    \qquad l(C_n) = l(D_n) = n,
\end{equation}
where $l(G)$ is the smallest band limit that expresses the orbit of $G$, and $p_G$ is the fraction of training shapes in the class labeled $G$ (Table~\ref{tab:sym_group_dist}).
The rule presumes no polyhedral symmetry, which our scan does not find (Appendix~\ref{appendix:sym_stats}).
If no non-trivial group meets the threshold, we use the floor $L_{\mathrm{sym}} = 2$.
Appendix~\ref{appendix:lmax_sweep} compares this label-based choice with an exhaustive band sweep.

\section{Experiments}
\label{sec:experiments}

\subsection{Setup}

\paragraph{Dataset and baselines.}
We train and evaluate on ShapeNet~\citep{chang2015shapenet} following prior protocols~\citep{kim2023choir, scarvelis2025symmetry}.
We add lamp and cellphone to the four standard categories (airplane, car, chair, and table) to cover more finite symmetry orders.
CHOIR~\citep{kim2023choir} predicts a single pose with a Vector Neurons backbone and an $SO(3)$-invariant residual module.
In the state-of-the-art method of \citet{scarvelis2025symmetry}, the orienter estimates orientation up to octahedral symmetry, and the flipper selects among the $24$ resulting candidates.
We retrain both baselines per category on identical splits using their public code and report our own measurements rather than published numbers.

To avoid an input distribution shift, each method retains its training-time input convention at inference.
\citet{scarvelis2025symmetry} use $2{,}000$ points at radius $0.95$ with normals from the ShapeNetCore~v2 meshes, whereas \methodname{} and CHOIR use $1{,}024$ points without normals at the dataset's scale (Appendix~\ref{appendix:data_eval}); \methodname{} enlarges only inputs substantially smaller than the class's training shapes.
All methods are scored on the same rotations and $2{,}000$-point clouds at radius $0.95$.

\paragraph{Evaluation metrics.}
Following~\citet{scarvelis2025symmetry}, we assess a predicted orientation by canceling it out
from the input and measuring how far the recovered cloud is from the reference cloud, so that all
orientations in the same symmetry orbit count as correct.
For each test object with canonical cloud $\mathbf{P}$, we sample $K$
random rotations $\{R_k\}_{k=1}^{K}$ and predict the highest-density
mode $\hat{R}_k$ on each rotated input $\mathbf{P}R_k$
(Appendix~\ref{appendix:inference}).
The \textit{mean Chamfer distance} and \textit{symmetry-aware
orientation accuracy} at threshold $\epsilon$ are defined as
\begin{align}
\label{eq:mean_chamfer}
    \overline{d}_{\mathrm{CD}} &= \frac{1}{K}\sum_{k=1}^{K} d_{\mathrm{CD}}\bigl(\mathbf{P}R_k\hat{R}_k^{\top},\, \mathbf{P}\bigr), \\
\label{eq:sym_acc}
    \mathrm{Acc}_{\mathrm{sym}}@\epsilon &= \frac{1}{K}\sum_{k=1}^{K} \mathbf{1}\!\left[\,d_{\mathrm{CD}}\bigl(\mathbf{P}R_k\hat{R}_k^{\top},\, \mathbf{P}\bigr) < \epsilon_{\theta}(\mathbf{P})\,\right],
\end{align}
with $d_{\mathrm{CD}}(X, Y) = d^{(2)}_X(Y) + d^{(2)}_Y(X)$ (Eq.~\eqref{eq:sym_score}) and $\mathbf{1}[\cdot]$
the indicator.
$\mathrm{Acc}_{\mathrm{sym}}@\epsilon$ extends the up-axis accuracy
of~\citet{scarvelis2025symmetry} from a single direction in $S^2$ to
all three rotational degrees of freedom.
We adapt the threshold to object geometry via the expected Chamfer error under rotations of angle $\theta$,
\begin{equation}
\label{eq:eps_object}
    \epsilon_{\theta}(\mathbf{P})
    = \mathbb{E}_{\mathbf{u} \sim \mathcal{U}(S^2)}
      \bigl[ d_{\mathrm{CD}}\bigl(\mathbf{P}R(\mathbf{u},\theta),\, \mathbf{P}\bigr) \bigr],
\end{equation}
where $R(\mathbf{u},\theta)$ is the rotation by $\theta$ about the unit axis
$\mathbf{u}$. We estimate it by Monte Carlo,
$\epsilon_{\theta}(\mathbf{P}) \approx \tfrac{1}{J}\sum_{j=1}^{J} d_{\mathrm{CD}}(\mathbf{P}R(\mathbf{u}_j,\theta), \mathbf{P})$,
over $J = 32$ axes $\mathbf{u}_j$ drawn uniformly on $S^2$ once per object;
we use $\theta{=}10^\circ$.
Each category's value averages over its test objects ($K{=}11$ rotations
each; Appendix~\ref{appendix:data_eval}).

\paragraph{Orientation calibration.}
CHOIR~\citep{kim2023choir} learns its own canonical frame, which can differ from the dataset frame by a fixed rotation in each class.
Without calibration, Eqs.~\eqref{eq:mean_chamfer}--\eqref{eq:sym_acc} therefore include this offset in the measured error (Table~\ref{tab:success_chamfer}, uncalibrated row).
We fit one rotation $R_{\mathrm{calib}}$ per class and report the calibrated results as CHOIR$^\dagger$; Appendix~\ref{appendix:data_eval} describes the fitting procedure.
\methodname{} and \citet{scarvelis2025symmetry} train against the
dataset's canonical frame and need no calibration.

\paragraph{Implementation details.}
Our model is trained with the Adam optimizer at a learning rate of
$2 \times 10^{-3}$, a batch size of $2 \times 64$ (two GPUs), and 1500 epochs, with
$\sigma = 0.2$.
All models, ours and the baselines, are evaluated at the final
checkpoint of their fixed training schedules, with no checkpoint selection.
Before training, we fix each class's band limit using the $L_{\mathrm{sym}}$ rule (Sec.~\ref{sec:method:lsym}) and the training split's symmetry labels alone.
Thus, test data does not influence band selection.
Appendices~\ref{appendix:lmax_sweep} and~\ref{appendix:model_training} cover uniform bands $L_{\max}\in\{2,\dots,6\}$ and training setup.

\begin{table}[t]
\vspace{1em}
\centering
\caption{\textbf{Single-pass Chamfer distance and symmetry-aware accuracy on ShapeNet~\citep{chang2015shapenet}.} CHOIR$^\dagger$ uses per-class frame calibration (Eq.~\eqref{eq:r_calib}). \methodname{} uses one forward pass at $L_{\mathrm{sym}}$ (Eq.~\eqref{eq:lsym}): $L=2/2/2/4/6/2$ for airplane/car/chair/table/lamp/cellphone (plane/phone in headers). Additional test-time computation is compared in Table~\ref{tab:tta}. Bold: best; underline: second best.}
\vspace{0.5em}
\label{tab:success_chamfer}
\small
\resizebox{\linewidth}{!}{%
\begin{tabular}{@{} l *{6}{r} @{\hskip 6pt} *{6}{r} @{}}
\toprule
\multirow{2}{*}[-0.5ex]{Method}
& \multicolumn{6}{c}{Mean Chamfer distance ($\times 10^{-3}$) $\downarrow$}
& \multicolumn{6}{c}{$\mathrm{Acc}_{\mathrm{sym}}@\epsilon$ (\%) $\uparrow$} \\
\cmidrule(lr){2-7} \cmidrule(lr){8-13}
& plane & car & chair & table & lamp & phone
& plane & car & chair & table & lamp & phone \\
\midrule
CHOIR~\citep{kim2023choir}
& 198.1 & 103.0 & 92.3 & 95.5 & 238.7 & 183.2
& 0.0 & 0.0 & 0.0 & 0.0 & 0.0 & 0.0 \\
CHOIR$^\dagger$~\citep{kim2023choir}
& 16.4 & 4.6 & 5.8 & 44.3 & 69.5 & 140.1
& 54.2 & 86.6 & 80.8 & 13.1 & 16.0 & 0.5 \\
\citet{scarvelis2025symmetry}
& \underline{4.6} & \underline{3.4} & \underline{4.3} & \underline{5.5} & \underline{29.5} & \underline{9.1}
& \underline{81.9} & \underline{90.1} & \underline{85.5} & \underline{80.5} & \underline{36.9} & \underline{67.6} \\
\methodname{} (ours)
& \textbf{1.5} & \textbf{1.2} & \textbf{2.1} & \textbf{5.1} & \textbf{28.2} & \textbf{5.0}
& \textbf{92.6} & \textbf{98.3} & \textbf{93.8} & \textbf{84.2} & \textbf{45.6} & \textbf{82.4} \\
\bottomrule
\end{tabular}%
}
\end{table}

\subsection{Benchmark results}
\label{sec:exp:benchmark}

\paragraph{Quantitative comparison.}
With a single forward pass, \methodname{} outperforms \citet{scarvelis2025symmetry} without test-time augmentation in all categories on both metrics
(Table~\ref{tab:success_chamfer}; six-category mean
$\mathrm{Acc}_{\mathrm{sym}}@\epsilon$ $82.8$ vs.\ $73.7$, geometric-mean
Chamfer distance $3.76$ vs.\ $6.80$). Section~\ref{sec:exp:averaging} further compares both methods when each uses additional test-time computation.

CHOIR's raw Chamfer ($92.3$--$238.7$) partly reflects the offset of its
learned frame, which the per-class calibration (CHOIR$^\dagger$) removes.
Calibrated accuracy is $86.6\%$ on car, $80.8\%$ on chair, and $54.2\%$
on airplane, but remains low on symmetric categories
(lamp $16.0\%$, table $13.1\%$, cellphone $0.5\%$),
despite CHOIR's $SO(3)$-equivariance.
\citet{scarvelis2025symmetry} absorbs ambiguity only within its
octahedral quotient; lamp, rich in high-order $C_n$ and continuous
symmetries, is its weakest category without TTA ($36.9$ vs.\ $45.6$).
Together with the matched-head comparison (Appendix~\ref{appendix:dist_heads}), these results show that equivariance alone is insufficient: symmetric categories also require a representation of the multiple valid orientations in each orbit.
The band rule, the effect of data volume, and parametric density heads
are analyzed in Appendices~\ref{appendix:lsym_analysis},
\ref{appendix:subsample}, and~\ref{appendix:dist_heads}.

\begin{figure}[t]
    \centering
    \setlength{\tabcolsep}{2pt}
    \renewcommand{\arraystretch}{1.05}
    \newlength{\qualcellwidth}\setlength{\qualcellwidth}{0.225\linewidth}
    \newcommand{\qualcell}[1]{\includegraphics[width=\qualcellwidth]{#1}}
    \newcommand{\rowlabel}[1]{\rotatebox[origin=c]{90}{\scriptsize #1}}
    \begin{tabular}{c *{4}{>{\centering\arraybackslash}m{\qualcellwidth}}}
        & \footnotesize Airplane
        & \footnotesize Chair
        & \footnotesize Table
        & \footnotesize Lamp \\
        \rowlabel{Input pose}
        & \qualcell{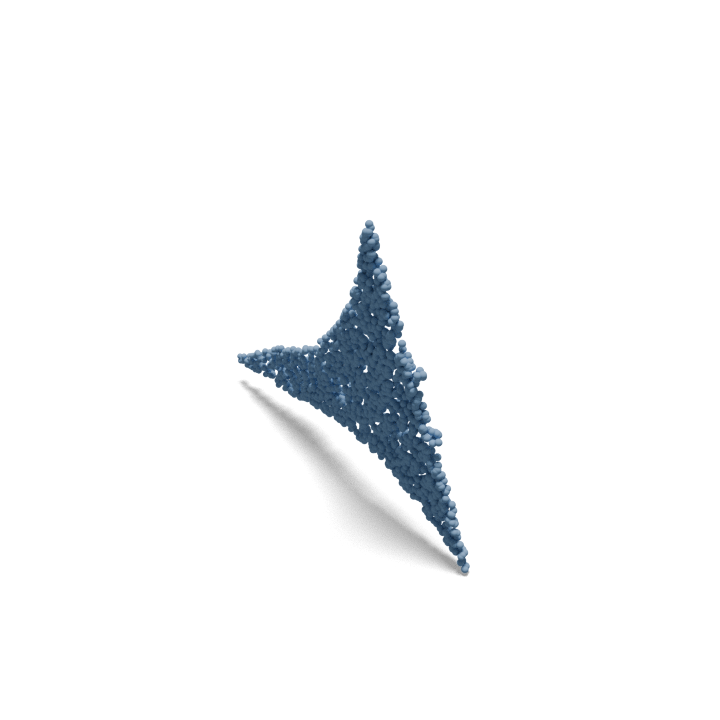}
        & \qualcell{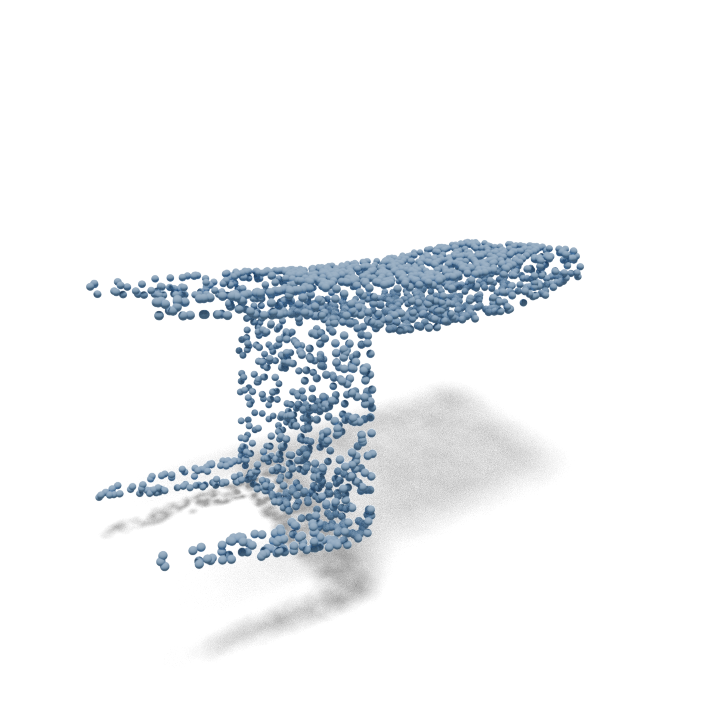}
        & \qualcell{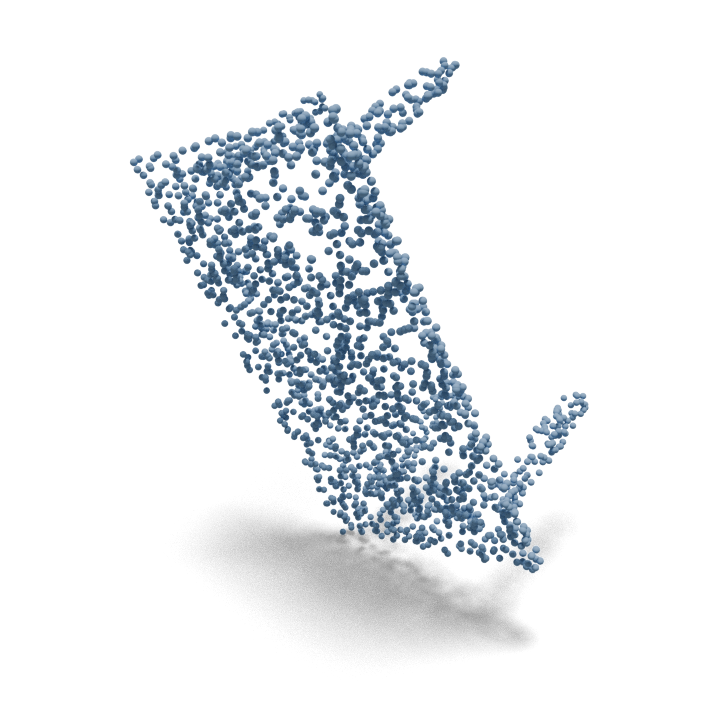}
        & \qualcell{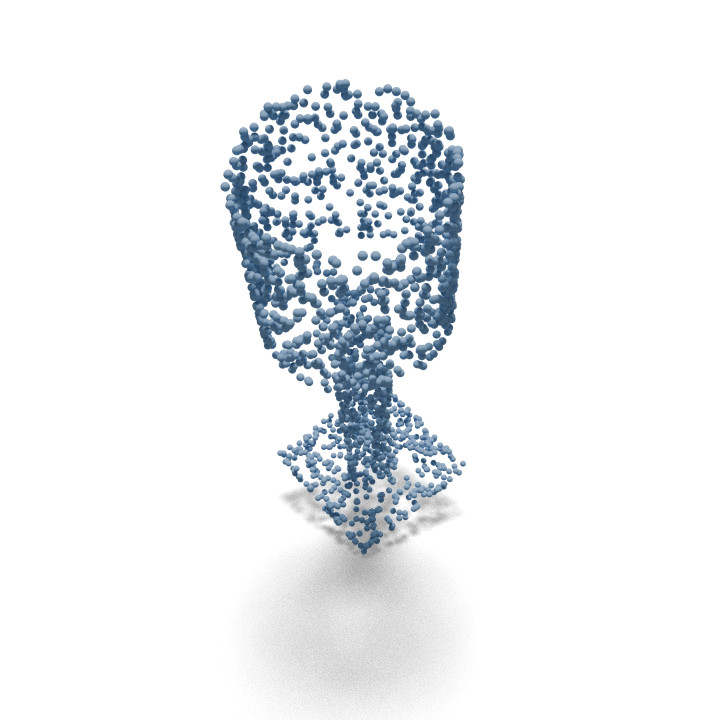} \\
        \rowlabel{CHOIR$^\dagger$~\citep{kim2023choir}}
        & \qualcell{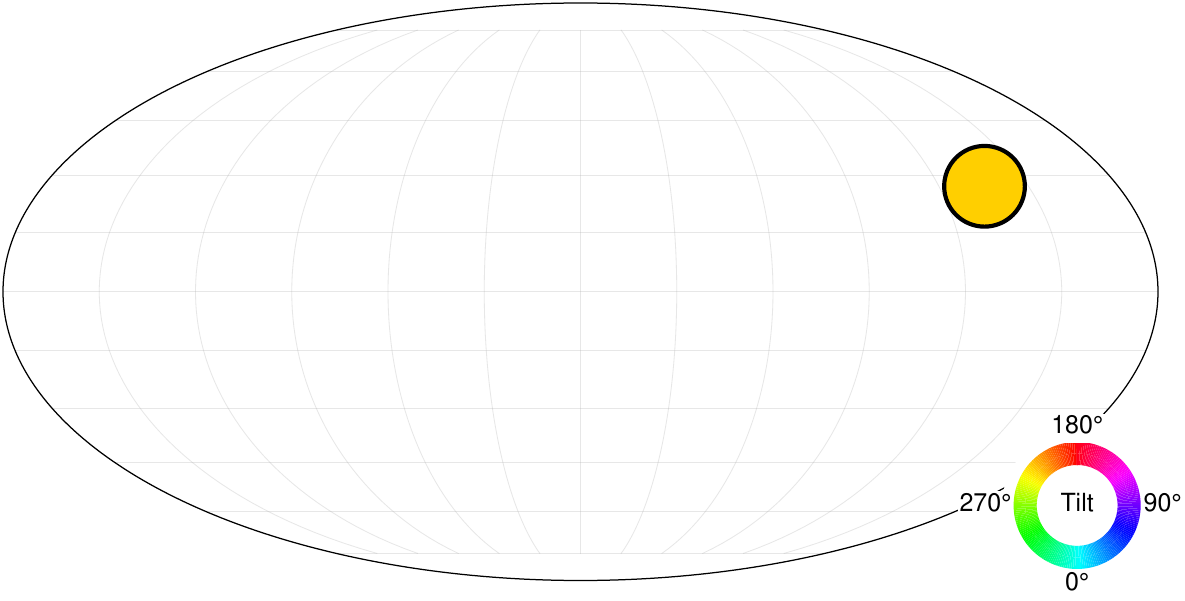}
        & \qualcell{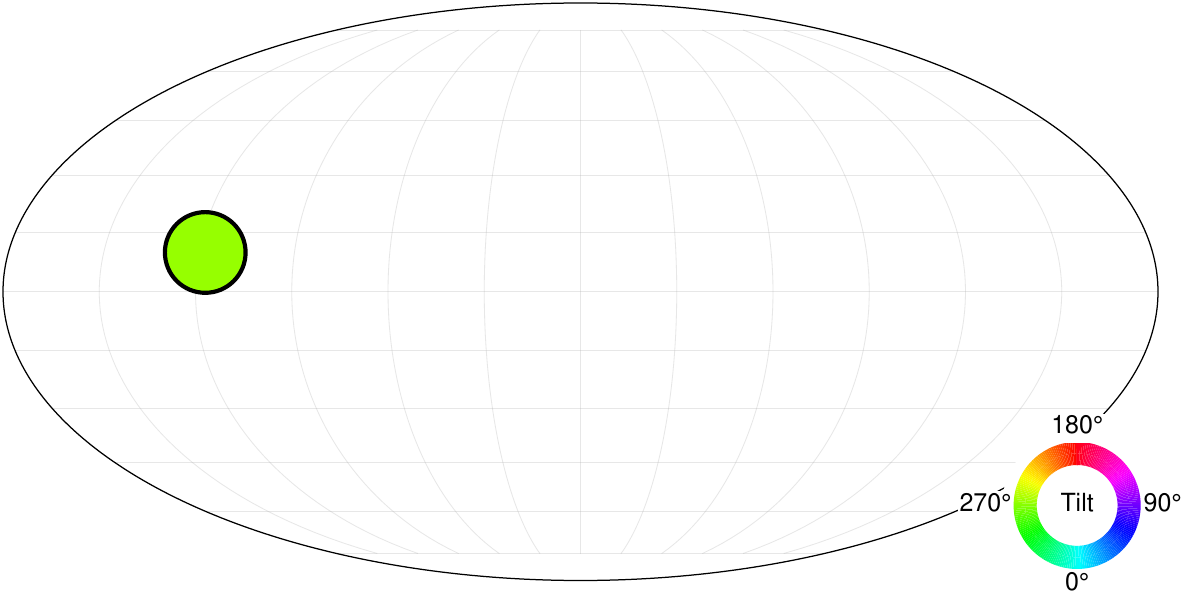}
        & \qualcell{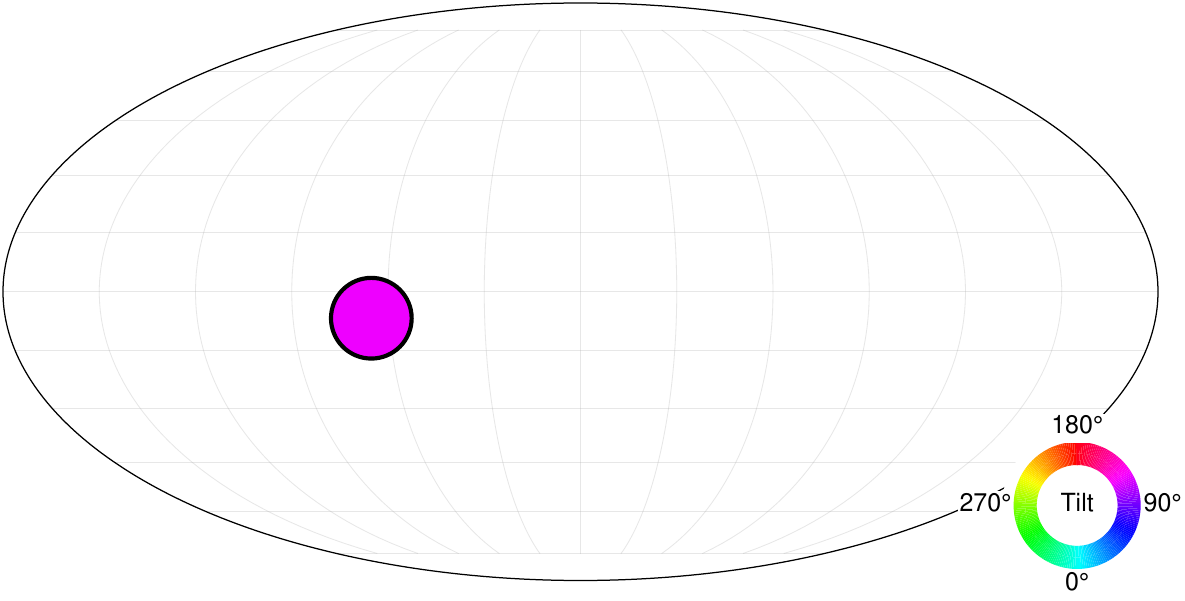}
        & \qualcell{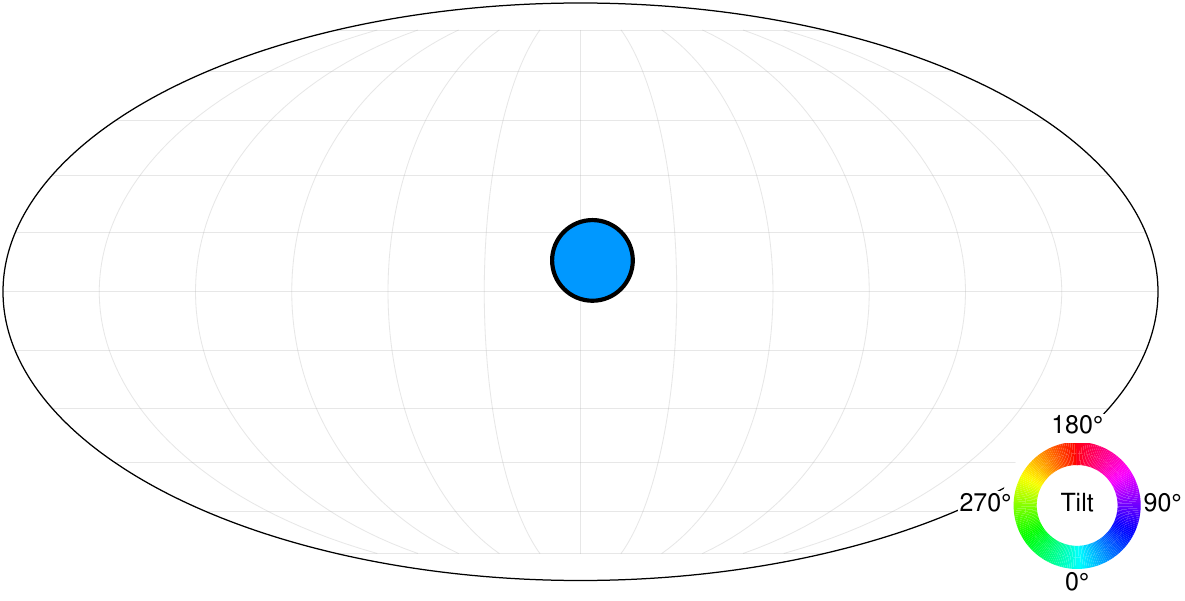} \\
        \rowlabel{\citet{scarvelis2025symmetry}}
        & \qualcell{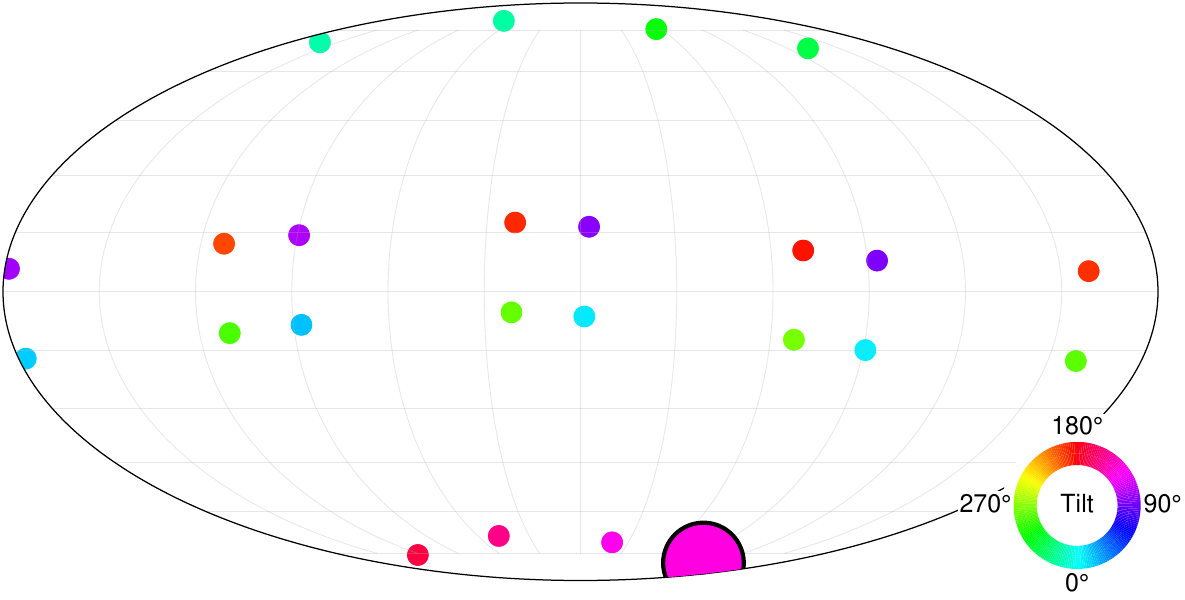}
        & \qualcell{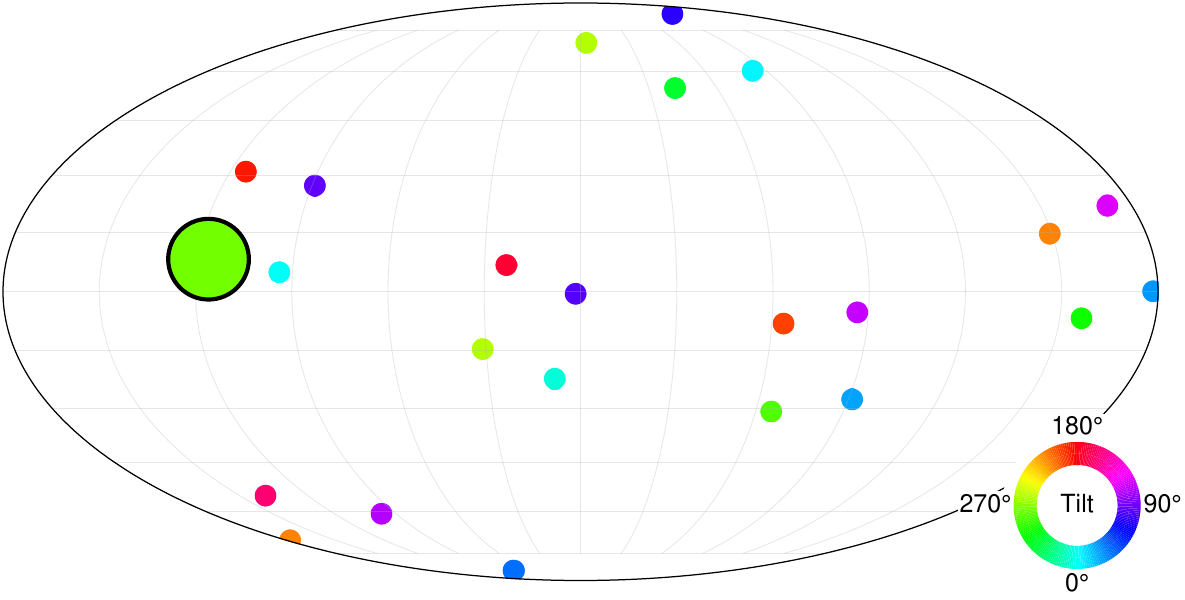}
        & \qualcell{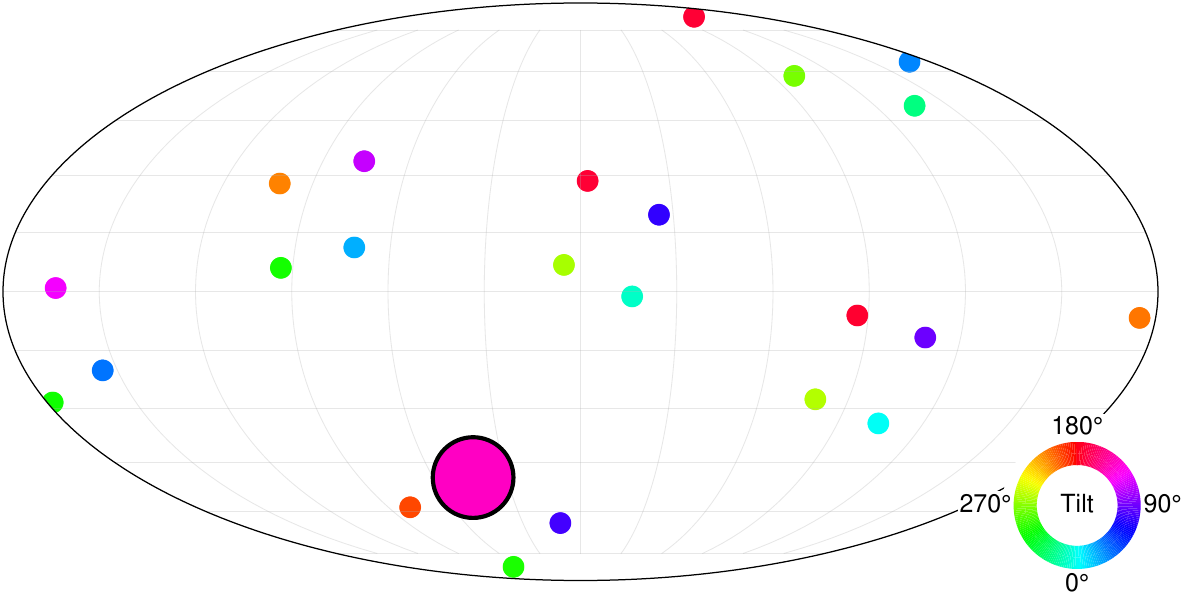}
        & \qualcell{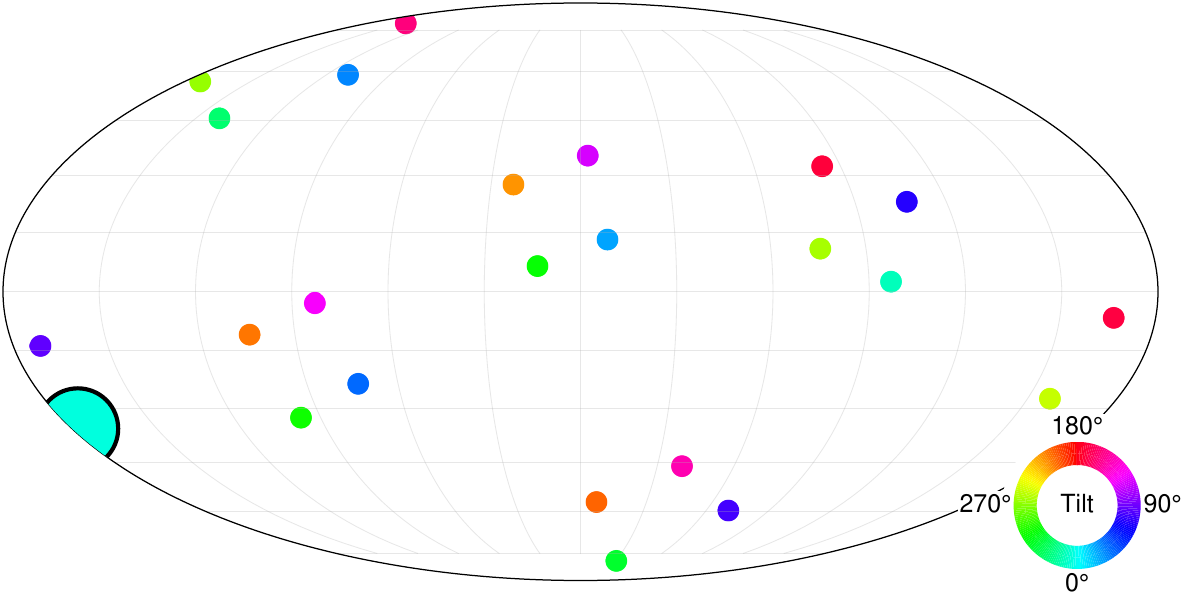} \\
        \rowlabel{\methodname{} (ours)}
        & \qualcell{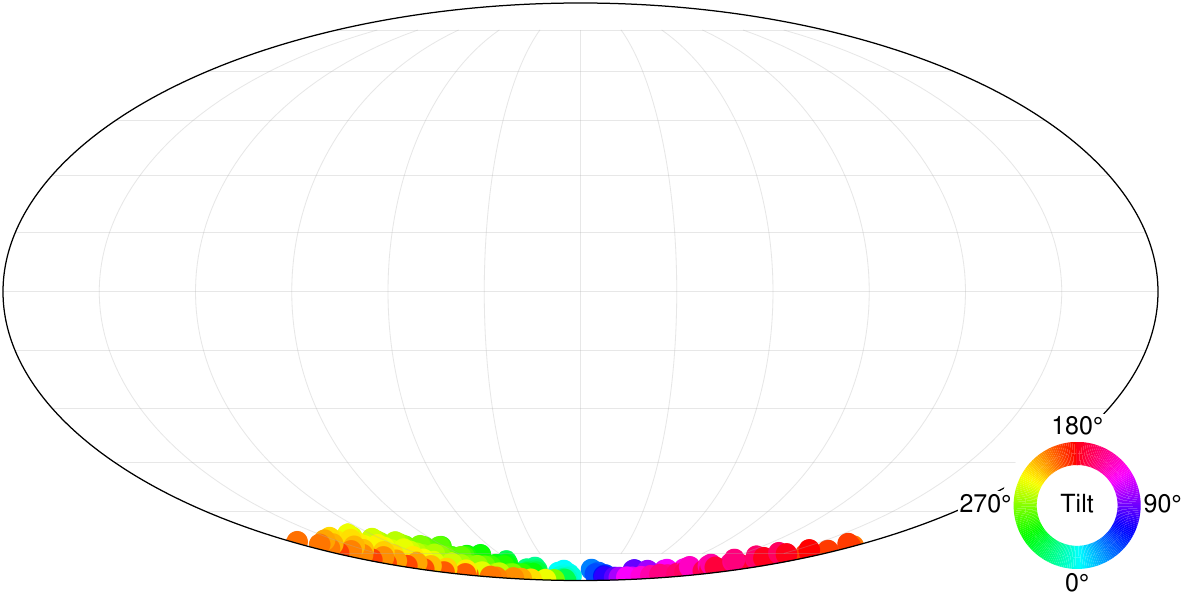}
        & \qualcell{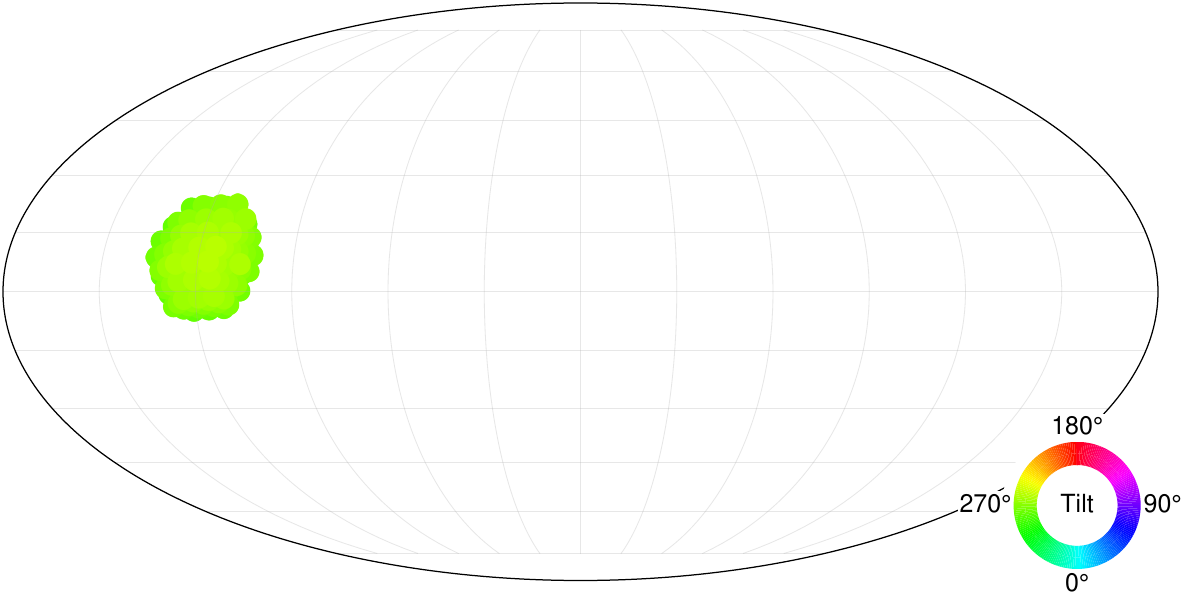}
        & \qualcell{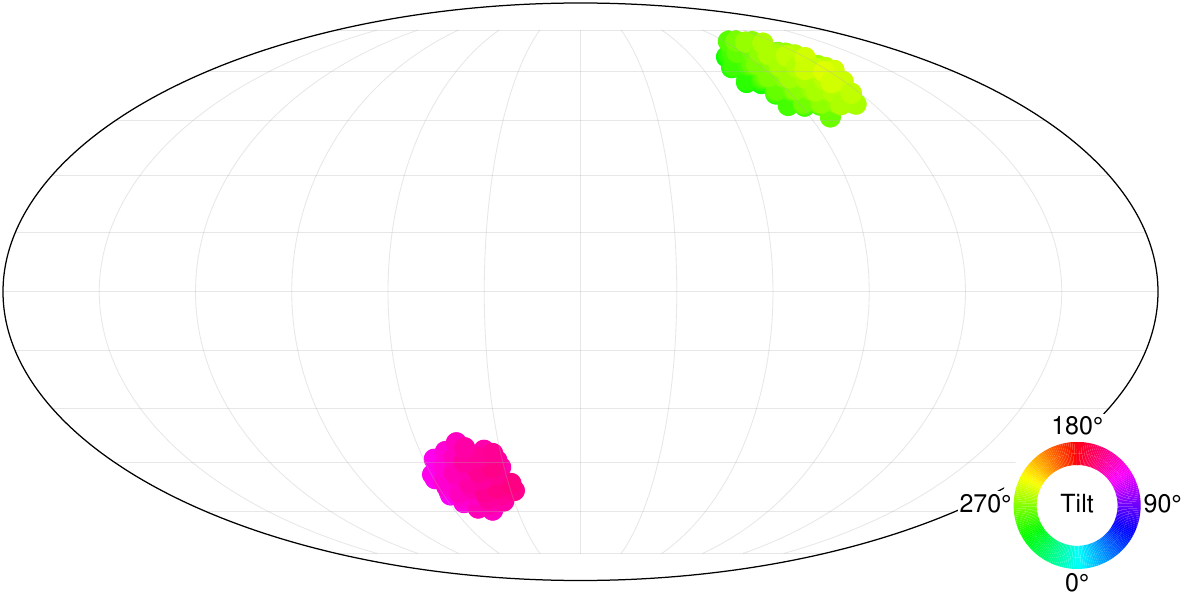}
        & \qualcell{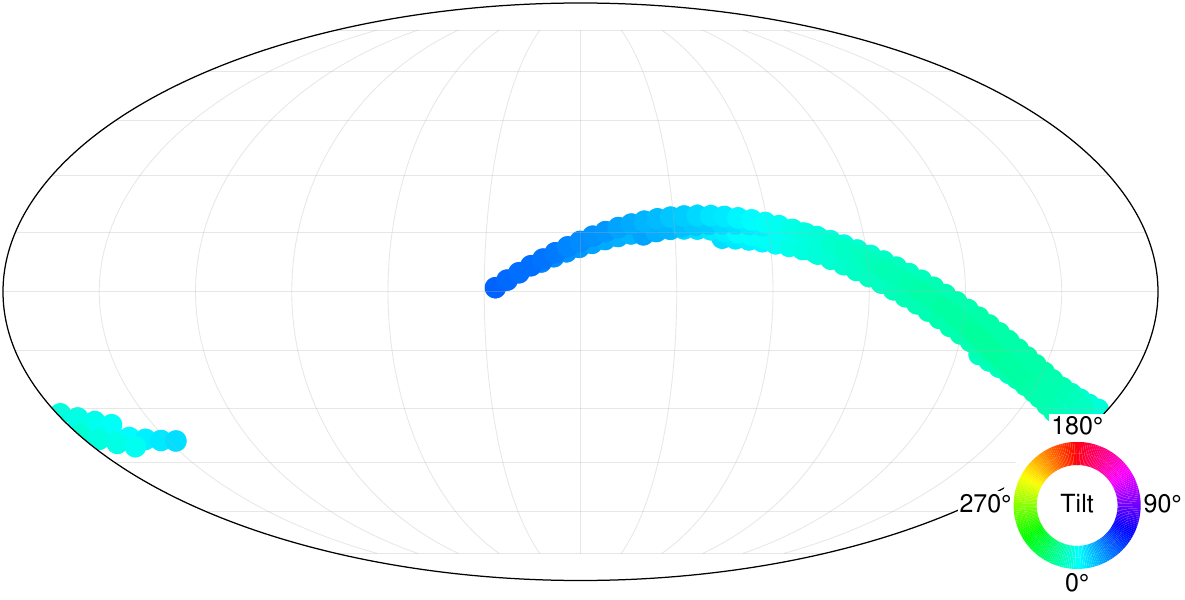} \\
        \rowlabel{Target}
        & \qualcell{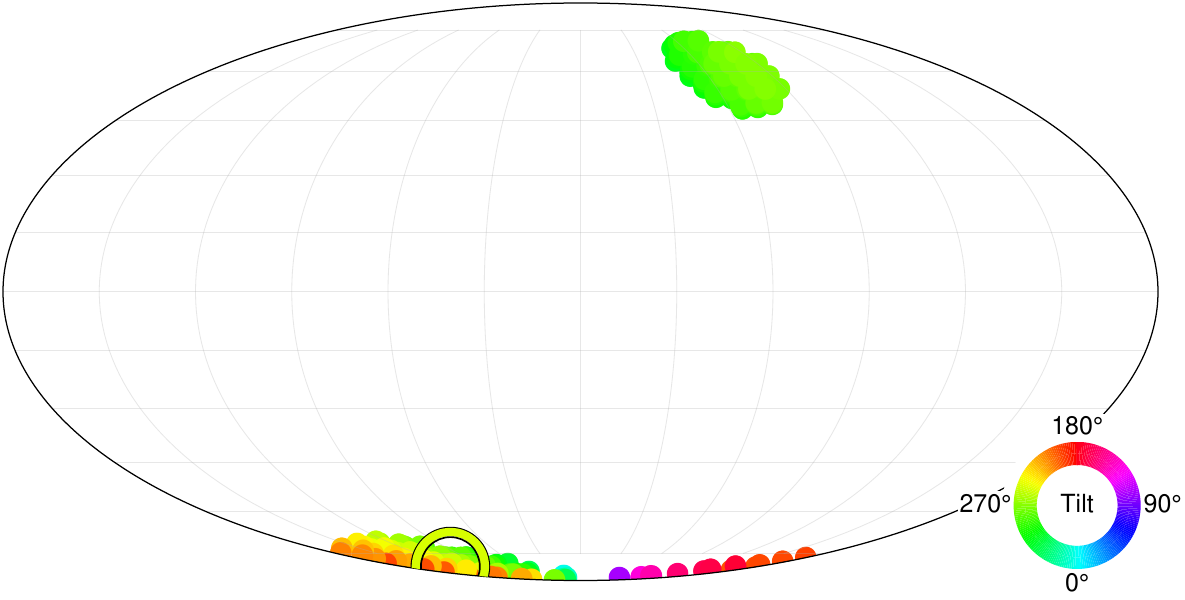}
        & \qualcell{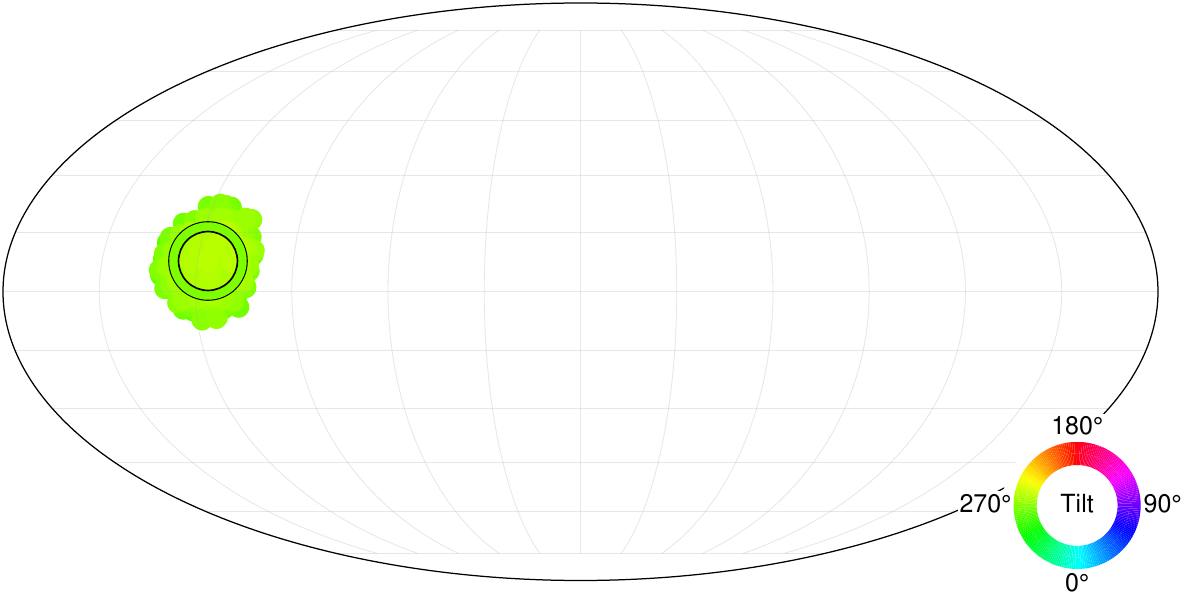}
        & \qualcell{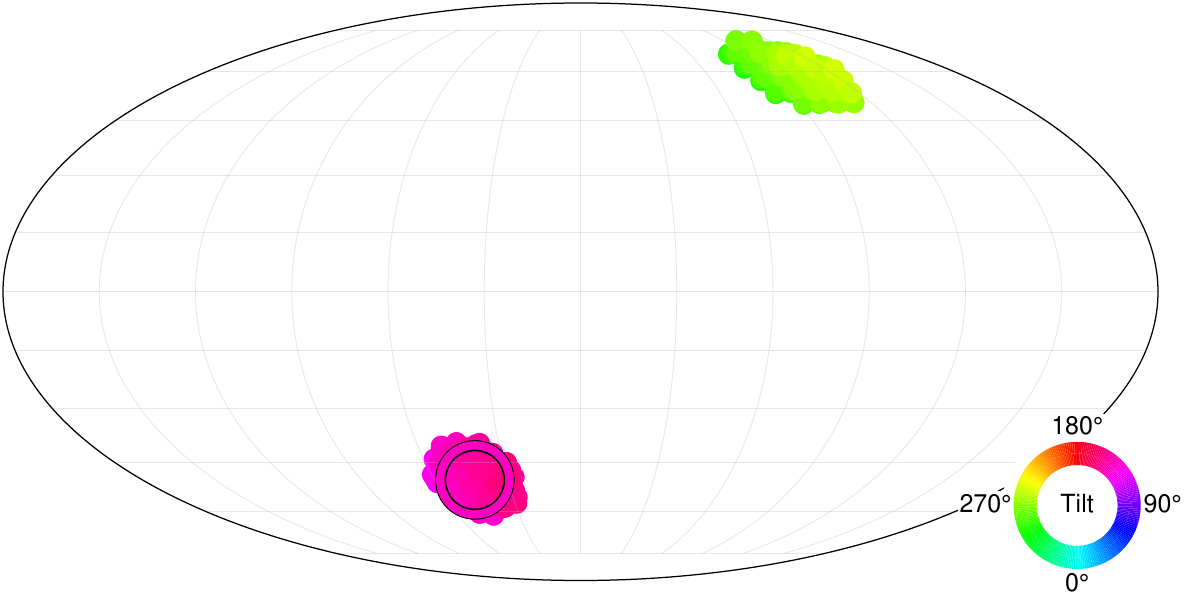}
        & \qualcell{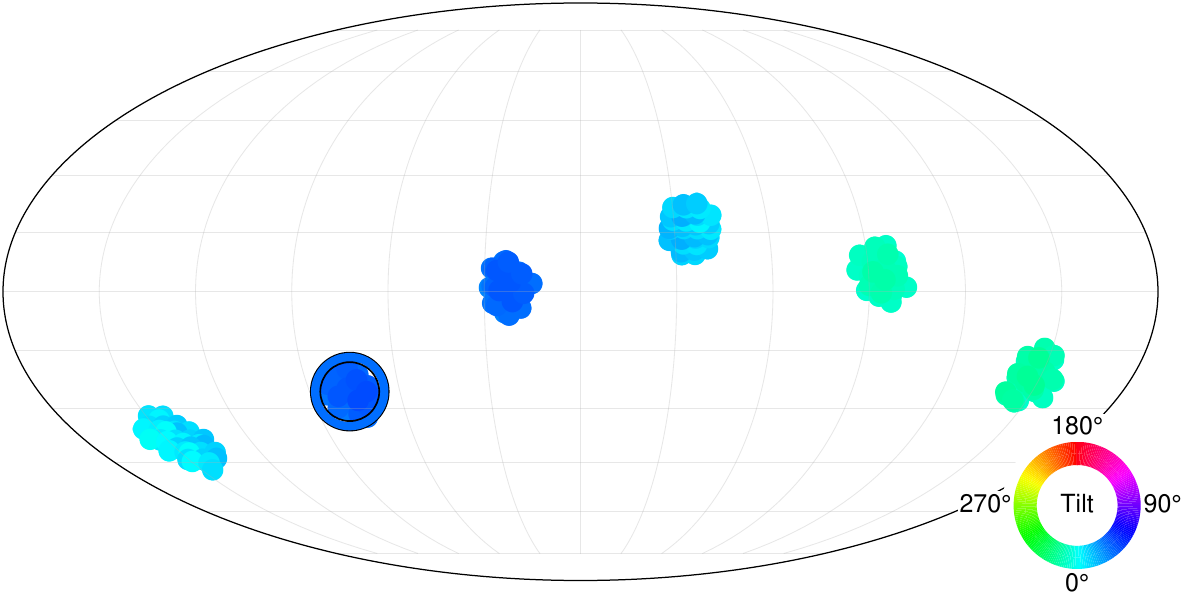} \\
    \end{tabular}
    \caption{\textbf{Qualitative ShapeNet results~\citep{chang2015shapenet}.} Rotations use a Mollweide projection of $S^2$, with hue indicating in-plane tilt~\citep{murphy2021implicit}. Filled circles show single predictions; for \citet{scarvelis2025symmetry}, the flipper selects one of 24 candidate orientations (dots; 50 votes, seed~0). \methodname{} and its target use $L_{\mathrm{sym}}$; the outlined circle marks the applied rotation. On the nearly $SO(2)$-symmetric lamp, all points on the arc are valid, including the prediction of \citet{scarvelis2025symmetry}. \methodname{} captures multiple target modes, although the second airplane mode ($81\%$ of the peak) falls below the display cutoff.}
    \label{fig:qualitative}
\end{figure}

\paragraph{Qualitative comparison.}
Figure~\ref{fig:qualitative} visualizes each method's predicted characteristic orientations, as a density for \methodname{}.
\methodname{} follows the target orbit: a single mode on chair, two modes for table's $C_2$ symmetry, and an arc through the six modes of lamp's $C_6$ label.
CHOIR's single prediction suffices for the asymmetric chair but covers at most one orbit element on symmetric shapes.
\citet{scarvelis2025symmetry} select one of the $24$ candidate orientations.
The lamp's broad arc reflects its near-continuous symmetry, which the $C_6$ label discretizes into six orientations (Appendix~\ref{appendix:axial_ambiguity}).

\subsection{Ablation study}
\begin{table}[!t]
\vspace{1em}
\centering
\caption{\textbf{Ablations on cellphone, table, and lamp} at $L_{\max}=2/4/6$, their respective $L_{\mathrm{sym}}$ bands. The base runs match Table~\ref{tab:success_chamfer}; the refinement ablation reuses those checkpoints with Newton--Raphson disabled. Accuracy is in \%, and CD is scaled by $10^{-3}$; bold marks the best value in each column. Appendix~\ref{appendix:properness} separately examines heat-kernel smoothing.}
\vspace{0.5em}
\label{tab:ablation}
\small
\setlength{\tabcolsep}{4pt}
\resizebox{\linewidth}{!}{%
\begin{tabular}{@{}l cc cc cc@{}}
\toprule
& \multicolumn{2}{c}{cellphone ($L_{\max}{=}2$)}
& \multicolumn{2}{c}{table ($L_{\max}{=}4$)}
& \multicolumn{2}{c}{lamp ($L_{\max}{=}6$)}\\
\cmidrule(lr){2-3}\cmidrule(lr){4-5}\cmidrule(lr){6-7}
Method
& $\mathrm{Acc}_{\mathrm{sym}}@\epsilon$ $\uparrow$ & CD $\downarrow$
& $\mathrm{Acc}_{\mathrm{sym}}@\epsilon$ $\uparrow$ & CD $\downarrow$
& $\mathrm{Acc}_{\mathrm{sym}}@\epsilon$ $\uparrow$ & CD $\downarrow$\\
\midrule
\methodname{} (ours)
& \textbf{82.4} & ~~~~\textbf{5.0} & \textbf{84.2} & ~~\textbf{5.1} & 45.6 & 28.2\\
\midrule
w/o higher-degree coefficients ($L_{\max}{=}1$)
& ~~2.2 & 120.8 & 15.3 & 37.4 & 12.9 & 53.9\\
w/o Laplace--Beltrami weighting
& 80.4 & ~~~~5.5 & 70.5 & ~~7.4 & 44.2 & 30.5\\
w/o equivariance loss ($\alpha{=}0$)
& 80.7 & ~~~~5.4 & 81.1 & ~~5.5 & \textbf{45.7} & \textbf{24.9}\\
w/o Newton--Raphson refinement (grid argmax)
& 62.7 & ~~~~7.2 & 62.6 & ~~7.4 & 39.5 & 29.1\\
\bottomrule
\end{tabular}}
\end{table}

Table~\ref{tab:ablation} evaluates each component at the $L_{\mathrm{sym}}$ bands of cellphone, table, and lamp.
These categories cover the smallest and largest symmetric training sets, together with the category richest in high-order $C_n$ and continuous symmetries.
Truncating the spectral head to $L_{\max}=1$, below the first expressible degree of all $C_n$ and $D_n$ (Proposition~\ref{prop:first_degree}), yields the largest drop
($84.2 \!\to\! 15.3$ $\mathrm{Acc}_{\mathrm{sym}}$,
$5.1 \!\to\! 37.4$ CD on table), confirming that higher-degree irreps
are needed for orbit ambiguity.

Removing the Laplace--Beltrami weighting costs $13.7$\,pp on table
($84.2 \!\to\! 70.5$) and less on cellphone and lamp ($-2.0$ and
$-1.4$\,pp), consistent with balancing each degree's contribution to the loss.
The representation and target remain unchanged in this ablation; only the relative contribution of each degree to the loss changes.
The table gap therefore shows that retaining higher-degree coefficients alone is insufficient: their training weight also matters for recovering the orbit.

Removing the equivariance term lowers accuracy on cellphone and table
($82.4 \!\to\! 80.7$, $84.2 \!\to\! 81.1$) and leaves lamp nearly unchanged
($45.6 \!\to\! 45.7$).
These smaller changes are consistent with its role as a consistency regularizer.
The backbone and spectral head already enforce the required transformation law, and thus the loss does not supply the model's equivariance.
Instead, it encourages predictions from two rotated views of the same shape to agree after transforming their coefficients into a common frame (Appendix~\ref{appendix:model_training}).
This complements orbit supervision by penalizing small equivariance deviations introduced by numerical operations in the implementation.

Disabling Newton--Raphson refinement reads the argmax directly from the $6{,}912$-point Hopf grid while keeping the trained predictor fixed.
Accuracy falls by $19.7$\,pp on cellphone ($82.4 \!\to\! 62.7$), $21.6$\,pp on table ($84.2 \!\to\! 62.6$), and $6.1$\,pp on lamp ($45.6 \!\to\! 39.5$).
Chamfer distance also increases in all three categories, from $5.0$ to $7.2$, $5.1$ to $7.4$, and $28.2$ to $29.1$, respectively.
With predicted densities fixed, these drops reflect localization error from restricting predictions to the coarse grid.
The coarse grid initializes the search, and Newton--Raphson refinement improves localization to meet the geometry-dependent $10^\circ$ criterion without requiring an additional network evaluation.

\subsection{Test-time compute scaling for enhanced performance}
\label{sec:exp:averaging}
Test-time compute scaling offers an effective way to boost performance at the cost of increased latency. 
\citet{scarvelis2025symmetry} improve accuracy through rotation voting in testing; the orienter maps predictions from $50$ randomly rotated inputs and selects the one minimizing summed octahedral-invariant loss over all votes, while the flipper also selects the most frequent prediction from $50$ random octahedral flips.
This raises mean accuracy from $73.7$ to $86.0$ at $353.2$\,ms per shape (Table~\ref{tab:tta}). \methodname{} also improves mean accuracy from $82.8$ to $85.5$ at $28.5$\,ms by using two complementary test-time scaling methods: best-of-$N$ selection and coefficient averaging, described below. 

\emph{Best-of-$N$ selection (BoN)}: Following the verifier-based selection strategy of \citet{cobbe2021training}, 
we score candidate orientations at predicted density peaks and select the highest-scoring one.
To filter out low peaks, including potential ringing artifacts, we retain
up to four grid maxima at or above a fixed relative-height threshold
(we use $0.7$ of the highest peak), then apply Newton--Raphson
refinement to each (Sec.~\ref{sec:method:inference}).
The DGCNN verifier~\citep{wang2019dynamic} assigns a scalar canonical-alignment
score to the point cloud canonicalized by each candidate. It is trained on the training split to assign higher
scores to valid orientations (Appendix~\ref{appendix:verifier}).
The verifier is used only when at least two peaks qualify, which occurs
for $0.2\%$--$100\%$ of test inputs depending on the category. Canonicalizing the input with each candidate makes verification rotation-invariant, up to finite-grid errors (Appendix~\ref{appendix:averaging}).

\emph{Coefficient averaging (CA)}: we form $8$ inputs of $1{,}024$ points
from the same $2{,}000$-point cloud using subsampling and small spatial
perturbations (Appendix~\ref{appendix:coeff_avg_exp}).
We average their predicted coefficients and run one peak search;
this averages the predicted densities $f$ by linearity, aiming to reduce prediction variance across input samples.
Rotation augmentation is redundant under exact $SO(3)$ equivariance:
after undoing each input rotation, the predicted density is unchanged.

Best-of-$N$ raises the six-category mean accuracy from $82.8$ to $84.6$,
mostly on lamp ($+5.0$\,pp), cellphone ($+4.1$\,pp) and table ($+0.9$\,pp).
Combined, they outperform 50-vote TTA in accuracy on chair and cellphone at about $12\times$ lower latency. At matched latency (four votes per network), \citet{scarvelis2025symmetry} reach $81.0$ versus our $85.5$ mean accuracy (Appendix~\ref{appendix:matched_latency}).

\begin{table}[t]
\centering
\caption{\textbf{Performance and latency with additional test-time computation.} Base models and protocol match Table~\ref{tab:success_chamfer}. Best-of-$N$ selects one of up to four candidate modes (Sec.~\ref{sec:exp:averaging}). Coefficient averaging uses eight inputs (Appendix~\ref{appendix:coeff_avg_exp}); other \methodname{} rows use one input. TTA uses 50 votes per network. Latency is the wall time per shape at batch size 64 on one RTX~3090 (Appendix~\ref{appendix:data_eval}). Bold: best; underline: second best.}
\label{tab:tta}
\small
\resizebox{\linewidth}{!}{%
\begin{tabular}{@{} l *{6}{r} @{\hskip 6pt} *{6}{r} @{\hskip 6pt} r @{}}
\toprule
\multirow{2}{*}[-0.5ex]{Method}
& \multicolumn{6}{c}{Mean Chamfer distance ($\times 10^{-3}$) $\downarrow$}
& \multicolumn{6}{c}{$\mathrm{Acc}_{\mathrm{sym}}@\epsilon$ (\%) $\uparrow$}
& \multirow{2}{*}[-0.5ex]{\shortstack{Latency\\(ms) $\downarrow$}} \\
\cmidrule(lr){2-7} \cmidrule(lr){8-13}
& plane & car & chair & table & lamp & phone
& plane & car & chair & table & lamp & phone & \\
\midrule
\citet{scarvelis2025symmetry}
& 4.6 & 3.4 & 4.3 & 5.5 & 29.5 & 9.1
& 81.9 & 90.1 & 85.5 & 80.5 & 36.9 & 67.6 & \underline{7.1} \\
\citet{scarvelis2025symmetry} + TTA
& \textbf{0.8} & 1.6 & \underline{2.0} & \textbf{3.6} & \textbf{18.6} & 4.5
& \textbf{96.4} & \textbf{99.5} & \underline{93.9} & \textbf{87.7} & \textbf{54.8} & 83.6 & 353.2 \\
\methodname{}
& 1.5 & \underline{1.2} & 2.1 & 5.1 & 28.2 & 5.0
& 92.6 & 98.3 & 93.8 & 84.2 & 45.6 & 82.4 & \textbf{3.0} \\
\methodname{} + BoN
& 1.5 & \underline{1.2} & 2.1 & 4.9 & 27.5 & \underline{4.4}
& 93.1 & 98.5 & 93.8 & 85.1 & 50.6 & \underline{86.5} & 7.8 \\
\methodname{} + BoN + CA
& \underline{1.2} & \textbf{1.1} & \textbf{1.7} & \underline{4.5} & \underline{26.5} & \textbf{4.1}
& \underline{94.9} & \underline{99.1} & \textbf{95.2} & \underline{86.1} & \underline{51.3} & \textbf{86.6} & 28.5 \\
\bottomrule
\end{tabular}%
}
\end{table}

\section{Conclusion}
\label{sec:conclusion}

We have introduced \methodname{}, an equivariant framework that represents 3D object orientation as a continuous distribution over $SO(3)$.
This formulation captures the full orbit of valid orientations induced by symmetry, allowing multiple correct poses to coexist in a single prediction.
The equivariant backbone and spectral head predict a truncated Wigner-D expansion that transforms consistently with the input.
On ShapeNet, under per-category training and single-pass inference, \methodname{} outperforms the previous state of the art in all categories.
Best-of-$N$ selection and coefficient averaging achieve mean accuracy within $0.5$ percentage points of the $50$-vote result of \citet{scarvelis2025symmetry}, at roughly $12\times$ lower latency, without using rotation augmentation.
These results support a distributional view that preserves geometric ambiguity while enabling task-specific pose selection.

\section{Limitations}
\label{sec:limitations}

The output has unit mass but may contain negative side lobes; heat-kernel smoothing reduces them at the cost of localization accuracy (Appendix~\ref{appendix:properness}). We predict orientations from density peaks; interpreting the output as a probability density additionally requires nonnegativity.
Our supervision covers symmetry ambiguity in complete shapes, but not partial observations, appearance ambiguity, or unequally weighted modes. Although the spectral representation can express these cases, extending supervision to them remains untested.
The labeler is limited to $C_n$ and $D_n$ with $n\leq6$, excluding polyhedral groups, and the threshold $\tau$ and smoothing scale $\sigma$ are chosen heuristically.
Finally, we train per-class models; a single model for all 55 categories remains untested.

\section*{Acknowledgments}
This work was supported by the Institute of Information \& communications Technology Planning \& Evaluation (IITP) grants funded by the Korean government (MSIT) (RS-2022-II220290: Visual Intelligence for Space-Time Understanding and Generation based on Multi-layered Visual Common Sense (50\%), RS-2022-II220113: Developing a Sustainable Collaborative Multi-modal Lifelong Learning Framework (45\%), RS-2019-II191906: AI Graduate School Program at POSTECH (5\%)).

\bibliographystyle{abbrvnat}
\bibliography{main}

\newpage

\appendix

\startcontents[appendix]
{\centering\Large\bfseries Appendix\par}
\vspace{0.5ex}
\section*{Appendix contents}
\printcontents[appendix]{l}{1}{\setcounter{tocdepth}{2}}
\clearpage

\FloatBarrier
\section{Theory and proofs}
\subsection{Harmonic analysis on \texorpdfstring{$SO(3)$}{SO(3)} via the Peter--Weyl theorem}
\label{appendix:peter_weyl}
 
We first review why Wigner-D coefficients can represent orientation distributions, then relate the retained degrees to the symmetry groups they can express.
 
\paragraph{Peter--Weyl theorem.}
Let $G$ be a compact real Lie group.
By the Peter--Weyl theorem, $L^2(G)$ is a Hilbert space direct sum indexed by the equivalence classes of irreducible unitary representations $(\rho, V_\rho)$ of $G$:
\begin{equation}
    L^2(G) \;\cong\; \widehat{\bigoplus}_{\rho \in \hat{G}}\,
    V_\rho \otimes V_\rho^*,
\end{equation}
where $\hat{G}$ denotes the unitary dual of $G$.
By the Schur orthogonality relations, the matrix coefficients
$\rho_{ij}(g) = \langle e_i, \rho(g) e_j \rangle$ are mutually
orthogonal with $\|\rho_{ij}\|_{L^2}^2 = 1/\dim\rho$; the rescaled
collection
$\{\sqrt{\dim\rho}\;\rho_{ij}\}$ is a complete orthonormal Fourier basis for $L^2(G)$.
 
\paragraph{Application to \texorpdfstring{$SO(3)$}{SO(3)}.}
$SO(3)$ is a compact real Lie group, and thus the Peter--Weyl theorem applies.
Its irreducible unitary representations are indexed by non-negative
integers $l \in \{0, 1, 2, \ldots\}$, with each irrep $V^l$ having
dimension $2l+1$.
The corresponding decomposition is
\begin{equation}
    L^2(SO(3)) \;\cong\; \widehat{\bigoplus}_{l=0}^{\infty}\,
    V^l \otimes (V^l)^* \;\cong\;
    \widehat{\bigoplus}_{l=0}^{\infty}\, \mathrm{End}(V^l),
\end{equation}
where $\mathrm{End}(V^l) \cong \mathbb{R}^{(2l+1)\times(2l+1)}$ is the space of linear maps from $V^l$ to itself.
 
\paragraph{Wigner-D matrices as basis elements.}
The real spherical harmonics $\{Y^l_m\}_{m=-l}^{l}$ form an orthonormal
basis for $V^l$.
In this basis, the group action of $R \in SO(3)$ on $V^l$ is represented
by the degree-$l$ Wigner-D matrix $D^l(R) \in \mathbb{R}^{(2l+1)\times(2l+1)}$,
whose $(i,j)$-entry is the matrix coefficient
$D^l_{ij}(R) = \langle Y^l_i, \rho^l(R) Y^l_j \rangle$.
These matrix coefficients satisfy the Schur orthogonality relations,
\begin{equation}
\label{eq:schur_so3}
    \int_{SO(3)} D^l_{ij}(R)\, D^{l'}_{i'j'}(R)\, \mathrm{d}R
    = \frac{1}{2l+1}\,\delta_{ll'}\,\delta_{ii'}\,\delta_{jj'},
\end{equation}
and thus $\{\sqrt{2l+1}\,D^l_{ij}\}$ over all $l$ is a complete orthonormal basis for $L^2(SO(3))$.
 
\paragraph{Fourier expansion.}
Each square-integrable function $f \in L^2(SO(3))$ admits the expansion
\begin{equation}
\label{eq:fourier_expansion}
    f(R) = \sum_{l=0}^{\infty} (2l+1)\,
    \operatorname{tr}\!\bigl(H^l\, D^l(R)^\top\bigr),
    \quad H^l \in \mathbb{R}^{(2l+1)\times(2l+1)},
\end{equation}
where $H^l = \int_{SO(3)} f(R)\, D^l(R)\, \mathrm{d}R$ is the degree-$l$
Fourier coefficient matrix and $\mathrm{d}R$ denotes the normalized Haar measure (total mass $1$) on
$SO(3)$.
Truncating at degree $L_{\max}$ gives the band-limited approximation used
in our method, with a coefficient vector of dimension
$\sum_{l=0}^{L_{\max}}(2l+1)^2$.

\paragraph{Plancherel identity.}
For a compact group $G$, the Fourier transform
$f \mapsto \{\hat{f}(\rho)\}_{\rho \in \hat{G}}$ with
$\hat{f}(\rho) = \int_G f(g)\, \rho(g)\, \mathrm{d}g$, with $\mathrm{d}g$ the normalized Haar measure, satisfies
\begin{equation}
    \|f\|_{L^2(G)}^2
    = \sum_{\rho \in \hat{G}} (\dim\rho)\, \|\hat{f}(\rho)\|_F^2.
\end{equation}
Specializing to $SO(3)$, where $\dim\rho^l = 2l+1$ and
$\hat{f}(\rho^l) = H^l$,
\begin{equation}
\label{eq:plancherel}
    \|f\|_{L^2(SO(3))}^2
    = \sum_{l=0}^{\infty} (2l+1)\, \|H^l\|_F^2,
\end{equation}
which follows directly from the orthogonality relations of
Eq.~\eqref{eq:schur_so3}. Up to the per-degree factors $2l+1$, the
Fourier transform is thus an isometry between $L^2(SO(3))$ and the
space of coefficient blocks, enabling coefficient-based distances between band-limited densities (Appendix~\ref{appendix:objective_analysis}).

\paragraph{Which symmetry groups a band can express.}
Our labels are heat-damped group averages.
The multiplicity of the trivial representation at each degree determines which groups a truncated label can distinguish and the first degree at which they become distinguishable.
These multiplicities also identify groups directly from stored coefficients, allowing us to analyze the labels (Appendix~\ref{appendix:sym_stats}) and reconstruct the Bingham mixture's orbit components without additional information (Appendix~\ref{appendix:dist_heads}).

\begin{lemma}[Group identification]
\label{lem:group_id}
Let $G \leq SO(3)$ be a closed subgroup and let
$F^l_G = \frac{1}{|G|} \sum_{g \in G} D^l(g)$, with the sum replaced by
the Haar average when $G$ is continuous. Then:
\begin{enumerate}[label=(\roman*),itemsep=1pt,topsep=2pt,align=left,
labelindent=0pt,widest=iii,leftmargin=*]
\item $F^l_G$ is the orthogonal projector onto the subspace of
$G$-invariant vectors of $V^l$; in particular
$\|F^l_G\|_F^2 = \operatorname{tr} F^l_G = m_l(G) \in
\mathbb{Z}_{\geq 0}$, the multiplicity of the trivial representation
of $G$ in $V^l$.
\item $m_l(C_n) = 1 + 2\lfloor l/n \rfloor$ and
$m_l(D_n) = \lfloor l/n \rfloor + \mathbf{1}[l \text{ even}]$.
\item The full sequence $(m_l(G))_{l \geq 0}$ depends only on the
conjugacy class of $G$ and determines it completely: distinct
conjugacy classes of closed subgroups have distinct multiplicity
sequences. Truncation to $l \leq L$ is what loses information: the
tuple $\mathbf{m}_L(G) = (m_0, \dots, m_L)$ still separates each
pair whose separating degree lies within the band (for $C_n$ and
$D_n$, the degree separating them from $SO(2)$ and $O(2)$ is $n$), and, for each band $L \geq 2$, merges the
remainder into the band-limit fibers $\{C_n : n > L\} \cup \{SO(2)\}$,
$\{D_n : n > L\} \cup \{O(2)\}$, and a polyhedral fiber that thins
with the band ($\{T, O, I, SO(3)\}$ for $L < 3$, $\{O, I, SO(3)\}$
at $L = 3$, and $\{I, SO(3)\}$ for $4 \leq L < 6$), following the
first-invariant degrees $3$, $4$, $6$ of $T$, $O$, $I$.
\end{enumerate}
\end{lemma}

Part (i) follows from the standard projector onto the invariant subspace.
Part (ii), together with the first-invariant degrees $3$, $4$, and $6$ of $T$, $O$, and $I$, follows from Theorem~3.2 of \citet{ihrig1984pattern}: with the axis along $z$, a
degree-$l$ vector is $C_n$-invariant iff its azimuthal index satisfies
$n \mid m$, and the flip of $D_n$ keeps one combination of each pair
$\pm m$ and the $m = 0$ line only for even $l$. Part (iii) follows from
(ii) and the classification of the closed subgroups of
$SO(3)$~\citep{golubitsky1988singularities}: $m_1$ and $m_2$ split the
classes, the first degree at which $m_l$ departs from the $SO(2)$ or
$O(2)$ pattern recovers $n$, and below that degree the tuples of $C_n$
and $D_n$ coincide with those of $SO(2)$ and $O(2)$, as the polyhedral
groups coincide with $SO(3)$ below their first invariants.
The proposition below turns the count into the density-level claim
that Sec.~\ref{sec:method:lsym} uses; the same condition $n \mid m$
underlies the spherical-harmonic symmetry-detection criteria
of~\citet{martinet2006accurate}.

\begin{proposition}[First expressible degree]
\label{prop:first_degree}
Fix the common axis of $C_n$ or $D_n$ ($n \geq 2$), and let $f_L^G$
denote the band-limited Haar-averaged orbit density of $G$ with any positive
per-degree damping. Then:
(i) for each band $L < n$, $f_L^{C_n} = f_L^{SO(2)}$ and
$f_L^{D_n} = f_L^{O(2)}$ identically on $SO(3)$, and thus no band below $n$
distinguishes either discrete orbit from its corresponding continuous orbit; and
(ii) at $L = n$ the densities separate, and along the axial fiber
$\{R_z(\phi)\}$ the maxima of $f_n^{C_n}$ are exactly the $n$ orbit
elements $\phi = 2\pi j/n$.
\end{proposition}

\begin{proof}
Both parts follow from the condition $n \mid m$ of
Lemma~\ref{lem:group_id}(ii). (i) For $l < n$ the only admissible index
is $m = 0$, and thus the degree-$l$ projectors of $C_n$ and $SO(2)$ coincide
(with the flip, those of $D_n$ and $O(2)$); damping scales each block by
the same positive factor and the density is linear in the blocks.
(ii) At $l = n$ the pair $m = \pm n$ enters (for $D_n$, its flip-invariant
combination), and thus the densities separate; on the axial fiber the
density becomes $c_0 + a\cos(n\phi)$ with $a > 0$, the contribution of the
$m = \pm n$ entries, and thus peaks exactly at $\phi = 2\pi j/n$.
\end{proof}

\begin{table}[h]
\centering
\small
\caption{\textbf{Multiplicity signatures of closed subgroups of $SO(3)$} (Lemma~\ref{lem:group_id}). Stored labels extend to $l=6$, where all rows are distinct. Cyclic and dihedral orders separate from their continuous limits at $l=n$, and thus $C_{n\geq7}$ and $D_{n\geq7}$ share the displayed signatures with $SO(2)$ and $O(2)$, respectively.}
\label{tab:group_id}
\begin{tabular}{l ccccccc}
\toprule
& $m_0$ & $m_1$ & $m_2$ & $m_3$ & $m_4$ & $m_5$
& \multicolumn{1}{c}{$m_6$}\\
\cmidrule(lr){2-8}
$E$ & 1 & 3 & 5 & 7 & 9 & 11 & 13\\
$C_2$ & 1 & 1 & 3 & 3 & 5 & 5 & 7\\
$C_3$ & 1 & 1 & 1 & 3 & 3 & 3 & 5\\
$C_4$ & 1 & 1 & 1 & 1 & 3 & 3 & 3\\
$C_5$ & 1 & 1 & 1 & 1 & 1 & 3 & 3\\
$C_6$ & 1 & 1 & 1 & 1 & 1 & 1 & 3\\
$C_{n \geq 7}$, $SO(2)$ & 1 & 1 & 1 & 1 & 1 & 1 & 1\\
\midrule
$D_2$ & 1 & 0 & 2 & 1 & 3 & 2 & 4\\
$D_3$ & 1 & 0 & 1 & 1 & 2 & 1 & 3\\
$D_4$ & 1 & 0 & 1 & 0 & 2 & 1 & 2\\
$D_5$ & 1 & 0 & 1 & 0 & 1 & 1 & 2\\
$D_6$ & 1 & 0 & 1 & 0 & 1 & 0 & 2\\
$D_{n \geq 7}$, $O(2)$ & 1 & 0 & 1 & 0 & 1 & 0 & 1\\
\midrule
$T$ & 1 & 0 & 0 & 1 & 1 & 0 & 2\\
$O$ & 1 & 0 & 0 & 0 & 1 & 0 & 1\\
$I$ & 1 & 0 & 0 & 0 & 0 & 0 & 1\\
$SO(3)$ & 1 & 0 & 0 & 0 & 0 & 0 & 0\\
\bottomrule
\end{tabular}
\end{table}

A stored label satisfies $H^{*l} = \kappa_l F^l_G$, and thus its multiplicities are recovered as $m_l = \kappa_l^{-2}\, \|H^{*l}\|_F^2$ without accessing the shape or repeating symmetry detection.
We use this reconstruction to supply label-derived components to the Bingham baseline (Appendix~\ref{appendix:dist_heads}).
At $L = 5$, we reconstruct $C_6$ and $D_6$ labels as $C_{12}$ and $D_{12}$ because their retained coefficients coincide.
Regenerating the coefficients checks each reconstruction, although at this band the check cannot resolve the flip-axis phase of a $D_6$ label, a limitation affecting 4 of the 8{,}436 table shapes in this reconstruction.

The fibers in (iii) are
Proposition~\ref{prop:first_degree}(i) at the vocabulary boundary:
a $C_6$ label first separates from a continuous one at $l = 6$, the
same $l \geq n$ threshold that governs peak-search resolution
and motivates the
$L_{\mathrm{sym}}$ rule (Sec.~\ref{sec:method:lsym}). At $L=5$, however, these fibers are unambiguous within the labeler's vocabulary: it stops at $n = 6$ (Sec.~\ref{sec:method:sym_label}), leaving one possible output group in each relevant fiber and none in $\{I, SO(3)\}$.
Finally, all $C_n$ and $D_n$ have $m_2 \geq 1$ while $T$, $O$, $I$
have $m_2 = 0$, and thus a polyhedral label could not be silently misread
as cyclic or dihedral.

\FloatBarrier
\subsection{Equivariance proof}
\label{appendix:equivariance_proof}
 
For an observed cloud $\mathbf{X}=\mathbf{P}R^*$, our network organizes the predicted Fourier coefficients in a block-diagonal matrix
\begin{equation}
    h(\mathbf{X}) = \bigoplus_{l=0}^{L_{\max}} \hat{H}^l,
\end{equation}
whose blocks define the truncated Fourier expansion of the predicted orientation density,
\begin{equation}
    h(\mathbf{X})(S) = \sum_{l=0}^{L_{\max}} (2l+1) \sum_{i,j=-l}^{l}
    \hat{h}^l_{ij} D^l_{ij}(S).
\end{equation}
\paragraph{Transport of the density with the input.}
A valid orientation $S$ is a characteristic orientation of the input:
$\mathbf{X}S^{\top}$ is canonical, as in the metrics of
Sec.~\ref{sec:experiments}. Rotating the input to
$\mathbf{X}R^{\top}$ (by $R^{\top}$ in the convention of Sec.~\ref{sec:problem}) gives the orientation $SR^{\top}$, since
$(\mathbf{X}R^{\top})(SR^{\top})^{\top} = \mathbf{X}S^{\top}$. Thus, the predicted density $f$ transforms as $(\rho(R)f)(S) = f(SR)$, or $h(\mathbf{X}R^{\top}) = \rho(R)\,h(\mathbf{X})$, with the representation law
\begin{equation}
    \rho(R_1R_2) = \rho(R_1)\rho(R_2),
    \qquad
    \bigl(\rho(R_1)\rho(R_2)f\bigr)(S) = \bigl(\rho(R_2)f\bigr)(SR_1) = f(SR_1R_2).
\end{equation}
This matches the input composition law, $(\mathbf{X}R_2^{\top})R_1^{\top} = \mathbf{X}(R_1R_2)^{\top}$.
Thus, successive input rotations transport the density in the same way as their product. Replacing $R$ by $R^{-1}$ gives the input convention used throughout the method: $h(\mathbf{X}R)(S) = h(\mathbf{X})(SR^{-1})$.

\begin{proposition}[Coefficient condition for equivariance]
\label{prop:equivariance}
Let $R \in SO(3)$. The predicted coefficients satisfy
$\hat{H}^l(\mathbf{X}R) = \hat{H}^l(\mathbf{X})\, D^l(R)$ for all
$l \leq L_{\max}$ if and only if
$h(\mathbf{X}R)(S) = h(\mathbf{X})(S R^{-1})$ for all $S \in SO(3)$.
The latter states that the predicted density transports with the
input: rotating the input by $R$ moves each mode of $h(\mathbf{X})$
from $S^{*}$ to $S^{*}R$, on the same side on which $R$ acts on the
input, so that repeated rotations keep the density aligned with the point
cloud.
\end{proposition}

\begin{proof}
Using the homomorphism property of Wigner-D matrices,
$D^l(gh) = D^l(g)D^l(h)$, we expand
\begin{align}
    h(\mathbf{X})(SR^{-1})
    &= \sum_{l=0}^{L_{\max}} (2l+1) \sum_{i,j=-l}^{l}
       \hat{h}^l_{ij} D^l_{ij}(SR^{-1}) \\
    &= \sum_{l=0}^{L_{\max}} (2l+1) \sum_{i,j=-l}^{l}
       \hat{h}^l_{ij}
       \left(\sum_{k=-l}^{l} D^l_{ik}(S) D^l_{kj}(R^{-1})\right) \\
    &= \sum_{l=0}^{L_{\max}} (2l+1) \sum_{i,k=-l}^{l}
       \left(\sum_{j=-l}^{l} \hat{h}^l_{ij}\, D^l_{kj}(R^{-1})\right)
       D^l_{ik}(S).
\end{align}
The inner sum contracts the \emph{column} index of both factors, and thus
its matrix form carries a transpose:
\begin{equation}
    \sum_{j=-l}^{l} \hat{h}^l_{ij}\, D^l_{kj}(R^{-1})
    = \bigl[\hat{H}^l\, D^l(R^{-1})^{\top}\bigr]_{ik}
    = \bigl[\hat{H}^l\, D^l(R)\bigr]_{ik},
\end{equation}
where the last step uses the orthogonality of the real Wigner-D
matrices, $D^l(R^{-1}) = D^l(R)^{\top}$. Hence the function
$S \mapsto h(\mathbf{X})(SR^{-1})$ is the expansion with coefficient
blocks $\hat{H}^l(\mathbf{X})\,D^l(R)$. If
$\hat{H}^l(\mathbf{X}R) = \hat{H}^l(\mathbf{X})D^l(R)$ for all $l$,
the functions $h(\mathbf{X}R)$ and $S \mapsto h(\mathbf{X})(SR^{-1})$
have identical coefficients and therefore coincide. Conversely, the
matrix entries $\{D^l_{ik}\}$ are linearly independent functions on
$SO(3)$ (Peter--Weyl), and thus equality of the two functions forces
equality of the coefficients degree by degree. The condition is
therefore both necessary and sufficient.
\end{proof}

\FloatBarrier
\subsection{Equivariance of the spectral head}
\label{appendix:head_equivariance}
 
\begin{proposition}[Equivariance of the spectral head]
\label{prop:head_equivariance}
In exact arithmetic, the spectral head satisfies
\begin{equation}
    \hat{H}^l(\mathbf{X}R) = \hat{H}^l(\mathbf{X})\, D^l(R)
    \quad \forall\, R \in SO(3), \quad l = 0, \ldots, L_{\max}.
\end{equation}
\end{proposition}

\begin{proof}
We track each degree-$l$ feature block under an input rotation $R$.
 
\paragraph{Notation.}
Let $\{v_c(\mathbf{X})\}_{c=1}^C$ denote the $C$ type-$1$ equivariant
vectors produced by the VN backbone after mean pooling on input
$\mathbf{X}$.
Rotating $\mathbf{X}\in\mathbb{R}^{N\times 3}$ by $R\in SO(3)$ sends each row $x_i$ to $x_iR$ and the cloud to $\mathbf{X}R$.
The VN backbone is equivariant to this action, and thus each $v_c$, written as a row vector, transforms in the same way:
\begin{equation}
    v_c(\mathbf{X}R) = v_c(\mathbf{X})\,R
    \quad \forall\, c.
    \label{eq:vn_equiv}
\end{equation}
Mean pooling commutes with the linear action of $R$ and therefore preserves equivariance.
 
\paragraph{Spherical harmonic projection.}
The degree-$l$ SH feature for channel $c$ is
$\mathbf{z}^l_c(\mathbf{X}) = Y^l(v_c(\mathbf{X})) \in \mathbb{R}^{2l+1}$, written as a row vector, with $Y^l$ evaluated at $v/\|v\|$ and $Y^l(0) = 0$ for $l \geq 1$.
By the defining property of real spherical harmonics, written for row vectors,
$Y^l(vQ) = Y^l(v)\,D^l(Q)$ for all $Q \in SO(3)$.
Combining this identity with the backbone transformation in Eq.~\eqref{eq:vn_equiv} gives
\begin{equation}
    \mathbf{z}^l_c(\mathbf{X}R)
    = Y^l(v_c(\mathbf{X})\,R)
    = Y^l(v_c(\mathbf{X}))\,D^l(R)
    = \mathbf{z}^l_c(\mathbf{X})\,D^l(R).
\end{equation}
Stacking over channels, the full degree-$l$ block transforms as
\begin{equation}
    \mathbf{z}^l(\mathbf{X}R) = \mathbf{z}^l(\mathbf{X})\,D^l(R),
    \label{eq:sh_equiv}
\end{equation}
where $D^l(R)$ acts on the $(2l+1)$ irrep dimension and leaves the channel index unchanged.
Writing the block as a $C \times (2l+1)$ matrix whose rows are the channels makes this separation explicit: channel mixing acts from the left, while rotations act from the right, and thus the two commute.
The following steps preserve equivariance through this separation and scalar gates that are invariant to rotation.
 
\paragraph{Equivariant linear layers.}
Each linear layer mixes channels with $W^l \in \mathbb{R}^{C_{\mathrm{out}} \times C_{\mathrm{in}}}$, applying the same channel weights independently to each coordinate of the degree-$l$ representation:
\begin{equation}
    [W^l \mathbf{z}^l]_{c'} = \sum_c W^l_{c'c}\,\mathbf{z}^l_c \in \mathbb{R}^{2l+1}.
\end{equation}
The channel action of $W^l$ commutes with the irrep action of $D^l(R)$ on $\mathbb{R}^{C \times (2l+1)}$:
\begin{align}
    [W^l (\mathbf{z}^l D^l(R))]_{c'}
    &= \sum_c W^l_{c'c}\,\mathbf{z}^l_c\,D^l(R) \notag \\
    &= \Bigl(\sum_c W^l_{c'c}\,\mathbf{z}^l_c\Bigr) D^l(R) \notag \\
    &= [W^l\,\mathbf{z}^l]_{c'}\,D^l(R).
\end{align}
Hence if $\mathbf{z}^l(\mathbf{X}R) = \mathbf{z}^l(\mathbf{X})\,D^l(R)$,
then after the linear layer the same relation holds.
 
\paragraph{Gate nonlinearity.}
After the first linear layer, the $l{=}0$ output splits into a self-path,
passed through $\tanh$ to the second layer, and a gate-path
$\tilde{\mathbf{z}}^0_{\mathrm{gate}}$ with one entry per $l{\geq}1$ channel.
The gate scalar for channel $c$ is
$s_c = \sigma([\tilde{\mathbf{z}}^0_{\mathrm{gate}}]_c)$,
derived solely from the $l{=}0$ channel.
Since $D^0(R) = 1$ for all $R \in SO(3)$, the $l{=}0$ channel is
rotation-invariant:
\begin{equation}
    \tilde{\mathbf{z}}^0_{\mathrm{gate}}(\mathbf{X}R)
    = \tilde{\mathbf{z}}^0_{\mathrm{gate}}(\mathbf{X})\,D^0(R)
    = \tilde{\mathbf{z}}^0_{\mathrm{gate}}(\mathbf{X}).
\end{equation}
Therefore $s_c(\mathbf{X}R) = s_c(\mathbf{X})$, and gating preserves equivariance for all $l \geq 1$:
\begin{equation}
    s_c(\mathbf{X}R) \cdot \mathbf{z}^l_{c}(\mathbf{X}R)
    = s_c(\mathbf{X}) \cdot \mathbf{z}^l_c(\mathbf{X})\,D^l(R)
    = [s_c(\mathbf{X}) \cdot \mathbf{z}^l_c(\mathbf{X})]\,D^l(R).
\end{equation}
 
\paragraph{Composition and conclusion.}
The spectral head is the composition
$\mathrm{Linear}_2 \circ \mathrm{Gate} \circ \mathrm{Linear}_1 \circ \mathrm{SH}$.
The three preceding paragraphs show that each constituent map $\phi$ satisfies
\begin{equation}
    \phi(\mathbf{z}^l(\mathbf{X}R)) = \phi(\mathbf{z}^l(\mathbf{X}))\,D^l(R),
\end{equation}
and thus after the composition each output channel, a row vector in
$\mathbb{R}^{2l+1}$, transforms by right multiplication with $D^l(R)$. The degree-$l$
coefficient block stacks the $2l+1$ output channels as the rows of
$\hat{H}^l$, and thus the block transforms in the same way. The final output projection (Sec.~\ref{sec:method:network}) rescales each degree block using only its Frobenius norm.
Because $D^l(R)$ is orthogonal, this norm is rotation-invariant, and thus the projection also preserves equivariance.
Consequently,
\begin{equation}
    \hat{H}^l(\mathbf{X}R) = \hat{H}^l(\mathbf{X})\, D^l(R)
    \quad \forall\, R \in SO(3),
\end{equation}
which is precisely the coefficient condition of
Proposition~\ref{prop:equivariance}.
\end{proof}

\paragraph{Expressivity on exactly symmetric inputs.}
Equivariance does not imply that the network can realize all band-limited orbit targets.
For a point set exactly invariant under $C_n$ ($n\geq2$), permutation-invariant pooling and rotation equivariance constrain each pooled type-$1$ vector to the symmetry axis.
The head then produces a density invariant under all rotations about that axis, rather than resolving the discrete orbit.
For exact $D_n$ symmetry ($n\geq2$), all pooled vectors vanish; each output block with $l\geq1$ is then invariant under all rotations and hence zero, and the density is thus constant.
These statements concern exact input symmetries; they do not preclude the multi-modal predictions observed on sampled point clouds.

\FloatBarrier
\subsection{Equivalence of one-sided and symmetric Chamfer score in $S(G)$}
\label{appendix:one_sided_equiv}

\begin{lemma}[One-sided and symmetric Chamfer]
\label{lem:one_sided}
Let
\begin{equation*}
    d^{(p)}_X(Y) = \frac{1}{|X|}\sum_{x\in X}\min_{y\in Y}\|x-y\|_2^p
\end{equation*}
with distance exponent $p > 0$, as in Eq.~\eqref{eq:sym_score}, where $S(G)$ uses $p = 1$ and $d_{\mathrm{CD}}$ (Sec.~\ref{sec:experiments}) uses $p = 2$. For any nonempty finite set $\Gamma \subseteq SO(3)$ closed under inversion, in particular any finite group, and any nonempty finite cloud $\mathbf{X}$, averaging the one-sided distance over $\Gamma$ gives
\begin{equation}
    \mathbb{E}_{g \sim \mathrm{Unif}(\Gamma)}\bigl[d^{(p)}_{\mathbf{X}}(\mathbf{X}g)\bigr]
    = \mathbb{E}_{g \sim \mathrm{Unif}(\Gamma)}\bigl[d^{(p)}_{\mathbf{X}g}(\mathbf{X})\bigr].
\end{equation}
\end{lemma}

The symmetric sum $d^{(p)}_{\mathbf{X}}(\mathbf{X}g) + d^{(p)}_{\mathbf{X}g}(\mathbf{X})$ therefore averages over $\Gamma$ to twice the mean one-sided distance. Both $S(G)$ and the implemented score of Appendix~\ref{appendix:model_training} thus require only one-sided nearest-neighbor searches.

\begin{proof}
Each point of $\mathbf{X}g$ is uniquely $xg$ for some row $x\in\mathbf{X}$, and thus $|\mathbf{X}g|=|\mathbf{X}|$.
Rotations preserve distance: $\|xg-z\|_2=\|x-zg^{-1}\|_2$. Reindexing the source points by $x$ and the target points by $y=zg^{-1}$ therefore gives
\begin{equation}
\begin{aligned}
    d^{(p)}_{\mathbf{X}g}(\mathbf{X})
    &= \frac{1}{|\mathbf{X}|}\sum_{x\in\mathbf{X}}\min_{z\in\mathbf{X}}\|xg-z\|_2^p \\
    &= \frac{1}{|\mathbf{X}|}\sum_{x\in\mathbf{X}}\min_{y\in \mathbf{X}g^{-1}}\|x-y\|_2^p
    = d^{(p)}_{\mathbf{X}}(\mathbf{X}g^{-1}).
\end{aligned}
\end{equation}
Thus reversing the one-sided distance is equivalent to replacing $g$ by $g^{-1}$.
Because $\Gamma$ is closed under inversion, $g\mapsto g^{-1}$ permutes its elements; hence $g^{-1}$ is uniform on $\Gamma$ whenever $g$ is.
Averaging the identity over $g\sim\mathrm{Unif}(\Gamma)$ proves the claim.
\end{proof}
 
\FloatBarrier

\FloatBarrier
\section{Inference and implementation}
\subsection{Inference: one-shot mode search and Newton--Raphson refinement}
\label{appendix:inference}

We reconstruct the density $f$ from the predicted Wigner-D coefficients and seek its highest mode,
\begin{equation}
    f(R) = \sum_{l=0}^{L_{\max}} (2l+1)
    \operatorname{tr}\!\bigl(\hat{H}^l\, D^l(R)^\top\bigr),
\end{equation}
whose local maxima form $\mathcal{M}_f$ (Eq.~\eqref{eq:mode_set}).
For top-1 evaluation, we seek $\hat{R}=\operatorname*{argmax}_{R\in SO(3)}f(R)$, which exists by continuity on compact $SO(3)$.

\paragraph{Differential characterization.}
Wigner-D entries are polynomial in $R$, and thus a band-limited $f$ is real-analytic.
At critical points, its Hessian is coordinate-independent. A closed connected submanifold $M\subseteq SO(3)$ with constant $f$ is a \emph{nondegenerate critical manifold of maxima} in the Morse--Bott sense if, at each $R\in M$,
\begin{equation}
\nabla_R f = 0, \qquad
\ker \mathrm{Hess}_R f = T_R M, \qquad
\mathrm{Hess}_R f \prec 0 \ \text{on a complement of } T_R M,
\end{equation}
The isolated mode has $\dim M=0$. Along a ridge, differentiating the constant $f$ twice gives $v^\top\mathrm{Hess}_R f\,v=0$ for $v\in T_RM$, since $\nabla_R f=0$. As $\mathrm{Hess}_R f\preceq0$, this forces $T_RM\subseteq\ker\mathrm{Hess}_R f$, ruling out strict negative definiteness.

\begin{proposition}[Modes of the damped orbit target]
\label{prop:orbit_modes}
Let $G=C_n$ or $D_n$, $n\geq2$, and let $f$ have coefficients $H^l=\kappa_l F_G^l$ for $0\leq l\leq L_{\max}$, with $\kappa_l>0$ and $F_G^l$ as in Lemma~\ref{lem:group_id}.
For $C_n$, the maximum set is an $SO(2)$ ridge when $1\leq L_{\max}<n$.
For $D_n$, $f$ is constant when $L_{\max}\leq1$; when $2\leq L_{\max}<n$, its maximum set is the embedded $O(2)$, whose two circles are nondegenerate ridges.
For either group, each orbit element is an isolated nondegenerate maximum once $L_{\max}\geq n$.
\end{proposition}

\begin{proof}
Take the principal axis to be $z$. At $R=I$, let $X_v^{(l)}$ denote the infinitesimal degree-$l$ representation of $v\in\mathfrak{so}(3)$.
For symmetric idempotent $F$ and skew $X$, $\operatorname{tr}(FX)=0$ and $\operatorname{tr}(FX^2)=-\|XF\|_F^2$. Thus $I$ is critical and
\begin{equation}
\label{eq:hess_identity}
v^\top \mathrm{Hess}_I f\, v
= -\sum_{l=1}^{L_{\max}} (2l+1)\, \kappa_l\,
  \bigl\| X^{(l)}_v F^l_G \bigr\|_F^2 \;\leq\; 0,
\end{equation}
For $v\ne0$, equality holds iff all retained invariant subspaces lie in $\ker X_v^{(l)}$, the one-dimensional $v$-zonal line for $l\geq1$.
Below degree $n$, the $C_n$ invariants are exactly the $z$-zonal lines; degree $1$ forces $v\parallel z$, giving $\ker\mathrm{Hess}_I f=\mathbb R e_z$.
At degree $n$, the pair $m=\pm n$ enters, and thus no zonal line contains the invariant subspace and the Hessian is negative definite.

For $D_n$, only even zonal lines survive below degree $n$. Hence $L_{\max}\leq1$ gives a constant; for $2\leq L_{\max}<n$, degree $2$ restricts the kernel to $\mathbb R e_z$.
At degree $n$, the even zonal component and the flip-invariant $m=\pm n$ component together rule out any nonzero kernel direction (for odd $n$, use the zonal component at degree $2$).
Right invariance, $F_G^lD^l(g)=F_G^l$ for $g\in G$, extends these conclusions along the orbit. Globally, since $D^l(R)$ is orthogonal and $F_G^l$ is an orthogonal projector,
\[
f(I)-f(R)=\frac12\sum_{l=0}^{L_{\max}}(2l+1)\kappa_l
\bigl\|(D^l(R)-I)F_G^l\bigr\|_F^2\geq0.
\]
In the ridge regimes, equality requires $Rz=z$ for $C_n$ (degree $1$) or $Rz=\pm z$ for $D_n$ (degree $2$). These conditions also fix all retained zonal lines pointwise, giving exactly the maximum sets $SO(2)$ and $O(2)$, whose tangent directions are the Hessian kernels.
\end{proof}

These results describe the orbit elements of the ideal target.
Away from the orbit, a truncated density can retain additional local maxima (for $C_2$ at $L_{\max} = 2$
the circle of horizontal flips survives as a ridge of local maxima at
$14\%$ of the mode height); such lower maxima do not affect the selected orientation
as long as the global grid argmax of Sec.~\ref{sec:method:inference} lies
near the highest mode, since refinement starts from it. When the global maximum is a ridge, the mode search can return any point along that ridge.

\paragraph{Coarse mode search.}
We evaluate the density on a Hopf grid~\citep{yershova2010generating} with
$N_{\mathrm{grid}} = 6{,}912$ points ($3{,}456$ distinct rotations, each listed under both quaternion signs).
The grid uses the Hopf fibration, which parametrizes $SO(3) \cong S^3 / \mathbb{Z}_2$
as a circle bundle over $S^2$, to provide uniform coverage.
The precomputed scoring matrix $W \in \mathbb{R}^{N_{\mathrm{grid}} \times 455}$
requires approximately 12\,MB and is built once for the largest band
($L_{\max} = 6$); a smaller band uses its leading columns.
A single matrix-vector multiplication $\mathbf{f} = Wc$ evaluates all $N_{\mathrm{grid}}$ scores without computing Wigner-D matrices at inference time.
The highest-scoring grid point, $R_{\mathrm{coarse}} = \operatorname*{argmax}_{R\in\{R_i\}} f(R)$, then initializes refinement.

\paragraph{Newton--Raphson refinement.}
Starting from $R_{\mathrm{coarse}}$, we apply Newton--Raphson iterations
on the $SO(3)$ manifold to converge to a nearby local maximum of $f$.
At each step we parameterize a local perturbation around the current
estimate $R_t$ via the exponential map,
\begin{equation}
    R(\omega) = R_t \cdot \exp(\hat{\omega}), \quad \omega \in \mathbb{R}^3 \cong \mathfrak{so}(3),
\end{equation}
and estimate the gradient $\nabla f \in \mathbb{R}^3$ and Hessian
$\nabla^2 f \in \mathbb{R}^{3 \times 3}$ of $f$ with respect to $\omega$ at
$\omega = 0$ via central finite differences with step $\eta = 0.01$ along
the Lie-algebra basis $\{\hat{e}_k\}_{k=0}^2$:
\begin{align}
    (\nabla f)_k &= \frac{f(R_t \exp(\eta \hat{e}_k)) - f(R_t \exp(-\eta \hat{e}_k))}{2\eta}, \\
    (\nabla^2 f)_{kk} &= \frac{f(R_t \exp(\eta \hat{e}_k)) + f(R_t \exp(-\eta \hat{e}_k)) - 2f(R_t)}{\eta^2}.
\end{align}
For the off-diagonal entries, letting
$\Delta_{kj}^{\pm\pm} = f(R_t \exp(\eta(\pm\hat{e}_k \pm \hat{e}_j)))$,
\begin{equation}
    (\nabla^2 f)_{kj} = \frac{\Delta_{kj}^{++} - \Delta_{kj}^{+-} - \Delta_{kj}^{-+} + \Delta_{kj}^{--}}{4\eta^2}.
\end{equation}
The gradient and Hessian then define the Newton update on the rotation group,
\begin{equation}
    \omega^* = -(\nabla^2 f)^{-1}\nabla f, \qquad R_{t+1} = R_t \cdot \exp(\widehat{\omega^*}),
\end{equation}
clamped to a trust region $\|\omega^*\| \leq 0.1$\,rad per iteration.
On a ridge, the Hessian is singular along the tangent, and thus $(\nabla^2 f)^{-1}$ does not exist and numerical steps can diverge along the near-null direction.
The trust region bounds these steps.
We also replace non-ascending steps with short gradient steps and skip the update if the linear solve fails.
These safeguards keep the steps bounded; they are meant to move the estimate toward a ridge without constraining its position along it, not to guarantee convergence.
We use $n_{\mathrm{iter}} = 2$ iterations during training-time monitoring for speed and
$n_{\mathrm{iter}} = 3$ at evaluation: in our measurements, further steps
change the metrics by less than run-to-run noise.
We seed monitoring rotations by sample index to isolate model changes from evaluation randomness.

\clearpage
\subsection{Using the full density at test time}
\label{appendix:averaging}

Representing the prediction as a density retains information beyond a single rotation.
This supports two complementary inference procedures: mode selection and coefficient averaging.

\begin{figure}[h]
    \centering
    \includegraphics[width=\linewidth]{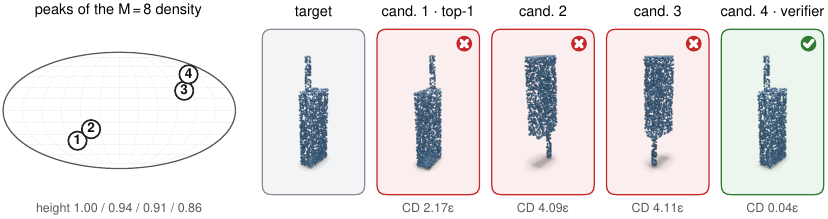}
    \caption{\textbf{Best-of-$N$ recovers a cellphone orientation.} Left: the four peaks above $0.7$ of the maximum after coefficient averaging, shown with their heights using the projection of Fig.~\ref{fig:qualitative}. Right: the cloud aligned by each candidate, with Chamfer distance in units of $\epsilon$. Candidate~1 flips front and back, while candidates~2 and~3 invert the up axis. The verifier selects the correct candidate~4.}
    \label{fig:bon_recovery}
\end{figure}

\paragraph{Best-of-$N$ selection.}
The density keeps multiple modes of a near-symmetric shape, and thus, when several
modes have similar height, selecting the highest peak may yield an incorrect orientation.
For an observed cloud $\mathbf{X}$, best-of-$N$ takes the local maxima $S_1,\dots,S_N$ of $h(\mathbf{X})$
whose height is at least a fixed fraction of the highest, and a separate
verifier chooses among the canonicalized clouds $\mathbf{X}S_k^{\top}$,
given also the density ratios $h(\mathbf{X})(S_k)/h(\mathbf{X})(S_1)$.
Because the candidates are modes of the predicted density, selection is restricted to orientations that the predictor supports.
These modes rotate with the input (Appendix~\ref{appendix:equivariance_proof}), making the resulting canonicalized clouds invariant to input rotation, so that the verifier needs no training on rotated inputs.
This holds for exact local maxima; since the search finds them on a finite grid, near-tied modes can be selected differently under rotation. The verifier is described in Appendix~\ref{appendix:verifier} and
evaluated in Table~\ref{tab:tta}; Fig.~\ref{fig:bon_recovery} shows a
cellphone for which the verifier corrects an incorrect top-1 prediction.

\paragraph{Coefficient averaging.}
Coefficient averaging combines multiple predicted densities by averaging their coefficient vectors.
This is possible because the density depends linearly on its coefficients.
This combines the full distributions instead of reducing each to a single rotation.
In contrast, an arithmetic average of rotation matrices generally leaves $SO(3)$, and a mixture of matrix-Fisher distributions is generally not itself a single matrix-Fisher distribution.
Coefficient averaging can combine predictions from subsamples, augmentations, or different models; here, we study subsamples of one input. With more points available than one pass uses, we average $M$ subsample predictions ($M=8$ by default) before one peak search to improve accuracy without retraining (Appendix~\ref{appendix:coeff_avg_exp}).

\FloatBarrier
\subsection{Implementation details: model and training}
\label{appendix:model_training}

\paragraph{Architecture.}
The VN backbone used by \methodname{} and CHOIR~\citep{kim2023choir} processes the input point cloud $\mathbf{X} \in \mathbb{R}^{N \times 3}$
and produces point-wise equivariant features of dimension $C \times 3$
per point.
After global mean pooling, the spectral head lifts these features via
spherical harmonic projection to a multi-degree irrep space and applies
two equivariant linear layers separated by a Gate nonlinearity.
The spectral head uses hidden channel multiplicities $C_l=(128,64,32,16,8,4,4)$ for $l=0,\ldots,6$.
Since the second linear layer only mixes channels, each output block satisfies $\operatorname{rank}\hat{H}^l \leq \min(C_l, 2l+1)$, at most $8$, $4$, and $4$ at $l = 4, 5, 6$.
A target block has rank $m_l(G^*)$ (Lemma~\ref{lem:group_id}), which exceeds this cap only for $E$ ($l \geq 4$), $C_2$ ($l \geq 5$), and $C_3$ ($l = 6$), groups already distinguished at lower degrees; these blocks are fit only approximately, a trade-off of the tapering between cost and coefficient expressivity.
At the bands used for the CG variant in Appendix~\ref{appendix:dist_heads} (cellphone $L{=}2$, table $L{=}4$), its final channel-mixing layer imposes no rank bound below the block dimension ($12$ hidden channels for the $9\times9$ block at $l=4$).
This variant yields no clear empirical gain, although it also changes cross-degree interactions and therefore does not isolate the effect of the rank constraint.
The final output is the flattened block-diagonal coefficient matrix
$\bigoplus_{l=0}^{L_{\max}} \hat{H}^l$.

\paragraph{Bound-aware output projection.}
The target bound $\|H^{*l}\|_F \leq \sqrt{2l+1}\,\kappa_l$ motivates our three-stage output projection, applied independently to each degree-$l$ block. Stages (i)--(ii)
keep each block within a ceiling no tighter than the bound at the default bandwidth $\sigma = 0.2$, and stage
(iii) is a learnable per-degree rescaling of that ceiling.
The degree-$0$ block is exempt: it is fixed to $1$ rather than
predicted, so that each prediction integrates to exactly $1$ over $SO(3)$
(Appendix~\ref{appendix:properness}).

\emph{(i) Direction normalization.}
Let $\mathbf{b}^l$ be the flattened degree-$l$ output before projection. We normalize it as
$\hat{\mathbf{d}}^l = \mathbf{b}^l / \max(\|\mathbf{b}^l\|_2, \epsilon_0)$ with $\epsilon_0 = 10^{-12}$.

\emph{(ii) Magnitude gating.}
The magnitude is mapped into a dynamic range via tanh gating,
$m^l = r^l_{\min} + (r^l_{\max} - r^l_{\min})\tanh(\|\mathbf{b}^l\|_2)$,
where $r^l_{\max} = \sqrt{2l+1}\,\exp(-l(l+1)\sigma_p^2/2)$ with $\sigma_p = 0.1$, a ceiling no tighter than
$\sqrt{2l+1} \cdot \kappa_l$ at the default $\sigma = 0.2$, since $\sigma_p^2/2 < \sigma^2$ (Lemma~\ref{lem:spectral_bound}; see the
note after it), and
$r^l_{\min} = 0.8 \cdot r^l_{\max} / \sqrt{K}$ with $K = 6$ fixed,
the vocabulary's largest cyclic order. Only the ceiling follows from the bound (Lemma~\ref{lem:spectral_bound}); the floor is a heuristic for keeping early gradients nonzero.
It cannot depend on the unknown per-shape $|G^*|$: dihedral orbits can have $|G| = 12$, and blocks without invariants have zero target norm (Table~\ref{tab:group_id}).
The learnable multiplicative rescaling below therefore allows trained magnitudes to fall beneath this initial floor.

\emph{(iii) Learnable multiplicative rescaling.}
A per-degree scalar $\gamma_l$, initialized to $0$, rescales the window, so that trained
magnitudes can settle above or below it,
$\tilde{m}^l = m^l \cdot \exp(\gamma_l)$.
The projected block combines the learned magnitude and unit-normalized coefficient direction as $\hat{H}^l = \tilde{m}^l \, \hat{\mathbf{d}}^l$.

\paragraph{Derivation of the spectral bound.}

\begin{lemma}[Spectral bound of the smoothed target]
\label{lem:spectral_bound}
For each retained degree $l\leq L_{\max}$, the heat-kernel-smoothed target obeys the coefficient bound $\|H^{*l}\|_F \leq \sqrt{2l+1}\,\kappa_l$.
\end{lemma}

\begin{proof}
In the canonical frame, the degree-$l$ coefficient of the target $f^*$ after
smoothing is
\begin{equation}
    H^{*l} = \kappa_l \cdot \frac{1}{|G^*|} \sum_{g \in G^*} D^l(g).
\end{equation}
Since $D^l(g)$ is a $(2l+1)\times(2l+1)$ unitary matrix for each
$g \in SO(3)$, its Frobenius norm is exactly
$\|D^l(g)\|_F = \sqrt{\operatorname{tr}(D^l(g)^\top D^l(g))}
= \sqrt{\operatorname{tr}(I_{2l+1})} = \sqrt{2l+1}$
for all $g$. The triangle inequality therefore bounds the norm of the averaged target coefficients:
\begin{equation}
    \|H^{*l}\|_F
    \leq \kappa_l \cdot \frac{1}{|G^*|} \sum_{g \in G^*} \|D^l(g)\|_F
    = \kappa_l \cdot \sqrt{2l+1}. \qedhere
\end{equation}
\end{proof}

The bound constrains only the maximum target norm, and thus any ceiling at or above it remains valid.

\paragraph{Training objective.}
 
The total loss combines supervised coefficient regression with a regularizer that encourages consistency between rotated views.
 
The equivariance loss enforces consistency between predictions from two
randomly rotated views $\mathbf{X}_1 = \mathbf{P}R_1$ and
$\mathbf{X}_2 = \mathbf{P}R_2$.
Under perfect equivariance $\hat{H}^l_{2,b}$ equals
$\tilde{H}^l_{2,b} := \hat{H}^l_{1,b}\, D^l(R_1^\top R_2)$.
Since the naive normalized MSE of this constraint becomes unstable when
coefficient norms approach zero, we instead measure consistency via
block-wise cosine similarity:
\begin{equation}
    c_l = \frac{1}{B}\sum_{b=1}^{B}
    \frac{\langle \tilde{H}^l_{2,b}, \hat{H}^l_{2,b} \rangle}
    {\max(\|\tilde{H}^l_{2,b}\|, \epsilon_1)\,\max(\|\hat{H}^l_{2,b}\|, \epsilon_1)},
\end{equation}
\begin{equation}
    \mathcal{L}_{\mathrm{equiv}} = 1 - \frac{1}{Z}
    \sum_{l=1}^{L_{\max}} w_l c_l,
\end{equation}
with $\epsilon_1 = 10^{-6}$ and $w_l$ and $Z$ as in Sec.~\ref{sec:method:loss}, where $l = 0$ is excluded since degree-0 coefficients are rotation-invariant
scalars for which the equivariance constraint is trivially satisfied.
Although our architecture is equivariant in exact arithmetic, floating-point
evaluation deviates from it, \eg, where max pooling selects among near-tied features.
$\mathcal{L}_{\mathrm{equiv}}$ acts as a soft regularizer that encourages
consistency between the predictions for rotated views.
 
Combining supervision with this equivariance regularizer gives the final training objective,
\begin{equation}
    \mathcal{L} = \mathcal{L}_{\mathrm{sup}} + \alpha \mathcal{L}_{\mathrm{equiv}},
\end{equation}
where $\alpha$ balances equivariance consistency and supervised coefficient regression.

\paragraph{Training.}
We train with the Adam optimizer, learning rate $2 \times 10^{-3}$,
weight decay $10^{-4}$, batch size 64 per GPU (128 effective with DDP),
for 1500 epochs. We fix this schedule before the experiments, use it for all \methodname{} runs, and evaluate the final checkpoint.
The baselines keep their own fixed schedules ($3{,}000$ epochs for
CHOIR; $1{,}919$ orienter and $3{,}719$ flipper epochs for
\citet{scarvelis2025symmetry}).
The loss is multiplied by a constant $20$ to keep its small values away
from floating-point underflow. Training uses a 10-epoch linear warm-up with cosine decay, gradient-norm clipping at 1, and Gaussian jitter of $0.01$ on each view; the band limit and $\sigma$ are as in Sec.~\ref{sec:experiments}. We additionally apply an
equivariance consistency regularizer between predictions on two
randomly rotated views with weight $\alpha = 0.05$ (the
$\mathcal{L}_{\mathrm{equiv}}$ term of Eq.~\eqref{eq:loss_sup}); removing it reduces cellphone and table accuracy by $1.7$ and $3.1$ points, respectively, while leaving lamp accuracy nearly unchanged (Table~\ref{tab:ablation}).

\paragraph{Symmetry labeling.}
Our symmetry labeler uses beam search (Algorithm~\ref{alg:sym_label}) with $k = 20$, $m = 5$, $L = 80$, $K = 5$,
initial sample count $M = 2000$, and angular radius schedule
$(25^\circ, 15^\circ, 9^\circ, 5^\circ, 3^\circ)$, keeping selected axes at least $10^\circ$ apart.
The implementation replaces $S(G)$ with $\tilde{S}(G) = -\frac{1}{|\Gamma_G|}\sum_{g\in\Gamma_G} d^{\mathrm{norm}}_{\mathbf{P}}(\mathbf{P}g)$,
where $d^{\mathrm{norm}}_{\mathbf{P}} = d^{(1)}_{\mathbf{P}}/\rho_{\mathbf{P}}$ is the unsquared distance of Lemma~\ref{lem:one_sided}
divided by the RMS radius $\rho_{\mathbf{P}} > 0$ of $\mathbf{P}$, and $\Gamma_G$ is $C_n \setminus \{e\}$ for $C_n$ and
$D_n \setminus C_n$, the $n$ half-turns about axes perpendicular to the principal axis, for $D_n$;
both sets are closed under inversion, and thus Lemma~\ref{lem:one_sided} applies.
The identity group threshold $\tau = -0.075$, the model-size prior weight $\beta = 10^{-2}$,
and the dihedral tolerances below refer to $\tilde{S}$, which Algorithm~\ref{alg:sym_label} uses in place of $S$.
The dihedral check accepts $D_n$ when its error is at most $r = 1.2$
times the cyclic error plus $\epsilon_D = 0.01$.
Because ShapeNet models are axis-aligned, the implementation does not search the phase of the flip axes about $\hat{a}_n$: it places them at multiples of $\pi/n$ from the projection of the $x$-axis (the $y$-axis when $\hat{a}_n$ is near $x$).
For $95\%$ of the $D_n$ labels of the six benchmark categories, a sweep of this phase finds its best value within $2.1^\circ$ of the fixed phase and lowers the flip error by less than $1\%$.
If some order $n \geq 3$ has cyclic error within the same tolerance of
the smallest cyclic error, only such orders are kept (removing $C_2$
and $D_2$); the existence test and the group selection are both taken
over this set $\mathcal{G}'$.
Labeling uses 512 centered points per shape, with scale handled solely by RMS-radius normalization.

\paragraph{Inference acceleration.}
At test time the inputs are processed in batches of $64$. The coarse
search scores a whole batch with one matrix product of its coefficients
with $W$, and the Newton--Raphson refinement shares its Wigner-D
evaluations across the batch, so that the search runs once per batch rather
than once per shape. The search runs on the CPU and the forward pass on
the GPU, and the two are thus pipelined across batches: the search of one
batch overlaps the forward pass of the next. With best-of-$N$, the
candidate extraction joins the CPU stage and the verifier of one batch
overlaps the search of the next.

\subsection{Implementation details: data and evaluation protocol}
\label{appendix:data_eval}

\paragraph{Input point clouds.}
All three methods compared in Table~\ref{tab:success_chamfer} use the Cap3D release of ShapeNet~\citep{luo2023cap3d}:
$16{,}384$ points per shape on the outer surface, the clouds on which the
symmetry labels are computed. \methodname{} uses $1{,}024$ points, matching the input size of CHOIR~\citep{kim2023choir}, on whose Vector Neurons backbone it builds.
Both methods use zero-centered points at their original scale, without normals, during training and evaluation. \citet{scarvelis2025symmetry}
take $2{,}000$ points with normals, as its released code expects, with
each cloud normalized once to mean $0$ and largest radius $0.95$.
The baseline's default input requires normals, which a range
scan does not measure directly; \methodname{}'s default inference procedure uses
point positions alone.

The normals used by \citet{scarvelis2025symmetry} come from the
ShapeNetCore~v2 mesh of the same model.
The mesh is brought into the frame of the cloud by a fixed rotation of
$+90^\circ$ about the $x$-axis, centering of its bounding box and
scaling of its largest extent to one, and a per-object scale and
translation fitted to the cloud (rotation fixed, ten trimmed
closest-point iterations). Each point takes the face normal of its
closest triangle. Mesh winding does not reliably determine normal direction because many faces are duplicated with opposite winding.
We therefore orient each normal by visibility: from the closest surface point, we cast $16$ random rays into each hemisphere and select the side from which more rays leave the mesh.
Rare ties use $\langle \mathbf{n}, \mathbf{p}-\bar{\mathbf{p}}\rangle \ge 0$. Each training
iteration of the baseline draws $2{,}000$ of the $16{,}384$ points with
their normals, and its test inputs are fixed draws. Four car training
clouds of the release are degenerate (collapsed to a small cluster) and
are excluded from the baseline's training.

\paragraph{Input scale check.}
About $0.2$--$2.6\%$ of the Cap3D clouds in each category are much smaller
than the rest while otherwise intact. Since \methodname{} reads its input at
the original scale, each test input is compared with its class: if the
largest side of its PCA-aligned bounding box is below $0.75$ times the
median of that quantity over the class's training clouds, the input is
scaled about its centroid by $(4/3)^n$ with the smallest $n$ that brings
the ratio to at least $0.75$. The statistic uses training data only and is rotation invariant when the covariance eigenvalues are distinct; inputs above the threshold are untouched. The check raises the six-category mean
$\mathrm{Acc}_{\mathrm{sym}}@\epsilon$ from $82.6$ to $82.8$. The
baseline normalizes each cloud and needs no such check.

\paragraph{Why we use $1{,}024$ input points.}
Increasing \methodname{}'s input from $1{,}024$ to $2{,}000$ points changes the spatial extent of its neighborhoods when $k=40$ is held fixed.
Its only local aggregation uses one $k$-nearest-neighbor graph on the input positions.
A denser cloud therefore shrinks the region each neighborhood covers, from $3.9\%$ of the points at $1{,}024$ to $2.0\%$ at $2{,}000$
(a radius about $\sqrt{1{,}024/2{,}000} \approx 0.72$ times as large).
Keeping the receptive field the layers were designed for would require
scaling $k$, and with it the architecture, with the input.

\paragraph{Baseline retraining protocol.}
The baseline results in Tables~\ref{tab:success_chamfer} and~\ref{tab:tta} come from our own evaluations; none is transcribed from
\citet{scarvelis2025symmetry}, whose paper reports multi-category results
only. Both of its networks are trained from scratch with the authors'
public code and settings for their full schedule, with no early stopping
($1{,}919$ orienter and $3{,}719$ flipper epochs, scored at the final saved
checkpoints, epochs $1{,}910$ and $3{,}710$), once per category on our
80:20 split (the first $80\%$ of each category's shapes in ShapeNet model-ID order for training) instead of one model across categories, on the inputs
described above. CHOIR~\citep{kim2023choir} is retrained per category on
the same split with its default settings ($1{,}024$ points, no normals)
and calibrated as below.

\paragraph{Evaluation protocol.}
We evaluate each run at its final checkpoint under the same frozen test protocol. Each test shape is evaluated
under eleven fixed rotations (one drawn from a seeded generator, ten
stored with the dataset). All Chamfer distances are computed on a frozen
$2{,}000$-point cloud per view, normalized once per object (mean $0$,
largest radius $0.95$), as the symmetric
$d_{\mathrm{CD}}(X,Y) = d^{(2)}_X(Y)+d^{(2)}_Y(X)$ of the one-sided term of
Eq.~\eqref{eq:sym_score}; $\mathrm{Acc}_{\mathrm{sym}}$ is thresholded per
object by $\epsilon_{\theta}(\mathbf{P})$ of Eq.~\eqref{eq:eps_object}.
All methods are scored using these same rotations, clouds, and thresholds, regardless of their model inputs.
We release the frozen evaluation set with the code. \citet{scarvelis2025symmetry} retain their official unseeded flipper voting, and thus TTA results vary slightly across runs.

\paragraph{Orientation calibration for CHOIR.}
We calibrate each class using unrotated test clouds (Sec.~\ref{sec:experiments}),
\begin{equation}
\label{eq:r_calib}
    R_{\mathrm{calib}} = \operatorname*{argmin}\limits_{R \in SO(3)} \sum_{i=1}^{N} d_{\mathrm{CD}}\bigl(\mathbf{P}_i \hat{R}_{i}^{\top} R,\, \mathbf{P}_i\bigr),
\end{equation}
where $\hat{R}_i$ is the prediction on the unrotated input
$\mathbf{P}_i$, and the metrics of
Eqs.~\eqref{eq:mean_chamfer}--\eqref{eq:sym_acc} are reported with
$\hat{R}_k$ replaced by the calibrated rotation
$\hat{R}^{\mathrm{calib}}_k = R_{\mathrm{calib}}^{\top}\hat{R}_k$
(the CHOIR$^\dagger$ rows).
A deterministic search finds one rotation per class using $65$ initializations and coordinate refinement down to $0.125^\circ$.
Because calibration uses the test shapes' canonical poses, this adjustment benefits CHOIR$^\dagger$ alone; the other methods receive neither this adjustment nor any test-set calibration.

\paragraph{Latency breakdown.}
We measure latency for all methods on the same RTX~3090, 12 physical cores of an Intel Xeon Gold 6342 CPU (2.8\,GHz), and software stack, without kernel-level optimizations (Table~\ref{tab:tta}).
For each category, we use the first $23$ frozen test batches, discard the first $3$, and divide the remaining wall time by their $1{,}280$ inputs, including result transfer to the host.
We report the median of three runs, averaged over the six categories.

Table~\ref{tab:latency_stages} breaks down \methodname{}'s per-shape latency into stages,
run sequentially with a synchronization after each, under the protocol
above. A single pass spends $2.8$\,ms in the forward pass and $1.0$\,ms in
the peak search ($3.8$\,ms); pipelining overlaps the two, giving
$3.0$\,ms. The search grows with the band, from $0.5$--$0.6$\,ms at
$L{=}2$ to $1.4$\,ms on table ($L{=}4$) and $2.5$\,ms on lamp ($L{=}6$),
while the forward pass stays at $2.7$--$2.8$\,ms. With best-of-$N$,
candidate extraction raises the search to $2.6$\,ms and the verifier
adds $4.6$\,ms on average, from under $0.01$\,ms on car and chair, where
it is called on at most $0.08\%$ of the timed inputs, to $13.0$\,ms on
cellphone, where it is called on all of them; overlapping these stages gives a pipelined best-of-$N$ latency of $7.8$\,ms.

\begin{table}[h]
\centering
\small
\caption{\textbf{Per-shape latency of \methodname{} by stage (ms).} We time its inference stages sequentially with synchronization after each, while the final column reports the pipelined latency used in Table~\ref{tab:tta}. Values average the six benchmark categories using the same hardware and timing protocol.}
\label{tab:latency_stages}
\begin{tabular}{l rrr rr}
\toprule
& forward & search & verifier & sequential & pipelined\\
\midrule
\methodname{} & 2.8 & 1.0 & -- & 3.8 & 3.0\\
\methodname{} + BoN & 2.8 & 2.6 & 4.6 & 10.0 & 7.8\\
\bottomrule
\end{tabular}
\end{table}

\paragraph{Hardware.}
All models trained in our pipeline (\methodname{} and the
distributional heads of Appendix~\ref{appendix:dist_heads}) use two
GPUs (Titan RTX or RTX 3090; the two
have the same 24\,GB of memory, so that all runs share one configuration,
including the per-GPU batch size) with Distributed Data Parallel
training under the configuration of Appendix~\ref{appendix:model_training}. \citet{scarvelis2025symmetry}
follows its own schedule and settings (Baseline retraining protocol above).

\FloatBarrier
\section{Analysis of the objective and the target}
\subsection{The training objective as a Sobolev metric}
\label{appendix:objective_analysis}

Eq.~\eqref{eq:loss_sup} weights the per-entry-averaged block errors,
$\mathcal{L}^{(l)}_{\mathrm{mse}} = \frac{1}{2(2l+1)^2}\sum_{i=1}^{2}\|\hat{H}^l_i - H^{*l}_i\|_F^2$ with the standard Frobenius norm, by
$w_l = l(l+1)$. Since the degree-$l$ block has $(2l+1)^2$ entries, the
effective weight per coefficient entry is
\begin{equation}
    \frac{l(l+1)}{(2l+1)^2}
    = \frac{1}{4}\Bigl(1 - \frac{1}{(2l+1)^2}\Bigr),
\end{equation}
which is bounded above and below by absolute constants for all
$l \ge 1$, independently of the band limit. The supervised objective is thus equivalent, up to constants, to flat coefficient $\ell^2$ error.

This approximately uniform per-entry weighting is consistent with the high-frequency emphasis described in Sec.~\ref{sec:method:loss}: the two statements use different reference weights.
Relative to uniform per-degree averaging (the ``w/o Laplace--Beltrami weighting'' row of Table~\ref{tab:ablation}), our weights increase each entry's contribution by $l(l+1)$, a tenfold difference between the $l{=}1$ and $l{=}4$ blocks.
The corresponding density-space metric follows by comparison with the $L^2$ norm.

For band-limited densities $f$ and $g$, the Plancherel identity (Eq.~\eqref{eq:plancherel}) gives
\begin{equation}
    \|f - g\|_{L^2(SO(3))}^2
    = \sum_{l=0}^{L_{\max}} (2l+1)\,\|H^l_f - H^l_g\|_F^2,
\end{equation}
and thus the flat $\ell^2$ scales the degree-$l$ term of the $L^2$ distance
by $1/(2l+1) \asymp (1 + l(l+1))^{-1/2}$: it is equivalent to the
squared Sobolev distance $H^{-1/2}$. By the same accounting, removing the
Laplace--Beltrami weighting is
equivalent to the squared $H^{-3/2}$ distance, and the squared Parseval $L^2$ distance
corresponds to $w_l \propto (2l+1)^3$. These are members of the
one-parameter family $w_l \propto (2l+1)^{2s+3}$ over the Sobolev
exponent $s$; negative orders compare smoothed densities and are thus consistent with our heat-kernel targets.

We now derive this correspondence from the derivative-based definition of Sobolev norms. Let
$X_1, X_2, X_3$ be an orthonormal basis of $\mathfrak{so}(3)$ with respect to
$\langle A,B\rangle = -\tfrac12\operatorname{tr}(AB)$, i.e., half the negative Killing form, acting
on $C^\infty(SO(3))$ as the associated left-invariant vector fields,
and define the bi-invariant Laplace--Beltrami operator $\Delta=\sum_i X_i^2$. Its degree-$l$ eigenvalues have magnitude $\lambda_l=l(l+1)$, which determines the spectral weights below.

\begin{lemma}[Casimir spectrum and the Dirichlet energy]
\label{lem:casimir}
Each $X_i$ is skew-symmetric with respect to the Haar $L^2$ inner
product on smooth functions, and
$\Delta D^l_{ij} = -\lambda_l D^l_{ij}$ for all $l$ and all entries.
For any finite expansion $u$ with coefficient blocks $H^l_u$, this yields
\begin{equation}
\label{eq:dirichlet}
\sum_{i=1}^{3} \|X_i u\|_{L^2}^2
= \langle -\Delta u,\, u\rangle
= \sum_{l} (2l+1)\,\lambda_l\, \|H^l_u\|_F^2 .
\end{equation}
\end{lemma}

\begin{proof}
The flow of a left-invariant vector field is right translation, which
preserves the Haar measure, and thus $\int (X_i u)v = -\int u (X_i v)$ and
$X_i^{*} = -X_i$; the first equality in Eq.~\eqref{eq:dirichlet}
follows. For the spectrum, the homomorphism property gives
$D^l(R\exp(tX)) = D^l(R)\,D^l(\exp(tX))$, and thus $\Delta$ acts on the
degree-$l$ block by the Casimir element of the degree-$l$ irrep,
which is the scalar $-l(l+1)$. The last equality is the polarized
(inner-product) form of Eq.~\eqref{eq:plancherel} applied to the pair
$(-\Delta u, u)$, whose respective degree-$l$ Fourier coefficient matrices are $\lambda_l H^l_u$ and $H^l_u$.
\end{proof}

\begin{proposition}[Derivative norms are degree weights]
\label{prop:sobolev_weights}
For each integer $k \geq 0$, with the polynomial
$p_k(\lambda) = \sum_{m=0}^{k} \lambda^m$ of degree $k$, positive on
$[0,\infty)$,
\begin{equation}
\sum_{|\alpha| \leq k} \|X^\alpha u\|_{L^2}^2
= \sum_{l} (2l+1)\, p_k(\lambda_l)\, \|H^l_u\|_F^2 ,
\end{equation}
the sum running over all $3^m$ ordered products
$X^\alpha = X_{i_1}\!\cdots X_{i_m}$
of each order $m \leq k$; in particular $p_1(\lambda) = 1 + \lambda$. Hence the
squared classical Sobolev norm $\|u\|^2_{W^{k,2}}$ is equivalent to
$\sum_l (2l+1)(1+\lambda_l)^k \|H^l_u\|_F^2$, the form that defines
$\|u\|^2_{H^s}$ for real $s$ through $(I-\Delta)^{s/2}$.
\end{proposition}

\begin{proof}
The sum over all ordered words of one order obeys an exact identity.
Write, bilinearly,
$Q_m(v, u) := \sum_{i_1,\ldots,i_m}
\langle X_{i_1}\!\cdots X_{i_m} v,\; X_{i_1}\!\cdots X_{i_m} u\rangle$.
Skew-symmetry gives
$Q_1(v, u) = \langle -\Delta v,\, u\rangle$
(Lemma~\ref{lem:casimir}), and since the Casimir $\Delta$ is central
(it commutes with all $X_i$), we group terms by their outermost factor to obtain the following recurrence:
\begin{equation}
Q_m(v, u)
= \sum_{|\alpha| = m-1}
  \bigl\langle -\Delta X^{\alpha} v,\; X^{\alpha} u \bigr\rangle
= Q_{m-1}(-\Delta v,\, u),
\end{equation}
and thus induction on $m$ yields
$Q_m(u, u) = \langle (-\Delta)^m u,\, u\rangle
= \sum_l (2l+1)\, \lambda_l^m\, \|H^l_u\|_F^2$,
the last step by the polarized form of Eq.~\eqref{eq:plancherel}.
Summing over $m \leq k$ gives the statement with
$p_k(\lambda) = \sum_{m=0}^{k} \lambda^m$ exactly, which is positive
on $[0,\infty)$ and satisfies $p_k(\lambda) \asymp (1+\lambda)^k$,
the stated equivalence.
\end{proof}

\begin{corollary}[Locating Eq.~\eqref{eq:loss_sup}: $s = k - 3/2$]
\label{cor:s_dictionary}
Let the difference $u$ have $H^0_u = 0$ and set $w_0 = 0$, as in training.
For each view $i$, the degree-$l$ contribution to $Z\mathcal{L}_{\mathrm{sup}}$ before averaging over views is
$\omega_l\|\hat{H}^l_i - H^{*l}_i\|_F^2$, where $\omega_l = w_l/(2l+1)^2$
accounts for the mean over block entries in Eq.~\eqref{eq:loss_sup}. Since
$(2l+1)^2/4 \leq 1 + \lambda_l \leq (2l+1)^2$ for all $l \geq 0$, the
$H^s$ weight satisfies
$4^{-|s|}(2l+1)^{2s+1} \leq (2l+1)(1+\lambda_l)^{s} \leq
4^{|s|}(2l+1)^{2s+1}$, and thus taking $w_l = \lambda_l^{k}$ with $k$ real
(the derivative reading of
Proposition~\ref{prop:sobolev_weights} applying at integer $k$)
gives $\omega_l \asymp (2l+1)^{2k-2}$ and hence an objective
equivalent to $\|u\|^2_{H^{s}}$ with
\begin{equation}
s = k - \tfrac{3}{2}.
\end{equation}
The statement concerns $Z\,\mathcal{L}_{\mathrm{sup}}$, averaged over the
two views; $Z = \sum_l w_l$ grows with the band and only rescales the
objective at a fixed band.
The $-3/2$ comes from two normalizations: averaging over the
$(2l+1)^2$ entries and omitting the Plancherel factor $(2l+1)$. The
four settings of Table~\ref{tab:sobolev_sweep} are $k = 0$ (uniform
averaging, $s = -3/2$), the default $k = 1$ (the Dirichlet energy of
Eq.~\eqref{eq:dirichlet}, $s = -1/2$), $k = 3/2$ (Parseval $L^2$,
$s = 0$), and $k = 2$ ($s = +1/2$), the last two run with the
equivalent weights $w_l = (2l+1)^{2k}$.
\end{corollary}

Two details concern the implemented loss. First, the default weights are
$\omega_l = \lambda_l/(2l+1)^2$ rather than a constant, the flat weight equivalent to
$s = -1/2$, and the two agree to within $11\%$ for
all $l \geq 1$, since $\omega_l = \tfrac14(1 - (2l+1)^{-2})
\in [\tfrac29, \tfrac14)$. Second, $w_0 = 0$ makes
Eq.~\eqref{eq:loss_sup} a squared seminorm whose kernel is the degree-$0$
component, but the kernel is never exercised: the prediction pins that
block to $1$ (Appendix~\ref{appendix:model_training}) and the smoothed orbit
target has $H^{*0} = 1$ for all groups, and thus the loss acts on differences with zero degree-$0$ coefficients, where it is a squared norm.

This correspondence characterizes the existing objective rather than establishing its optimality.
Table~\ref{tab:sobolev_sweep} compares the default with other Sobolev weights at the three assigned $L_{\mathrm{sym}}$ bands ($L_{\max} = 2/4/6$).

\begin{table}[h]
\centering
\caption{\textbf{Sobolev-weight sensitivity at $L_{\mathrm{sym}}$.} Cellphone, table, and lamp use $L_{\max}=2/4/6$. The $s=-\tfrac32$ and $s=-\tfrac12$ rows report the same results as the unweighted and default rows in Table~\ref{tab:ablation}, respectively. Each cell uses the training setup of Appendix~\ref{appendix:model_training} and one run. Accuracy is in \%, and CD is scaled by $10^{-3}$. Bold marks the best result per class and metric, without establishing an optimal exponent.}
\label{tab:sobolev_sweep}
\small
\setlength{\tabcolsep}{4pt}
\resizebox{\linewidth}{!}{%
\begin{tabular}{ll cc @{\hskip 1.0em} cc @{\hskip 1.0em} cc}
\toprule
& & \multicolumn{2}{c}{table} & \multicolumn{2}{c}{cellphone}
& \multicolumn{2}{c}{lamp}\\
\cmidrule(lr){3-4}\cmidrule(lr){5-6}\cmidrule(lr){7-8}
$s$ (metric) & $w_l \propto$
& $\mathrm{Acc}_{\mathrm{sym}}$ $\uparrow$ & CD $\downarrow$
& $\mathrm{Acc}_{\mathrm{sym}}$ $\uparrow$ & CD $\downarrow$
& $\mathrm{Acc}_{\mathrm{sym}}$ $\uparrow$ & CD $\downarrow$ \\
\midrule
$-3/2$ (uniform averaging) & $1$
& 70.5 & 7.4 & 80.4 & 5.5 & 44.2 & 30.5 \\
$-1/2$ (default, Eq.~\eqref{eq:loss_sup}) & $l(l+1)$
& \textbf{84.2} & 5.1 & 82.4 & \textbf{5.0} & \textbf{45.6} & \textbf{28.2} \\
$0$ (Parseval $L^2$) & $(2l+1)^3$
& 84.1 & 5.0 & \textbf{83.0} & 5.1 & 40.6 & 33.3 \\
$+1/2$ & $(2l+1)^4$
& 84.1 & \textbf{4.6} & 81.7 & \textbf{5.0} & 34.3 & 41.5 \\
\bottomrule
\end{tabular}}
\end{table}

The default is close to the best setting in each column: it has the
highest accuracy on table and lamp and is within $0.6$\,pp of the best
on cellphone. Since $w_l \propto (2l+1)^{2s+3}$, raising $s$ shifts the
loss weight toward the highest degrees of the band and away from the
lower ones, and lowering it does the reverse: over $l \geq 1$, the
degrees $l \leq 2$ receive $7.1\%$ of the weight at $s=-1/2$, $3.2\%$ at
$s=0$, and $1.3\%$ at $s=+1/2$ when $L_{\max}=6$, and at $L_{\max}=4$, the top degree receives $50\%$ under the default weights but $25\%$ under uniform weighting.

The $L_{\mathrm{sym}}$ rule chooses the lowest degree that expresses all groups above a $2\%$ label share (Sec.~\ref{sec:method:lsym}).
Its top degree is therefore needed for the highest-order group, while lower degrees encode the remaining target structure. Uniform weighting lowers
the weight of the top degree and costs $13.7$\,pp on table, whose
$L_{\mathrm{sym}}=4$ comes from its $C_4$ labels; sharper weighting
lowers that of the low degrees and costs $5.0$ and $11.3$\,pp on lamp,
the widest band. On cellphone, with only two degrees above $l=0$, the
exponent has little weight to redistribute, and the four settings span
$80.4$--$83.0$.

Each cell is a single run, and thus the differences on cellphone and among the
settings $s=-1/2,0,+1/2$ on table are not resolved against the seed spread
of Table~\ref{tab:lsym_seeds}. These single-run comparisons therefore characterize sensitivity rather than choose the benchmark exponent.

\FloatBarrier
\subsection{Properness and the smoothing trade-off}
\label{appendix:properness}

Truncating the orbit density at $L_{\max}$ leaves negative side lobes;
the heat-kernel bandwidth $\sigma$ of the target damps them but widens
the mode. For a single peak ($|G| = 1$) both effects are closed-form,
since the smoothed, truncated kernel depends only on the geodesic angle
$\theta$ from the peak,
\begin{equation}
\label{eq:sigma_profile}
f_\sigma(\theta) = \sum_{l=0}^{L_{\max}} (2l+1)\, e^{-l(l+1)\sigma^2}\,
\frac{\sin\bigl((l+\tfrac{1}{2})\theta\bigr)}{\sin(\theta/2)}.
\end{equation}
The degree-$0$ term fixes the integral at $1$, since each higher-degree
character integrates to zero under normalized Haar measure. This unit-mass
constraint survives truncation but does not ensure nonnegativity. In
particular, negative mass is not a fraction of probability: if its
magnitude is $a$, the positive part integrates to $1+a$. Thus, the
negative mass $0.94$ reported below coexists with positive mass $1.94$,
whose difference is $1$.

Table~\ref{tab:sigma_tradeoff} reports, at $L_{\max} = 4$, its undershoot
$\min_\theta f_\sigma / f_\sigma(0)$, its full width at half maximum, and
its negative mass $|\!\int f^-|$ (against a total of $\int f = 1$), the
same quantity for the predictions of models trained on chair at each
$\sigma$, and their accuracy. We sweep at $L_{\max} = 4$ rather than chair's
$L_{\mathrm{sym}} = 2$ because only there does this range of $\sigma$
span the trade-off: at $L_{\max} = 2$ the undershoot shrinks only from
$-12.0\%$ to $-5.4\%$ by $\sigma = 0.4$, around a mode already $100^\circ$ wide. At $L_{\max}=6$, the undershoot is already only $-2.3\%$ at the default bandwidth $\sigma=0.2$.

The negative lobes are shallow but cover
about half of $SO(3)$, and thus at $\sigma = 0.2$ they integrate to $-0.94$ at a
depth of only $5.8\%$. Smoothing therefore trades precision for
properness: a larger $\sigma$ removes more of the negative mass but
widens the mode ($58^\circ$ at $\sigma = 0$, $81^\circ$ at $0.4$), and
the models trained on the smoother targets lose accuracy
($\mathrm{Acc}_{\mathrm{sym}}@\epsilon$ on chair $96.3$ at $\sigma = 0$
and $93.4$ at $0.4$; mean Chamfer distance $1.75$ and $2.19$). Because the trade-off depends on the category and band, we use $\sigma = 0.2$ throughout without claiming it is optimal.
Because orientations are selected from the maxima of $f$, the remaining negative side lobes do not enter orientation selection.

\begin{table}[h]
\centering
\small
\caption{\textbf{Smoothing trade-off at $L_{\max}=4$.} Target columns describe the single-peak kernel ($|G|=1$; Eq.~\eqref{eq:sigma_profile}): relative undershoot $\min f/f(0)$, full width at half maximum, and negative mass $|\!\int f^-|$ with $\int f=1$. Trained columns use identically trained chair models; $\sigma=0.2$ reuses Appendix~\ref{appendix:lmax_sweep}. Predicted negative mass averages 128 test shapes on a 30{,}314-rotation grid. Each setting uses one run, with CD scaled by $10^{-3}$ under the evaluation protocol of Table~\ref{tab:success_chamfer}.}
\label{tab:sigma_tradeoff}
\begin{tabular}{l rrr rrr}
\toprule
& \multicolumn{3}{c}{target (closed form)}
& \multicolumn{3}{c}{trained (chair)}\\
\cmidrule(lr){2-4}\cmidrule(lr){5-7}
$\sigma$ & undershoot & FWHM & $|\!\int f^{-}|$
& $|\!\int f^{-}|$
& $\mathrm{Acc}_{\mathrm{sym}}@\epsilon$ $\uparrow$
& CD $\downarrow$\\
\midrule
0 (no smoothing) & $-9.7\%$ & $58^\circ$ & $2.62$ & $2.50$ & $96.3$ & $1.75$\\
0.10 & $-8.7\%$ & $59^\circ$ & $2.05$ & $1.97$ & $96.6$ & $1.71$\\
0.20 (ours) & $-5.8\%$ & $62^\circ$ & $0.94$ & $0.94$ & $95.0$ & $1.95$\\
0.30 & $-1.5\%$ & $69^\circ$ & $0.18$ & $0.23$ & $95.0$ & $2.21$\\
0.40 & $-0.3\%$ & $81^\circ$ & $0.02$ & $0.06$ & $93.4$ & $2.19$\\
\bottomrule
\end{tabular}
\end{table}

\FloatBarrier
\section{Additional experiments and analyses}
This appendix expands the evaluation in Sec.~\ref{sec:experiments}, connecting the benchmark results to metric choice, representation capacity, and inference design. Appendix~\ref{appendix:metric_disagreement} examines where the two
metrics of Tables~\ref{tab:success_chamfer} and~\ref{tab:tta} agree or disagree and compares the
per-object threshold with a class-wide one,
Appendix~\ref{appendix:dist_heads} compares parametric density heads under a matched
setup, Appendix~\ref{appendix:axial_ambiguity} analyzes predictions broader than their targets,
Appendix~\ref{appendix:failure_modes} motivates best-of-$N$ from failures of the top-1 prediction,
and Appendix~\ref{appendix:coeff_avg_exp} gives the settings of the
test-time procedures.

Appendices~\ref{appendix:lmax_sweep}--\ref{appendix:phone_seeds} examine how band limit and data size affect stability and convergence.
Together, they identify two requirements for choosing a band. First, the band must be wide enough to represent the category's symmetry groups: on table, $L_{\max} \in \{2,3\}$ stay below $L{=}4$ in accuracy,
and across the 13-category sweep the uniform
$L{=}4$ is the strongest single band (Appendix~\ref{appendix:lmax_sweep}).

Second, its capacity must remain compatible with the available data, since each degree adds $(2l{+}1)^2$ coefficients: the collapse at $L{=}5$ is confined to the two categories
with the fewest training shapes, cellphone (871) and monitor (874); on cellphone it
does not converge within the 1{,}500-epoch schedule and occurs in two of five
seeds, while at its $L_{\mathrm{sym}}$ band ($L{=}2$) three seeds give
$81.53 \pm 1.14$ with no collapse (Appendix~\ref{appendix:phone_seeds}); on car,
with $3.2\times$ cellphone's training data, all bands reach the same floor; and at
a fixed band, accuracy grows with the number of training shapes by a class-dependent
amount (Appendix~\ref{appendix:subsample}). The $L_{\mathrm{sym}}$ rule balances these requirements using labels alone (Sec.~\ref{sec:method:lsym}; Appendix~\ref{appendix:lsym_analysis}): the smallest band covering groups above a $2\%$ share assigns cellphone $L=2$.

\subsection{Metric agreement and the success threshold}
\label{appendix:metric_disagreement}

\paragraph{Agreement of the two metrics.}
Against \citet{scarvelis2025symmetry} with test-time augmentation (Table~\ref{tab:tta}), the two metrics rank methods differently only on car: their method achieves higher accuracy, while \methodname{} achieves lower mean Chamfer distance. The rankings agree across all categories in the single-pass comparison (Table~\ref{tab:success_chamfer}). Accuracy counts predictions below the per-object error threshold, whereas mean Chamfer distance also reflects the magnitude of each error. Among successful predictions on car, \methodname{} achieves a much lower median error relative to that threshold ($0.02$--$0.03$ versus $0.16$; Table~\ref{tab:car_disagreement}), revealing a difference in precision that accuracy does not capture.

\begin{table}[h]
\centering
\small
\caption{\textbf{Accuracy and prediction errors on car.} We compare accuracy, mean Chamfer distance, and the median error of successful predictions on the car category, using the settings of Table~\ref{tab:tta}. The final column reports the median of $d_{\mathrm{CD}}/\epsilon_\theta(\mathbf{P})$ over successful predictions. CD is scaled by $10^{-3}$. Bold: best; underline: second best.}
\label{tab:car_disagreement}
\begin{tabular}{l rrr}
\toprule
& $\mathrm{Acc}_{\mathrm{sym}}@\epsilon$ $\uparrow$ & CD $\downarrow$
& median error of successes\\
\midrule
\citet{scarvelis2025symmetry} + TTA & \textbf{99.5} & 1.6 & $0.16\epsilon$ \\
\methodname{} & 98.3 & \underline{1.2} & \underline{$0.03\epsilon$} \\
\methodname{} + BoN + CA & \underline{99.1} & \textbf{1.1} & {\boldmath$0.02\epsilon$} \\
\bottomrule
\end{tabular}
\end{table}

\paragraph{Per-object and class-wide threshold.}
Table~\ref{tab:success_chamfer} thresholds each sample by its own
object's $\epsilon_{\theta}(\mathbf{P})$ (Eq.~\eqref{eq:eps_object}).
Table~\ref{tab:acc_threshold} repeats its accuracy with this per-object
threshold and with one threshold per class, $\bar{\epsilon}_{\theta}$,
the mean of $\epsilon_{\theta}(\mathbf{P})$ over the class's test
objects, on the same predictions and per-sample Chamfer distances. The
two thresholds give accuracies within $0.8$\,pp of each other in all
categories except lamp, where the class-wide threshold raises accuracy by
$2.9$--$5.1$\,pp for all methods except CHOIR. The order of the
methods is the same in each column under both thresholds.

\begin{table}[h]
\centering
\caption{\textbf{Effect of threshold choice on accuracy (\%).} Left: each object's $\epsilon_{\theta}(\mathbf{P})$ from Eq.~\eqref{eq:eps_object}. Right: the class mean $\bar{\epsilon}_{\theta}$ over test objects. Both use $\theta=10^\circ$ and the predictions and distances of Table~\ref{tab:success_chamfer}, isolating the threshold's effect. Bold: best; underline: second best.}
\label{tab:acc_threshold}
\small
\resizebox{\linewidth}{!}{%
\begin{tabular}{@{} l *{6}{r} @{\hskip 6pt} *{6}{r} @{}}
\toprule
\multirow{2}{*}[-0.5ex]{Method}
& \multicolumn{6}{c}{per-object $\epsilon_{\theta}(\mathbf{P})$}
& \multicolumn{6}{c}{class-wide $\bar{\epsilon}_{\theta}$} \\
\cmidrule(lr){2-7} \cmidrule(lr){8-13}
& plane & car & chair & table & lamp & phone
& plane & car & chair & table & lamp & phone \\
\midrule
CHOIR~\citep{kim2023choir}
& 0.0 & 0.0 & 0.0 & 0.0 & 0.0 & 0.0 & 0.0 & 0.0 & 0.0 & 0.0 & 0.4 & 0.5 \\
CHOIR$^\dagger$~\citep{kim2023choir}
& 54.2 & 86.6 & 80.8 & 13.1 & 16.0 & 0.5 & 54.9 & 87.3 & 80.4 & 12.4 & 20.1 & 0.5 \\
\citet{scarvelis2025symmetry}
& \underline{81.9} & \underline{90.1} & \underline{85.5} & \underline{80.5} & \underline{36.9} & \underline{67.6} & \underline{82.5} & \underline{90.0} & \underline{85.7} & \underline{80.0} & \underline{42.0} & \underline{67.3} \\
\methodname{} (ours)
& \textbf{92.6} & \textbf{98.3} & \textbf{93.8} & \textbf{84.2} & \textbf{45.6} & \textbf{82.4} & \textbf{93.1} & \textbf{98.5} & \textbf{93.8} & \textbf{84.1} & \textbf{48.5} & \textbf{83.2} \\
\bottomrule
\end{tabular}%
}
\end{table}

\FloatBarrier
\subsection{Distributional heads under a matched setup}
\label{appendix:dist_heads}

We compare distributional heads under a matched training setup by training matrix-Fisher~\citep{mohlin2020probabilistic} and Bingham-mixture~\citep{gilitschenski2020deep} heads from scratch with the same backbone, data, schedule, evaluation protocol, and metric code.
The heads differ in their density representation, supervision, and orientation inference procedure, and each head is evaluated at the final checkpoint. The Bingham mixture uses orbit components recovered from the $L{=}5$ labels stored when this baseline was trained, normally with $K = |G^*|$.
It shares a single concentration matrix across components, with the recovered orbit supplying the component modes when computing the loss.
At $L{=}5$, however, $C_6$ and $D_6$ have the same retained coefficients as $C_{12}$ and $D_{12}$, respectively.
These cases use the latter orbits as band-equivalent surrogates that differ from their true orbits ($K = 12$ and $24$), affecting $131$ of the $6{,}748$ table training shapes and none on cellphone.
Table~\ref{tab:success_chamfer} instead benchmarks the full single-pass pipelines.

Orientation inference also differs: the parametric heads use closed-form solutions. The matrix-Fisher head uses the analytic mode
$U\,\mathrm{diag}(1,1,\det UV^{\top})V^{\top}$ of
$\arg\max_R \mathrm{tr}(F^{\top}R)$, exact and free of discretization,
and the mixture uses the same mode of its component $F$, one element of the predicted orbit rather than the maximum of the full mixture,
while \methodname{} incurs a grid search plus refinement
(Appendix~\ref{appendix:inference}).

\begin{table}[h]
\centering
\caption{\textbf{Density heads under a matched training setup.} Cellphone and table use the same backbone, data, and schedule across heads. Both \methodname{} rows use $L_{\mathrm{sym}}$. We report $\mathrm{Acc}_{\mathrm{sym}}@\epsilon$ in \% and CD scaled by $10^{-3}$.}
\label{tab:dist_heads}
\small
\begin{tabular}{@{}l cc cc@{}}
\toprule
& \multicolumn{2}{c}{cellphone} & \multicolumn{2}{c}{table}\\
\cmidrule(lr){2-3}\cmidrule(lr){4-5}
Head & $\mathrm{Acc}_{\mathrm{sym}}@\epsilon$ $\uparrow$ & CD $\downarrow$
& $\mathrm{Acc}_{\mathrm{sym}}@\epsilon$ $\uparrow$ & CD $\downarrow$\\
\midrule
matrix-Fisher~\citep{mohlin2020probabilistic}
& 2.7 & 114.3 & 21.2 & 42.0\\
Bingham mixture (label-derived components)~\citep{gilitschenski2020deep}
& 8.6 & 65.7 & 22.5 & 37.1\\
\methodname{} (Wigner-D density, CG tensor-product head)
& \textbf{82.5} & 5.6 & 83.3 & 5.3\\
\methodname{} (Wigner-D density, default head)
& 82.4 & \textbf{5.0} & \textbf{84.2} & \textbf{5.1}\\
\bottomrule
\end{tabular}
\end{table}

Table~\ref{tab:dist_heads} shows a large gap on both symmetric categories.
The matrix-Fisher statistic degenerates on an orbit and leaves the azimuth unconstrained.
The
default-head row reuses the corresponding runs of
Table~\ref{tab:success_chamfer}; the CG row is described below. Both
exceed the parametric heads in all cells, and the
default-head row puts the gap at $62$--$80$\,pp
$\mathrm{Acc}_{\mathrm{sym}}@\epsilon$, measured between the spectral head and these parametric heads, each with its own supervision and orientation inference procedure, on
symmetric categories under the same setup.

The CG row augments the head with a Clebsch--Gordan
tensor-product channel that lets the degree-$l$ blocks exchange
information across degrees, projected to a reduced multiplicity so
that head parameters grow only $2.35\times$, trained at the same
bands (cellphone $L{=}2$, table $L{=}4$). Zeroing the added channel recovers the original head, but the extension gives no clear gain: accuracy changes by $+0.1$\,pp on cellphone and $-0.9$\,pp on table, while mean Chamfer rises ($5.6$ vs.\ $5.0$ and $5.3$ vs.\ $5.1$).

\FloatBarrier
\subsection{Band-limit sweep and the \texorpdfstring{$L_{\mathrm{sym}}$}{Lsym} rule}
\label{appendix:lmax_sweep}
\label{appendix:lsym_analysis}

Table~\ref{tab:lmax_sweep} sweeps the band limit
$L_{\max} \in \{2,\dots,6\}$ on all 13 categories, and
Table~\ref{tab:band_rows} gives both metrics on the six benchmark
categories at the uniform bands $L \in \{4,5,6\}$, the
$L_{\mathrm{sym}}$ bands, and the per-class best band. Among uniform
bands, $L{=}4$ is the strongest (mean $76.3$), followed by $L{=}6$
($74.3$). The collapse at $L{=}5$ is confined to the two categories with
the fewest training shapes, cellphone ($47.9$) and monitor ($15.6$;
Appendix~\ref{appendix:phone_seeds}). Both recover at $L=6$ ($75.7$, $66.2$), showing that the degradation is not monotonic in bandwidth.

\begin{table}[h]
\centering
\caption{\textbf{Accuracy across band limits on 13 categories.} Each $L_{\max}\in\{2,\dots,6\}$ uses one run evaluated at the final checkpoint. Bold marks the best swept band per category; the final columns compare that band with the label-based $L_{\mathrm{sym}}$ choice (Eq.~\eqref{eq:lsym}).}
\label{tab:lmax_sweep}
\small
\begin{tabular}{lccccccc}
\toprule
Category & $L{=}2$ & $L{=}3$ & $L{=}4$ & $L{=}5$ & $L{=}6$
& best & $L_{\mathrm{sym}}$\\
\midrule
Airplane    & 92.6 & 94.0 & 94.3 & 93.9 & \textbf{94.4} & 6 & 2 \\
Bench       & 88.7 & 88.2 & \textbf{88.9} & 86.1 & 85.6 & 4 & 2 \\
Cabinet     & 21.5 & 14.9 & \textbf{48.3} & 42.0 & 35.3 & 4 & 2 \\
Car         & 98.3 & \textbf{98.9} & 98.7 & 98.2 & 98.7 & 3 & 2 \\
Chair       & 93.8 & 94.5 & \textbf{95.0} & 94.4 & \textbf{95.0} & 4, 6 & 2 \\
Couch       & 91.6 & 92.0 & \textbf{92.6} & 92.3 & 92.5 & 4 & 2 \\
Firearm     & 88.0 & 89.0 & 89.4 & \textbf{91.1} & 90.8 & 5 & 6 \\
Lamp        & 37.0 & 36.6 & 45.5 & 41.5 & \textbf{45.6} & 6 & 6 \\
Monitor     & 58.5 & 60.9 & \textbf{67.0} & 15.6 & 66.2 & 4 & 2 \\
Cellphone   & \textbf{82.4} & 77.4 & 80.6 & 47.9 & 75.7 & 2 & 2 \\
Speaker     & 7.6 & 7.0 & \textbf{20.3} & 20.1 & 15.4 & 4 & 2 \\
Table       & 69.7 & 73.0 & \textbf{84.2} & 82.9 & 82.4 & 4 & 4 \\
Watercraft  & 86.6 & \textbf{88.0} & 87.3 & 86.9 & 87.6 & 3 & 6 \\
\midrule
Mean & 70.5 & 70.3 & \textbf{76.3} & 68.7 & 74.3 & & \\
\bottomrule
\end{tabular}
\end{table}

\begin{table}[h]
\centering
\caption{\textbf{Uniform and per-class band selection.} Metrics follow Table~\ref{tab:success_chamfer}; latency follows Appendix~\ref{appendix:data_eval}. The $L_{\mathrm{sym}}$ row repeats its results; the gray per-class best band is an oracle reference. The cellphone result at $L=5$ is a single run in the unstable regime analyzed in Appendix~\ref{appendix:phone_seeds}.}
\label{tab:band_rows}
\small
\resizebox{\linewidth}{!}{%
\begin{tabular}{@{} l *{6}{r} @{\hskip 6pt} *{6}{r} @{\hskip 6pt} r @{}}
\toprule
\multirow{2}{*}[-0.5ex]{Configuration}
& \multicolumn{6}{c}{Mean Chamfer distance ($\times 10^{-3}$) $\downarrow$}
& \multicolumn{6}{c}{$\mathrm{Acc}_{\mathrm{sym}}@\epsilon$ (\%) $\uparrow$}
& \multirow{2}{*}[-0.5ex]{\shortstack{Latency\\(ms) $\downarrow$}} \\
\cmidrule(lr){2-7} \cmidrule(lr){8-13}
& plane & car & chair & table & lamp & phone
& plane & car & chair & table & lamp & phone & \\
\midrule
\methodname{} (uniform $L{=}4$)
& 1.2 & 1.1 & 1.9 & 5.1 & 25.9 & 5.8
& 94.3 & 98.7 & 95.0 & 84.2 & 45.5 & 80.6 & 2.9 \\
\methodname{} (uniform $L{=}5$)
& 1.2 & 1.2 & 2.0 & 5.2 & 28.0 & 14.0
& 93.9 & 98.2 & 94.4 & 82.9 & 41.5 & 47.9 & 3.1 \\
\methodname{} (uniform $L{=}6$)
& 1.1 & 1.1 & 2.0 & 6.0 & 28.2 & 6.8
& 94.4 & 98.7 & 95.0 & 82.4 & 45.6 & 75.7 & 3.5 \\
\midrule
\methodname{} ($L_{\mathrm{sym}}$, $2/2/2/4/6/2$)
& 1.5 & 1.2 & 2.1 & 5.1 & 28.2 & 5.0
& 92.6 & 98.3 & 93.8 & 84.2 & 45.6 & 82.4 & 3.0 \\
\textcolor{gray}{\methodname{} (best $L$, oracle; $6/3/4/4/6/2$)}
& \textcolor{gray}{1.1} & \textcolor{gray}{1.2} & \textcolor{gray}{1.9} & \textcolor{gray}{5.1} & \textcolor{gray}{28.2} & \textcolor{gray}{5.0}
& \textcolor{gray}{94.4} & \textcolor{gray}{98.9} & \textcolor{gray}{95.0} & \textcolor{gray}{84.2} & \textcolor{gray}{45.6} & \textcolor{gray}{82.4} & \textcolor{gray}{3.1} \\
\bottomrule
\end{tabular}%
}
\end{table}

To assess the training-free rule in Eq.~\eqref{eq:lsym}, we define each category's regret as the accuracy gap between its $L_{\mathrm{sym}}$ setting and its best swept band. Over the 13 categories the median regret is $0.6$\,pp,
nine lie within $1.5$\,pp, and the rule selects the best swept band on
lamp, cellphone, and table. The three large regrets, cabinet
($26.8$\,pp), speaker ($12.7$), and monitor ($8.5$), belong to
categories whose labels leave them at $L{=}2$
(Table~\ref{tab:sym_group_dist}) while their accuracy rises at
$L{=}4$, a gain the label statistics the rule reads do not show. At one
run per cell, gaps of about a point are comparable to some of the seed standard deviations we measured at the selected bands of six categories (Table~\ref{tab:lsym_seeds}). Appendix~\ref{appendix:band_gallery} shows
each label truncated at each band.

\FloatBarrier
\subsection{Sample-size sweep}
\label{appendix:subsample}

To isolate the effect of training-set size from class identity, each
of the 13 categories of Table~\ref{tab:lmax_sweep} is subsampled at the fixed default band
$L_{\max}=4$ under the training setup of Appendix~\ref{appendix:model_training}, over
the sizes $n \in \{871, 2000, 5000\}$ plus its full split: 871 is
cellphone's full training-set size, and a category is subsampled to a
size only if its training split exceeds it (Table~\ref{tab:subsample});
monitor retains all 874 training shapes because its full split exceeds 871 by only three.

\begin{table}[h]
\centering
\caption{\textbf{Accuracy (\%) versus training-set size at $L_{\max}=4$.} Subsets are deterministic and nested, with the test split fixed. Dashes indicate unavailable sizes, including monitor at $n=871$ because its 874-shape split is not subsampled. Cellphone's full split has 871 shapes. Full-split results reuse Table~\ref{tab:lmax_sweep}; all cells use seed~0 and the evaluation protocol of Table~\ref{tab:success_chamfer}.}
\label{tab:subsample}
\small
\begin{tabular}{@{}l r cccc@{}}
\toprule
Category & $n_{\mathrm{full}}$ & $n{=}871$ & $n{=}2000$ & $n{=}5000$ & full \\
\midrule
plane & 3236 & 88.0 & 93.9 & ---  & 94.3 \\
car   & 2811 & 97.0 & 98.8 & ---  & 98.7 \\
chair & 5422 & 84.0 & 89.8 & 95.0 & 95.0 \\
table & 6748 & 61.5 & 77.5 & 82.4 & 84.2 \\
lamp  & 1854 & 41.8 & ---  & ---  & 45.5 \\
phone &  871 & 80.6 & ---  & ---  & 80.6 \\
\midrule
bench      & 1450 & 88.8 & ---  & --- & 88.9 \\
cabinet    & 1256 & 39.1 & ---  & --- & 48.3 \\
couch      & 2538 & 85.5 & 90.9 & --- & 92.6 \\
firearm    & 1898 & 89.8 & ---  & --- & 89.4 \\
monitor    &  874 & ---  & ---  & --- & 67.0 \\
speaker    & 1277 & 18.1 & ---  & --- & 20.3 \\
watercraft & 1551 & 84.3 & ---  & --- & 87.3 \\
\bottomrule
\end{tabular}
\end{table}

At 871 shapes the change against the full split ranges from $+0.4$\,pp
(firearm) to $-22.7$\,pp (table): the dependence on data volume is real
but strongly class-dependent. Table, chair ($-11.0$\,pp), cabinet
($-9.2$\,pp), and couch ($-7.1$\,pp) lose the most; bench and firearm stay
within $0.4$\,pp of their full split and car within $1.7$\,pp, near
saturation. Only two changes break monotonicity, both near saturation and within $0.4$\,pp: car at $n=2000$ ($98.8$ vs.\ $98.7$) and firearm at $n=871$ ($89.8$ vs.\ $89.4$).

\subsection{Training convergence across bands}
\label{appendix:convergence}

Table~\ref{tab:phone_convergence} tracks cellphone training at each band, reporting the first epoch at which the monitored Chamfer distance $\mathrm{CD}_{\mathrm{monitored}}$ reaches each target and its lowest value. Lower bands reach each target earlier, and
$L_{\max}{=}5$ reaches none of them within the 1{,}500-epoch schedule (lowest $5.16$).

\begin{table}[h]
\centering
\small
\caption{\textbf{Cellphone convergence across bands.} Entries give the first epoch at which the monitored Chamfer distance $\mathrm{CD}_{\mathrm{monitored}}$ ($\times10^{-3}$) reaches each target, and its minimum. $\mathrm{CD}_{\mathrm{monitored}}$ is computed during training at 20-epoch intervals on 50 fixed test shapes with $1{,}024$-point clouds and does not select checkpoints; it is not on the scale of the CD in Table~\ref{tab:success_chamfer}. The $L_{\max}=5$ run is the degraded seed in Table~\ref{tab:phone_seeds}.}
\label{tab:phone_convergence}
\begin{tabular}{c c c c c}
\toprule
& \multicolumn{3}{c}{Epoch to $\mathrm{CD}_{\mathrm{monitored}} \leq$} & Lowest\\
\cmidrule(lr){2-4}
$L_{\max}$ & $4.0$ & $3.0$ & $2.5$ & $\mathrm{CD}_{\mathrm{monitored}}$\\
\midrule
2 & 259 & 299 & 319 & 1.56\\
3 & 399 & 439 & 599 & 1.90\\
4 & 539 & 579 & 759 & 2.17\\
5 & never & never & never & 5.16\\
\bottomrule
\end{tabular}
\end{table}

\FloatBarrier
\subsection{Run-to-run variance}
\label{appendix:phone_seeds}

We repeat each of the six per-class $L_{\mathrm{sym}}$ configurations with three random seeds while holding all other settings fixed.
Cellphone has the largest accuracy standard deviation, $1.14$\,pp (Table~\ref{tab:lsym_seeds}).

\begin{table}[h]
\centering
\small
\caption{\textbf{Seed variability at the selected bands.} Each of the six $L_{\mathrm{sym}}$ configurations (Sec.~\ref{sec:method:lsym}) is retrained with three seeds and otherwise identical settings. Values are mean $\pm$ sample standard deviation at epoch 1{,}500; seed~0 supplies Table~\ref{tab:success_chamfer}. Accuracy is in \%, and CD is scaled by $10^{-3}$.}
\label{tab:lsym_seeds}
\begin{tabular}{ll cc}
\toprule
Category & band
& $\mathrm{Acc}_{\mathrm{sym}}@\epsilon$ $\uparrow$ & CD $\downarrow$\\
\midrule
plane & $L{=}2$ & $92.88 \pm 0.31$ & $1.46 \pm 0.06$\\
car   & $L{=}2$ & $98.38 \pm 0.09$ & $1.21 \pm 0.05$\\
chair & $L{=}2$ & $94.59 \pm 0.85$ & $2.19 \pm 0.30$\\
table & $L{=}4$ & $83.26 \pm 0.97$ & $5.08 \pm 0.16$\\
lamp  & $L{=}6$ & $44.85 \pm 0.99$ & $29.15 \pm 0.90$\\
phone & $L{=}2$ & $81.53 \pm 1.14$ & $5.32 \pm 0.58$\\
\bottomrule
\end{tabular}
\end{table}

Larger instabilities appear outside the $L_{\mathrm{sym}}$ bands, at a
high band on the categories with the fewest training shapes: in the
13-category band sweep (Table~\ref{tab:lmax_sweep})
only cellphone (871 training shapes) and monitor (874) collapse at $L = 5$.
Table~\ref{tab:phone_seeds} repeats cellphone at $L = 5$ under five
seeds: two degrade while three reach $78.1$--$78.3$. Damping the degree-$4$ and degree-$5$ target blocks ($\times 0.5$, $\times 0.25$) does not prevent degradation.

The degraded runs fit their own training set less well:
over all training shapes, without test data, their training loss is
$0.354$--$0.368$ against $0.323$--$0.326$ for the converged runs, and
$0.256$--$0.282$ against $0.252$--$0.253$ with damping, and thus a degraded run
is identifiable without the test split. The gap lies in the
degree-$2$ and degree-$4$ blocks (with damping, which suppresses degree $4$,
mainly in degree $2$), while degrees $1$, $3$, and $5$ are fit equally by
all runs. The
$L_{\mathrm{sym}}$ rule avoids this regime by assigning cellphone
$L = 2$, the lowest band that expresses its groups above a $2\%$ share,
where all three seeds converge reliably without the high-band degradation.

\begin{table}[h]
\centering
\caption{\textbf{Effect of target damping on \methodname{} at cellphone $L_{\max}=5$.} We train with and without damping using the same five random seeds, keeping all other settings fixed. Without damping, two runs degrade and three reach $78.1$--$78.3$ accuracy; with damping, three reach $43.3$--$63.2$ and two reach $77.1$. Seed~0 degrades in both settings. CD is scaled by $10^{-3}$. Training $\mathcal{L}_{\mathrm{sup}}$ (Eq.~\eqref{eq:loss_sup}, scaled as in Appendix~\ref{appendix:model_training}) uses the final checkpoint, all training shapes, seeded rotations, and each run's own target; $l=2$ isolates its degree-2 term. }
\label{tab:phone_seeds}
\small
\setlength{\tabcolsep}{4pt}
\begin{tabular}{lcccc@{\hskip 12pt}cccc}
\toprule
& \multicolumn{4}{c}{no damping} & \multicolumn{4}{c}{damping} \\
\cmidrule(lr){2-5}\cmidrule(lr){6-9}
Seed & $\mathrm{Acc}_{\mathrm{sym}}@\epsilon$ $\uparrow$
& CD $\downarrow$ & train $\mathcal{L}_{\mathrm{sup}}$ $\downarrow$ & $l{=}2$
& $\mathrm{Acc}_{\mathrm{sym}}@\epsilon$ $\uparrow$
& CD $\downarrow$ & train $\mathcal{L}_{\mathrm{sup}}$ $\downarrow$ & $l{=}2$ \\
\midrule
0 & 47.9 & 13.96 & 0.368 & 0.089 & 43.3 & 18.19 & 0.282 & 0.089 \\
1 & 78.3 & 7.43 & 0.323 & 0.066 & 49.4 & 14.85 & 0.271 & 0.080 \\
2 & 78.2 & 6.49 & 0.326 & 0.064 & 77.1 & 6.42 & 0.253 & 0.065 \\
3 & 62.4 & 12.69 & 0.354 & 0.076 & 77.1 & 6.75 & 0.252 & 0.064 \\
4 & 78.1 & 6.18 & 0.325 & 0.064 & 63.2 & 7.91 & 0.256 & 0.066 \\
\bottomrule
\end{tabular}
\end{table}

\FloatBarrier
\subsection{Predictions broader than the orbit target}
\label{appendix:axial_ambiguity}

\begin{figure}[!htbp]
    \centering
    \setlength{\tabcolsep}{3pt}
    \newcommand{\axrow}[1]{\rotatebox[origin=c]{90}{\scriptsize #1}}
    \begin{tabular}{>{\centering\arraybackslash}m{0.03\linewidth} *{4}{>{\centering\arraybackslash}m{0.205\linewidth}}}
        & \footnotesize Lamp, $C_2$ & \footnotesize Lamp, $C_3$ & \footnotesize Lamp, $C_4$ & \footnotesize Table, $C_4$ \\
        \axrow{Input pose} & \includegraphics[width=\linewidth]{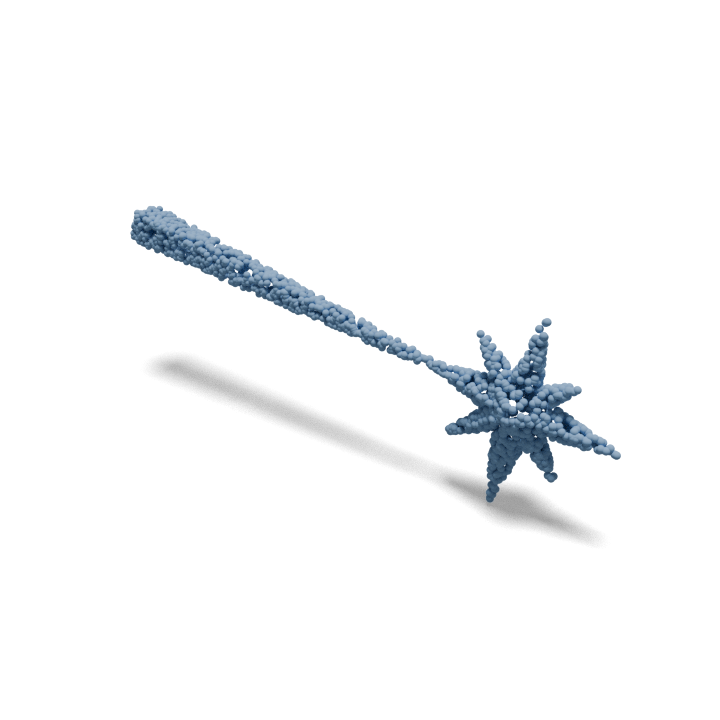} & \includegraphics[width=\linewidth]{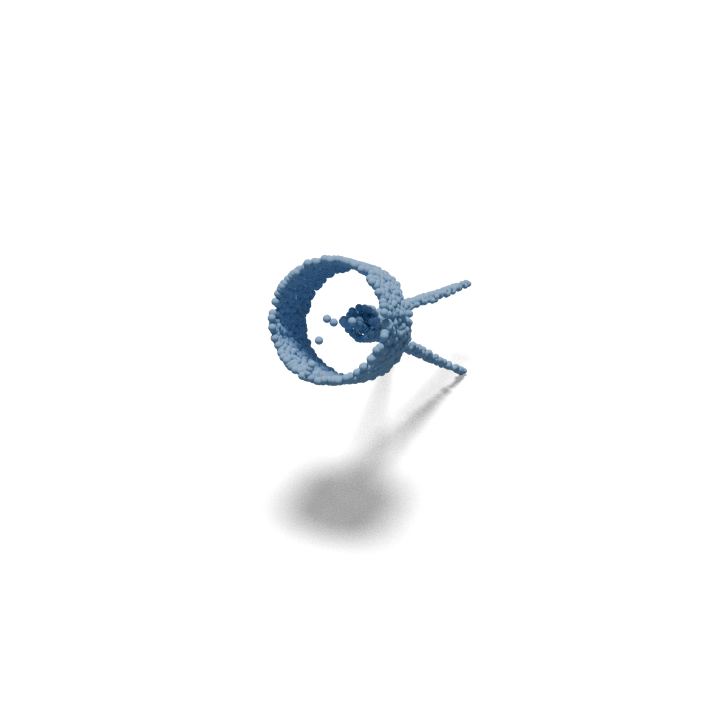} & \includegraphics[width=\linewidth]{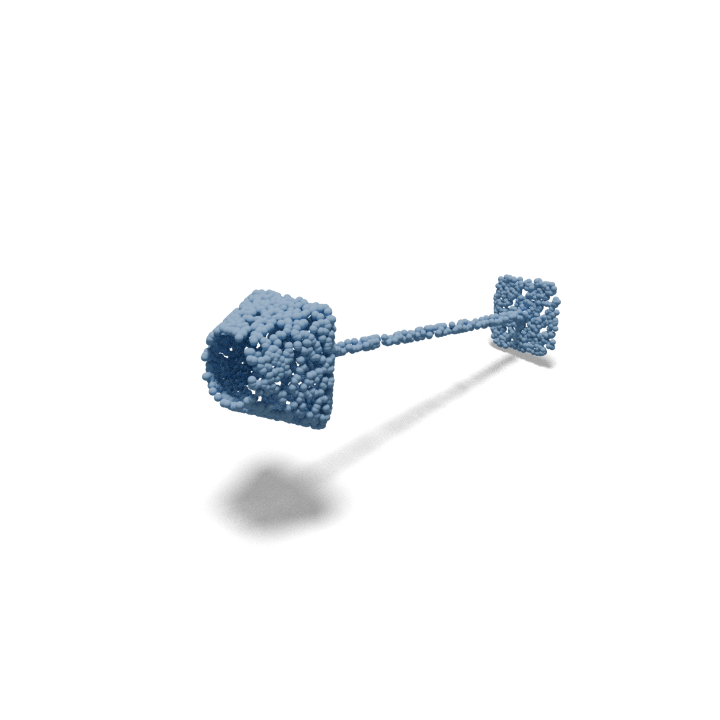} & \includegraphics[width=\linewidth]{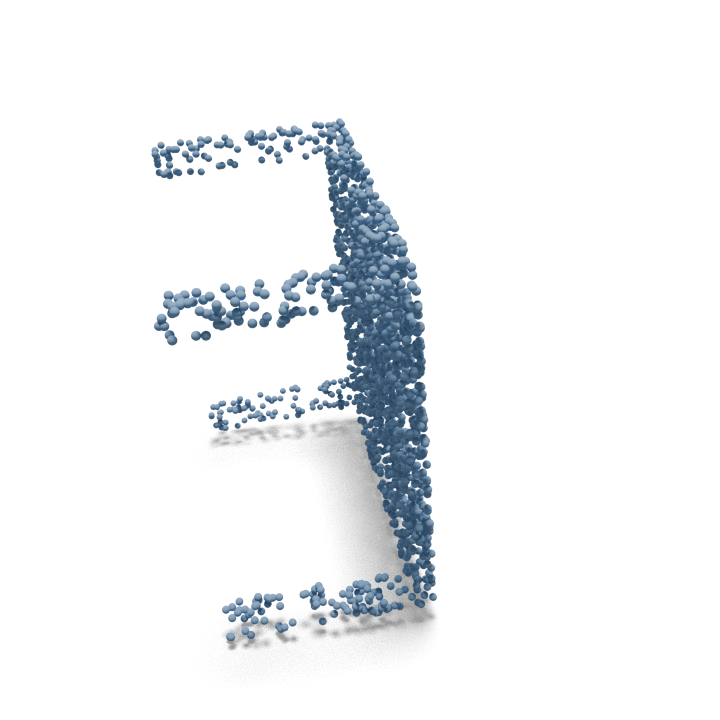} \\
        \axrow{\methodname{} (ours)} & \includegraphics[width=\linewidth]{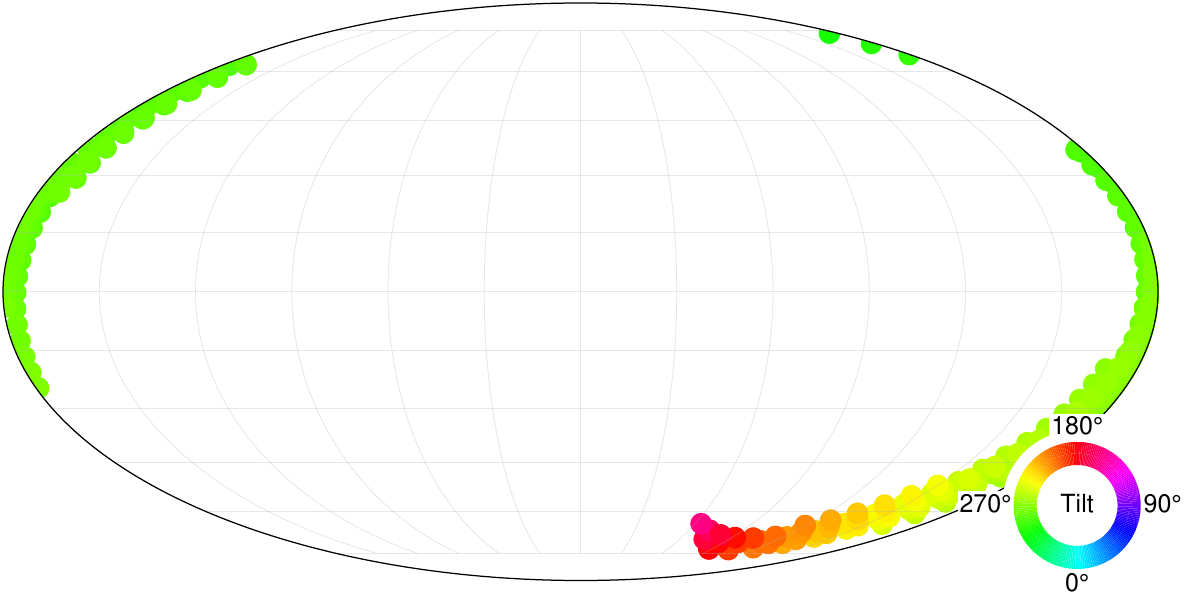} & \includegraphics[width=\linewidth]{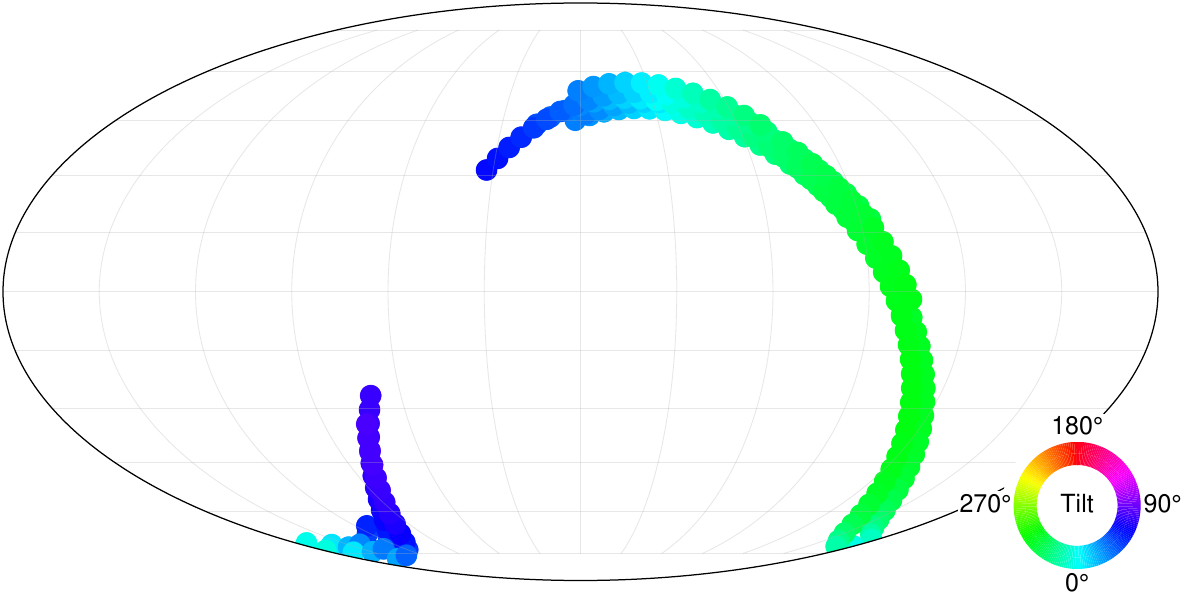} & \includegraphics[width=\linewidth]{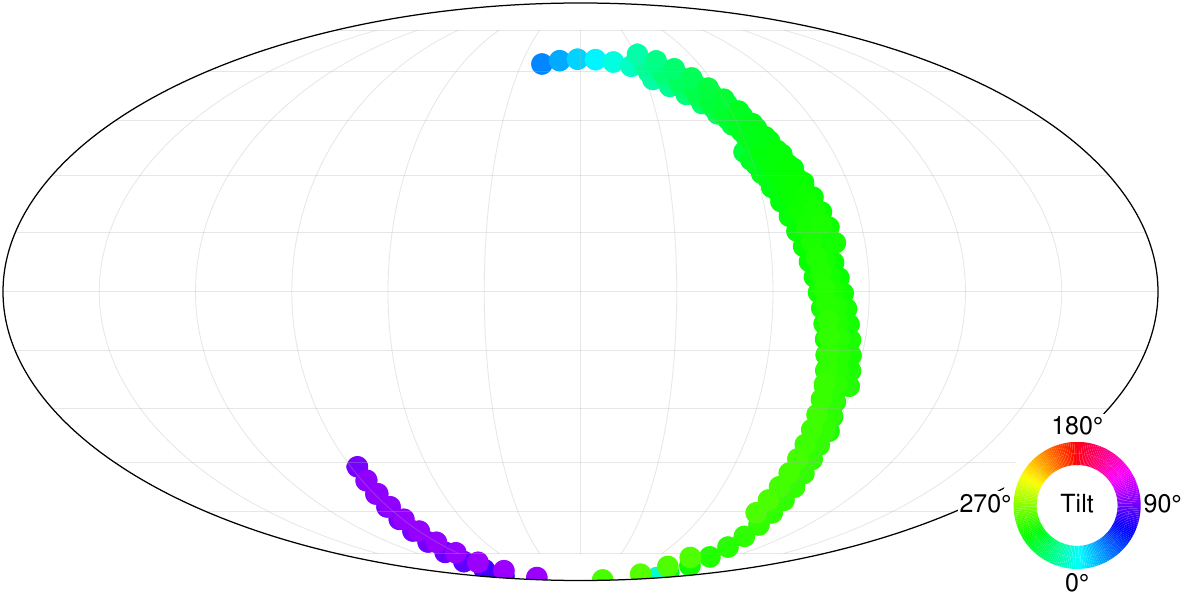} & \includegraphics[width=\linewidth]{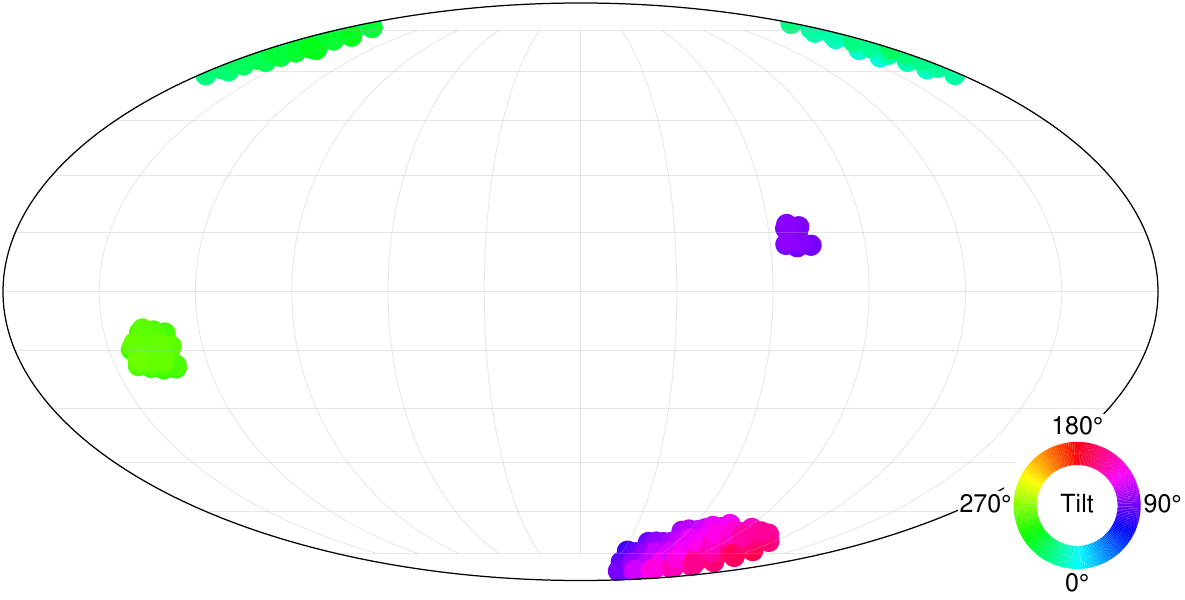} \\
        \axrow{Target} & \includegraphics[width=\linewidth]{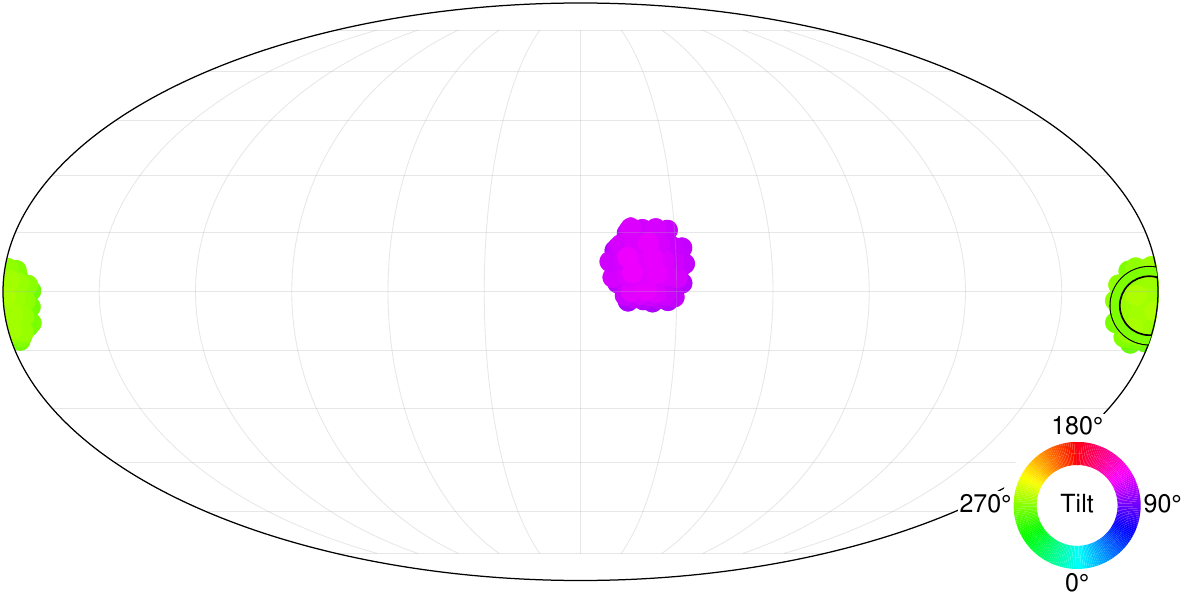} & \includegraphics[width=\linewidth]{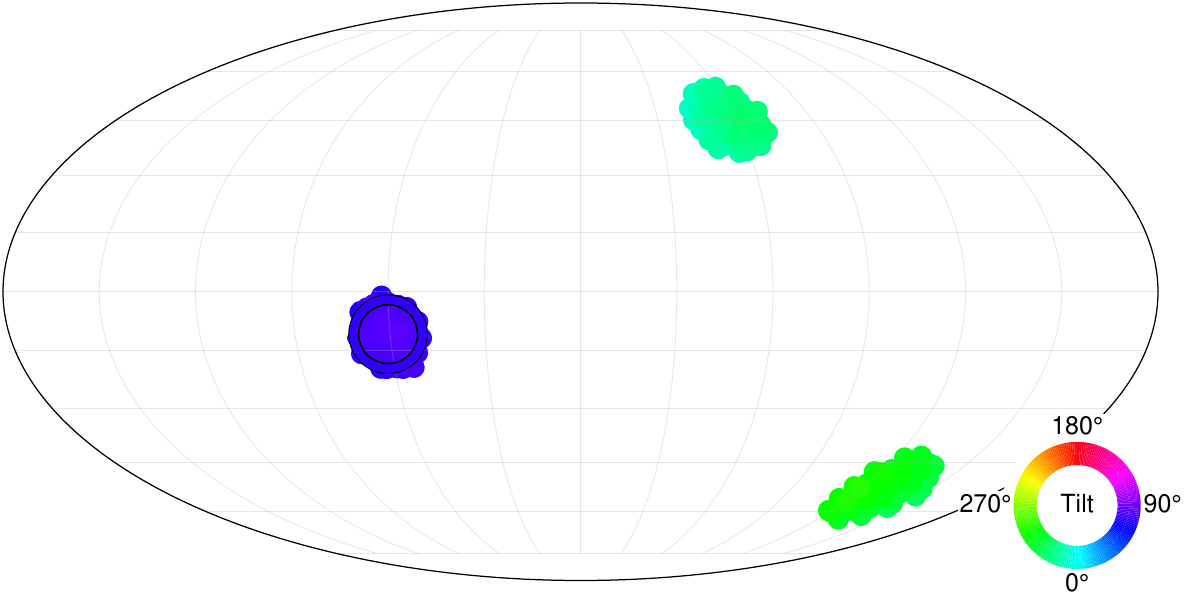} & \includegraphics[width=\linewidth]{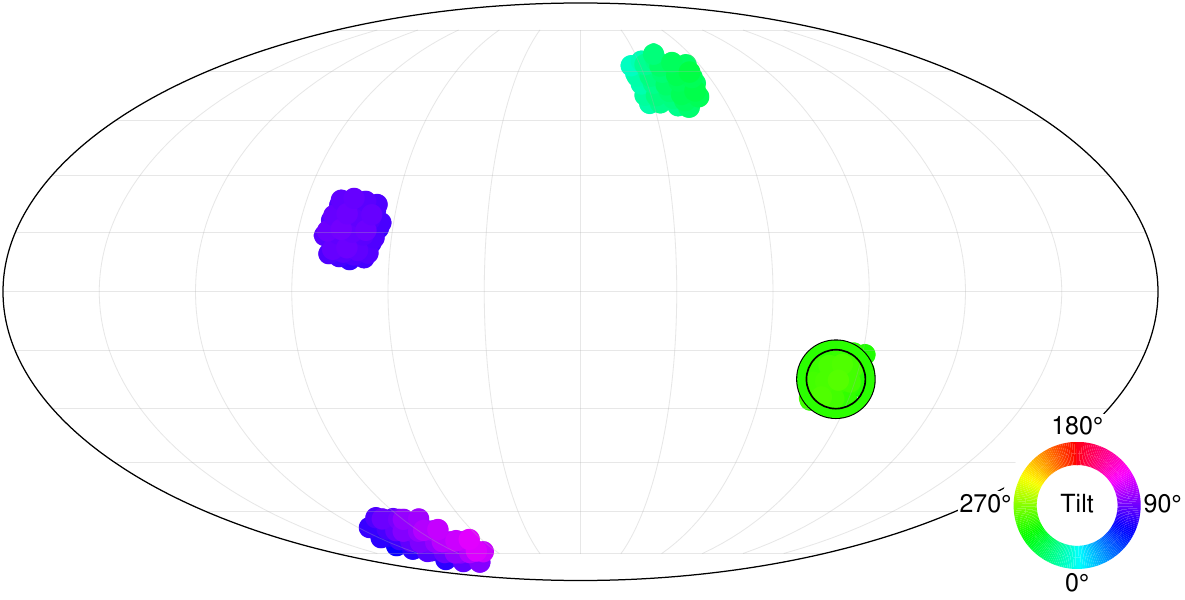} & \includegraphics[width=\linewidth]{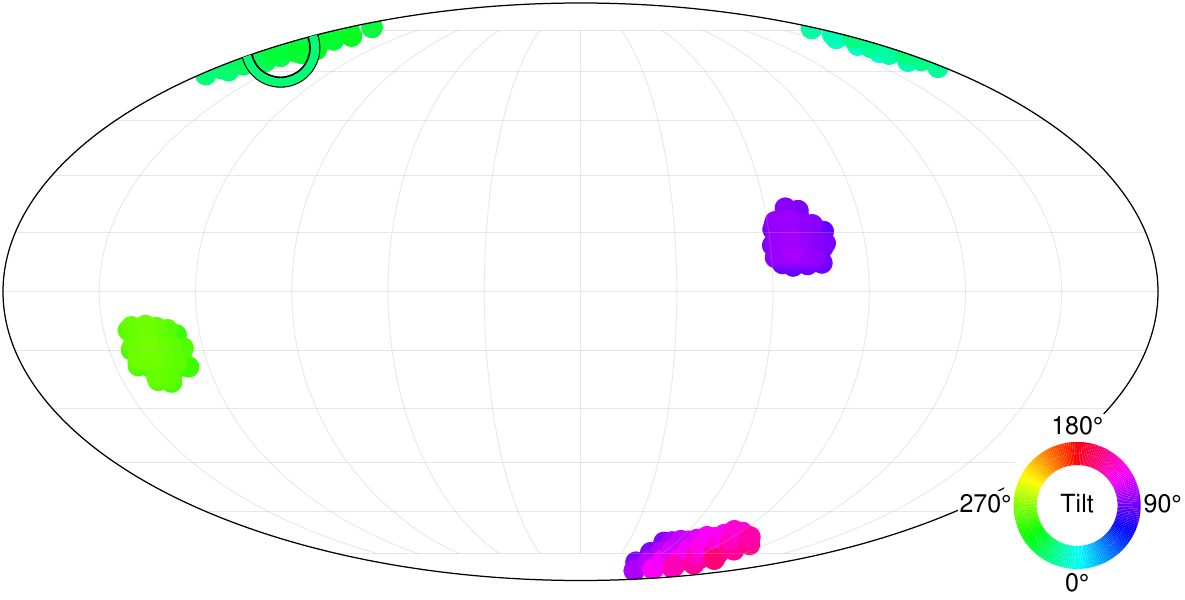} \\
    \end{tabular}
    \caption{\textbf{Predictions about the vertical axis.} Test shapes under a random rotation, drawn as in Fig.~\ref{fig:qualitative}. The lamp predictions are ridges, of which the display keeps the top $0.1\%$ of grid rotations; the table prediction separates the four modes of its $C_4$ target. The $C_2$ and $C_4$ lamps are predicted correctly in all eleven evaluation views, and the $C_3$ lamp in eight, not including the one shown.}
    \label{fig:axial_ambiguity}
\end{figure}

In Fig.~\ref{fig:qualitative}, the lamp prediction is a broad arc about the shape's vertical axis, whereas its target has six isolated modes; lamps with other labels behave alike (Fig.~\ref{fig:axial_ambiguity}).
To measure how close a density is to a ridge about the vertical axis, we use \emph{azimuthal uniformity} $v$.
For an input $\mathbf{P}R$ with top mode $\hat{R}$, we turn the shape once about that axis and divide the lowest density on this circle by the highest:
\begin{equation*}
    v = \frac{\min_{\phi} f(\hat{R}A_\phi)}{\max_{\phi} f(\hat{R}A_\phi)},
    \qquad
    A_\phi = R^{\top} R(\mathbf{a},\phi)\, R,
\end{equation*}
where $\mathbf{a}$ is the vertical axis of $\mathbf{P}$.
A flat ridge gives $v = 1$, and deeper valleys between modes give smaller values.
Truncation leaves negative side lobes (Appendix~\ref{appendix:properness}), and thus $v$ can be slightly negative.
In Table~\ref{tab:axial_ambiguity}, the $C_6$ targets have a larger $v$ than the $C_2$--$C_4$ targets, and on lamp the $C_2$--$C_4$ predictions have a larger $v$ than their targets.
These two gaps reflect two limitations.

\paragraph{Finite label vocabulary.}
By Proposition~\ref{prop:first_degree}, a $C_6$ target truncated below degree six is a flat ridge, and thus $v = 1.00$ on table ($L_{\mathrm{sym}} = 4$); on lamp ($L_{\mathrm{sym}} = 6$), only the degree-$6$ block separates its six modes, and $v = 0.64$.
The lamp predictions are even closer to a ridge (median $v = 0.90$; $0.94$ for the lamp of Fig.~\ref{fig:qualitative}).
The $C_6$-labeled lamps are nearly $SO(2)$-symmetric, and the labeling vocabulary, which ends at order six, represents this continuous symmetry with six discrete orientations (Sec.~\ref{sec:limitations}).
The ridge therefore follows the shape's own symmetry rather than its six-fold label, and accuracy is the highest among the lamp labels ($81.8\%$, against $14.0$--$60.1\%$ on $C_2$--$C_4$).

\paragraph{Undetermined azimuth.}
The $C_2$--$C_4$ lamp predictions have median $v$ of $0.75$--$0.88$, against $v \le 0.05$ for their targets.
The ridge contains the target orbit but also orientations that the shape's symmetry does not allow, and thus the top-1 prediction takes an arbitrary azimuth.
Accuracy is $60.1\%$ on $C_4$, $37.2\%$ on $C_2$, and $14.0\%$ on $C_3$; over all test lamps it is $45.6\%$ (Table~\ref{tab:success_chamfer}).
We hypothesize that the training data do not determine the azimuth of these shapes.
They are few ($189$ of $1{,}854$ training lamps), vary widely in form, and may not share a canonical azimuth.
On table, only the $C_3$ predictions are broader than their targets ($v = 0.73$; $64$ training shapes).

\begin{table}[h]
\centering
\small
\caption{\textbf{Azimuthal uniformity $v$ about the vertical axis, and accuracy.} $v_{\mathrm{target}}$ is the target's value, $v_{\mathrm{pred}}$ the median over \methodname{}'s predictions, and $\mathrm{Acc}_{\mathrm{sym}}@\epsilon$ is in \%, over the test shapes labeled $C_n$ about the vertical axis ($11$--$532$ shapes per label), with the $L_{\mathrm{sym}}$ models and inputs of Table~\ref{tab:success_chamfer}.}
\label{tab:axial_ambiguity}
\begin{tabular}{l ccc ccc}
\toprule
& \multicolumn{3}{c}{table} & \multicolumn{3}{c}{lamp} \\
\cmidrule(lr){2-4} \cmidrule(lr){5-7}
Label & $v_{\mathrm{target}}$ & $v_{\mathrm{pred}}$ & $\mathrm{Acc}_{\mathrm{sym}}@\epsilon$ & $v_{\mathrm{target}}$ & $v_{\mathrm{pred}}$ & $\mathrm{Acc}_{\mathrm{sym}}@\epsilon$ \\
\midrule
$C_2$ & $-0.03$ & $-0.03$ & $98.8$ & $-0.02$ & $0.84$ & $37.2$ \\
$C_3$ & $-0.02$ & $0.73$ & $72.7$ & $-0.03$ & $0.75$ & $14.0$ \\
$C_4$ & $0.33$ & $0.33$ & $93.7$ & $0.05$ & $0.88$ & $60.1$ \\
$C_6$ & $1.00$ & $0.79$ & $90.0$ & $0.64$ & $0.90$ & $81.8$ \\
\bottomrule
\end{tabular}
\end{table}

\FloatBarrier
\subsection{Motivation for best-of-\texorpdfstring{$N$}{N}}
\label{appendix:failure_modes}

\paragraph{The correct pose is often a lower peak.}
To assess whether lower peaks contain valid orientations missed by the top-1 prediction,
we measure pass@$k$: a sample is counted as correct if any of its first $k$ candidates is correct.
We obtain the candidates using Algorithm~\ref{alg:passk}, which selects up to four grid maxima
at least $0.7$ of the highest and applies Newton--Raphson refinement.
Table~\ref{tab:passk} reports the results; pass@1 equals the accuracy in Table~\ref{tab:success_chamfer}.
On the symmetric categories pass@$k$
rises with $k$: from $84.2$ to $87.6$ on table, from $45.6$ to $57.4$ on
lamp, and from $82.4$ to $89.4$ on cellphone. Airplane and car gain under one point; chair gains none, as a second peak rarely qualifies.

\begin{algorithm}[h]
\caption{Extracting density modes for best-of-$N$ selection and pass@$k$ evaluation}
\label{alg:passk}
\begin{algorithmic}[1]
\State \textbf{Input:} coefficients $\hat{H}$, Hopf grid $\{R_i\}_{i=1}^{6{,}912}$ of the peak search, $k$ ($=4$), $\rho$ ($=0.7$);
\Statex \hspace{\algorithmicindent} $d(R, R') = \arccos\bigl((\operatorname{tr}(R^{\top}R') - 1)/2\bigr)$, the rotation angle between $R$ and $R'$
\State \textbf{Output:} candidates $\hat{R}_1, \ldots, \hat{R}_n$, $n \leq k$
\State $s_i \leftarrow f(R_i)$ for all $i$ \Comment{one matrix--vector product, as in the coarse search}
\State $\mathcal{L} \leftarrow \{\, i : s_i \geq s_j \text{ for all } j \text{ with } d(R_i, R_j) < 20^\circ \,\}$, sorted by decreasing $s_i$ \Comment{local maxima}
\State $\mathcal{C} \leftarrow (\operatorname*{argmax}_i s_i)$ \Comment{the searcher's seed: $\hat{R}_1$ is the top-1 prediction}
\For{$i \in \mathcal{L}$}
    \If{$|\mathcal{C}| = k$} \textbf{break} \EndIf
    \If{$d(R_i, R_c) \geq 60^\circ$ for all $c \in \mathcal{C}$} append $i$ to $\mathcal{C}$ \EndIf
\EndFor
\State $\mathcal{C} \leftarrow (c \in \mathcal{C} : s_c \geq \rho\, s_{\mathcal{C}_1})$ \Comment{drop peaks below $\rho$ of the highest}
\State $\hat{R}_j \leftarrow$ Newton--Raphson refinement of $R_{\mathcal{C}_j}$ (3 steps, Appendix~\ref{appendix:inference}), $j = 1, \ldots, |\mathcal{C}|$
\State \Return $\hat{R}_1, \ldots, \hat{R}_{|\mathcal{C}|}$
\end{algorithmic}
\end{algorithm}

Thus, a top-1 failure does not always mean the density missed the correct pose: among the top-1 failures, a lower peak
is correct for $40\%$ on cellphone, $22\%$ on table and lamp, and
$8$--$9\%$ on airplane and car (Table~\ref{tab:flip_failures}). Most of
these are half-turn flips: the first correct candidate lies at least $150^\circ$
from the top-1 prediction on each such airplane, car, and cellphone sample, and
on $58\%$ and $33\%$ of those on table and lamp. For $k>1$, pass@$k$ gives the oracle upper bound on selection accuracy.

\paragraph{Best-of-\texorpdfstring{$N$}{N}.}
This motivates the verifier of Sec.~\ref{sec:exp:averaging}
(Appendix~\ref{appendix:averaging}), which chooses among the same
candidates. It recovers $55$--$82\%$ of the failures whose correct pose
is among the candidates on airplane, table, lamp, and cellphone, and all
of them on car, including $171$ of $370$ flips on table and $123$ of $169$
on cellphone, while turning at most $1.2\%$ of the top-1 successes into
failures, except $3.9\%$ on lamp. It is called only when at least two
peaks qualify: on at most $5\%$ of the inputs of airplane, car, and
chair, whose shapes carry at most $6.1\%$ symmetric labels, and on
$69$--$100\%$ of those of table, lamp, and cellphone, whose shapes carry $40$--$64\%$ non-trivial symmetry labels (Table~\ref{tab:flip_failures}).

\begin{table}[h]
\centering
\small
\caption{\textbf{Candidate coverage measured by pass@$k$.} A frozen test sample is correct if any of its first $k$ candidates has $d_{\mathrm{CD}}\leq\epsilon_{\theta}(\mathbf{P})$. Algorithm~\ref{alg:passk} selects grid maxima at least $60^\circ$ apart and above $0.7$ of the maximum, then refines them; samples with fewer candidates use those available. Pass@1 equals the single-pass $L_{\mathrm{sym}}$ accuracy in Table~\ref{tab:success_chamfer}, while $k>1$ assumes an oracle selector.}
\label{tab:passk}
\begin{tabular}{l rrrrrr}
\toprule
$k$ & plane & car & chair & table & lamp & phone\\
\midrule
1 & 92.6 & 98.3 & 93.8 & 84.2 & 45.6 & 82.4\\
2 & 93.2 & 98.5 & 93.8 & 86.8 & 51.5 & 85.9\\
3 & 93.2 & 98.5 & 93.8 & 87.5 & 55.3 & 87.8\\
4 & 93.2 & 98.5 & 93.8 & 87.6 & 57.4 & 89.4\\
\bottomrule
\end{tabular}
\end{table}

\begin{table}[h]
\centering
\small
\caption{\textbf{Single-pass failures and best-of-$N$ recovery.} All values are percentages. Failures are incorrect top-1 predictions; recoverable is the fraction of failures with a correct lower candidate (Table~\ref{tab:passk}). Among recoverable failures, flips have their first correct candidate at least $150^\circ$ from the top-1 prediction, and recovered are corrected by the verifier. Broken is the fraction of top-1 successes turned into failures. Called is the fraction of inputs with at least two candidates; symmetric is the fraction of shapes with non-identity labels (Table~\ref{tab:sym_group_dist}).}
\label{tab:flip_failures}
\begin{tabular}{l rrrrrrr}
\toprule
& failures & recoverable & flips & recovered & broken & called & symmetric\\
\midrule
plane & 7.4 & 9.2 & 100 & 82 & 0.0 & 4.8 & 6.1\\
car & 1.7 & 7.8 & 100 & 100 & 0.0 & 0.5 & 0.6\\
chair & 6.2 & 0.0 & -- & -- & 0.0 & 0.2 & 0.3\\
table & 15.8 & 21.6 & 58 & 55 & 1.2 & 68.8 & 43.1\\
lamp & 54.4 & 21.7 & 33 & 57 & 3.9 & 81.7 & 39.7\\
phone & 17.6 & 40.0 & 100 & 73 & 1.2 & 100.0 & 64.1\\
\bottomrule
\end{tabular}
\end{table}

\subsection{Settings for using the full density at test time}
\label{appendix:coeff_avg_exp}
\label{appendix:verifier}

We detail the extraction, verification, and averaging procedures used in Sec.~\ref{sec:exp:averaging}.

\paragraph{Best-of-$N$: candidates.}
Algorithm~\ref{alg:passk} extracts candidate orientations from the predicted density.
On the $6{,}912$-point Hopf grid, a local maximum must score at least as high as all grid points within $20^\circ$.
We greedily retain up to four maxima in descending score order, requiring at least $60^\circ$ separation and a score of at least $0.7$ times the highest.
Each retained candidate receives three Newton--Raphson steps.
When only one candidate remains, we return it without verification.

\paragraph{Best-of-$N$: verifier.}
Each candidate $R_k$ aligns the $2{,}000$-point cloud, which we center and scale to unit radius.
The DGCNN~\citep{wang2019dynamic} backbone from the flipper of \citet{scarvelis2025symmetry} scores this canonicalized cloud.
We add $\alpha \log (f_k / f_1)$, where $f_k$ is the density at $R_k$ and $\alpha$ is learned, then select the candidate with the highest combined score.

\paragraph{Best-of-$N$: training.}
The verifier of each category is trained on \methodname{}'s candidates for
the training shapes, built like test inputs, and on synthetic candidates:
the shape in its canonical pose and three rotated versions, using rotations
about the up axis or half-turns about horizontal axes, sampled more often
from transform types the verifier gets wrong. The target is uniform over the candidates within
$\epsilon_{\theta}(\mathbf{P})$ of the canonical shape, and the loss is its
cross-entropy with the softmax of the scores, plus a term preferring the
candidate within $20^\circ$ of the canonical pose.
Half of the real training samples contain both correct and incorrect candidates, and thus verifier selection can change the outcome.
Because such samples are scarce, we set the training duration by how often each is sampled. These settings were chosen on a
validation split of $10\%$ of the training shapes, and the final verifiers
are trained on all training shapes.
The category-specific training settings appear in Table~\ref{tab:verifier_settings}.

\begin{table}[h]
\centering
\small
\caption{\textbf{Training settings for the best-of-$N$ verifier.} Each category has its own verifier, trained to select among the orientation candidates produced by \methodname{}.}
\label{tab:verifier_settings}
\begin{tabular}{@{}l >{\raggedright\arraybackslash}p{0.74\linewidth}@{}}
\toprule
Backbone & EdgeConv with $k{=}20$ and widths $64, 64, 128, 256$; a $1{\times}1$ convolution to $1{,}024$; max and
mean pooling; an MLP $2048 \to 512 \to 256 \to 1$; $1.8$M parameters\\
\addlinespace[2pt]
Real samples & a $2{,}000$-point pool drawn from the $16{,}384$-point cloud, a random rotation, and \methodname{}'s
candidates from its first $1{,}024$ points ($M{=}1$) or from $M{=}8$ averaged inputs; four draws per shape (eight for
cellphone); at each step the $2{,}000$ points are redrawn and a rotation of at most $3^\circ$ is applied to all
candidates of a sample\\
\addlinespace[2pt]
Synthetic samples & the canonical pose and three transforms of it, rotations by $360^\circ k/n$ about the up axis and
$180^\circ$ flips about horizontal axes ($n = 2, \dots, 6$), each perturbed by at most $3^\circ$\\
\addlinespace[2pt]
Batch & $32$ samples; $M{=}1$, $M{=}8$ and synthetic samples in the ratio $40{:}40{:}20$; each $M{=}1$ or $M{=}8$
sample has, with probability $0.5$ each, both correct and wrong candidates or only correct ones\\
\addlinespace[2pt]
Loss & over samples with at least two candidates and at least one with $r_k = d_{\mathrm{CD}}/\epsilon_{\theta}(\mathbf{P})
\le 1$; weight $0.2$ on the term preferring the candidate within $20^\circ$ of the canonical pose\\
\addlinespace[2pt]
Shape augmentation & none for airplane, car, and chair; cellphone: per-axis scaling in $[0.9, 1.1]$; lamp: one scale
for $x, y$ and one for $z$ in $[0.8, 1.25]$, tapering ($|t| \le 0.2$), and a smooth local deformation; table: scaling
of $z$ in $[0.8, 1.25]$ and tapering; $\epsilon_{\theta}$ is rescaled with the shape\\
\addlinespace[2pt]
Optimization & AdamW (learning rate $10^{-3}$, weight decay $10^{-4}$), cosine schedule with 5\% warm-up, final
checkpoint; the length draws each sample with both correct and wrong candidates about $22$ times, with at least
$4{,}000$ steps and epochs of at least $100$ steps, rounded up to a multiple of $5$ epochs: $40$ for airplane, car,
and chair, $15$ for table, $55$ for lamp, $20$ for cellphone\\
\bottomrule
\end{tabular}
\end{table}

\paragraph{Coefficient averaging.}
We average predicted coefficients from $M$ input subsamples before a single peak search.
By linearity, this averages the corresponding densities (Appendix~\ref{appendix:averaging}). We construct the inputs from a shared pool of $2{,}000$ points from the same object as follows.

Input $1$ is
the model's own input; inputs $2$ and $3$ are other random $1{,}024$-point
subsets of these points; from input $4$ on, to vary the inputs beyond such
subsets, a growing fraction of the subset ($0.1$, $0.2$, \ldots, at most
$1$) is moved toward one of its $8$ nearest neighbors among the
$2{,}000$ points, by a random fraction of at most $0.5$ of their distance.
The neighbor is restricted to the same side of the surface, which the
normals decide; the normals are used for nothing else.
Table~\ref{tab:coeff_avg} reports $M = 1, 2, 4, 8$: the six-category mean
accuracy rises from $82.8$ to $83.5$, $84.0$, and $84.3$, while the geometric mean of Chamfer distance across the six categories falls from $3.76$ to $3.33$.

\begin{table}[h]
\vspace{1em}
\centering
\caption{\textbf{Effect of the number of inputs on coefficient averaging.} We average predicted coefficients across $M$ inputs per object using the models and evaluation protocol of Table~\ref{tab:success_chamfer}. Inputs are constructed from the same $2{,}000$-point cloud (Sec.~\ref{sec:exp:averaging}). The mean column uses the geometric mean for Chamfer distance and the arithmetic mean for accuracy.}
\vspace{0.5em}
\label{tab:coeff_avg}
\small
\resizebox{\linewidth}{!}{%
\begin{tabular}{@{} l *{7}{r} @{\hskip 12pt} *{7}{r} @{}}
\toprule
\multirow{2}{*}[-0.5ex]{$M$}
& \multicolumn{7}{c}{Mean Chamfer distance ($\times 10^{-3}$) $\downarrow$}
& \multicolumn{7}{c}{$\mathrm{Acc}_{\mathrm{sym}}@\epsilon$ (\%) $\uparrow$} \\
\cmidrule(lr){2-8} \cmidrule{9-15}
& plane & car & chair & table & lamp & phone & mean
& plane & car & chair & table & lamp & phone & mean \\
\midrule
1 & 1.54 & 1.20 & 2.14 & 5.09 & 28.23 & 4.99 & 3.76 & 92.6 & 98.3 & 93.8 & 84.2 & 45.6 & 82.4 & 82.8 \\
2 & 1.43 & 1.12 & 1.88 & 4.89 & 27.71 & 4.82 & 3.53 & 93.6 & 98.8 & 94.6 & 84.7 & 46.5 & 83.0 & 83.5 \\
4 & 1.30 & 1.08 & 1.76 & 4.76 & 27.62 & 4.76 & 3.40 & 94.0 & 98.9 & 95.1 & 85.0 & 47.7 & 83.6 & 84.0 \\
8 & 1.23 & 1.07 & 1.71 & 4.74 & 27.16 & 4.69 & 3.33 & 94.5 & 99.0 & 95.2 & 85.2 & 48.4 & 83.5 & 84.3 \\
\bottomrule
\end{tabular}%
}
\end{table}

\FloatBarrier
\section{Symmetry labeling}
\subsection{Symmetry group labeling algorithm}
\label{appendix:sym_label}

Algorithm~\ref{alg:sym_label} combines axis search, dihedral checks, and group selection into the labeling procedure described in Sec.~\ref{sec:method:sym_label}.
Appendix~\ref{appendix:model_training} lists its hyperparameters and implementation settings.

\begin{algorithm}[h]
\caption{Automatic symmetry group labeling through axis search and geometric verification}
\label{alg:sym_label}
\begin{algorithmic}[1]
\State \textbf{Input:} $\mathbf{P}$, orders $\mathcal{N}$, params $(k,m,L,K,M,\{\Theta_t\},\tau,\beta,r,\epsilon_D)$
\State \textbf{Output:} $G^*$
\State Center $\mathbf{P}$; build KD-tree $\mathcal{T}$
\For{$n \in \mathcal{N}$}
    \State $\mathcal{B}_0 \leftarrow$ top-$k$ diverse axes from $M$ Fibonacci samples
    \For{$t = 1, \ldots, K$}
        \State Retain top-$m$ elites from $\mathcal{B}_{t-1}$
        \State Sample $L$ axes within radius $\Theta_t$ per member
        \State $\mathcal{B}_t \leftarrow$ elites $\cup$ top-$(k{-}m)$ new candidates
    \EndFor
    \State $\hat{a}_n \leftarrow \operatorname*{argmax}_{a \in \mathcal{B}_K} S(a, n)$
\EndFor
\For{$n \in \mathcal{N}$} \Comment{Dihedral post-check}
    \State Evaluate $180^\circ$ flip scores on $n$ perpendicular $C_2$ axes
    \State Mark $D_n$ plausible if flip score $\geq S(\hat{a}_n, n) \cdot r - \epsilon_D$
\EndFor
\State $e_n \leftarrow -S(\hat{a}_n, n)$; $\mathcal{N}' \leftarrow \{n \in \mathcal{N} : n \geq 3,\ e_n \leq r \min_m e_m + \epsilon_D\}$, or $\mathcal{N}$ if empty
\State $\mathcal{G}' \leftarrow \{C_n \text{ and plausible } D_n : n \in \mathcal{N}'\}$
\If{$\max_{G \in \mathcal{G}'} S(G) < \tau$}
    \State \Return $G^* = \{e\}$
\EndIf
\State \Return $G^* = \operatorname*{argmax}_{G \in \mathcal{G}'}\bigl[S(G) + \beta\log |G|\bigr]$
\end{algorithmic}
\end{algorithm}

\FloatBarrier
\subsection{Symmetry group labeling validation}
\label{appendix:sym_validation}

We audit the automatic labels on 200 randomly sampled ShapeNet point clouds per class.
The first step checks the global threshold; the second tests the geometric consistency of the assigned groups.

\paragraph{Step 1: Threshold calibration.}
We compare the global threshold $\tau = -0.075$ with an object-specific reference $\tau_{\theta}(\mathbf{P})$.
Like $\epsilon_{\theta}(\mathbf{P})$ in Eq.~\eqref{eq:eps_object}, this reference measures the expected effect of a $\theta$ misalignment.
We estimate its normalized one-sided Chamfer score over $50$ axes,
\begin{equation}
    \tau_{\theta}(\mathbf{P}) = \mathbb{E}_{\mathbf{u} \sim \mathcal{U}(S^2)}
    \left[ -d^{\mathrm{norm}}_{\mathbf{P}}\bigl(\mathbf{P}R(\mathbf{u},\theta)\bigr) \right],
\end{equation}
where $d^{\mathrm{norm}}_{\mathbf{P}}$ is the normalized unsquared distance of Appendix~\ref{appendix:model_training}.

For each class and $\theta\in\{10^\circ,20^\circ\}$, Table~\ref{tab:sym_threshold} reports the mean and standard deviation of $\tau_{\theta}(\mathbf{P})$ and the fraction of objects for which the global threshold is stricter (less negative).

At $\theta = 20^\circ$, the global threshold
$\tau = -0.075$ is stricter than the per-object reference for all
objects in all classes. At $\theta = 10^\circ$, it remains stricter for
$96$--$100\%$ of samples in twelve classes, but only $61.5\%$ on lamp,
whose reference scores lie near $\tau$ ($-0.078 \pm 0.010$).
Thus, it is generally, but not uniformly, conservative
relative to these references and may reject genuine symmetries.

\begin{table}[h]
\centering
\small
\caption{\textbf{Global versus object-specific labeling thresholds.} We compare $\tau=-0.075$ with $\tau_{\theta}(\mathbf{P})$ using scores $-d^{\mathrm{norm}}_{\mathbf{P}}(\cdot)$ (Appendix~\ref{appendix:model_training}). The \emph{\%stricter} column counts objects with $\tau>\tau_{\theta}(\mathbf{P})$. Because the existence test accepts a non-trivial symmetry only when the best candidate score exceeds the threshold, a less negative threshold is more conservative.}
\label{tab:sym_threshold}
\setlength{\tabcolsep}{11pt}
\renewcommand{\arraystretch}{1.0}
\begin{tabular}{llccccc}
\toprule
Class & $\theta$ & $N$ & Mean $\tau_{\theta}(\mathbf{P})$ & Std $\tau_{\theta}(\mathbf{P})$ & \%stricter & \%looser \\
\midrule
\multirow{2}{*}{Airplane}
 & $10^\circ$ & 200 & $-0.091$ & $0.003$ & $100.0\%$ & $0.0\%$ \\
 & $20^\circ$ & 200 & $-0.163$ & $0.006$ & $100.0\%$ & $0.0\%$ \\
\midrule
\multirow{2}{*}{Bench}
 & $10^\circ$ & 200 & $-0.085$ & $0.006$ & $\mathbf{96.0\%}$ & $4.0\%$ \\
 & $20^\circ$ & 200 & $-0.147$ & $0.009$ & $100.0\%$ & $0.0\%$ \\
\midrule
\multirow{2}{*}{Cabinet}
 & $10^\circ$ & 200 & $-0.091$ & $0.003$ & $100.0\%$ & $0.0\%$ \\
 & $20^\circ$ & 200 & $-0.138$ & $0.006$ & $100.0\%$ & $0.0\%$ \\
\midrule
\multirow{2}{*}{Car}
 & $10^\circ$ & 200 & $-0.089$ & $0.002$ & $100.0\%$ & $0.0\%$ \\
 & $20^\circ$ & 200 & $-0.135$ & $0.004$ & $100.0\%$ & $0.0\%$ \\
\midrule
\multirow{2}{*}{Chair}
 & $10^\circ$ & 200 & $-0.092$ & $0.003$ & $100.0\%$ & $0.0\%$ \\
 & $20^\circ$ & 200 & $-0.152$ & $0.011$ & $100.0\%$ & $0.0\%$ \\
\midrule
\multirow{2}{*}{Monitor}
 & $10^\circ$ & 200 & $-0.091$ & $0.003$ & $100.0\%$ & $0.0\%$ \\
 & $20^\circ$ & 200 & $-0.150$ & $0.010$ & $100.0\%$ & $0.0\%$ \\
\midrule
\multirow{2}{*}{Lamp}
 & $10^\circ$ & 200 & $-0.078$ & $0.010$ & $\mathbf{61.5\%}$ & $38.5\%$ \\
 & $20^\circ$ & 200 & $-0.136$ & $0.019$ & $100.0\%$ & $0.0\%$ \\
\midrule
\multirow{2}{*}{Speaker}
 & $10^\circ$ & 200 & $-0.090$ & $0.004$ & $\mathbf{99.0\%}$ & $1.0\%$ \\
 & $20^\circ$ & 200 & $-0.134$ & $0.008$ & $100.0\%$ & $0.0\%$ \\
\midrule
\multirow{2}{*}{Firearm}
 & $10^\circ$ & 200 & $-0.083$ & $0.004$ & $\mathbf{99.0\%}$ & $1.0\%$ \\
 & $20^\circ$ & 200 & $-0.161$ & $0.010$ & $100.0\%$ & $0.0\%$ \\
\midrule
\multirow{2}{*}{Couch}
 & $10^\circ$ & 200 & $-0.089$ & $0.004$ & $100.0\%$ & $0.0\%$ \\
 & $20^\circ$ & 200 & $-0.136$ & $0.005$ & $100.0\%$ & $0.0\%$ \\
\midrule
\multirow{2}{*}{Table}
 & $10^\circ$ & 200 & $-0.090$ & $0.005$ & $\mathbf{98.5\%}$ & $1.5\%$ \\
 & $20^\circ$ & 200 & $-0.149$ & $0.013$ & $100.0\%$ & $0.0\%$ \\
\midrule
\multirow{2}{*}{Cellphone}
 & $10^\circ$ & 200 & $-0.089$ & $0.003$ & $100.0\%$ & $0.0\%$ \\
 & $20^\circ$ & 200 & $-0.147$ & $0.007$ & $100.0\%$ & $0.0\%$ \\
\midrule
\multirow{2}{*}{Watercraft}
 & $10^\circ$ & 200 & $-0.087$ & $0.004$ & $100.0\%$ & $0.0\%$ \\
 & $20^\circ$ & 200 & $-0.145$ & $0.008$ & $100.0\%$ & $0.0\%$ \\
\bottomrule
\end{tabular}
\end{table}

\paragraph{Step 2: Geometric consistency of assigned groups.}
For all samples labeled with a non-trivial symmetry group
($G^* \neq \{e\}$), we verify that the mean orbit Chamfer score exceeds
the reference score obtained by rotating the same object by $10^\circ$ about uniformly sampled axes,
\begin{equation}
    \frac{1}{|G^*|} \sum_{g \in G^*} d^{\mathrm{norm}}_{\mathbf{P}}(\mathbf{P}g)
    \;<\; |\tau_{10^\circ}(\mathbf{P})|.
\end{equation}
All 593 samples labeled symmetric across the 13 audited classes pass
this check (Table~\ref{tab:sym_fp_check}). The mean orbit score
($-0.040$) is about half the mean $\tau_{10^\circ}(\mathbf{P})$ ($-0.084$) in
magnitude. Without human labels, the audit establishes consistency with an independent geometric threshold only.

\begin{table}[!htbp]
\centering
\caption{\textbf{Geometric consistency of assigned symmetry groups.} For each class, we report the number of symmetric samples, the fraction with orbit score above $\tau_{10^\circ}(\mathbf{P})$, and the mean orbit score and reference threshold. This checks geometric consistency without human symmetry annotations.}
\label{tab:sym_fp_check}
\small
\setlength{\tabcolsep}{8pt}
\renewcommand{\arraystretch}{1.0}
\begin{tabular}{lcccccc}
\toprule
Class & \#total & \#sym & \%sym & \%pass & Mean orbit & Mean $\tau_{10^\circ}(\mathbf{P})$ \\
\midrule
Airplane   & 200 &  14 &  $7.0\%$ & $100.0\%$ & $-0.037$ & $-0.088$ \\
Bench      & 200 &  69 & $34.5\%$ & $100.0\%$ & $-0.031$ & $-0.082$ \\
Cabinet    & 200 &  10 &  $5.0\%$ & $100.0\%$ & $-0.040$ & $-0.088$ \\
Car        & 200 &   2 &  $1.0\%$ & $100.0\%$ & $-0.051$ & $-0.084$ \\
Chair      & 200 &   0 &  $0.0\%$ & N/A       & N/A       & N/A      \\
Monitor    & 200 &  37 & $18.5\%$ & $100.0\%$ & $-0.042$ & $-0.091$ \\
Lamp       & 200 &  89 & $44.5\%$ & $100.0\%$ & $-0.040$ & $-0.074$ \\
Speaker    & 200 &  21 & $10.5\%$ & $100.0\%$ & $-0.045$ & $-0.084$ \\
Firearm    & 200 &  77 & $38.5\%$ & $100.0\%$ & $-0.040$ & $-0.083$ \\
Couch      & 200 &   0 &  $0.0\%$ & N/A       & N/A       & N/A      \\
Table      & 200 &  98 & $49.0\%$ & $100.0\%$ & $-0.036$ & $-0.089$ \\
Cellphone  & 200 & 133 & $66.5\%$ & $100.0\%$ & $-0.046$ & $-0.088$ \\
Watercraft & 200 &  43 & $21.5\%$ & $100.0\%$ & $-0.049$ & $-0.084$ \\
\midrule
Total      & 2600 & 593 & $22.8\%$ & $100.0\%$ & $-0.040$ & $-0.084$ \\
\bottomrule
\end{tabular}
\end{table}

\FloatBarrier
\subsection{Symmetry labeling statistics}
\label{appendix:sym_stats}

Table~\ref{tab:sym_group_dist} reports the per-class, per-group
breakdown of inferred labels over all shapes of the 13 categories
($n = 39{,}739$; train and test splits).
Symmetry is strongly category-dependent: cellphone (64.1\% non-trivial),
table (43.1\%), lamp (39.7\%), and firearm (35.5\%) are the most
symmetric, while car, chair, and couch are nearly asymmetric.
Among symmetric shapes, $C_2$ dominates in airplane and bench
(an approximate half-turn); cellphone $D_2$ labels come from handsets
symmetric front-back and left-right; and the high-order labels ($C_6$
in lamp and firearm, $D_6$ in watercraft) set $L_{\mathrm{sym}} = 6$
for these three categories (Eq.~\eqref{eq:lsym}).
The table category mixes $C_2$ (rectangular tops), $C_4$ (square
tops), and $C_6$; lamp carries $C_6$ on 624 of its 2{,}318 shapes,
consistent with circular shades.
Rare high-order cyclic labels such as $C_6$ in airplane correspond
to near-axisymmetric, rocket-shaped outliers whose continuous
rotational symmetry is well-approximated by a discrete cyclic group.
In the audit of Appendix~\ref{appendix:sym_validation}, 593 of the
2{,}600 sampled shapes (22.8\%; 336 of 1{,}200 over the six benchmark
categories) receive a non-trivial symmetry label, and all pass its
geometric consistency check.

\begin{table}[h]
\centering
\caption{\textbf{Symmetry labels across 13 ShapeNet categories.} The census covers all $39{,}739$ shapes in the training and test splits. Band selection uses training fractions $p_G$ only (Eq.~\eqref{eq:lsym}); these choose the same $L_{\mathrm{sym}}$ bands as the full-census fractions shown here.}
\label{tab:sym_group_dist}
\small
\renewcommand{\arraystretch}{0.95}
\resizebox{\linewidth}{!}{%
\begin{tabular}{@{}lrccccccccccc@{}}
\toprule
Class & $n$ & $\{e\}$ & $C_2$ & $C_3$ & $C_4$ & $C_5$ & $C_6$
& $D_2$ & $D_3$ & $D_4$ & $D_5$ & $D_6$ \\
\midrule
Airplane    & 4045 & 3797 & 240 & 1 & 2 & -- & 2 & 3 & -- & -- & -- & -- \\
Bench       & 1813 & 1204 & 587 & 1 & 3 & -- & 3 & 12 & 1 & 1 & -- & 1 \\
Cabinet     & 1571 & 1501 & 40 & -- & 1 & -- & -- & 24 & -- & 5 & -- & -- \\
Car         & 3514 & 3493 & 18 & -- & -- & -- & -- & 1 & -- & 1 & -- & 1 \\
Chair       & 6778 & 6760 & 14 & 1 & 3 & -- & -- & -- & -- & -- & -- & -- \\
Couch       & 3173 & 3157 & 13 & -- & -- & -- & 1 & 1 & -- & 1 & -- & -- \\
Firearm     & 2373 & 1531 & 410 & -- & 1 & -- & 380 & 30 & -- & -- & -- & 21 \\
Lamp        & 2318 & 1398 & 117 & 40 & 94 & 12 & 624 & 2 & 1 & 9 & 2 & 19 \\
Monitor     & 1093 & 881 & 115 & -- & -- & -- & -- & 95 & -- & 2 & -- & -- \\
Cellphone   & 1089 & 391 & 278 & -- & -- & -- & -- & 417 & -- & 3 & -- & -- \\
Speaker     & 1597 & 1482 & 48 & 1 & 12 & 2 & 24 & 15 & -- & 11 & -- & 2 \\
Table       & 8436 & 4796 & 2774 & 82 & 577 & 10 & 157 & 30 & -- & 6 & -- & 4 \\
Watercraft  & 1939 & 1550 & 184 & -- & -- & -- & 23 & 15 & -- & 7 & -- & 160 \\
\bottomrule
\end{tabular}%
}
\end{table}

\paragraph{Absence of exact polyhedral symmetry.}
Our $C_n/D_n$ labeler (Sec.~\ref{sec:method:sym_label}) may omit polyhedral groups, and we thus test all $7{,}798$ non-trivially symmetric shapes for $T$, $O$, and $I$ (Table~\ref{tab:polyhedral_scan}). For each shape and group, we optimize the frame and divide the full-orbit mean Chamfer distance by a random-rotation baseline to obtain $r$. We compare it with the sampling floor $r_0$, the mean nearest-neighbor spacing divided by the same baseline. Exact symmetry should give $r/r_0\approx1$: synthetic $T$, $O$, and $I$ solids sampled as the benchmark yield $0.94$--$1.16$ at $1{,}024$ points and $0.97$--$1.13$ at $8{,}192$ points.

The benchmark medians are $9.2$, $9.5$, and $9.8$ for $T$, $O$, and $I$; all categories except lamp and table stay above $4$. At $8{,}192$ points, the next $18$ candidates rise from $2.2$--$3.7$ to $4.7$--$9.2$, away from the sampling floor (Table~\ref{tab:polyhedral_candidates}).

Only a wire-frame icosahedral pendant and a spherical shade score at or below $1.5$, rising to $1.7$--$2.1$ at $8{,}192$ points. Their cords restrict symmetry to rotations about them. The labeler assigns $C_5$, the pendant's group type, and $C_6$, the largest finite stand-in for the shade's continuous symmetry, but about axes other than the cords. The scan finds no exact polyhedral symmetry among these shapes, although the band expresses $T$, $O$, and $I$ (Appendix~\ref{appendix:polyhedral_gallery}).

\begin{table}[t]
\centering
\small
\caption{\textbf{Polyhedral-symmetry scan with optimized group frames.} All non-trivially symmetric benchmark shapes are tested. Cells give the lowest $r/r_0$ per category and group, with $n_{\neq e}$ counting the shapes not labeled $\{e\}$ (Table~\ref{tab:sym_group_dist}). Exact symmetry approaches the sampling floor, $r/r_0\approx1$; synthetic solids yield $0.94$--$1.16$.}
\label{tab:polyhedral_scan}
\resizebox{\linewidth}{!}{%
\begin{tabular}{l rrrrrrrrrrrrr r}
\toprule
 & Airpl. & Bench & Cab. & Car & Cell. & Chair & Couch & Fire. & Lamp
 & Mon. & Spk. & Table & Wat. & All\\
\midrule
$n_{\neq e}$ & 248 & 609 & 70 & 21 & 698 & 18 & 16 & 842 & 920 & 212 & 115
 & 3640 & 389 & 7798\\
best $T$ & 5.12 & 4.79 & 4.88 & 6.11 & 5.98 & 4.42 & 5.63 & 8.18
 & 1.31 & 5.70 & 4.61 & 2.22 & 5.85 & 1.31\\
best $O$ & 4.34 & 5.22 & 5.08 & 6.32 & 6.29 & 4.53 & 5.85 & 8.40
 & 1.35 & 5.46 & 5.20 & 2.48 & 6.01 & 1.35\\
best $I$ & 6.15 & 5.36 & 5.20 & 6.39 & 6.46 & 4.76 & 5.93 & 8.62
 & 1.38 & 6.05 & 5.29 & 4.02 & 6.89 & 1.38\\
\bottomrule
\end{tabular}%
}
\end{table}

\begin{table}[t]
\centering
\small
\caption{\textbf{Closest polyhedral candidates from Table~\ref{tab:polyhedral_scan}.} Shapes are ranked by their lowest $r/r_0$ over $T$, $O$, and $I$, then rescanned at $1{,}024$ points (three-subsample mean) and $8{,}192$ points. Genuine symmetry remains near one at both densities, as illustrated by the first row.}
\label{tab:polyhedral_candidates}
\begin{tabular}{r l c r r r}
\toprule
& Shape & Group & Scan & $1{,}024$ pts & $8{,}192$ pts\\
\midrule
-- & synthetic $T$, $O$, $I$ solids & own & -- & 0.94--1.16 & 0.97--1.13\\
1 & lamp, spherical shade & $T$ & 1.31 & 1.14 & 2.11\\
2 & lamp, icosahedral pendant & $T$ & 1.43 & 1.07 & 1.71\\
3--20 & 13 tables, 5 lamps & & 2.22--3.69 & 2.19--4.36 & 4.66--9.20\\
\bottomrule
\end{tabular}
\end{table}

\begin{figure}[!htbp]
    \centering
    \setlength{\tabcolsep}{3pt}
    \begin{tabular}{*{4}{>{\centering\arraybackslash}m{0.23\linewidth}}}
        \footnotesize Input & \footnotesize Target ($C_5$ label) & \footnotesize $I$ orbit, $L_{\max}{=}6$ & \footnotesize Prediction \\
        \includegraphics[width=\linewidth]{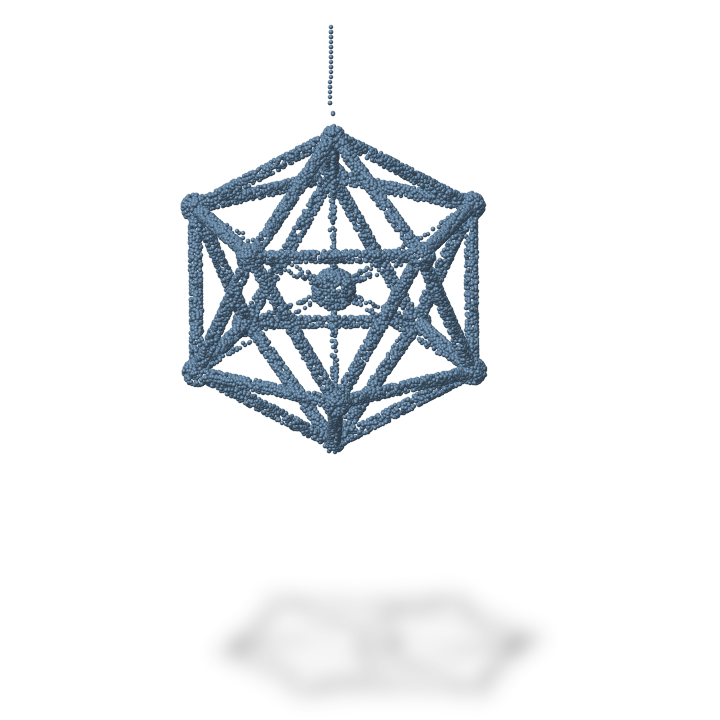} & \includegraphics[width=\linewidth]{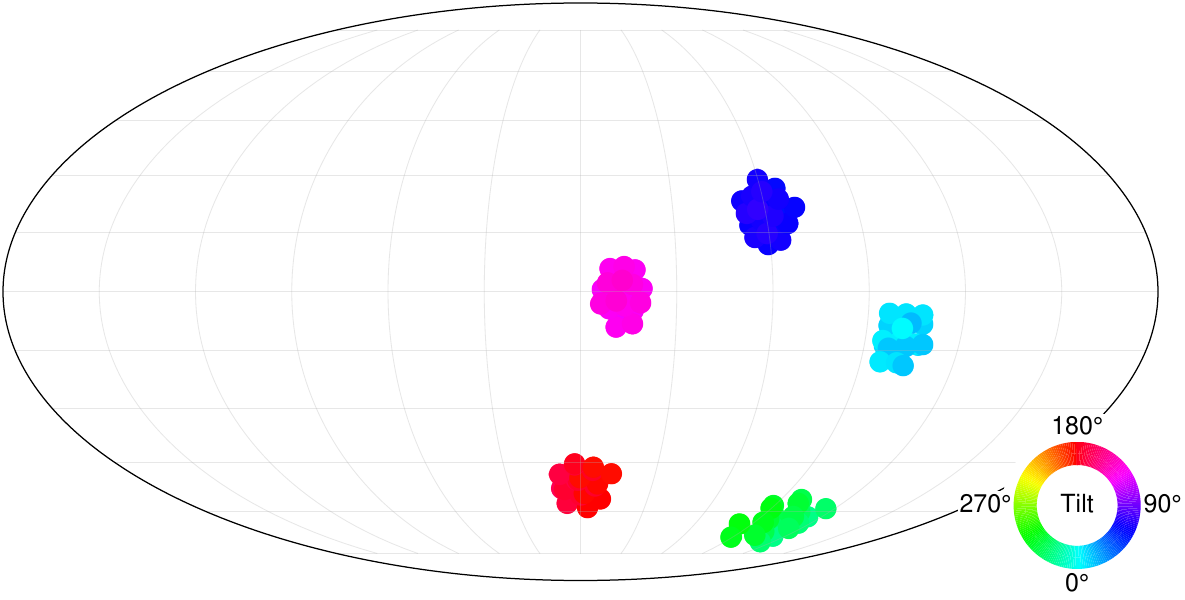} & \includegraphics[width=\linewidth]{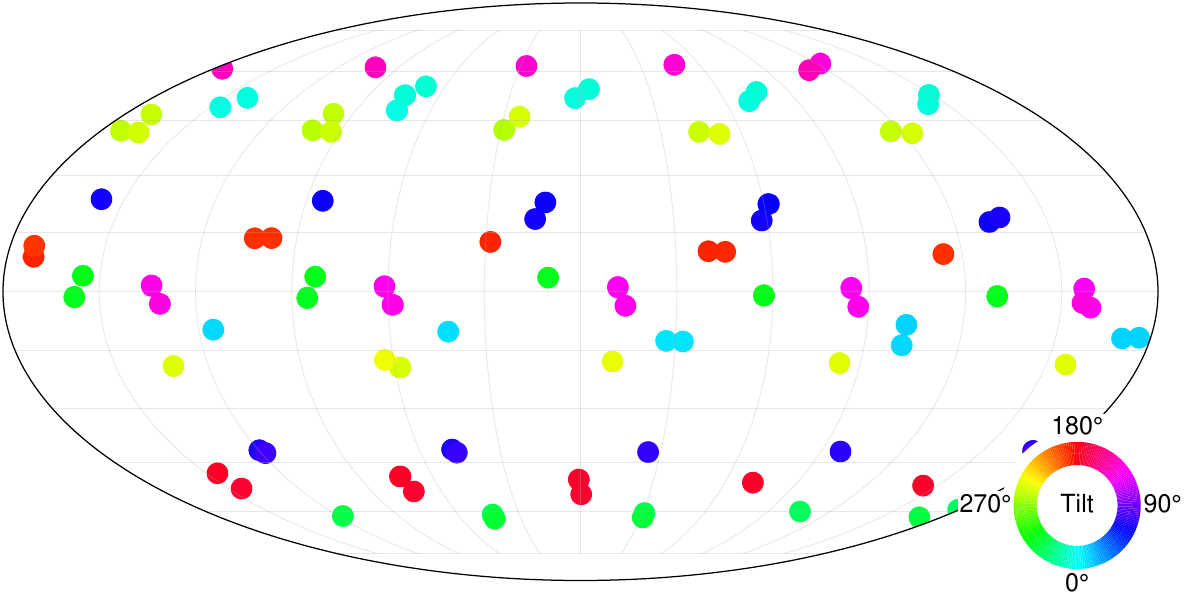} & \includegraphics[width=\linewidth]{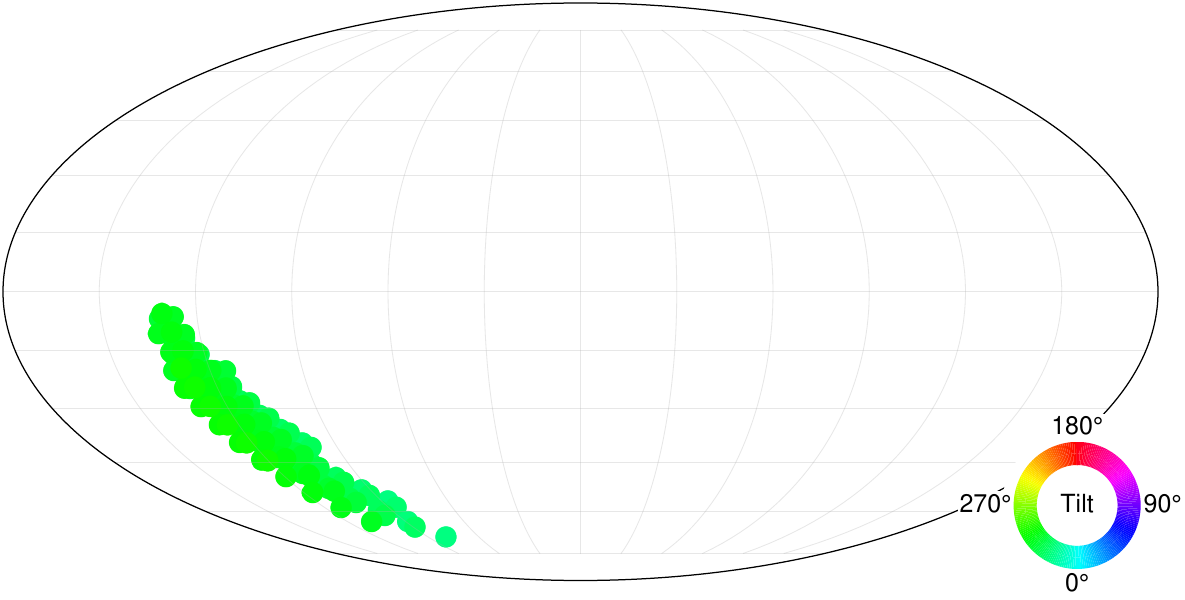} \\
    \end{tabular}
    \caption{\textbf{Failure on a near-icosahedral pendant.} From left: a training lamp, its $C_5$ target, the icosahedral target in the same frame at $L_{\max}=6$, and the lamp model's prediction (Table~\ref{tab:success_chamfer}). All densities are shown in the canonical frame. The predicted ridge matches neither target.}
    \label{fig:lamp983_failure}
\end{figure}

\paragraph{A near-icosahedral pendant.}
\label{appendix:lamp983_failure}
Figure~\ref{fig:lamp983_failure} compares the pendant's predicted density with its $C_5$ target and an icosahedral target. The prediction uses the input scale check of Appendix~\ref{appendix:data_eval}. Under three random input rotations, the aligned predictions differ from the unrotated prediction by at most $1.4\%$ in relative coefficient $\ell_2$ norm ($l\geq1$), but form a ridge matching neither the $C_5$ target (coefficient cosine $0.06$ over $l\geq1$) nor the icosahedral orbit ($0.00$). This is a training shape; successful test lamps reach a median cosine of $0.70$ (interquartile range $0.44$--$0.92$). Its $C_5$ target uses another icosahedral vertex axis rather than the cord, leaving little input cue for that axis.

\FloatBarrier
\section{Further evaluation and visualization}
\subsection{Baseline at matched latency}
\label{appendix:matched_latency}
Table~\ref{tab:tta} compares best-of-$N$ and coefficient averaging against the default 50-vote test-time augmentation of \citet{scarvelis2025symmetry}, which takes about $12\times$ longer.
The baseline's latency grows with the number of votes ($7.1$\,ms for one, $353.2$\,ms for 50), and we thus also evaluate it with four votes, whose latency matches that of best-of-$N$ and coefficient averaging, and with eight (Table~\ref{tab:matched_latency}).
In both settings, the orienter and flipper each use the stated number of votes.
With four votes, the baseline's mean accuracy is $81.0\%$ against $85.5\%$, lower in all categories; its Chamfer distance is higher on four of the six categories, the exceptions being table and lamp, where it is also lower with 50 votes. To assess whether the matched-latency gap stems from the allocation of votes between the orienter and the flipper, we additionally evaluate eight votes for each network. Their per-pass inference costs are similar ($3.6$ and $3.5$\,ms), and thus this setting increases the computation available to both networks rather than favoring either through reallocation. At about twice our latency, the baseline reaches $83.2\%$ mean accuracy, below our $85.5\%$. This result suggests that the gap is not simply due to an unfavorable allocation of the matched-latency budget.
Both settings use the checkpoints, inputs, and protocol of Table~\ref{tab:success_chamfer}.

\begin{table}[h]
\centering
\caption{\textbf{Baseline at matched latency.} \citet{scarvelis2025symmetry} with four and eight votes against best-of-$N$ with coefficient averaging (Table~\ref{tab:tta}). Evaluation and timing follow Appendix~\ref{appendix:data_eval}. Bold: best; underline: second best.}
\label{tab:matched_latency}
\small
\resizebox{\linewidth}{!}{%
\begin{tabular}{@{} l *{6}{r} @{\hskip 6pt} *{6}{r} @{\hskip 6pt} r @{}}
\toprule
\multirow{2}{*}[-0.5ex]{Method}
& \multicolumn{6}{c}{Mean Chamfer distance ($\times 10^{-3}$) $\downarrow$}
& \multicolumn{6}{c}{$\mathrm{Acc}_{\mathrm{sym}}@\epsilon$ (\%) $\uparrow$}
& \multirow{2}{*}[-0.5ex]{\shortstack{Latency\\(ms) $\downarrow$}} \\
\cmidrule(lr){2-7} \cmidrule(lr){8-13}
& plane & car & chair & table & lamp & phone
& plane & car & chair & table & lamp & phone & \\
\midrule
\citet{scarvelis2025symmetry} (4 votes)
& 2.2 & 2.2 & 2.8 & \underline{4.2} & \underline{24.6} & 6.1
& 91.4 & 97.5 & 91.3 & \underline{84.9} & 43.3 & 77.5 & \textbf{28.3} \\
\citet{scarvelis2025symmetry} (8 votes)
& \underline{1.6} & \underline{2.0} & \underline{2.5} & \textbf{3.9} & \textbf{21.5} & \underline{5.4}
& \underline{94.0} & \underline{98.9} & \underline{92.2} & \textbf{86.1} & \underline{47.8} & \underline{80.3} & 56.6 \\
\methodname{} + BoN + CA
& \textbf{1.2} & \textbf{1.1} & \textbf{1.7} & 4.5 & 26.5 & \textbf{4.1}
& \textbf{94.9} & \textbf{99.1} & \textbf{95.2} & \textbf{86.1} & \textbf{51.3} & \textbf{86.6} & \underline{28.5} \\
\bottomrule
\end{tabular}%
}
\end{table}

\subsection{Up-axis metrics}
\label{appendix:up_axis}

\citet{scarvelis2025symmetry} report a strict up-axis accuracy, following \citet{pang2022upright}; we additionally report an \emph{antipodal} variant that also accepts up/down flips. For rotation $k$, the predicted and true up axes form the angle $\theta_k$,
\begin{equation}
\cos\theta_k
= \bigl\langle \hat{R}_k^{\top} e_z,\; R_k^{\top} e_z \bigr\rangle
= \bigl(R_k \hat{R}_k^{\top}\bigr)_{33},
\end{equation}
with $R_k$ the applied rotation, $\hat{R}_k$ the predicted rotation,
and $e_z$ the canonical up axis (the benchmark frame is $z$-up), so
that $R_k^{\top} e_z$ is the up direction of the rotated cloud
$\mathbf{P}R_k$. Using the $K$ test rotations of Eq.~\eqref{eq:sym_acc}, we compute the strict and antipodal accuracies as follows:
\begin{equation}
\mathrm{up}^{\mathrm{strict}}@10
= \frac{1}{K}\sum_{k=1}^{K}
  \mathbf{1}\bigl[\theta_k < 10^{\circ}\bigr],
\qquad
\mathrm{up}^{\mathrm{anti}}@10
= \frac{1}{K}\sum_{k=1}^{K}
  \mathbf{1}\bigl[\min(\theta_k,\, 180^{\circ} - \theta_k)
  < 10^{\circ}\bigr],
\end{equation}
which differ only on predictions within $10^{\circ}$ of the flipped up axis $-R_k^{\top} e_z$.
Unlike $\mathrm{Acc}_{\mathrm{sym}}@\epsilon$, neither accounts for the object's full symmetry group (Table~\ref{tab:up_axis}).

\begin{table}[h]
\centering
\caption{\textbf{Strict and antipodal up-axis accuracy@$10^\circ$.} All rows use the runs, shapes, and frozen rotations of Table~\ref{tab:success_chamfer}. Results with TTA or with best-of-$N$ and coefficient averaging follow Table~\ref{tab:tta}, and latency follows Appendix~\ref{appendix:data_eval}. Bold: best; underline: second best.}
\label{tab:up_axis}
\small
\resizebox{\linewidth}{!}{%
\begin{tabular}{@{} l *{6}{r} @{\hskip 6pt} *{6}{r} @{\hskip 6pt} r @{}}
\toprule
\multirow{2}{*}[-0.5ex]{Method}
& \multicolumn{6}{c}{up@$10^\circ$ strict (\%) $\uparrow$}
& \multicolumn{6}{c}{up@$10^\circ$ antipodal (\%) $\uparrow$}
& \multirow{2}{*}[-0.5ex]{\shortstack{Latency\\(ms) $\downarrow$}} \\
\cmidrule(lr){2-7} \cmidrule(lr){8-13}
& plane & car & chair & table & lamp & phone
& plane & car & chair & table & lamp & phone & \\
\midrule
CHOIR~\citep{kim2023choir}
& 0.0 & 0.0 & 0.0 & 0.2 & 0.4 & 1.3 & 0.0 & 0.0 & 0.1 & 0.2 & 0.4 & 2.4 & \textbf{2.8} \\
CHOIR$^\dagger$~\citep{kim2023choir}
& 56.1 & 95.7 & 89.5 & 75.4 & 30.6 & 1.4 & 56.5 & 95.7 & 89.5 & 75.7 & 33.7 & 3.5 & \textbf{2.8} \\
\citet{scarvelis2025symmetry}
& 85.4 & 90.5 & 91.6 & \underline{95.4} & 61.1 & 53.0 & 87.2 & 90.5 & 91.8 & 96.2 & 67.2 & 71.6 & 7.1 \\
\citet{scarvelis2025symmetry} + TTA
& \textbf{97.1} & \textbf{99.9} & 96.4 & \textbf{98.6} & \textbf{75.4} & \textbf{69.0} & \textbf{98.3} & \textbf{99.9} & 96.6 & \textbf{99.1} & \textbf{82.4} & 88.2 & 353.2 \\
\methodname{}
& 93.6 & 99.4 & \underline{96.7} & 94.3 & 63.5 & 40.9 & 97.3 & 99.4 & \underline{96.9} & 96.0 & 74.3 & \textbf{89.2} & \underline{3.0} \\
\methodname{} + BoN + CA
& \underline{95.0} & \underline{99.5} & \textbf{97.1} & 95.0 & \underline{66.9} & \underline{56.8} & \underline{98.2} & \underline{99.5} & \textbf{97.4} & \underline{96.7} & \underline{77.4} & \underline{88.8} & 28.5 \\
\bottomrule
\end{tabular}%
}
\end{table}

On the antipodal criterion, the six-category mean of \methodname{} is $92.2$, against $84.1$
for \citet{scarvelis2025symmetry} without TTA and $94.1$ with it. On the strict
criterion the baseline with TTA leads by more ($89.4$ vs.\ $81.4$), mostly on
cellphone ($69.0$ vs.\ $40.9$). \methodname{} keeps the
orbit-equivalent modes and reads out the highest, and thus more of its
samples invert the up axis (strict failure, antipodal success):
$48.2\%$ on cellphone against $19.1\%$ for the baseline with TTA,
whose flipper is trained to reproduce the dataset's up direction.
Best-of-$N$ with coefficient averaging chooses among \methodname{}'s peaks and cuts
these to $32.0\%$, raising the strict mean to $85.1$ (cellphone
$56.8$).

Neither criterion accounts for each shape's symmetry, which decides whether an up/down flip is valid.
On $187$ of the $218$ cellphone test shapes, a half-turn about a horizontal axis changes the cloud by less than $\epsilon_{\theta}(\mathbf{P})$, and thus $87\%$ of the inverted cellphone samples of either method are correct poses under $\mathrm{Acc}_{\mathrm{sym}}@\epsilon$.
An upside-down chair is a wrong pose, yet the antipodal variant counts it as a success.
We report both criteria for comparison with the baseline; our main metric respects each shape's geometric symmetry.

\FloatBarrier
\subsection{Zero-shot transfer to ModelNet-40}
\label{appendix:modelnet}

We apply the ShapeNet models from Table~\ref{tab:success_chamfer} to the five shared ModelNet-40~\citep{wu2015shapenets} categories without retraining.
ModelNet-40 aligns mesh up axes but not azimuths, and we thus report up-axis accuracy (Appendix~\ref{appendix:up_axis}) instead of the Chamfer-based metrics; it evaluates two of the three rotational degrees of freedom.

\begin{table}[h]
\centering
\caption{\textbf{Zero-shot transfer to ModelNet-40~\citep{wu2015shapenets}.} ShapeNet models from Table~\ref{tab:success_chamfer} are evaluated without retraining. TTA uses 50 votes per network; best-of-$N$ with coefficient averaging follows Table~\ref{tab:tta}. Each test shape uses 16 fixed rotations, with 100 shapes per category except 20 for lamp. Latency follows Appendix~\ref{appendix:data_eval} on these inputs. Bold: best; underline: second best.}
\label{tab:modelnet_zeroshot}
\small
\resizebox{\linewidth}{!}{%
\begin{tabular}{@{} l *{5}{r} @{\hskip 6pt} *{5}{r} @{\hskip 6pt} r @{}}
\toprule
\multirow{2}{*}[-0.5ex]{Method}
& \multicolumn{5}{c}{up@$10^\circ$ strict (\%) $\uparrow$}
& \multicolumn{5}{c}{up@$10^\circ$ antipodal (\%) $\uparrow$}
& \multirow{2}{*}[-0.5ex]{\shortstack{Latency\\(ms) $\downarrow$}} \\
\cmidrule(lr){2-6} \cmidrule(lr){7-11}
& plane & car & chair & table & lamp
& plane & car & chair & table & lamp & \\
\midrule
CHOIR~\citep{kim2023choir}
& 0.0 & 0.0 & 0.0 & 0.0 & 0.0
& 0.0 & 0.0 & 0.0 & 0.0 & 0.0 & \textbf{2.8} \\
CHOIR$^\dagger$~\citep{kim2023choir}
& 78.0 & 96.0 & 89.0 & 95.0 & 25.0
& 78.0 & 96.0 & 89.0 & 95.0 & 25.0 & \textbf{2.8} \\
\citet{scarvelis2025symmetry}
& \underline{89.4} & 86.3 & 88.3 & 96.2 & \underline{75.6}
& \underline{89.6} & 86.3 & 88.8 & 96.3 & 80.6 & 7.1 \\
\citet{scarvelis2025symmetry} + TTA
& \textbf{98.0} & \textbf{99.9} & \textbf{95.3} & \underline{99.0} & \textbf{84.7}
& \textbf{98.0} & \textbf{99.9} & \textbf{95.3} & \underline{99.0} & \textbf{90.0} & 353.6 \\
\methodname{}
& \textbf{98.0} & 98.0 & 94.0 & \textbf{100.0} & 73.1
& \textbf{98.0} & 98.0 & 94.0 & \textbf{100.0} & 84.1 & \underline{3.1} \\
\methodname{} + BoN + CA
& \textbf{98.0} & \underline{98.5} & \underline{94.1} & \textbf{100.0} & 74.4
& \textbf{98.0} & \underline{98.5} & \underline{94.1} & \textbf{100.0} & \underline{85.0} & 27.1 \\
\bottomrule
\end{tabular}%
}
\end{table}

\methodname{} places the up axis within $10^\circ$ on $94$--$100\%$ of the airplane,
car, chair, and table samples and on $73.1\%$ of lamp, also its weakest
category in-distribution (Tables~\ref{tab:modelnet_zeroshot} and~\ref{tab:success_chamfer}). Only on lamp do
\methodname{}'s strict and antipodal accuracies differ ($73.1$ vs.\ $84.1$), and thus about two fifths of its
errors invert a correctly placed axis. On the other four categories, adding best-of-$N$ and coefficient averaging changes \methodname{}'s accuracy by at most $0.5$\,pp.
CHOIR's raw predictions never place the up
axis ($0.0\%$); with its ShapeNet anchor $R_{\mathrm{calib}}$, not refitted
on ModelNet, CHOIR$^\dagger$ reaches $78.0$--$96.0\%$ on airplane, car,
chair, and table and $25.0\%$ on lamp.

We evaluate each method in its learned coordinate convention.
For \citet{scarvelis2025symmetry}, inputs are rotated by $R_x(-90^\circ)$ and the predicted up axis (third column) is negated; this single global convention, not a per-object correction, reduces its median up-error from $175$--$179^\circ$ to $1$--$5^\circ$. The
baseline reaches $75.6$--$96.2\%$ (strict) without TTA and
$84.7$--$99.9\%$ with it; on lamp it leads both without ($75.6$ vs.\ $73.1$) and with additional test-time computation ($84.7$ vs.\ $74.4$).

\clearpage
\FloatBarrier
\subsection{Band-limit gallery}
\label{appendix:band_gallery}

Figures~\ref{fig:band_truncation_1}--\ref{fig:band_truncation_4} show, for each symmetry type in the labeling
vocabulary, one representative shape and its target density truncated
at each band limit $L_{\max} \in \{1,\dots,6\}$; $L_{\max}=1$ is the
setting of the ``w/o higher-degree coefficients'' row of
Table~\ref{tab:ablation}. Below a group's first expressible degree, the discrete orbit becomes indistinguishable from a continuous symmetry fiber.
The density then equals the $SO(2)$ target for $C_n$ or its flip-symmetrized $O(2)$ counterpart for $D_n$ (Proposition~\ref{prop:first_degree}). For consistent comparison across bands, each example is a lamp aligned with its symmetry axis along $+z$.

\newlength{\bandcellwidth}\setlength{\bandcellwidth}{0.26\linewidth}
\newcommand{\bandcell}[1]{\includegraphics[width=\bandcellwidth]{#1}}
\newcommand{\bandpcd}[1]{\includegraphics[width=\bandcellwidth]{#1}}
\newcommand{\bandrowlabel}[1]{\rotatebox[origin=c]{90}{\scriptsize #1}}
\newcommand{\bandwheel}{\raisebox{-0.55\height}[0pt][0pt]{\includegraphics[width=0.095\linewidth]{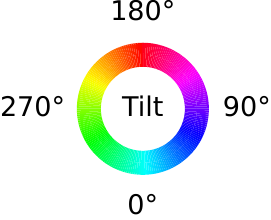}}}
\newcommand{\bandbox}[2]{%
    \fboxsep=0pt\fcolorbox{gray!45}{gray!8}{%
        \parbox[c][0.5\bandcellwidth][c]{\bandcellwidth}{\centering
        \tiny\textcolor{gray}{#1 #2}}}}
\newcommand{\bandpcdbox}[1]{%
    \fboxsep=0pt\fcolorbox{gray!45}{gray!3}{%
        \parbox[c][0.7\bandcellwidth][c]{\bandcellwidth}{\centering
        \tiny\textcolor{gray}{point cloud #1}}}}

\begin{figure}[!htbp]
    \centering
    \setlength{\tabcolsep}{4pt}
    \renewcommand{\arraystretch}{1.45}
    \begin{tabular}{c *{3}{>{\centering\arraybackslash}m{\bandcellwidth}}}
        \bandwheel & \footnotesize $E$ & \footnotesize $C_{2}$ & \footnotesize $C_{3}$ \\
        \bandrowlabel{Input} & \bandpcd{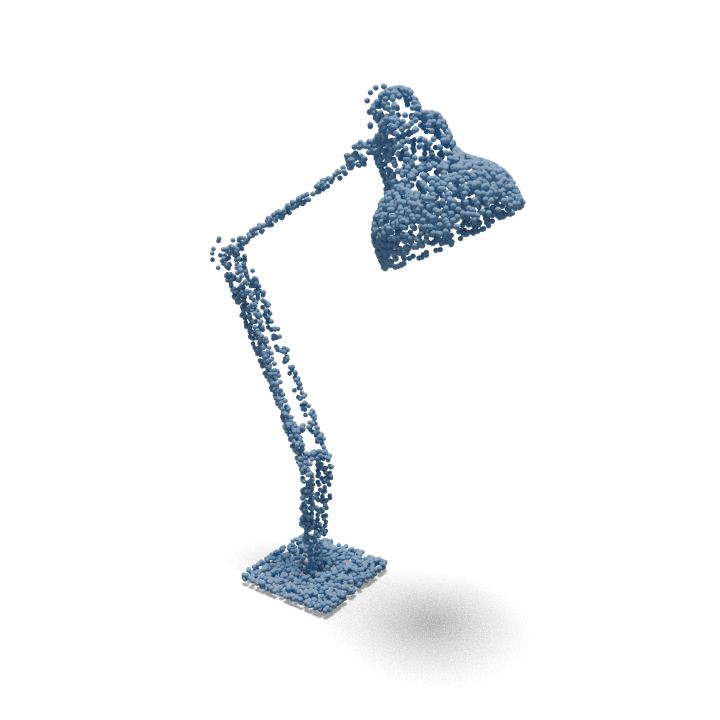} & \bandpcd{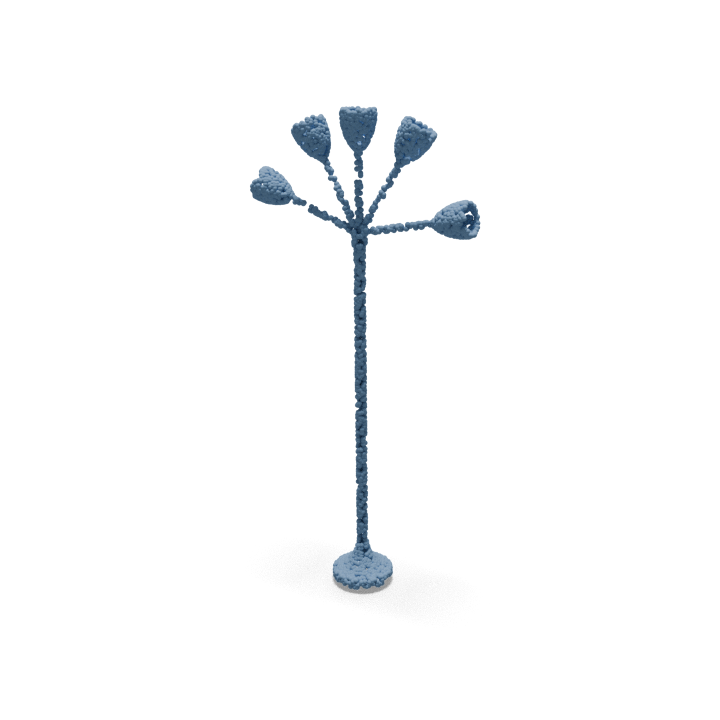} & \bandpcd{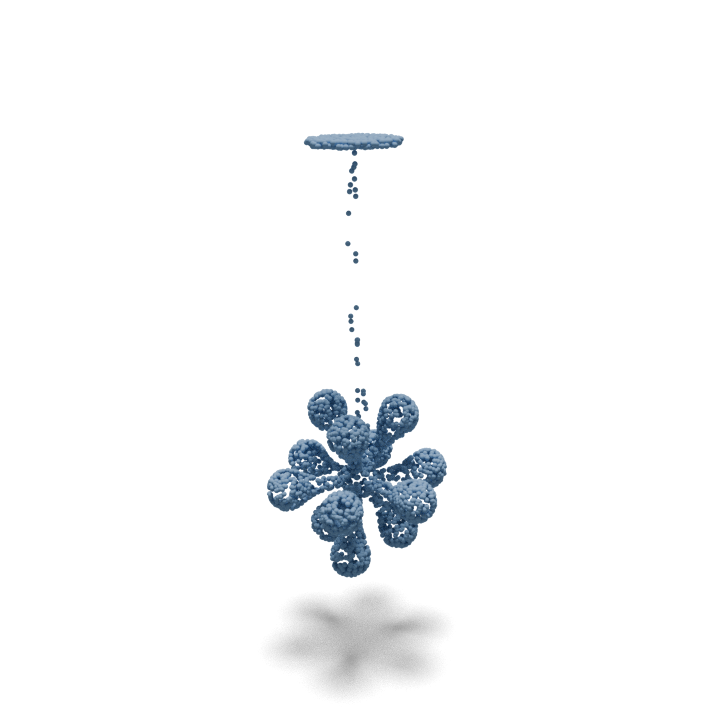} \\
        \bandrowlabel{$L_{\max}=1$} & \bandcell{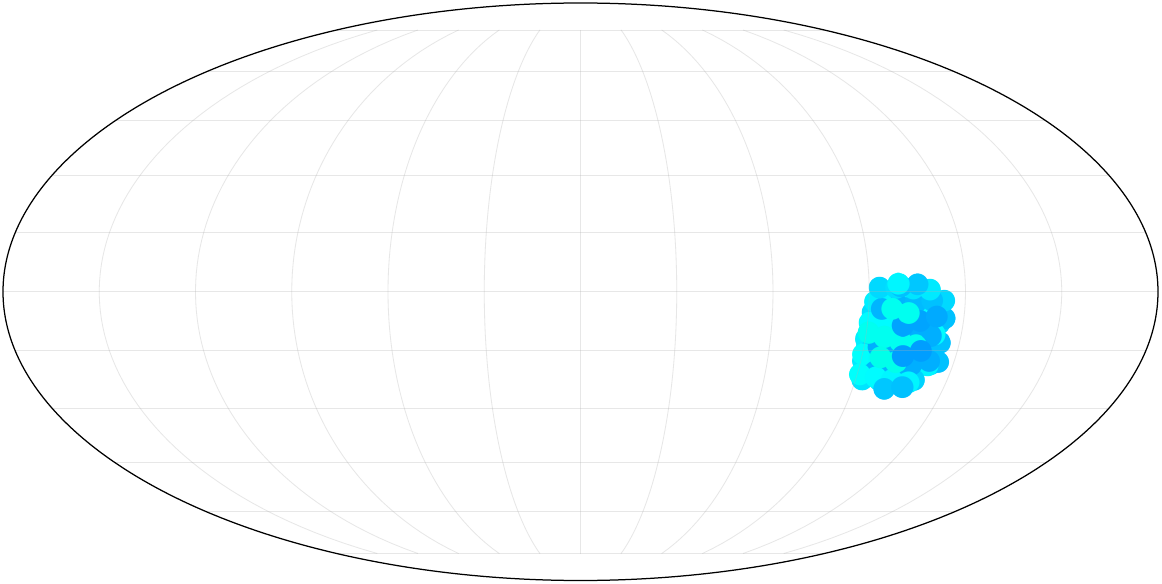} & \bandcell{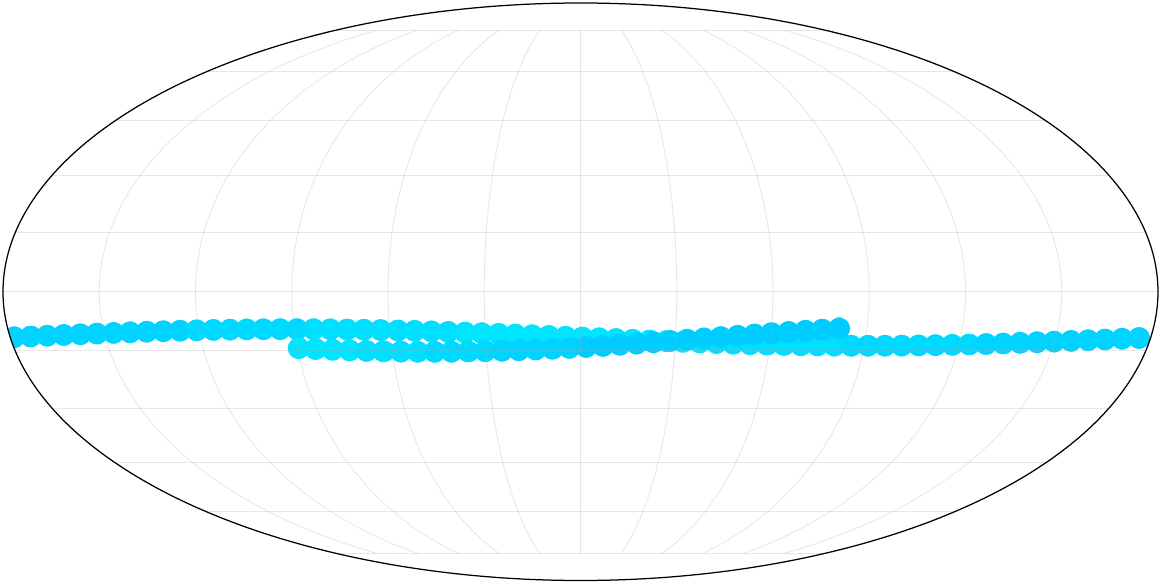} & \bandcell{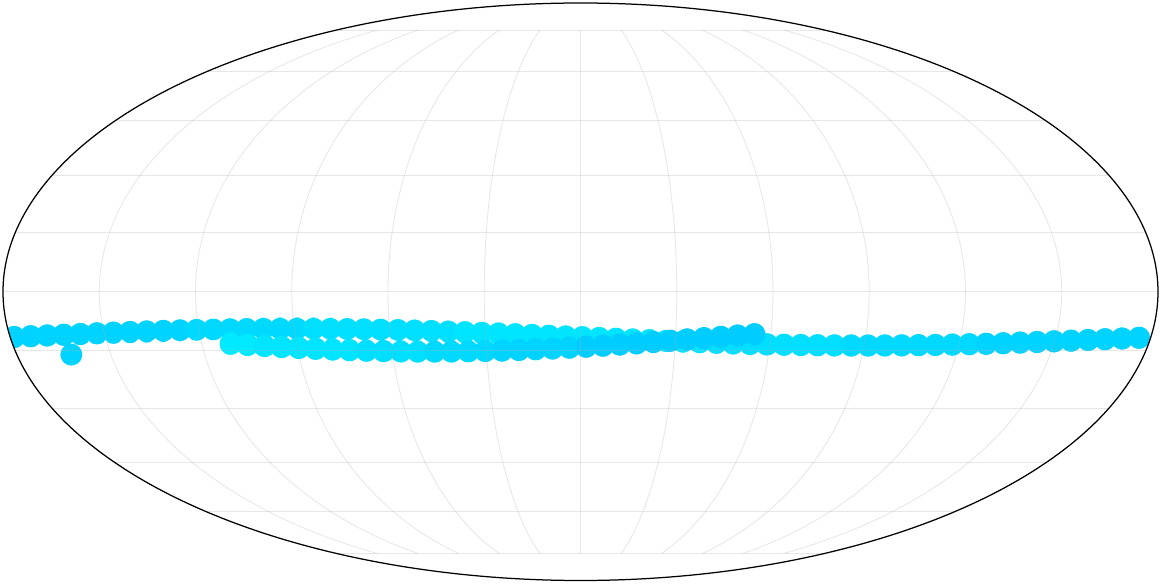} \\
        \bandrowlabel{$L_{\max}=2$} & \bandcell{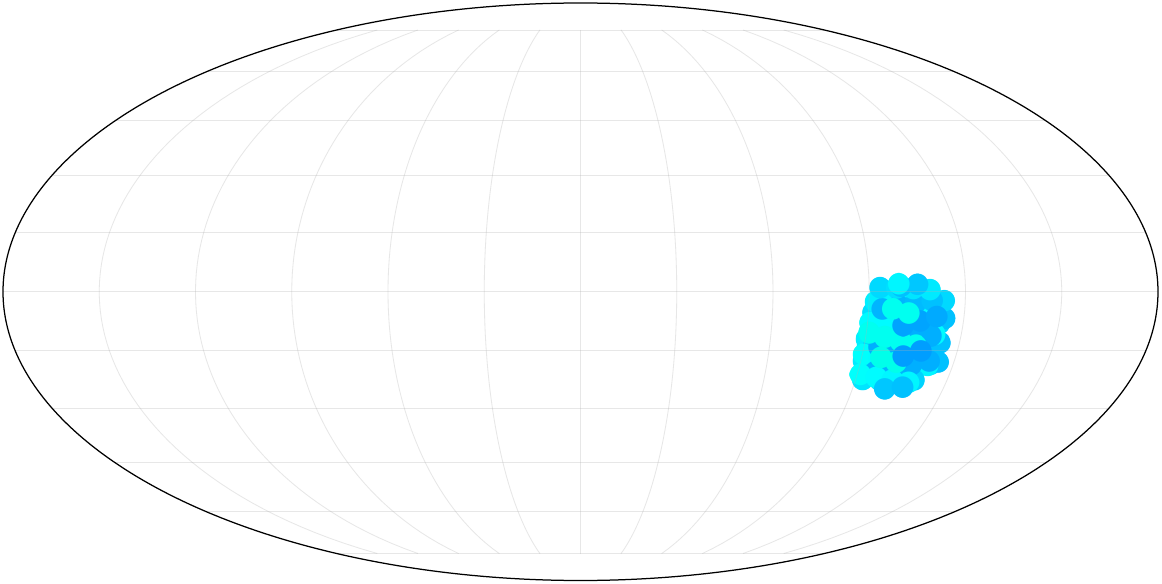} & \bandcell{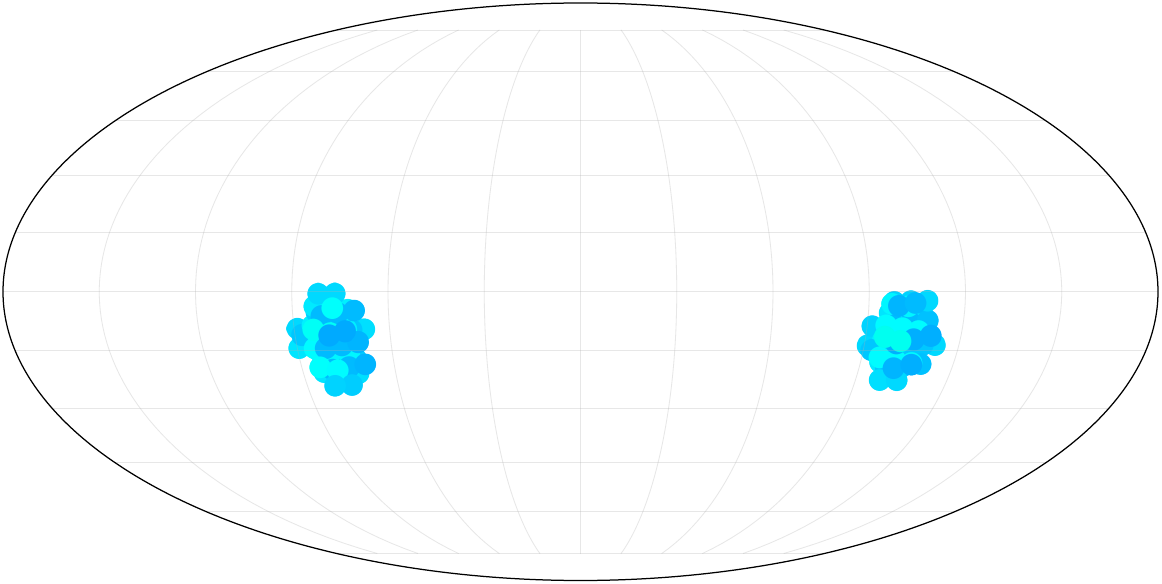} & \bandcell{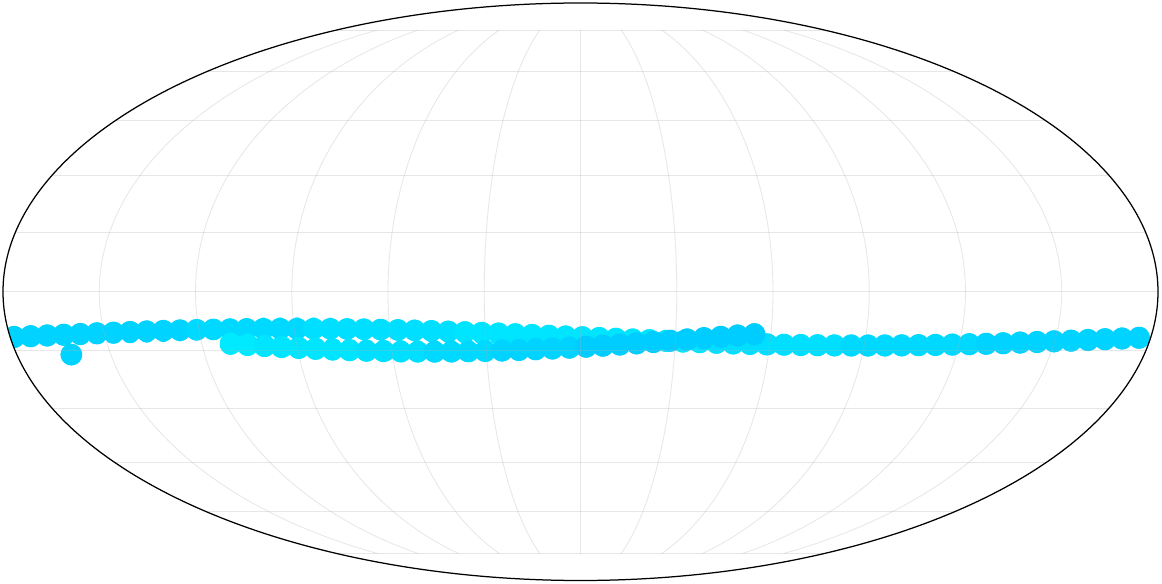} \\
        \bandrowlabel{$L_{\max}=3$} & \bandcell{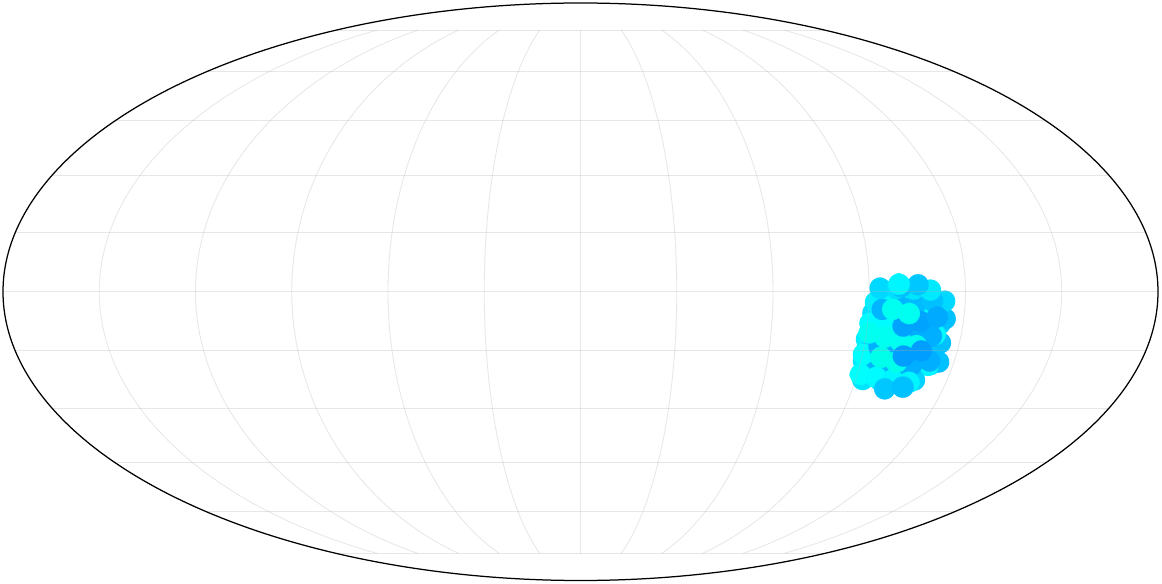} & \bandcell{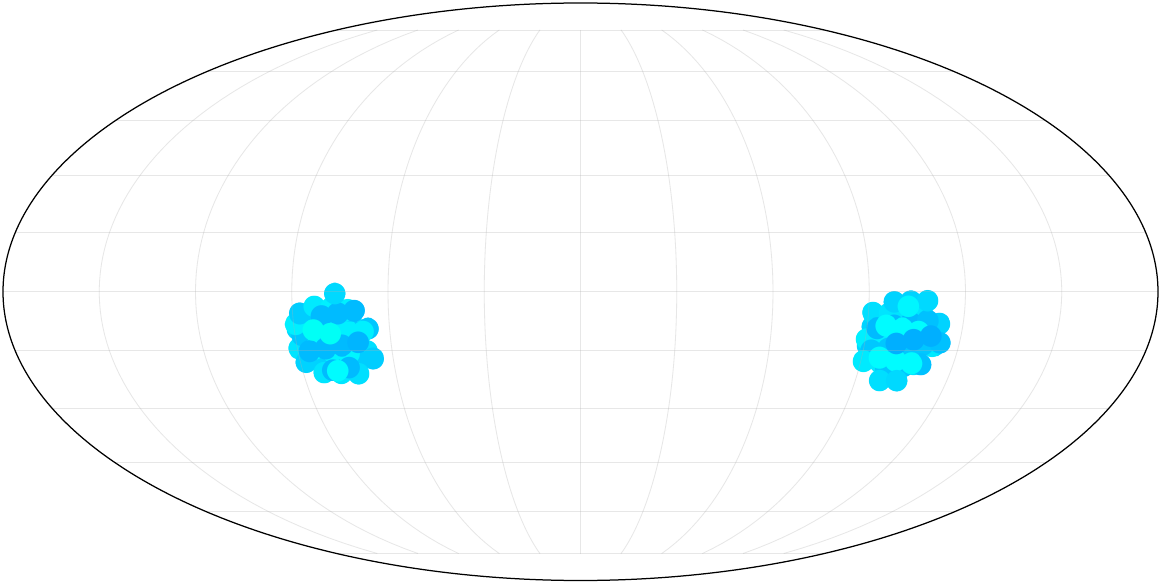} & \bandcell{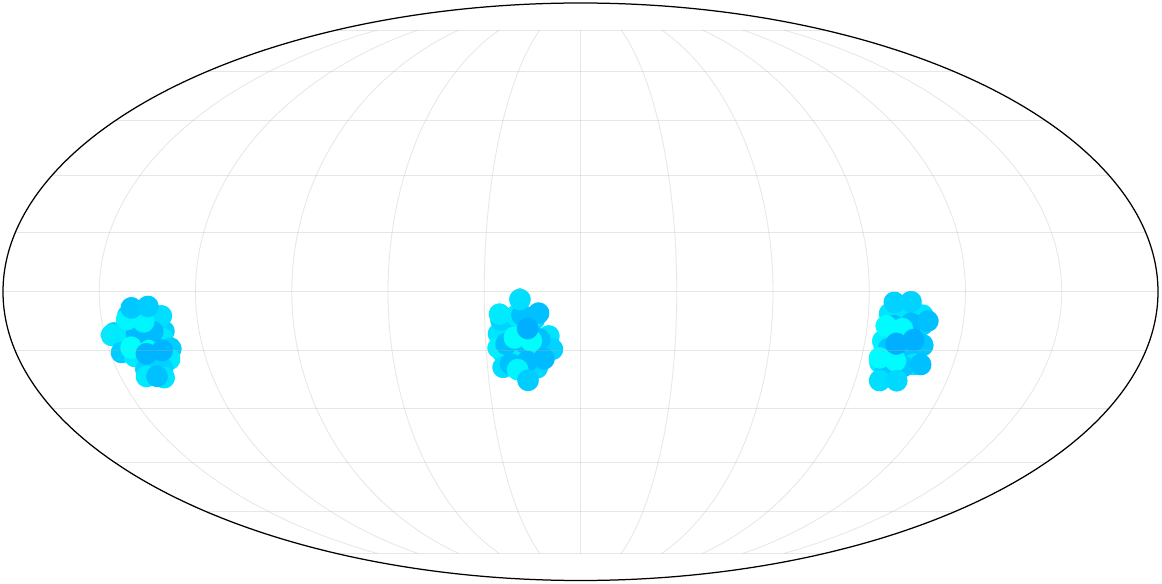} \\
        \bandrowlabel{$L_{\max}=4$} & \bandcell{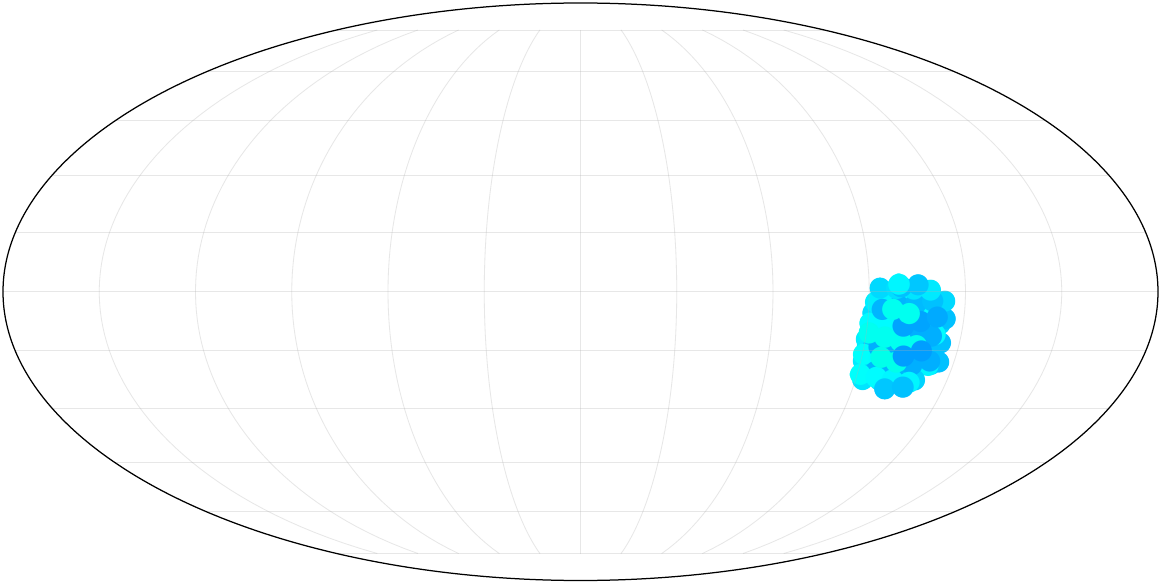} & \bandcell{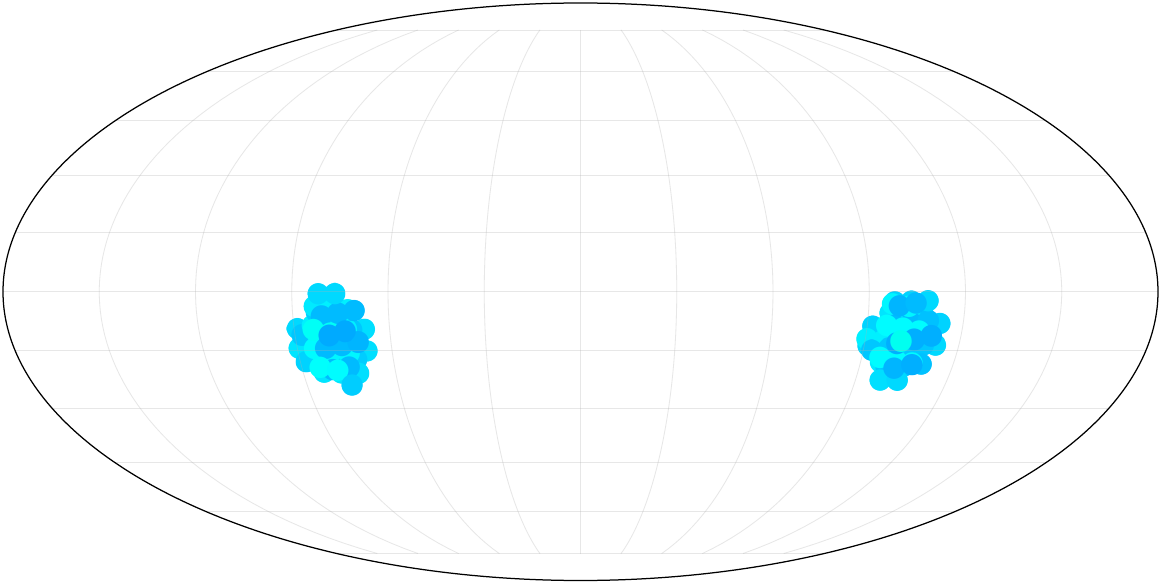} & \bandcell{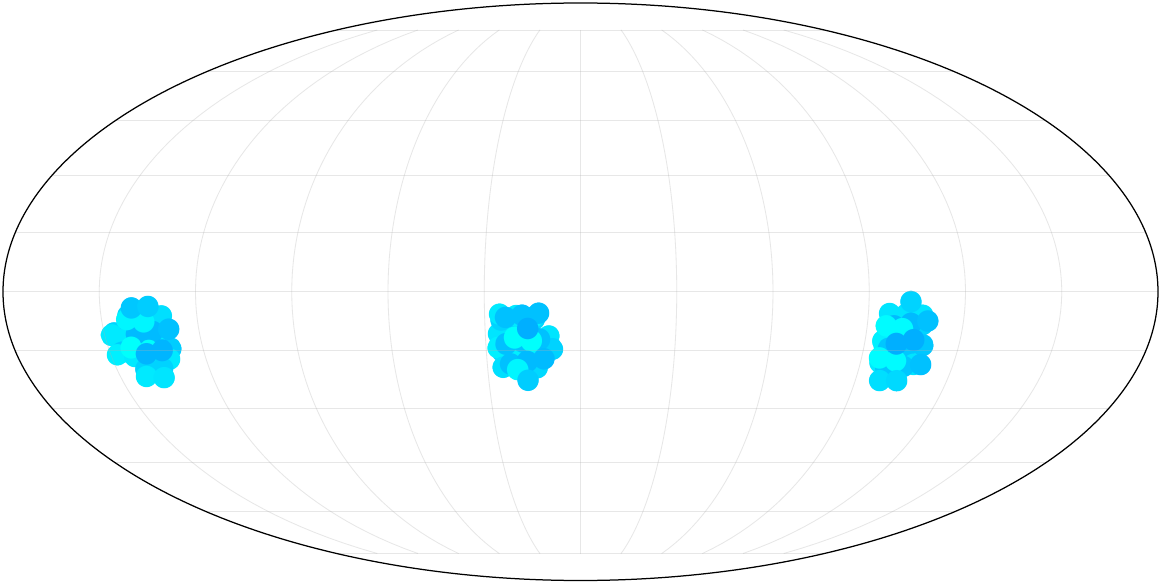} \\
        \bandrowlabel{$L_{\max}=5$} & \bandcell{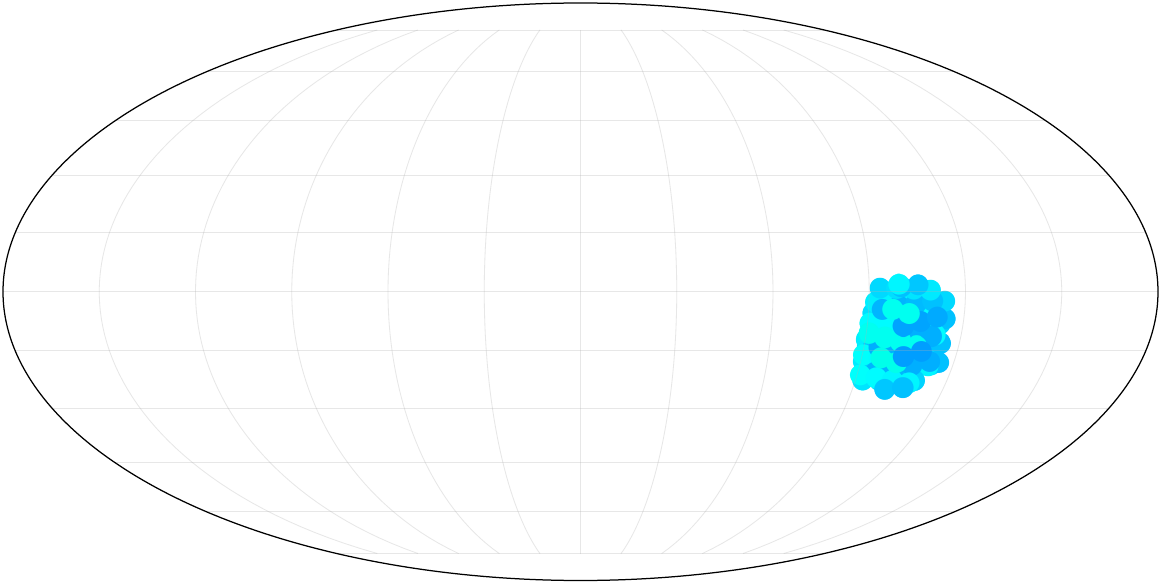} & \bandcell{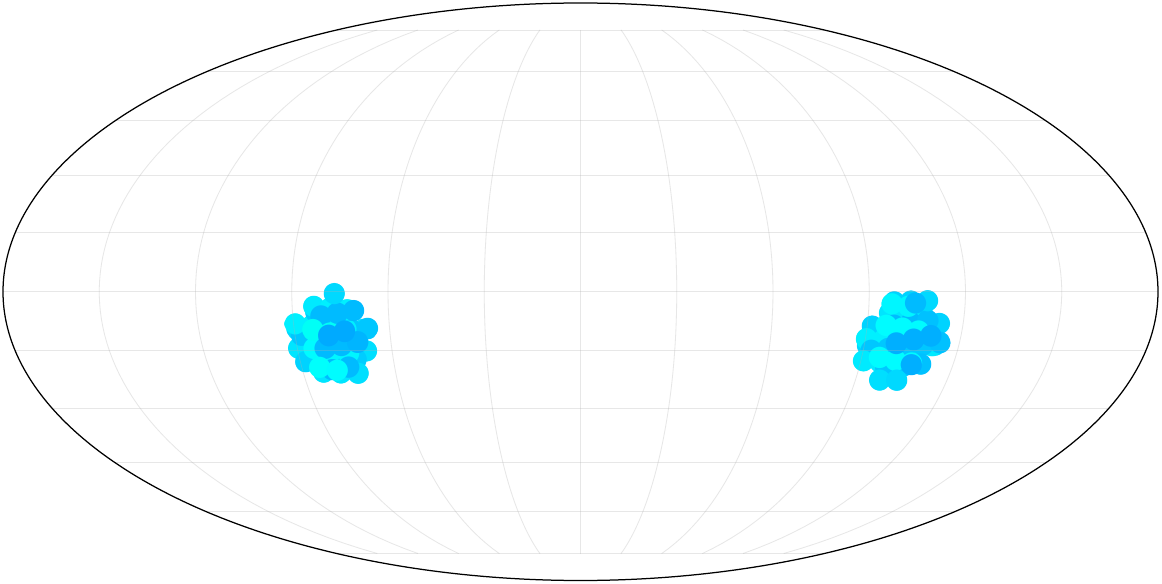} & \bandcell{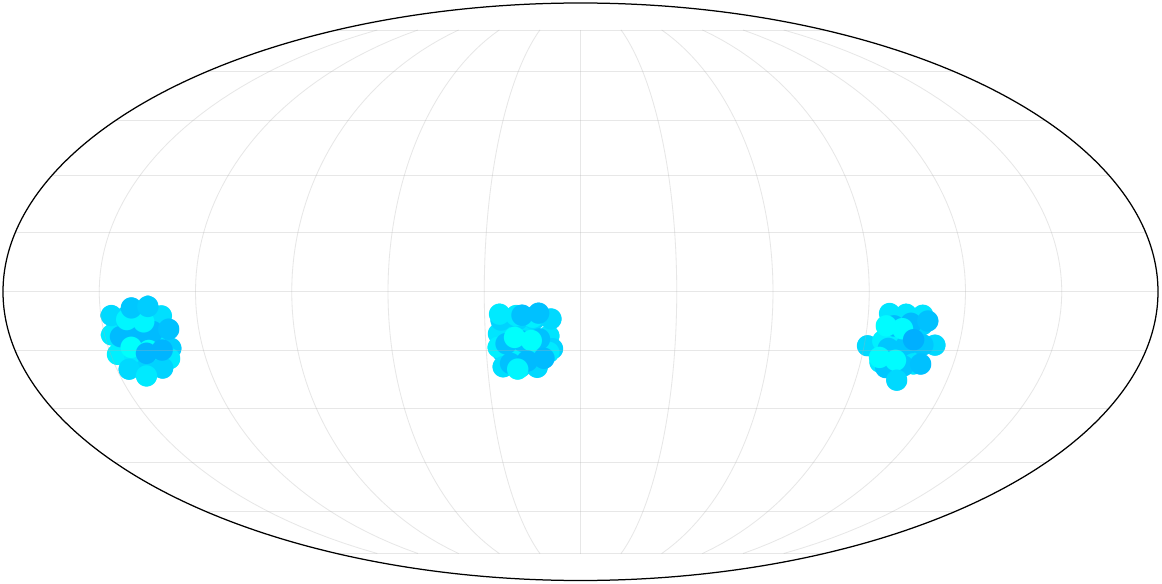} \\
        \bandrowlabel{$L_{\max}=6$} & \bandcell{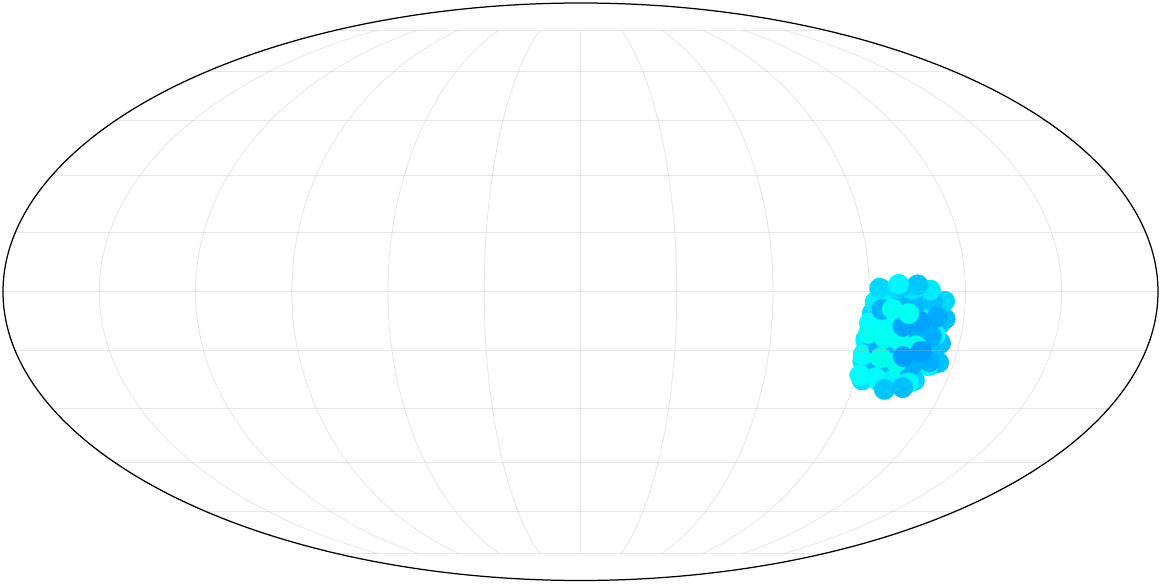} & \bandcell{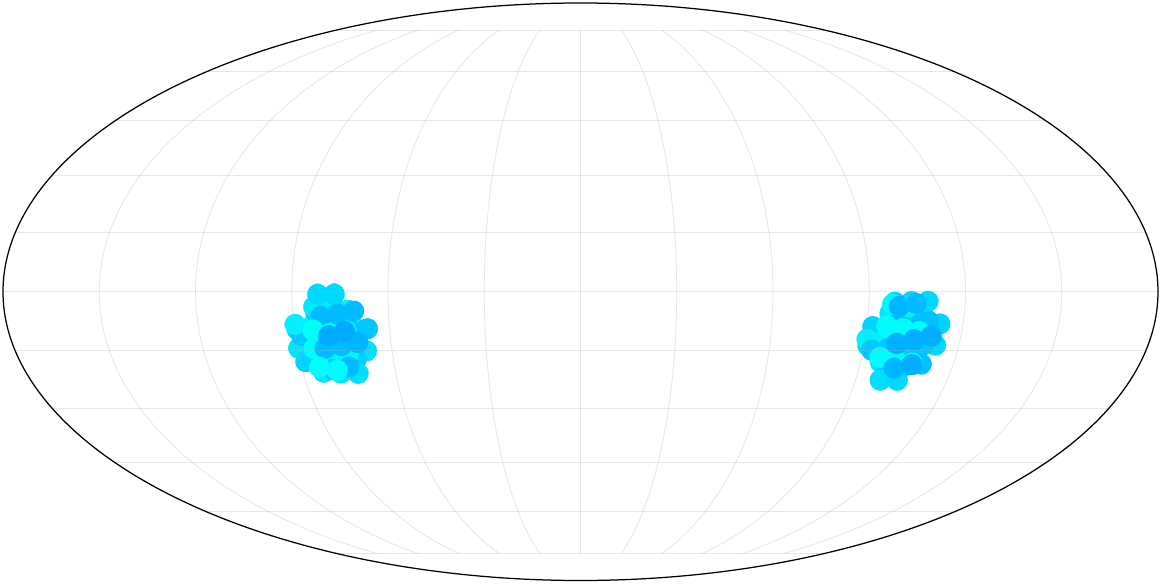} & \bandcell{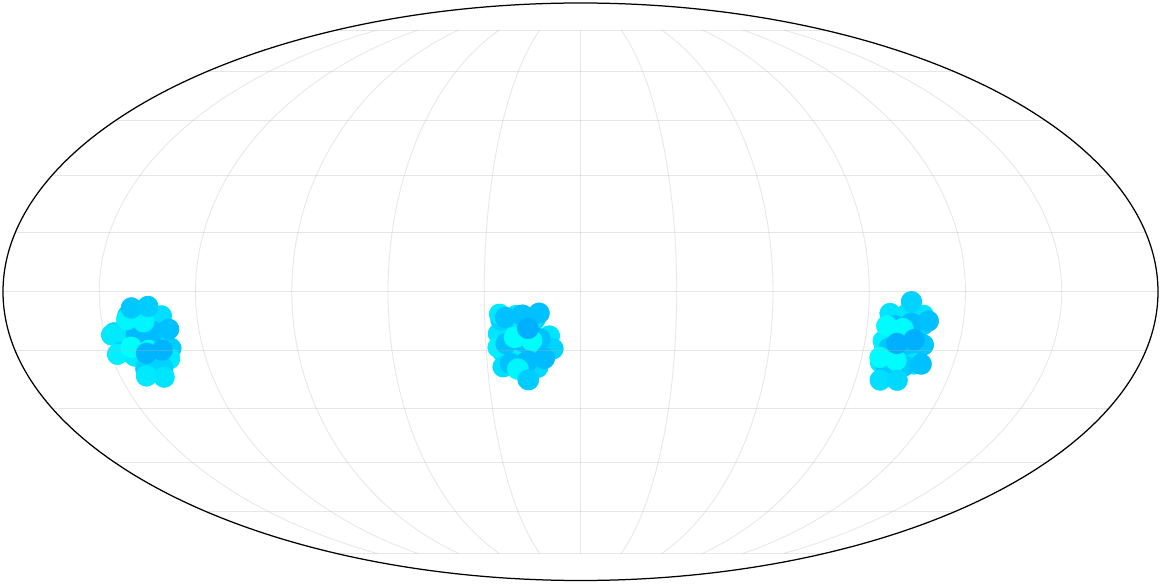} \\
    \end{tabular}
    \caption{\textbf{Band-limit gallery (1/4): $E$, $C_2$, and $C_3$.} The rendering follows Fig.~\ref{fig:qualitative}. Higher bands sharpen the single mode of $E$; $C_2$ and $C_3$ resolve at $L_{\max}=2$ and $3$.}
    \label{fig:band_truncation_1}
\end{figure}

\begin{figure}[!htbp]
    \centering
    \setlength{\tabcolsep}{4pt}
    \renewcommand{\arraystretch}{1.45}
    \begin{tabular}{c *{3}{>{\centering\arraybackslash}m{\bandcellwidth}}}
        \bandwheel & \footnotesize $C_{4}$ & \footnotesize $C_{5}$ & \footnotesize $C_{6}$ \\
        \bandrowlabel{Input} & \bandpcd{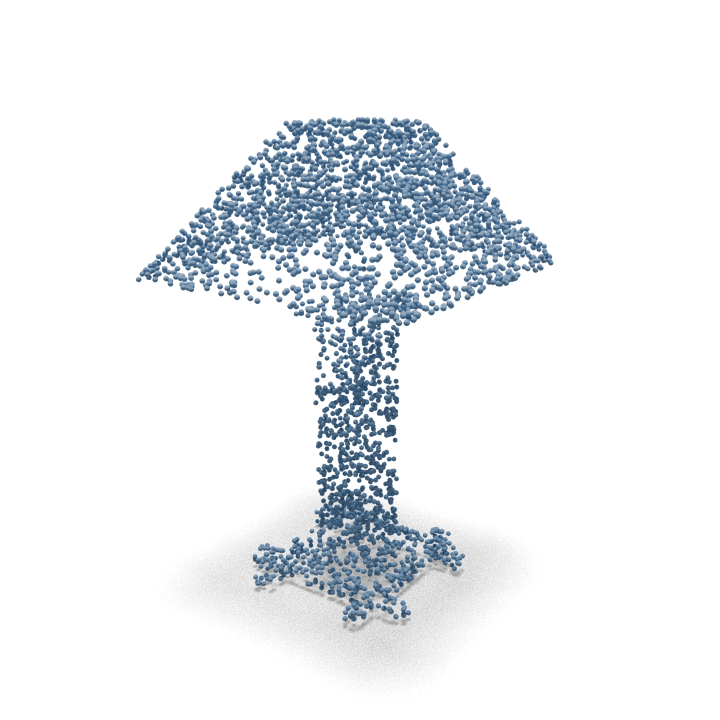} & \bandpcd{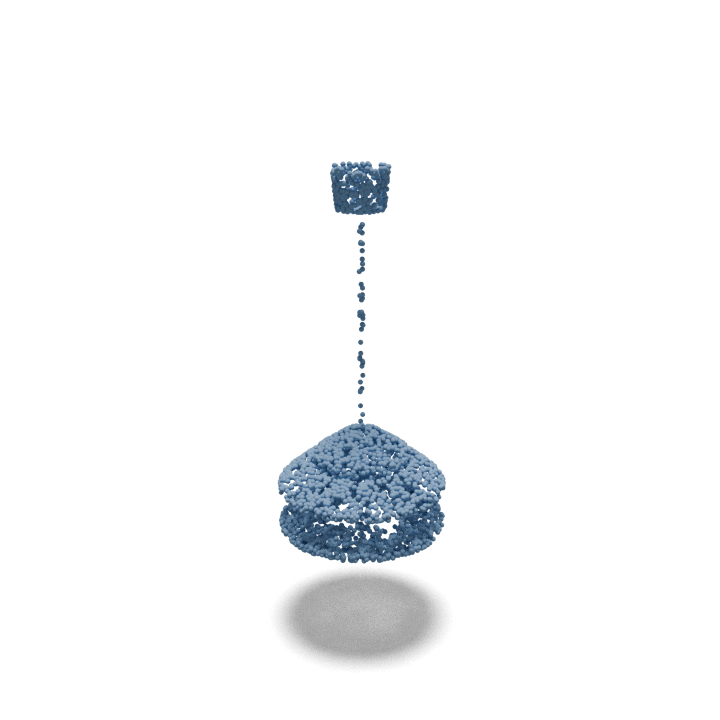} & \bandpcd{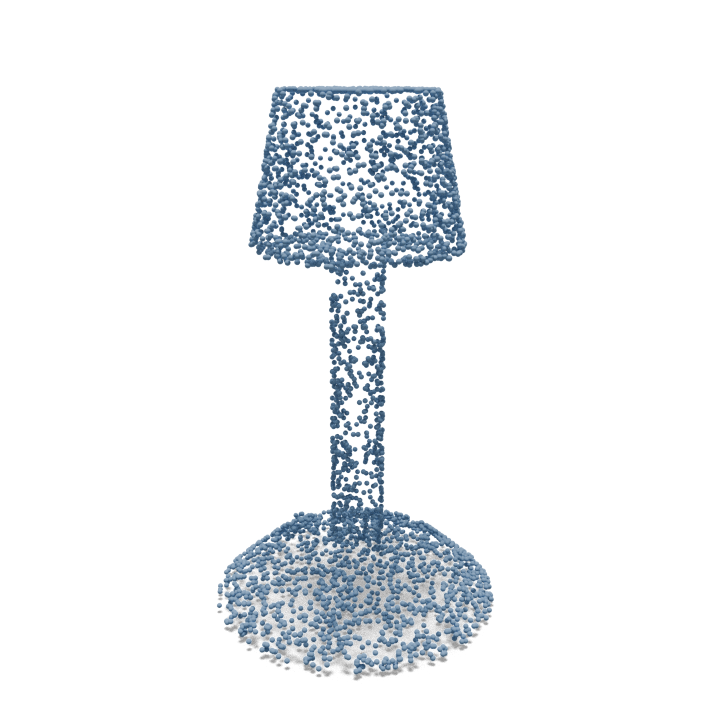} \\
        \bandrowlabel{$L_{\max}=1$} & \bandcell{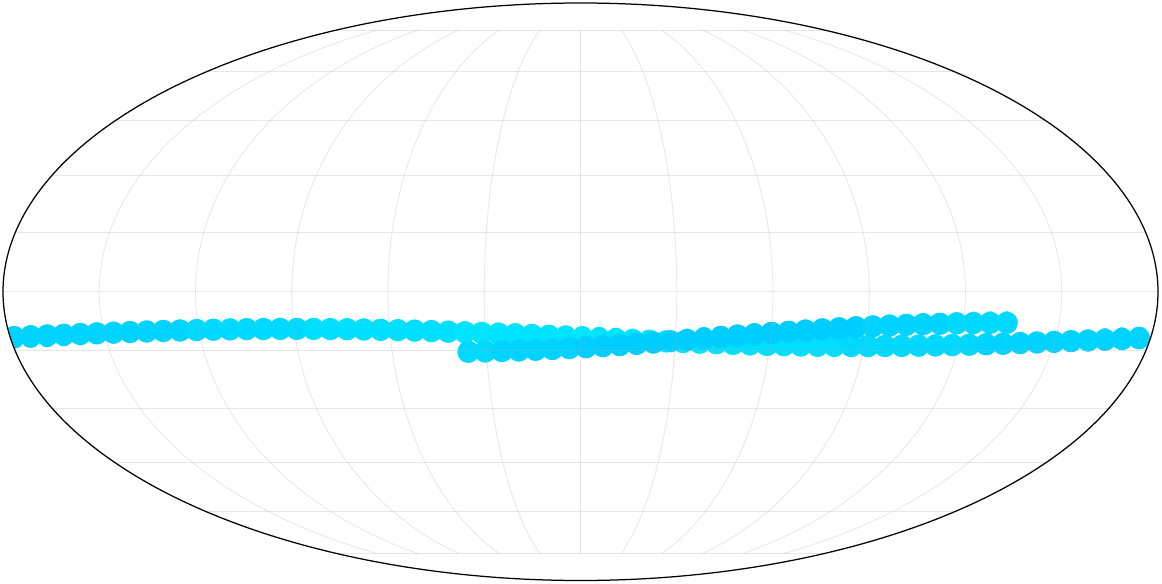} & \bandcell{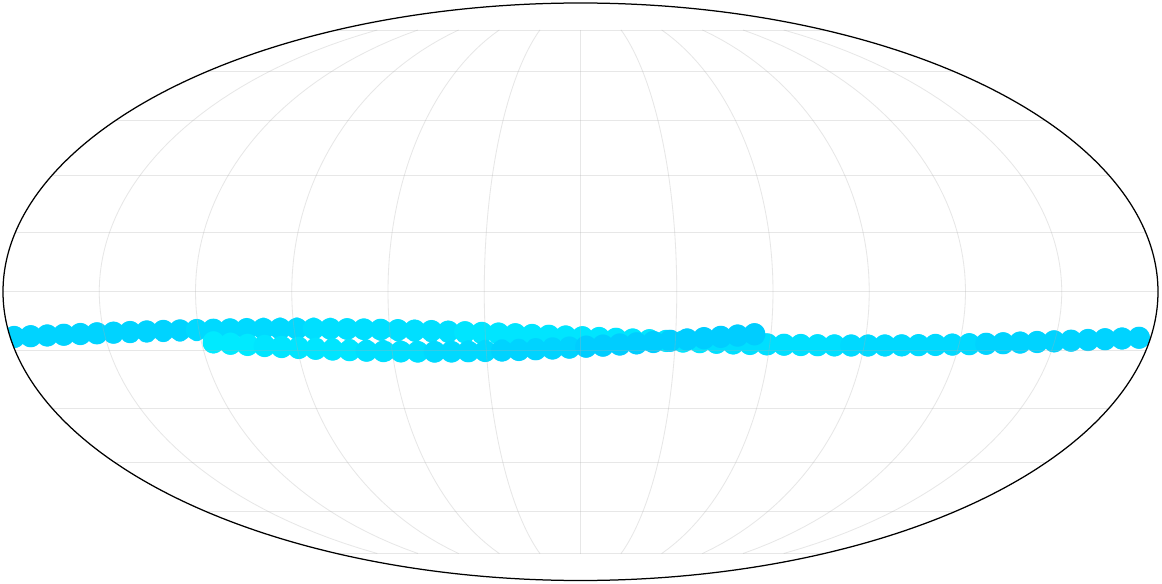} & \bandcell{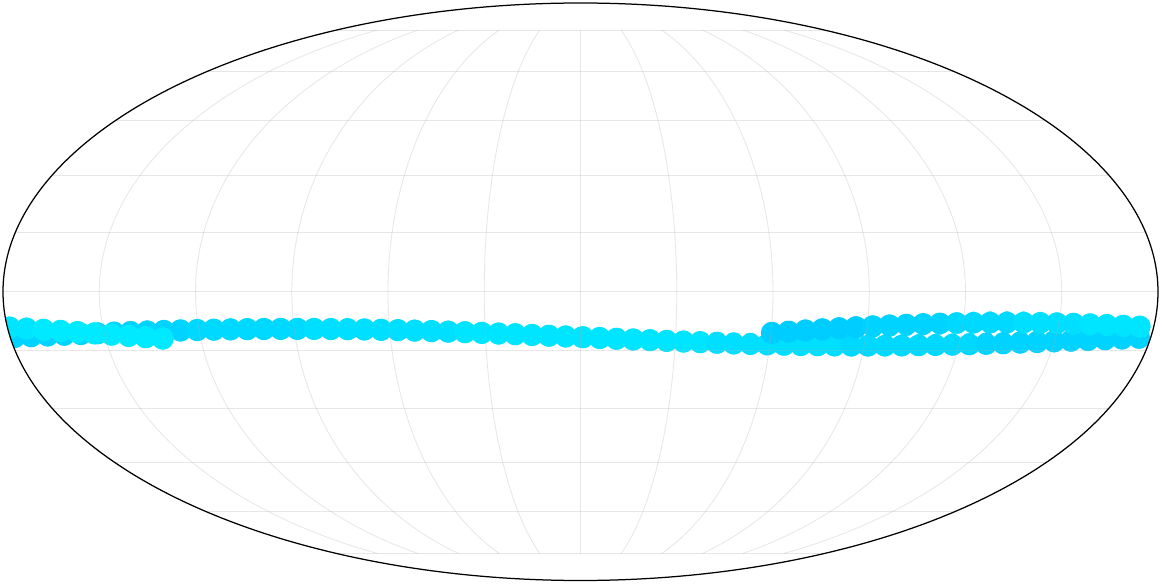} \\
        \bandrowlabel{$L_{\max}=2$} & \bandcell{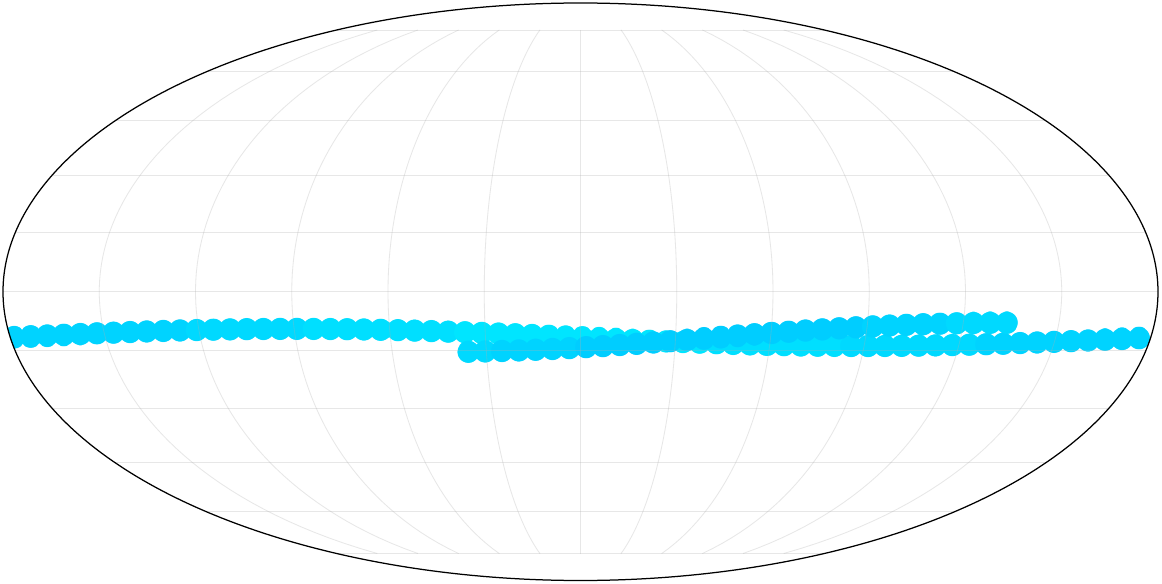} & \bandcell{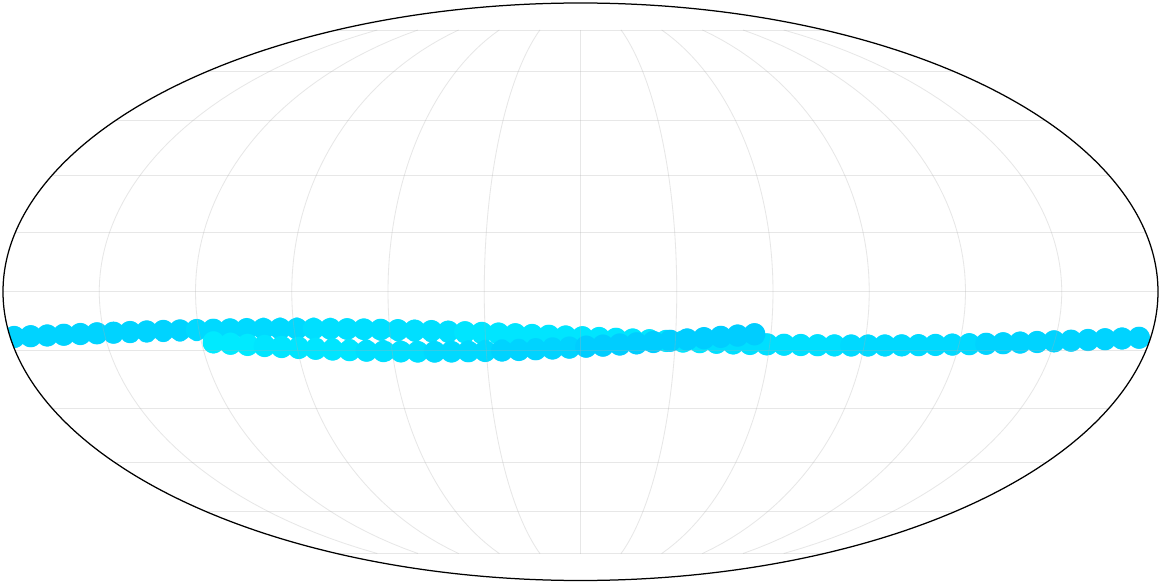} & \bandcell{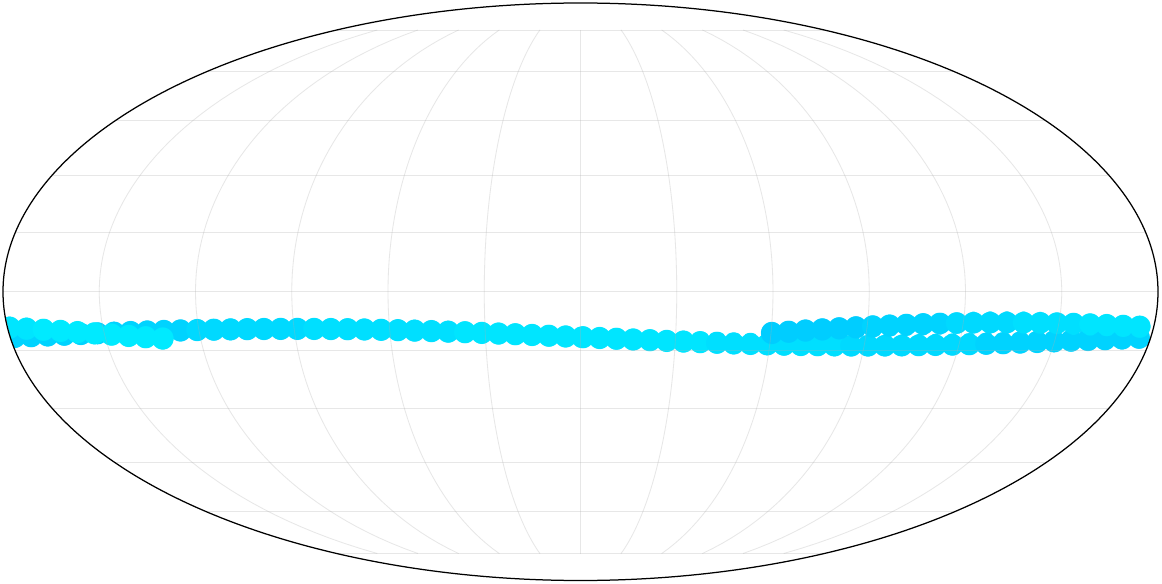} \\
        \bandrowlabel{$L_{\max}=3$} & \bandcell{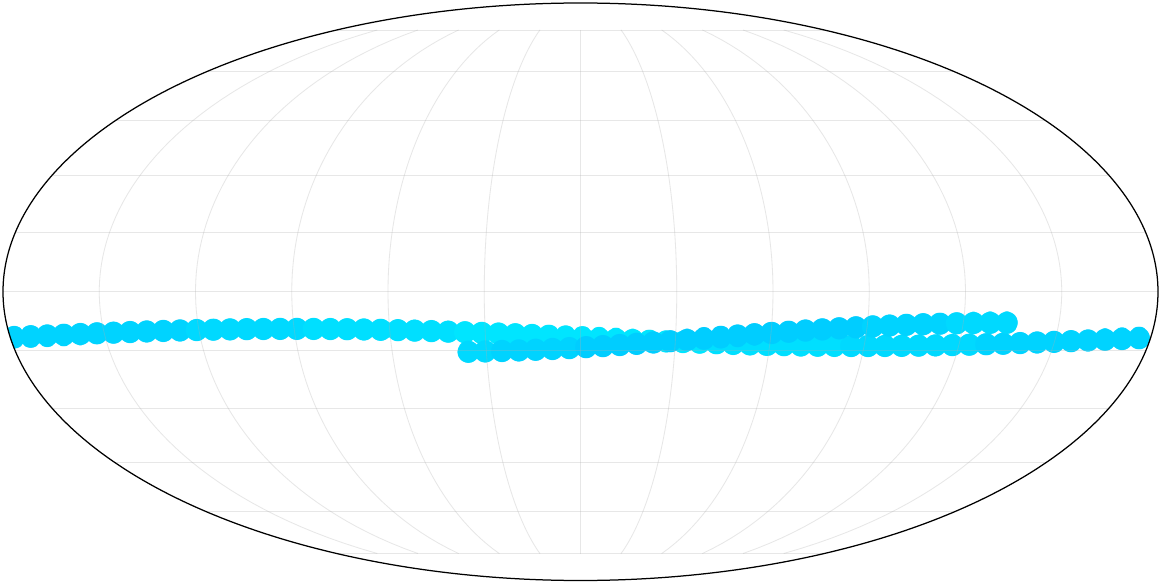} & \bandcell{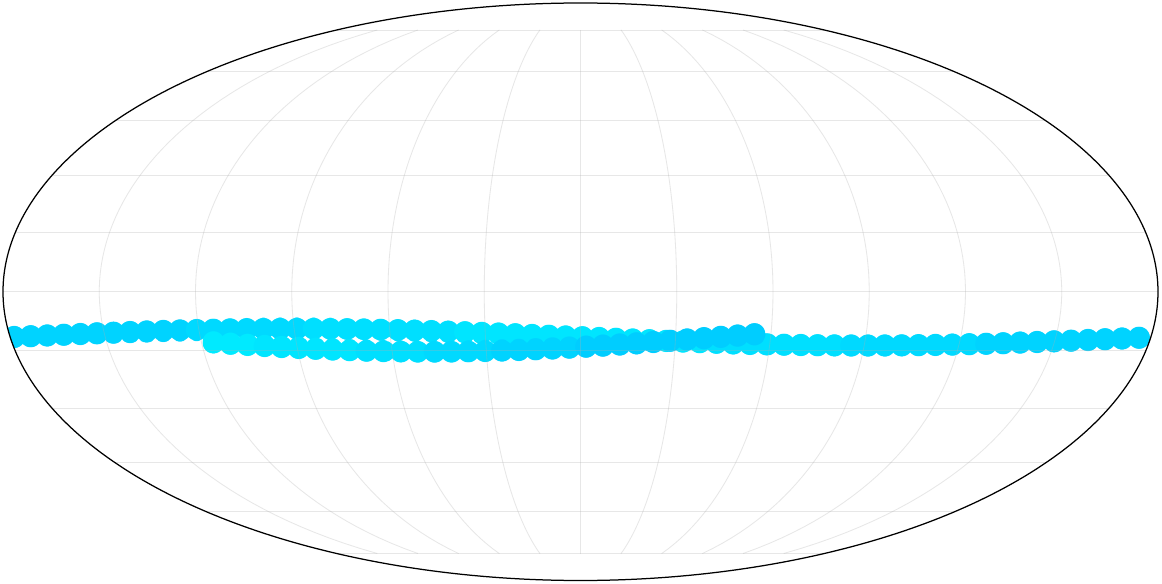} & \bandcell{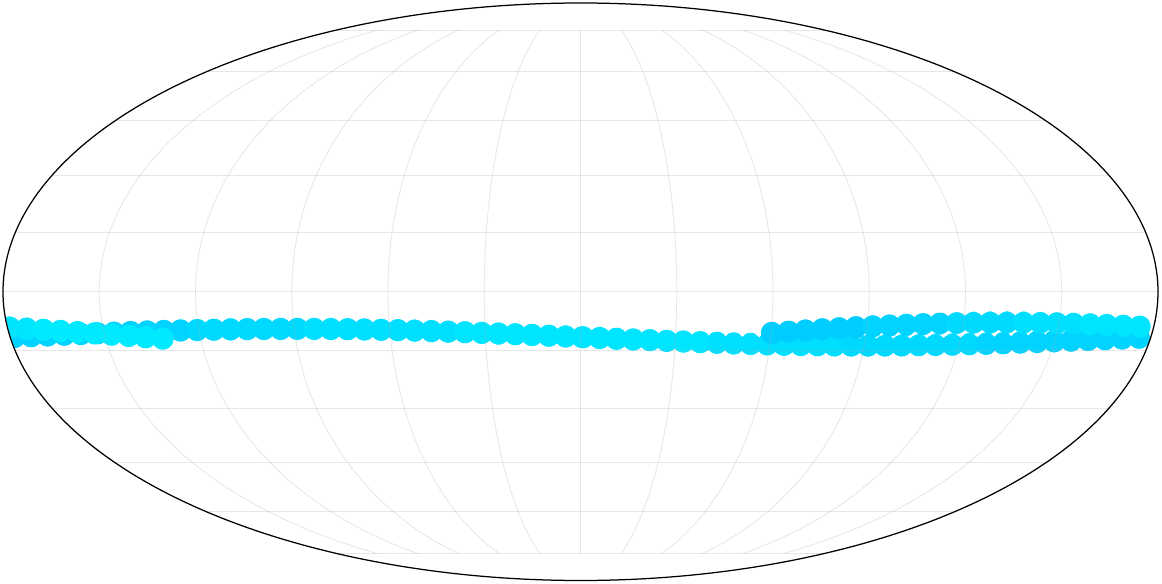} \\
        \bandrowlabel{$L_{\max}=4$} & \bandcell{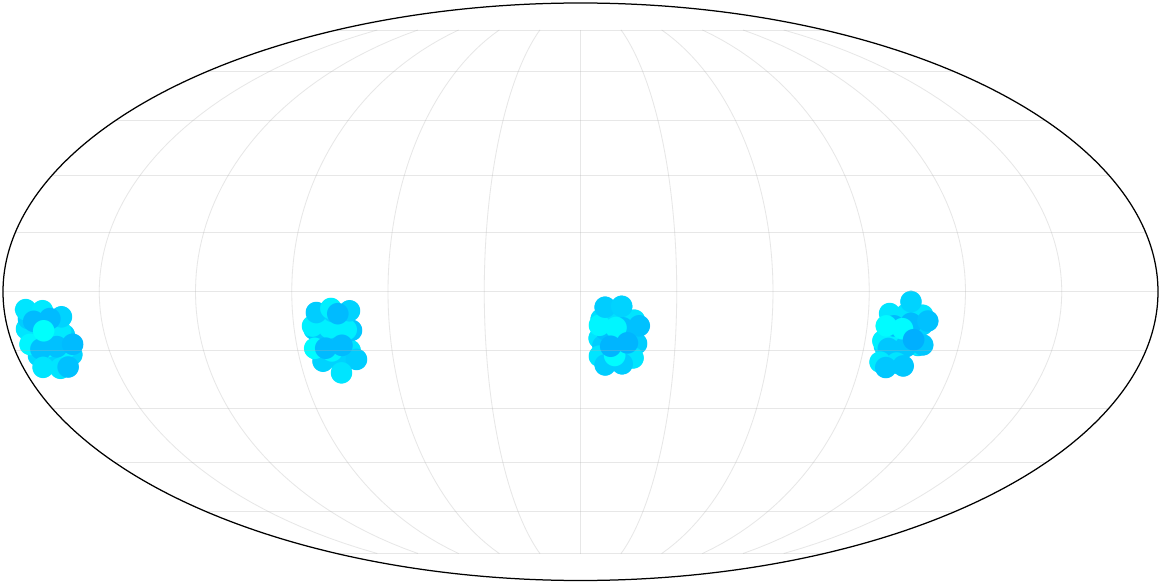} & \bandcell{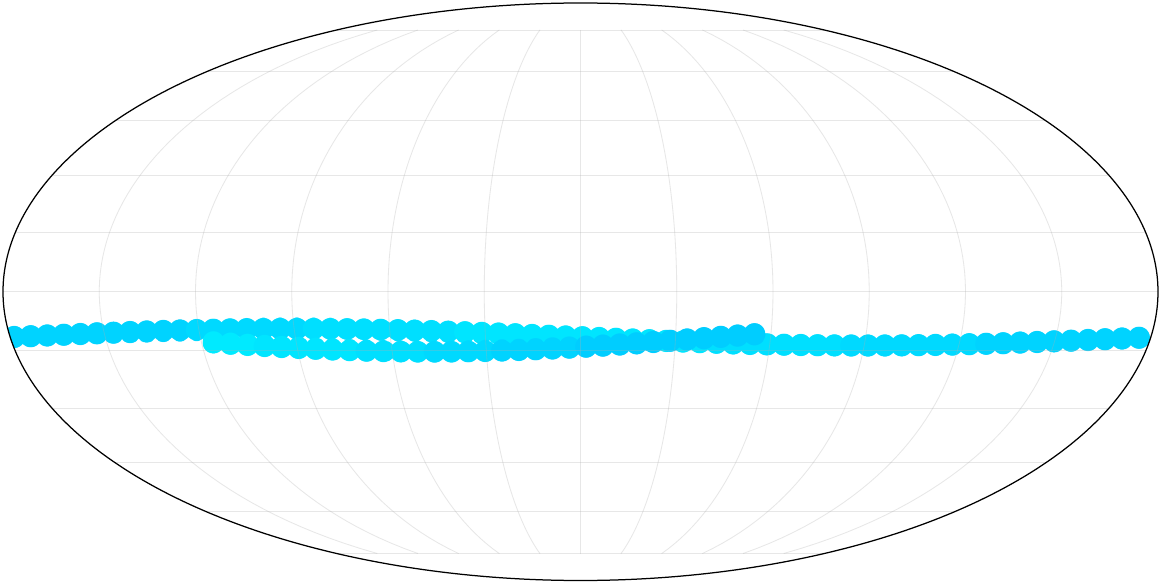} & \bandcell{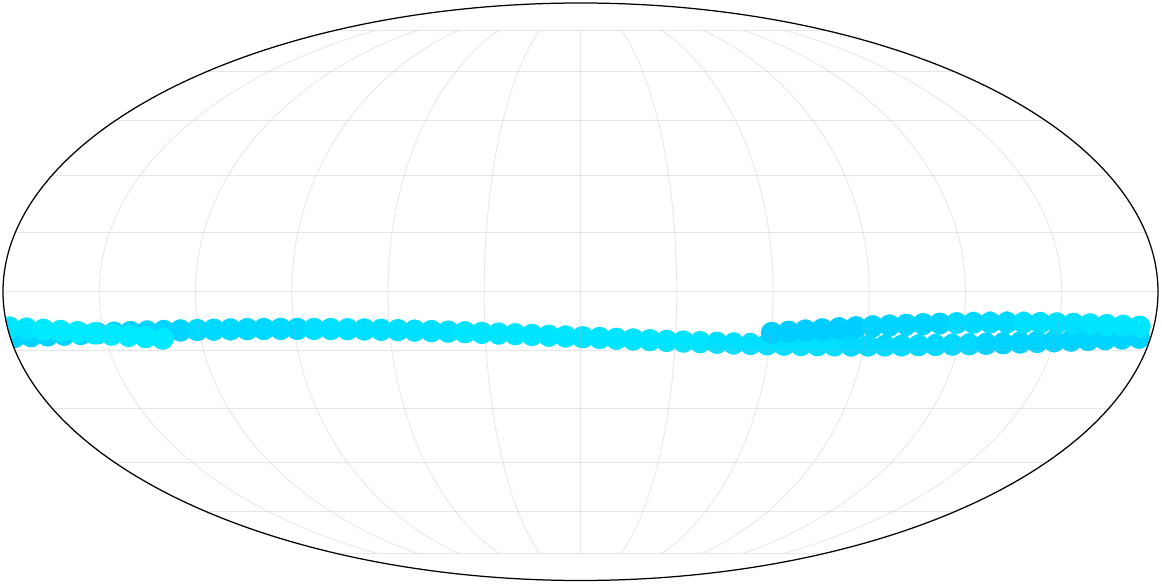} \\
        \bandrowlabel{$L_{\max}=5$} & \bandcell{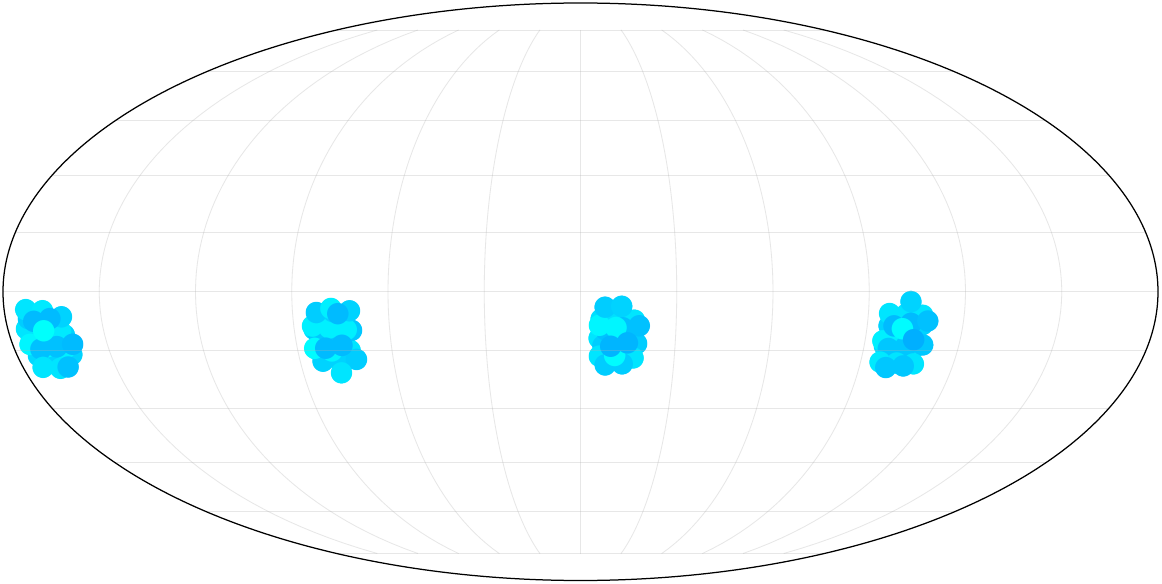} & \bandcell{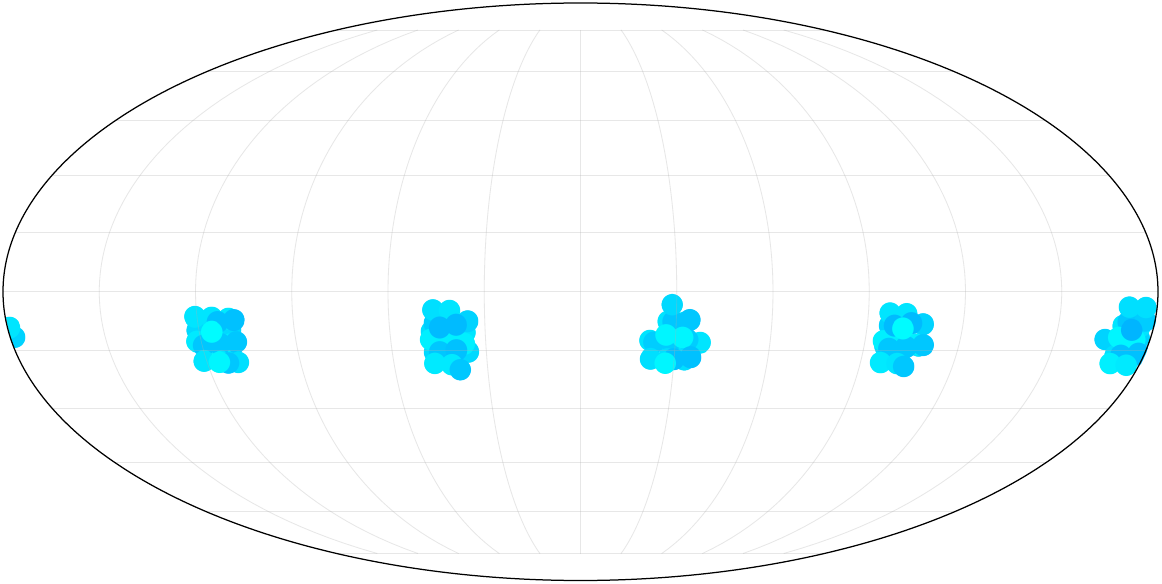} & \bandcell{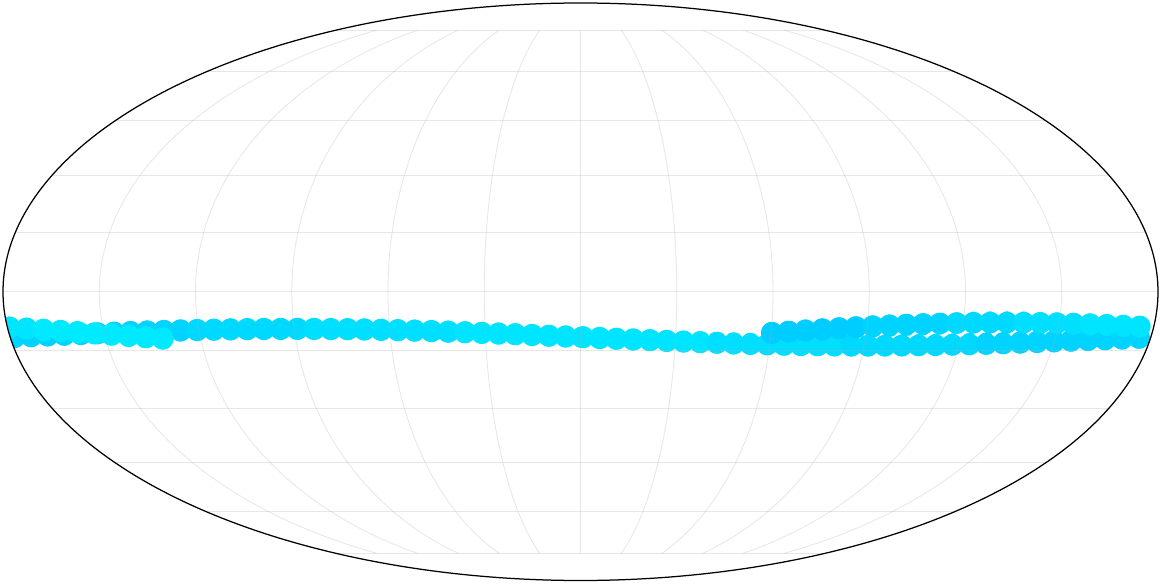} \\
        \bandrowlabel{$L_{\max}=6$} & \bandcell{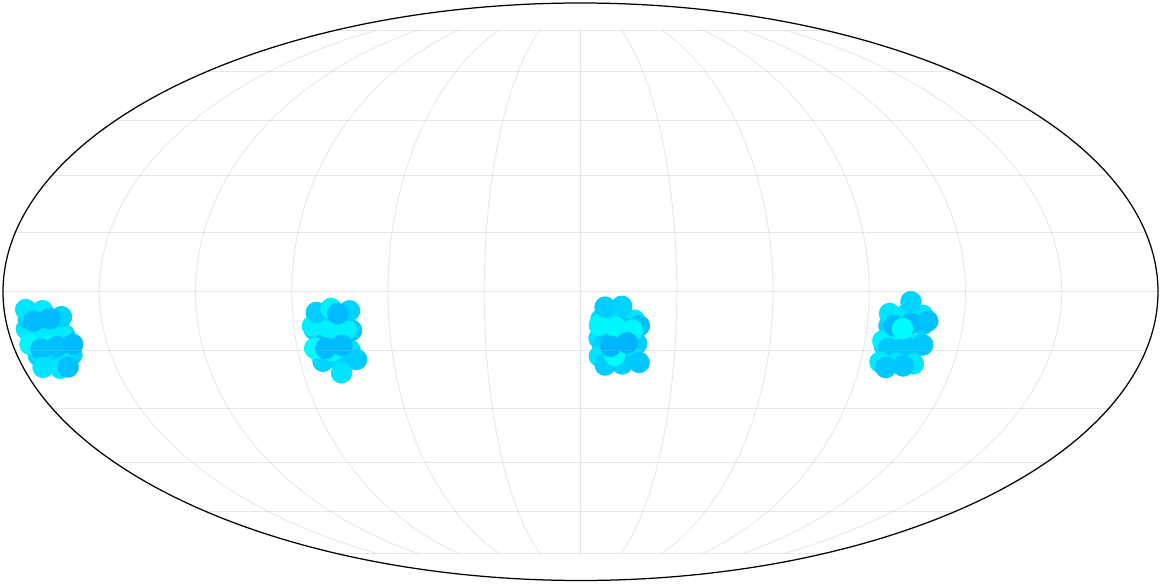} & \bandcell{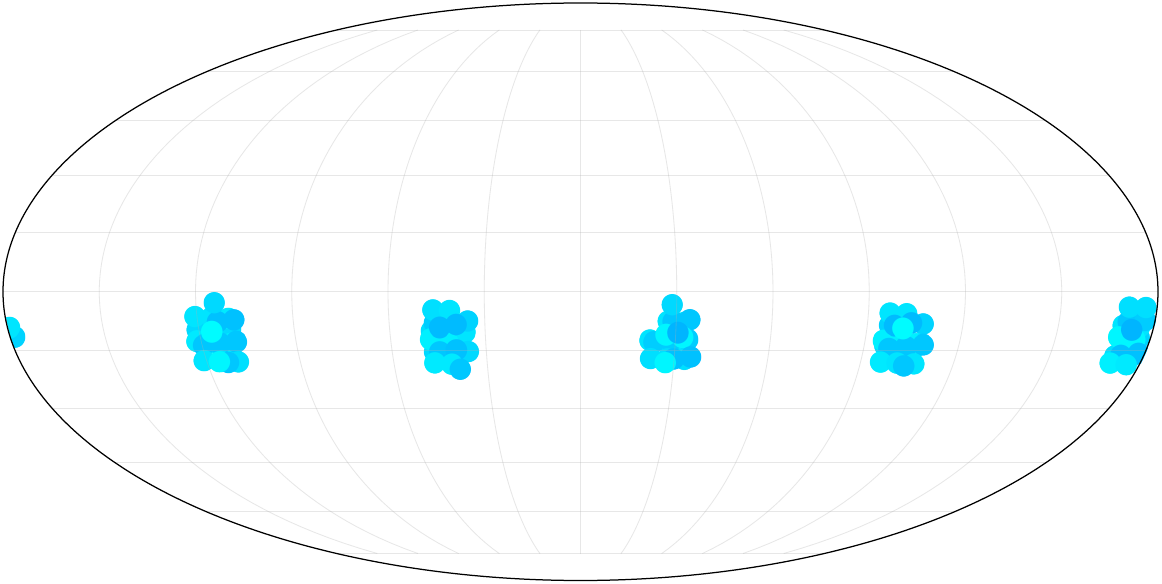} & \bandcell{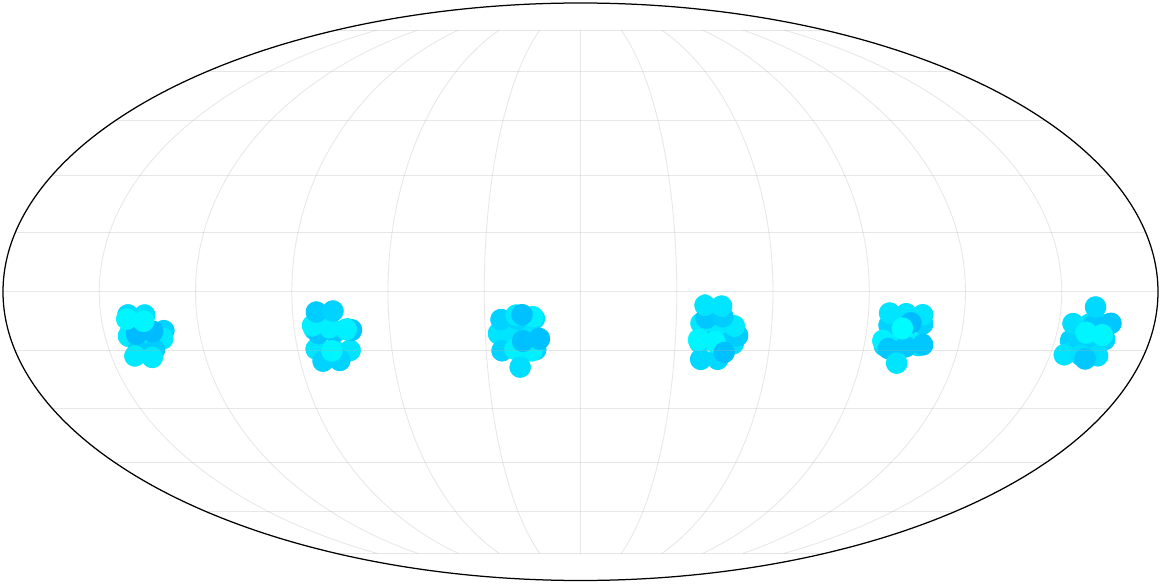} \\
    \end{tabular}
    \caption{\textbf{Band-limit gallery (2/4): $C_4$, $C_5$, and $C_6$.} Each $C_n$ orbit first resolves into $n$ peaks at $L_{\max}=n$. Thus, the six modes of $C_6$ appear only in the final row.}
    \label{fig:band_truncation_2}
\end{figure}

\begin{figure}[!htbp]
    \centering
    \setlength{\tabcolsep}{4pt}
    \renewcommand{\arraystretch}{1.45}
    \begin{tabular}{c *{3}{>{\centering\arraybackslash}m{\bandcellwidth}}}
        \bandwheel & \footnotesize $D_{2}$ & \footnotesize $D_{3}$ & \footnotesize $D_{4}$ \\
        \bandrowlabel{Input} & \bandpcd{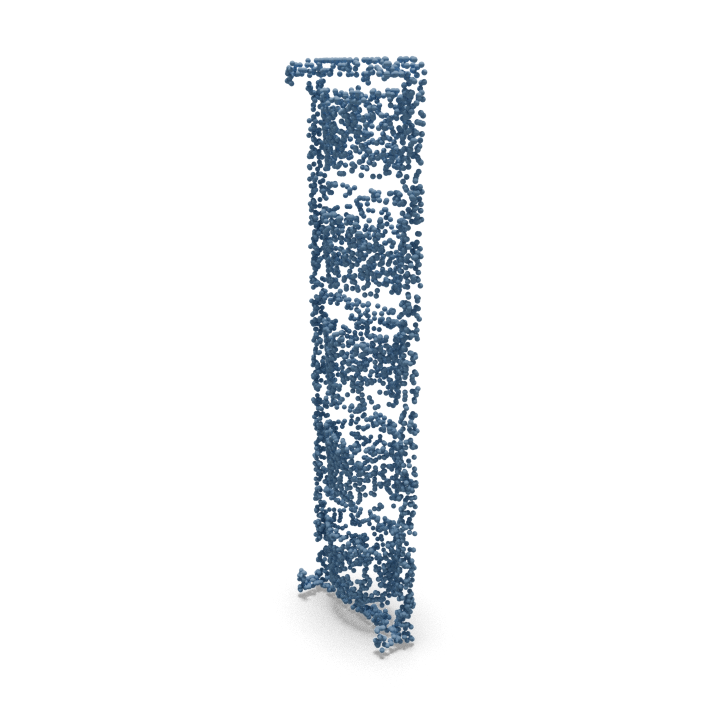} & \bandpcd{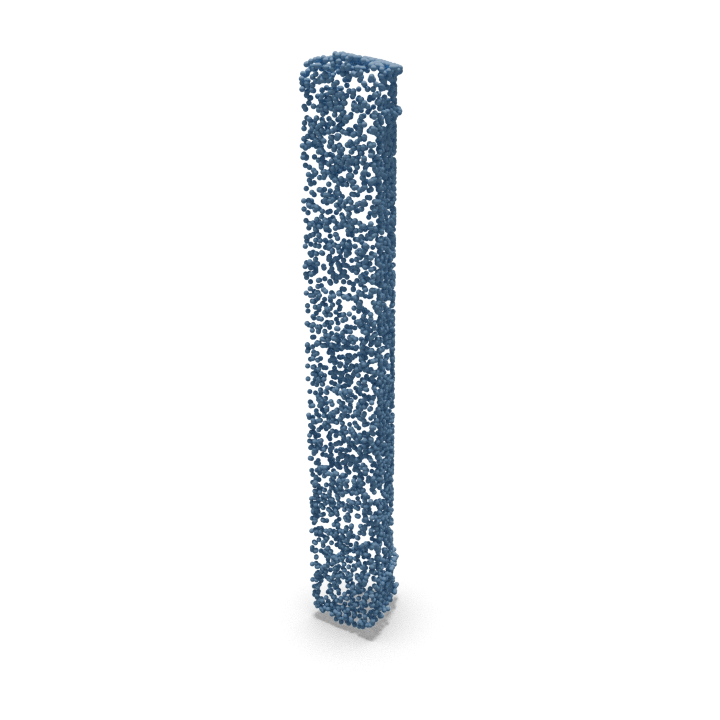} & \bandpcd{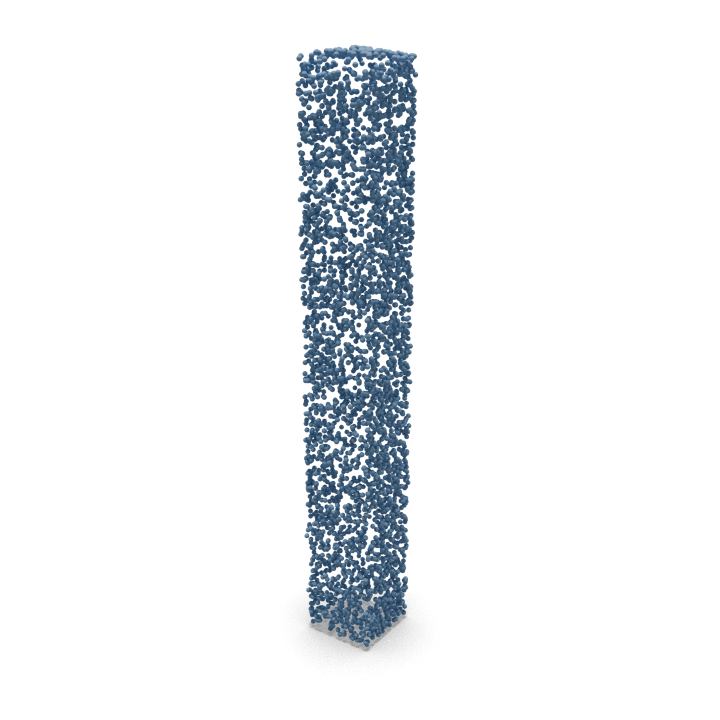} \\
        \bandrowlabel{$L_{\max}=1$} & \bandcell{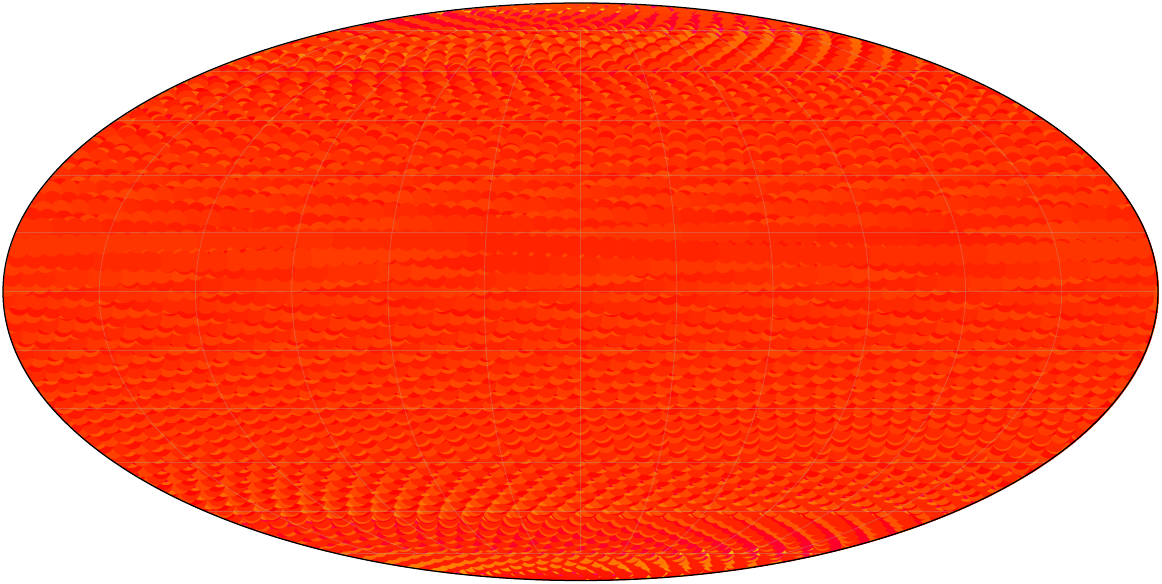} & \bandcell{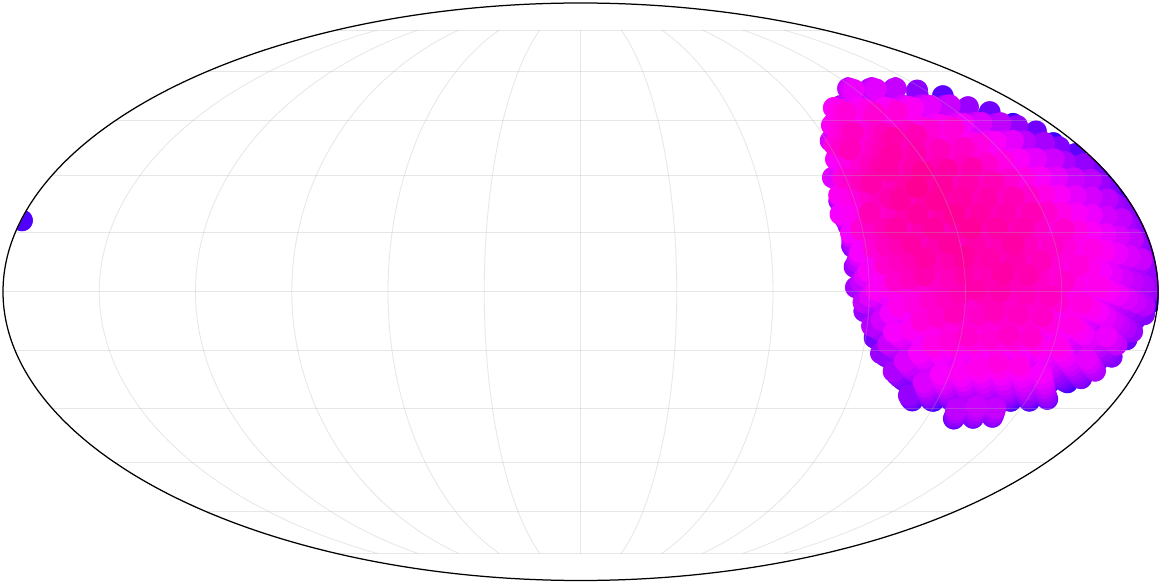} & \bandcell{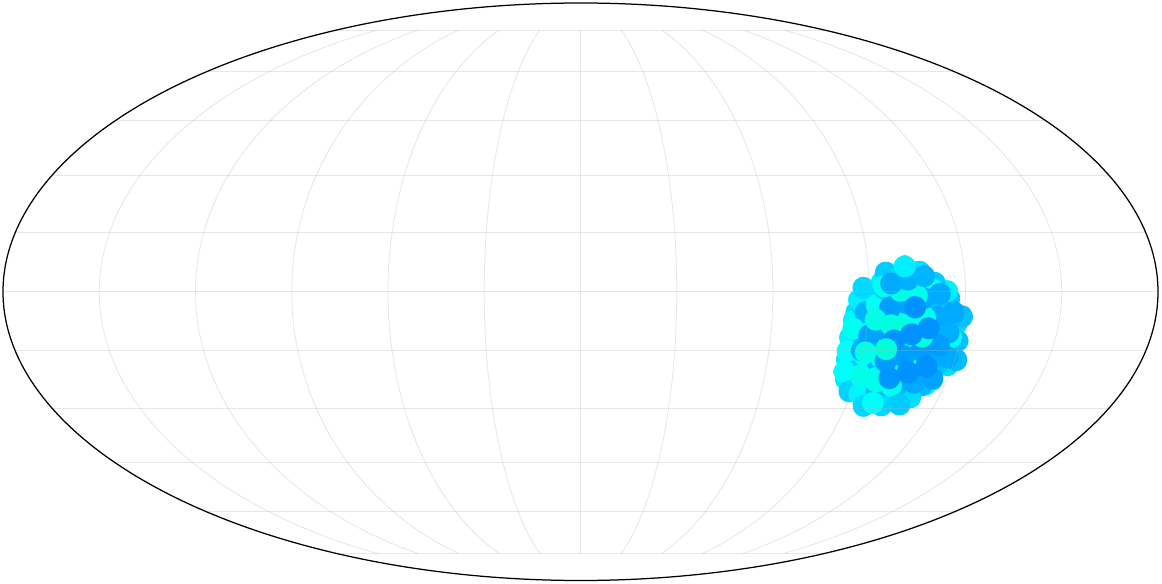} \\
        \bandrowlabel{$L_{\max}=2$} & \bandcell{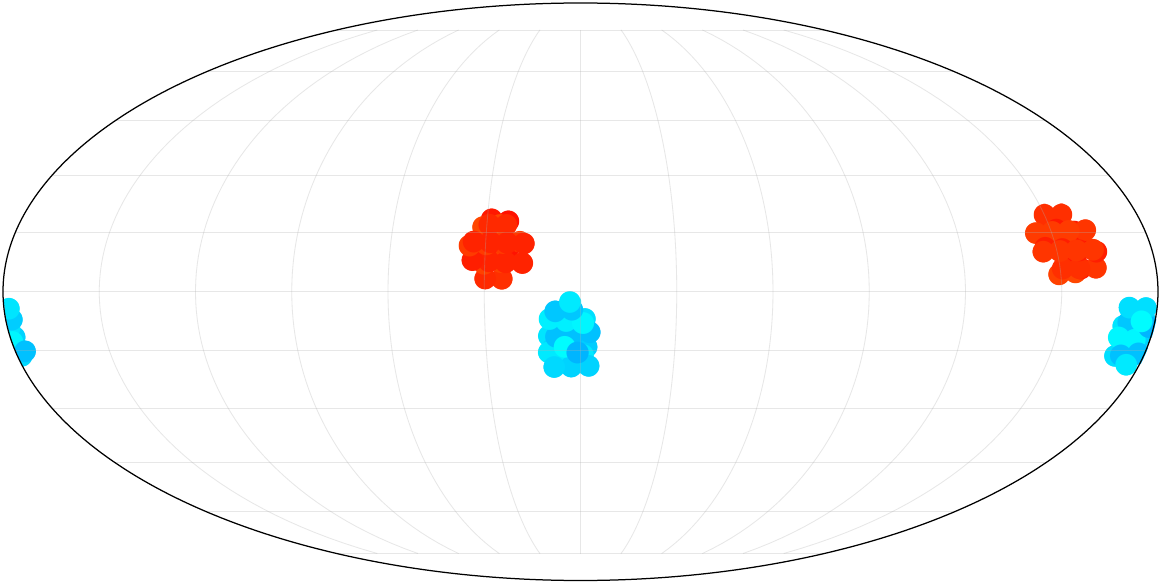} & \bandcell{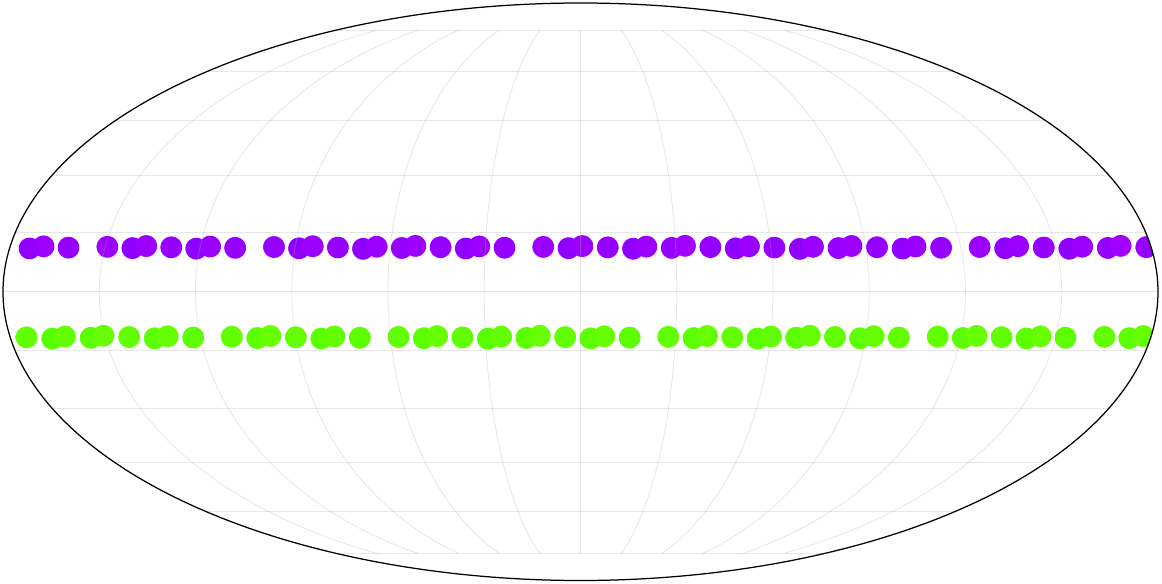} & \bandcell{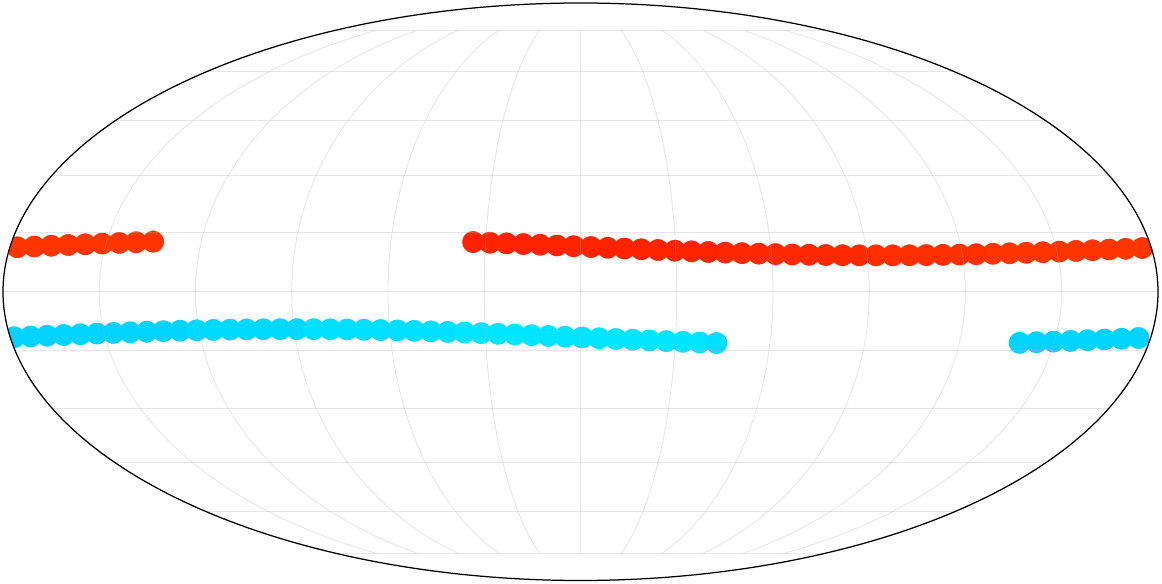} \\
        \bandrowlabel{$L_{\max}=3$} & \bandcell{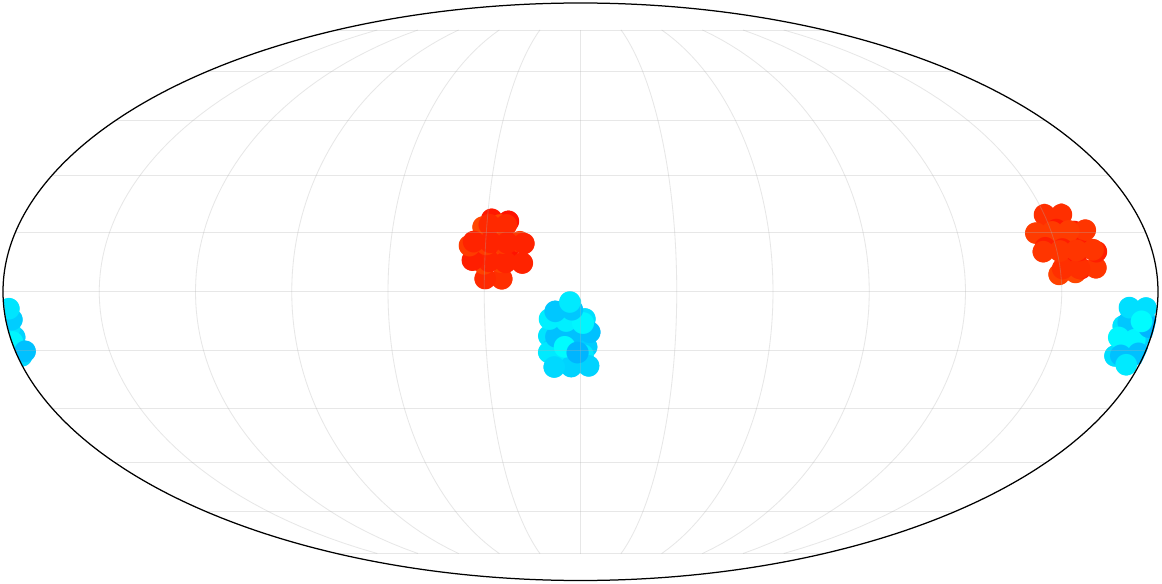} & \bandcell{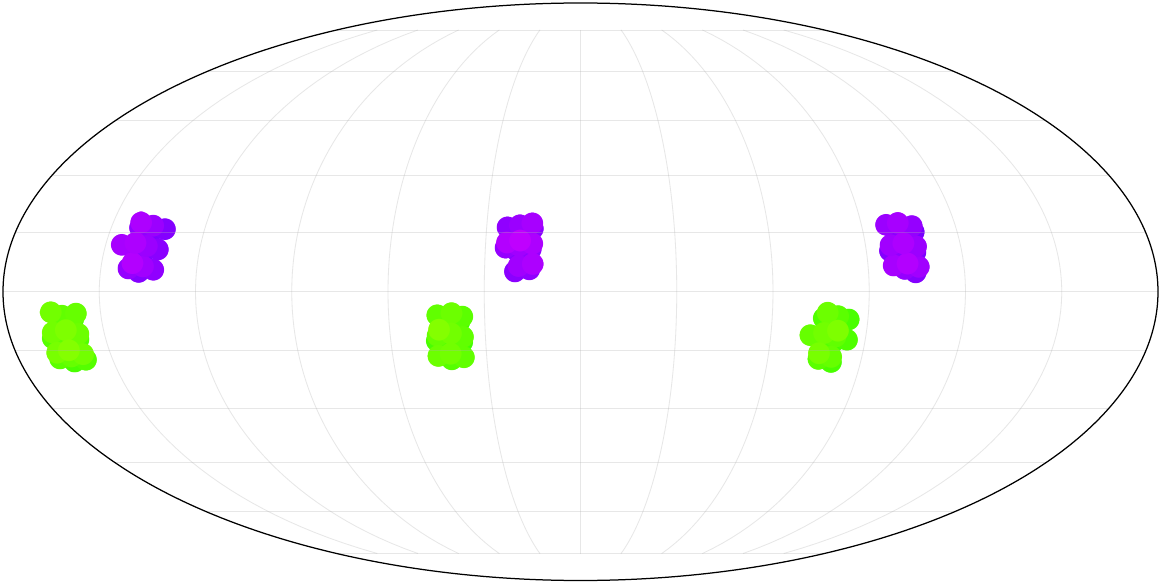} & \bandcell{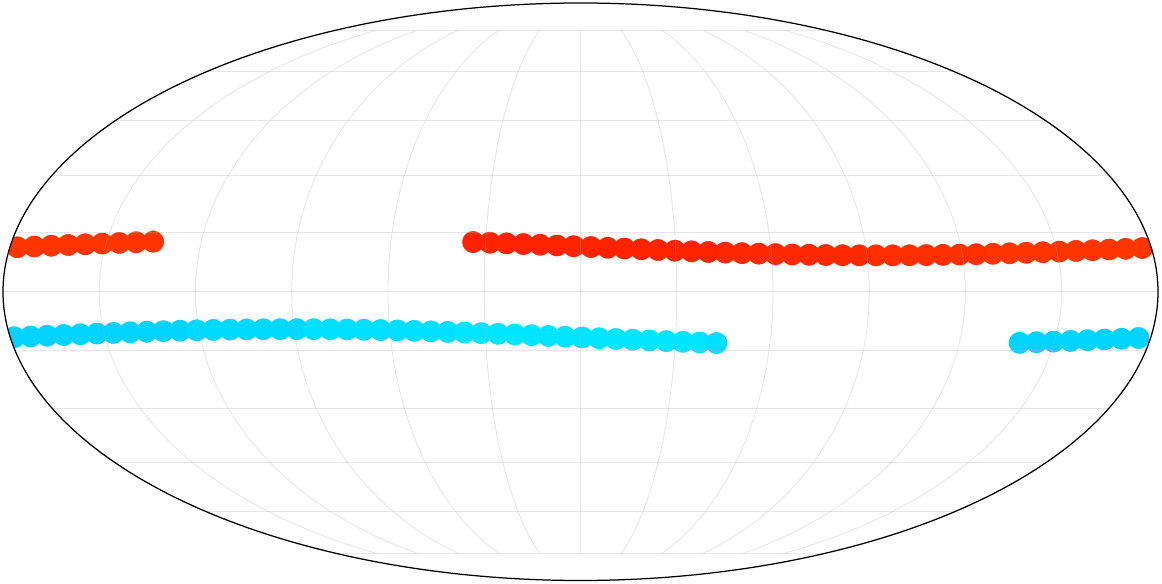} \\
        \bandrowlabel{$L_{\max}=4$} & \bandcell{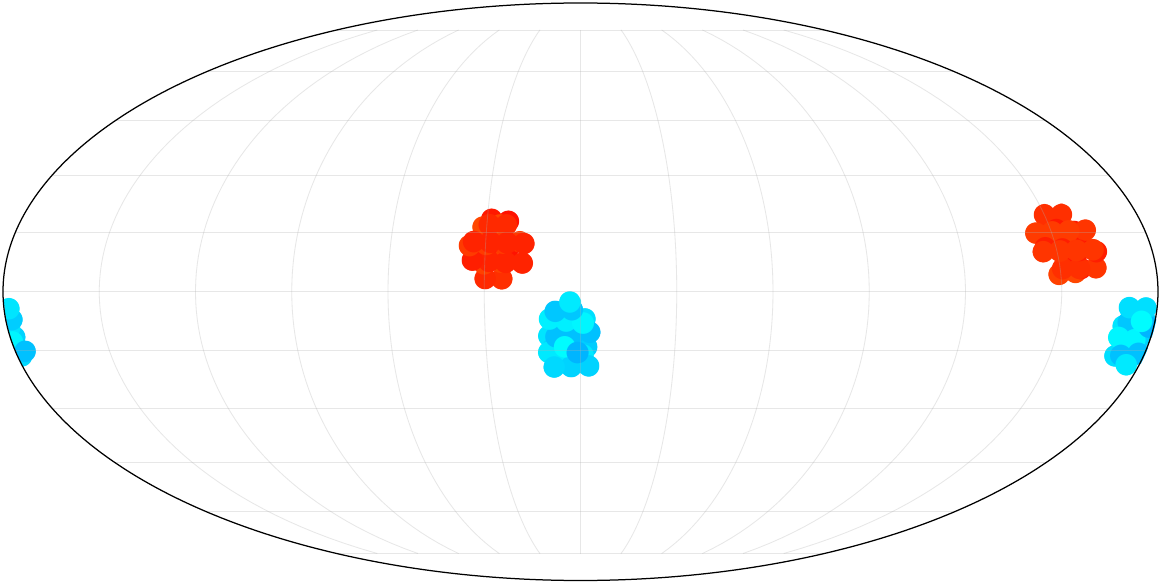} & \bandcell{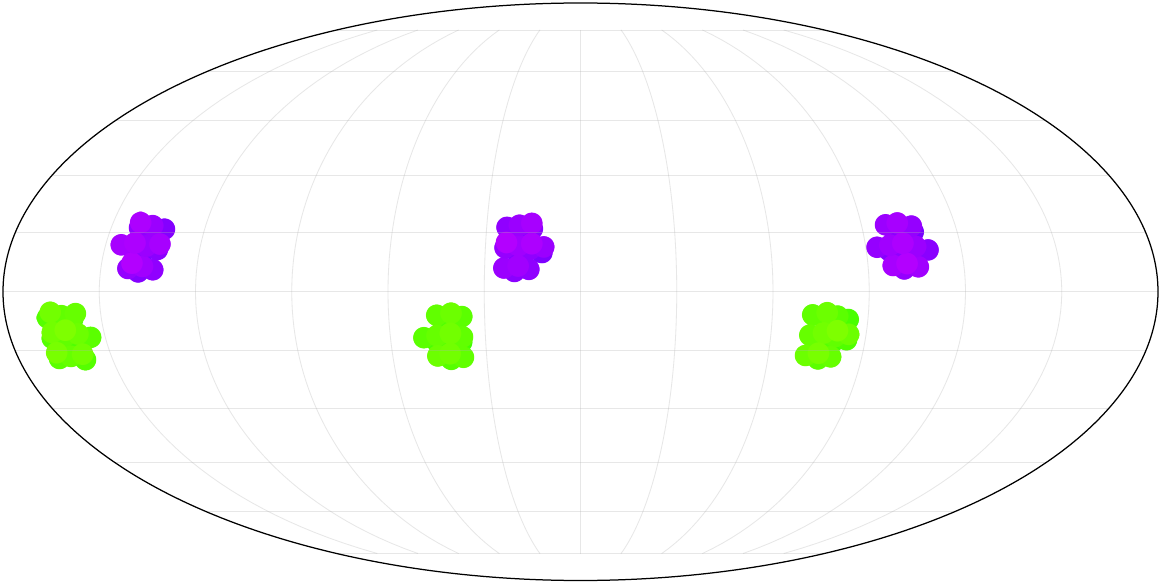} & \bandcell{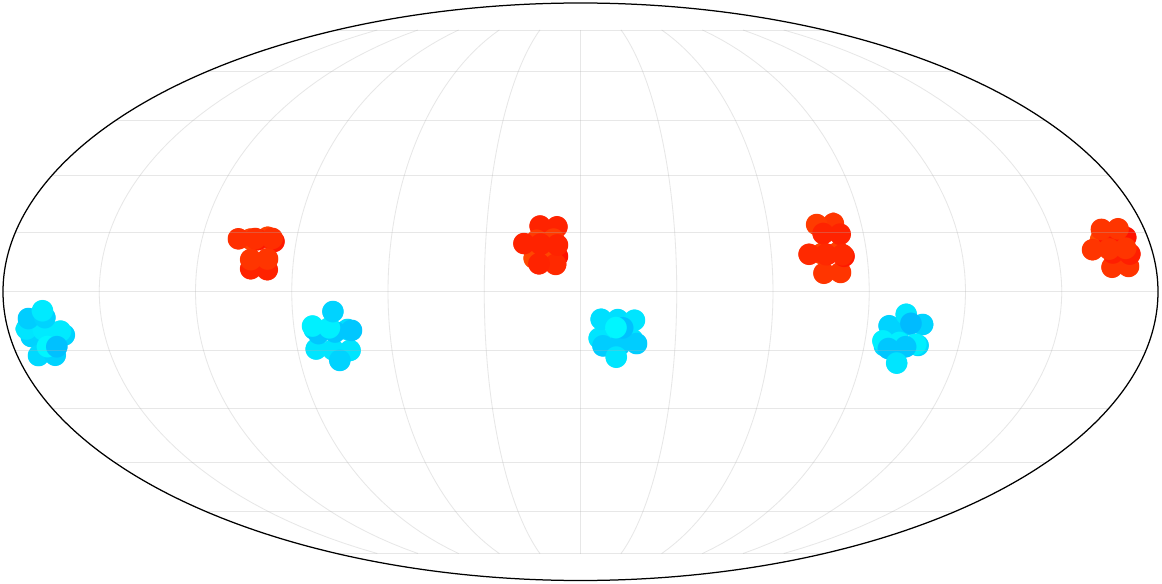} \\
        \bandrowlabel{$L_{\max}=5$} & \bandcell{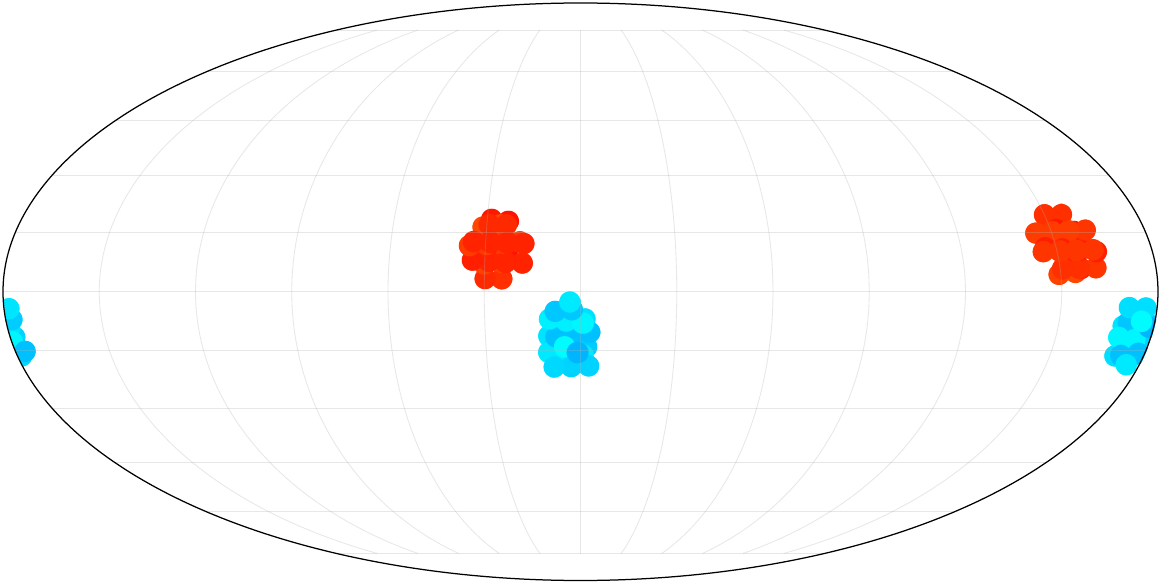} & \bandcell{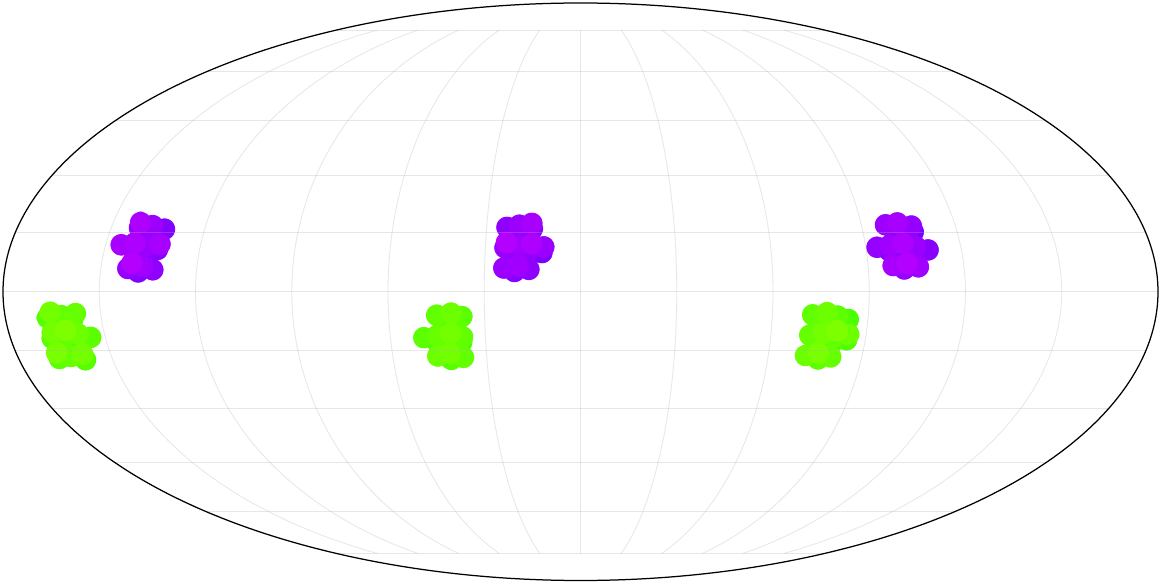} & \bandcell{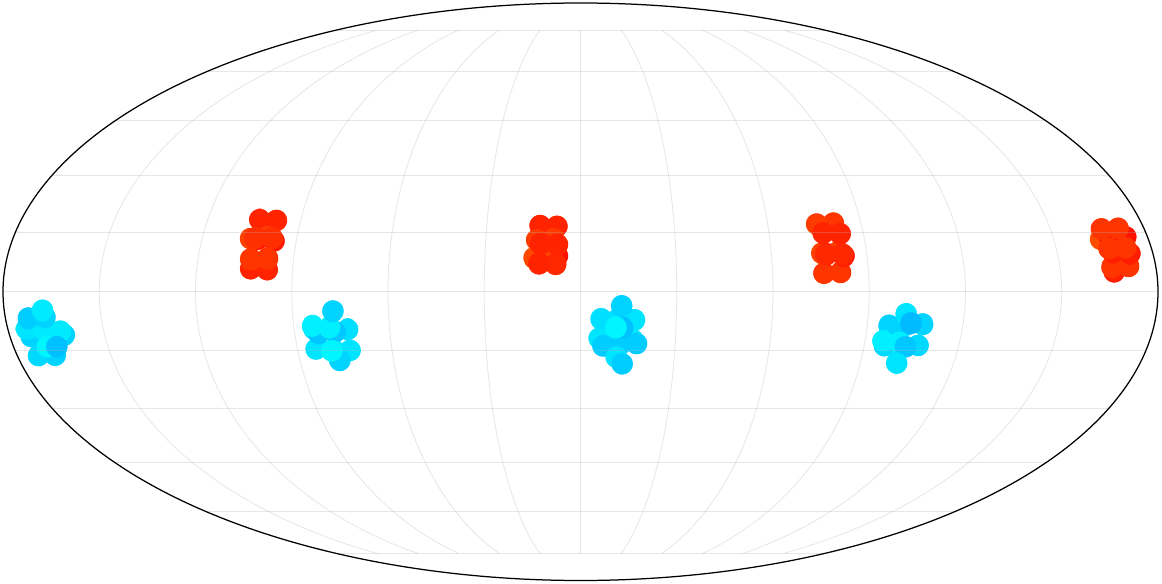} \\
        \bandrowlabel{$L_{\max}=6$} & \bandcell{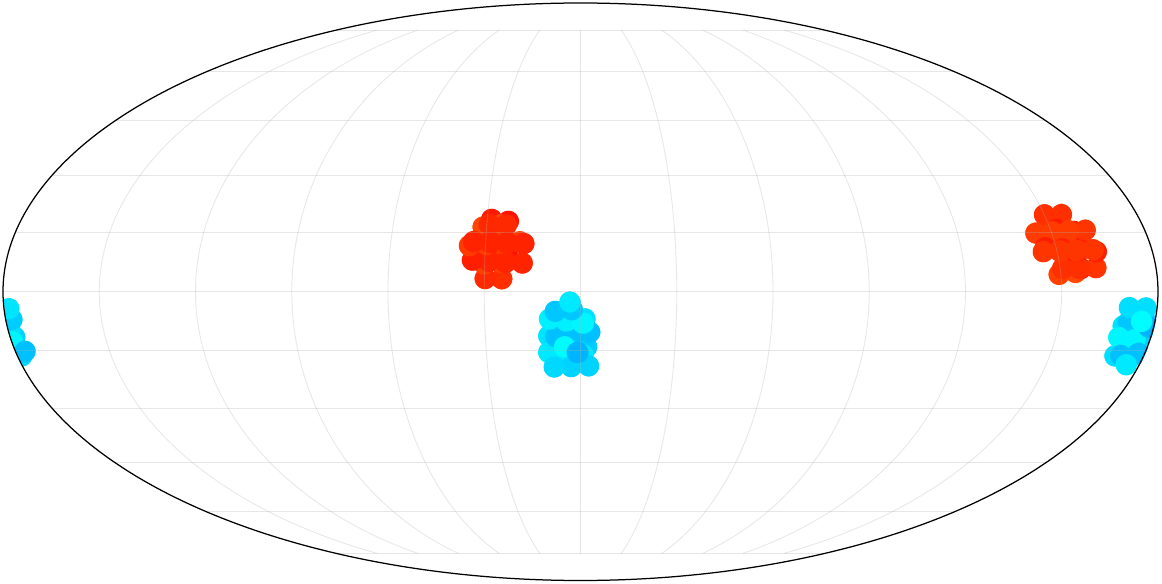} & \bandcell{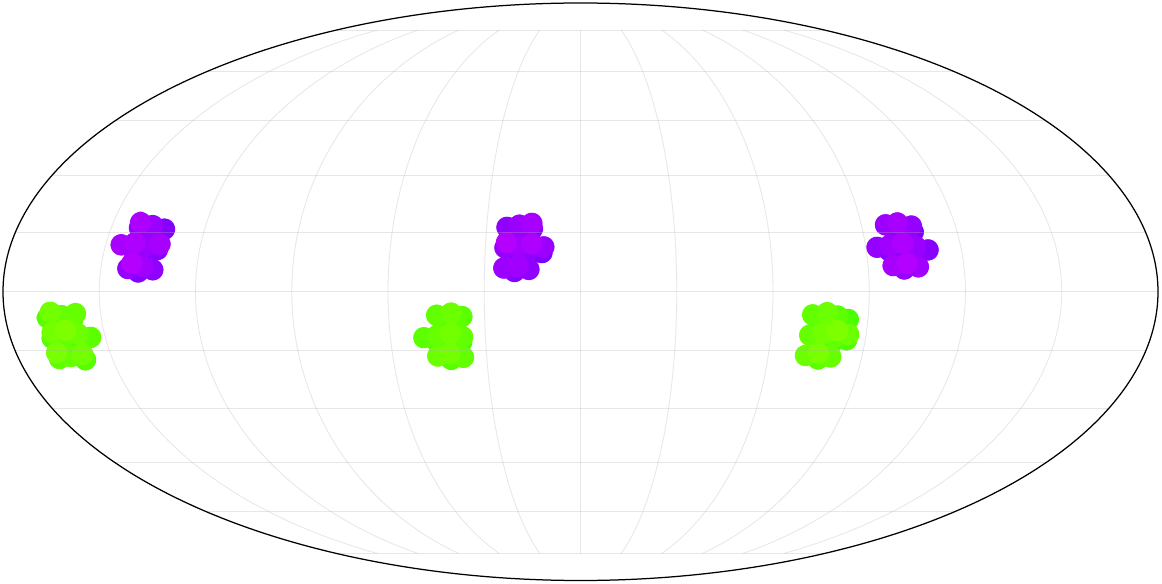} & \bandcell{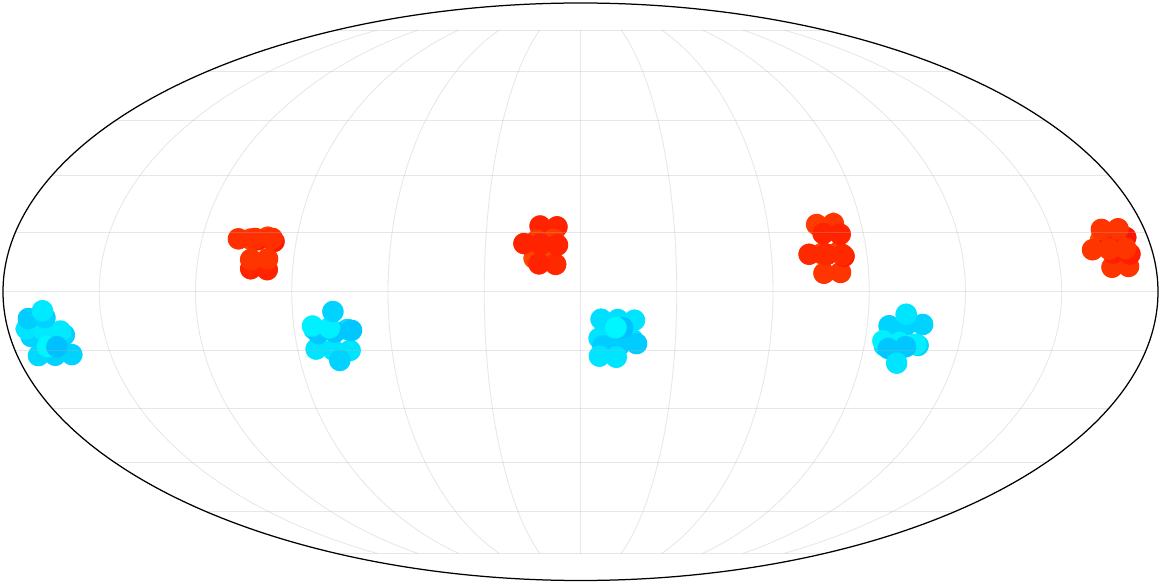} \\
    \end{tabular}
    \caption{\textbf{Band-limit gallery (3/4): $D_2$, $D_3$, and $D_4$.} Adding a flip doubles the cyclic orbit. Below $L_{\max}=n$, the target equals the truncated $O(2)$ density; at $L_{\max}=1$, it is uniform because $m_1=0$ (Table~\ref{tab:group_id}). Figure~\ref{fig:band_truncation_polyhedral} explains the rendering of uniform targets.}
    \label{fig:band_truncation_3}
\end{figure}

\begin{figure}[!htbp]
    \centering
    \setlength{\tabcolsep}{4pt}
    \renewcommand{\arraystretch}{1.45}
    \begin{tabular}{c *{3}{>{\centering\arraybackslash}m{\bandcellwidth}}}
        \bandwheel & \footnotesize $D_{5}$ & \footnotesize $D_{6}$ & \footnotesize $SO(2)$ \\
        \bandrowlabel{Input} & \bandpcd{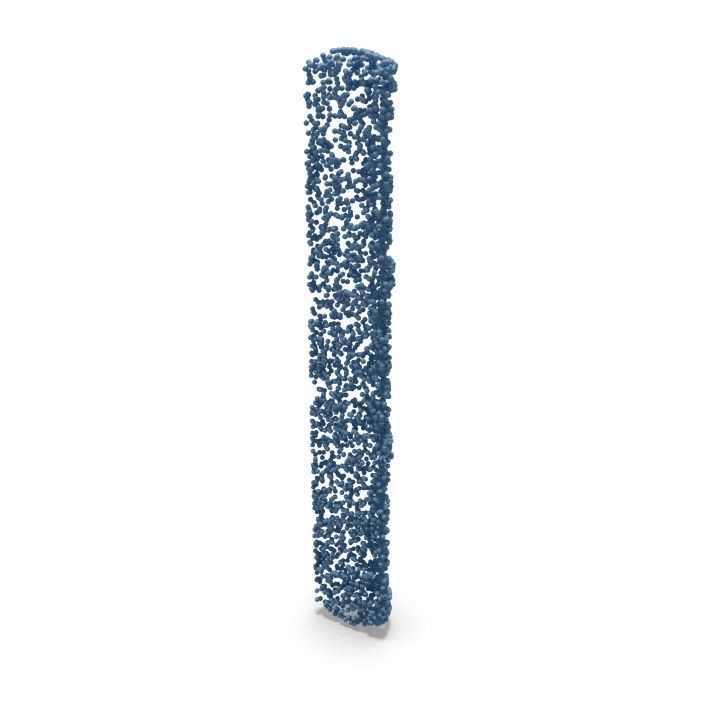} & \bandpcd{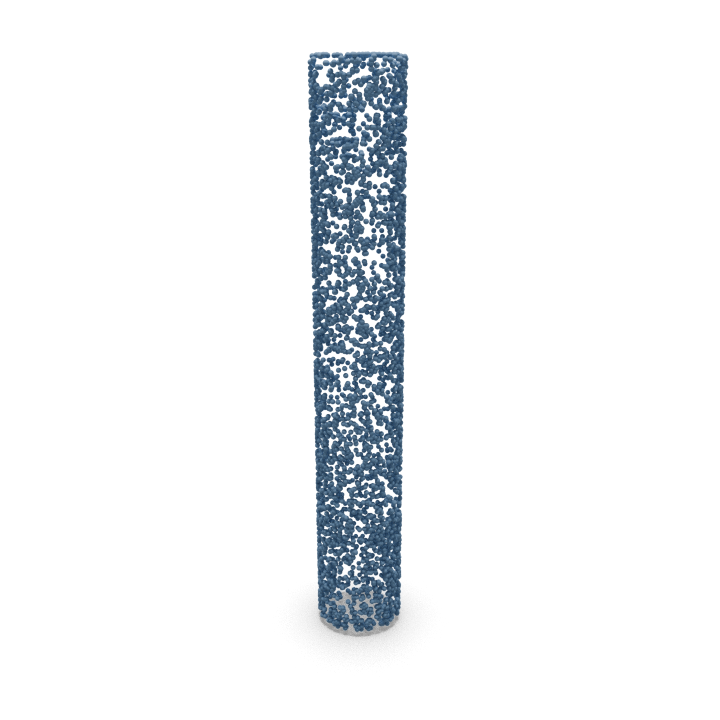} & \bandpcd{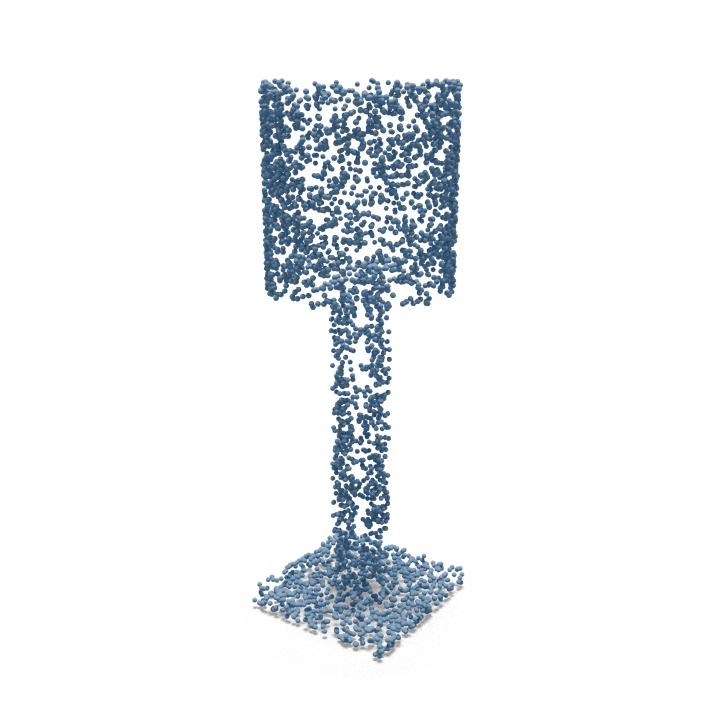} \\
        \bandrowlabel{$L_{\max}=1$} & \bandcell{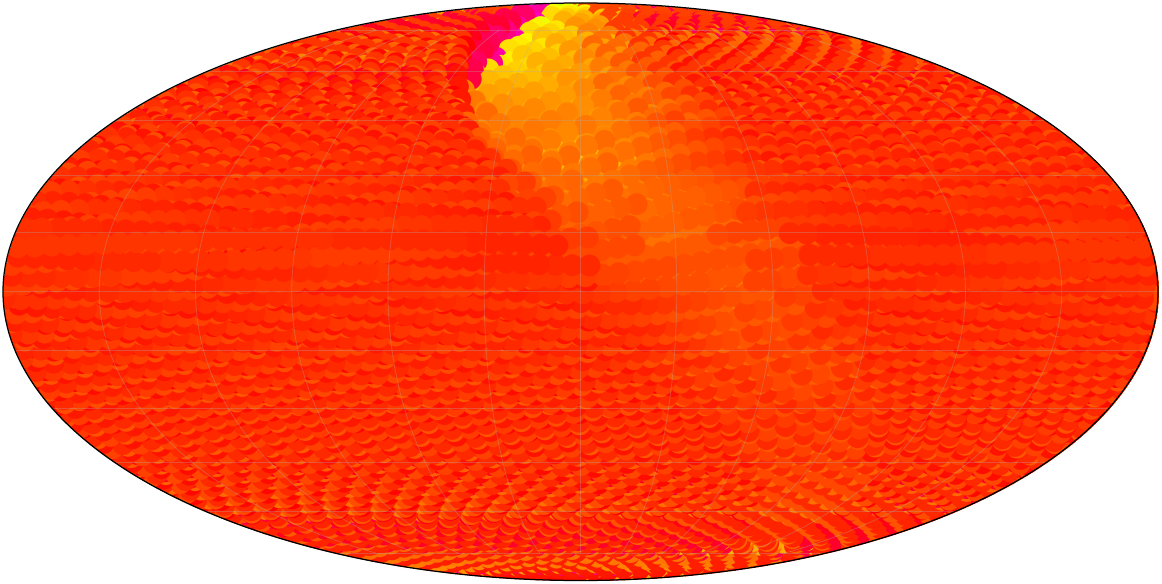} & \bandcell{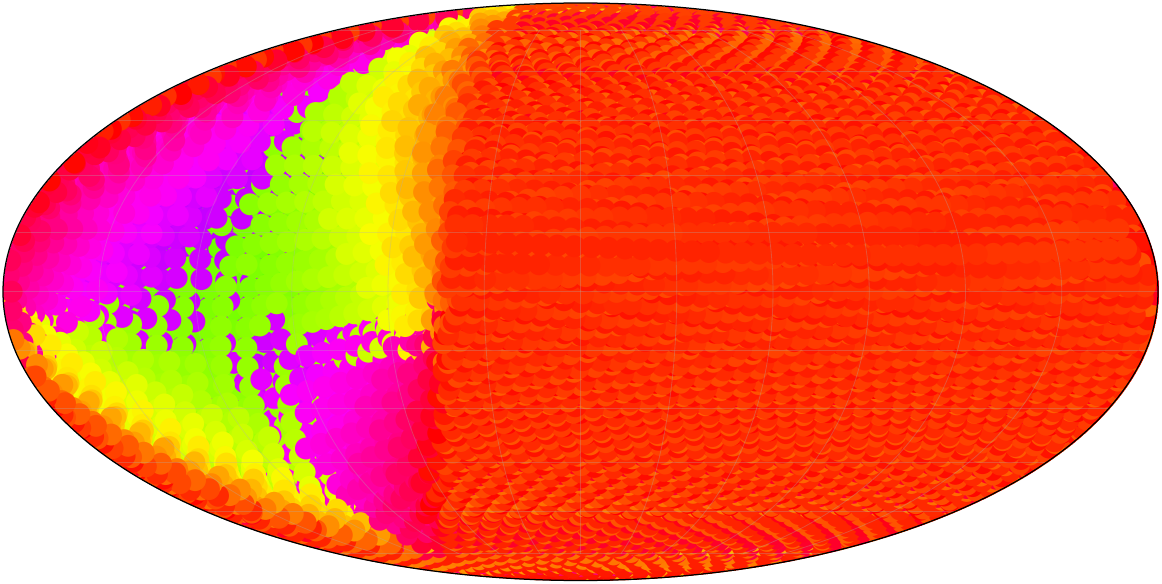} & \bandcell{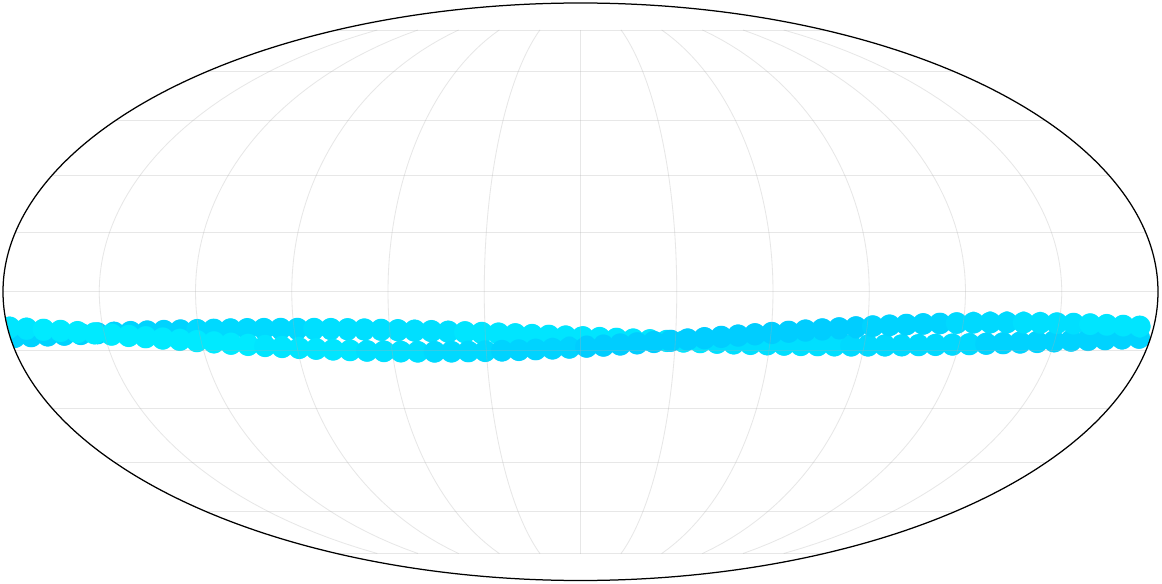} \\
        \bandrowlabel{$L_{\max}=2$} & \bandcell{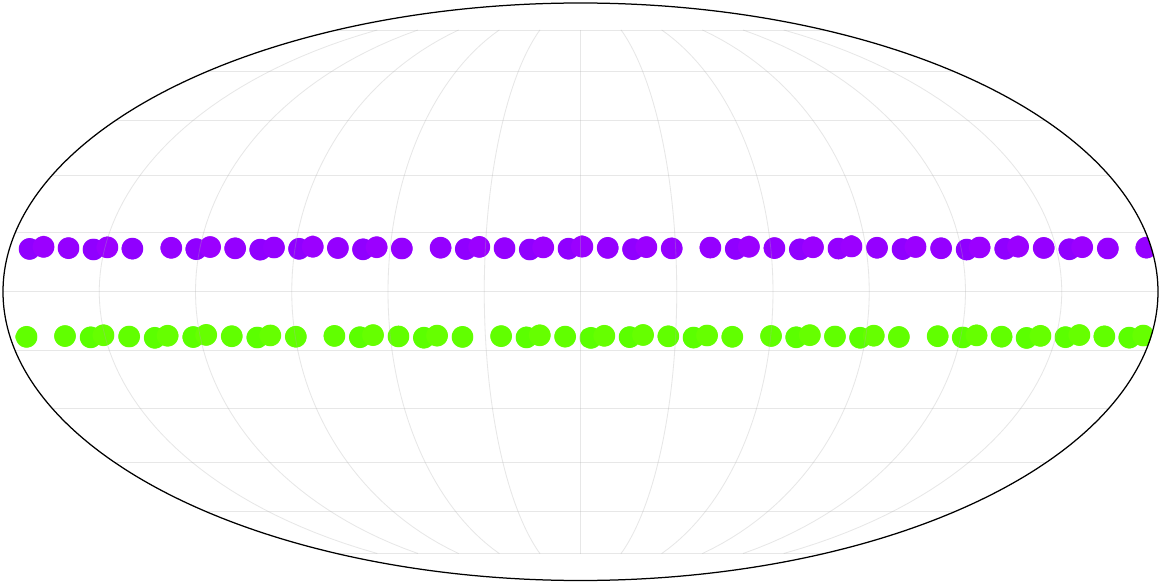} & \bandcell{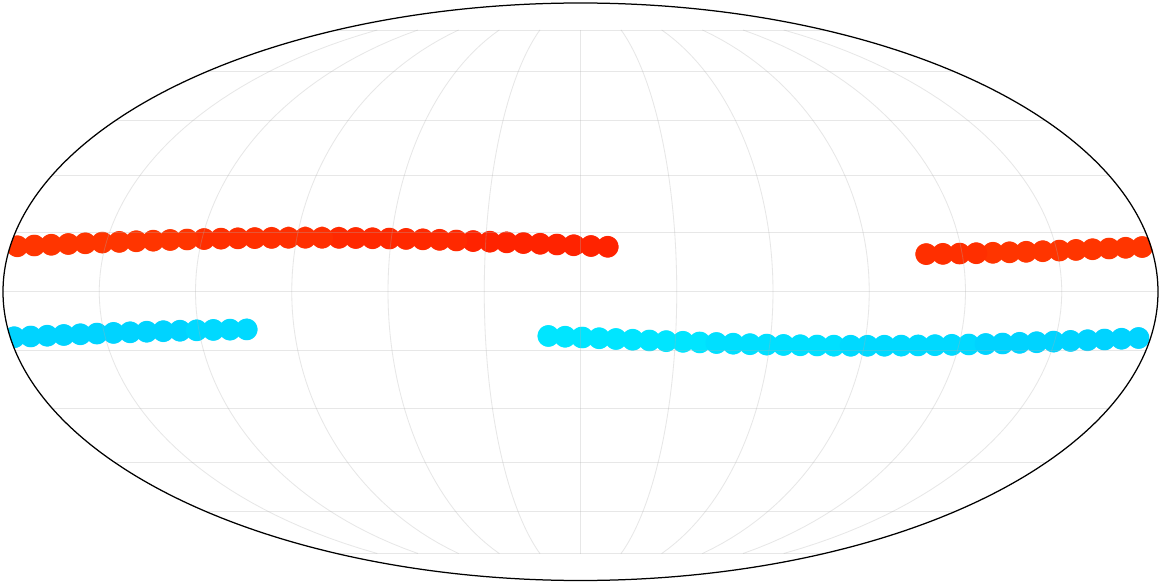} & \bandcell{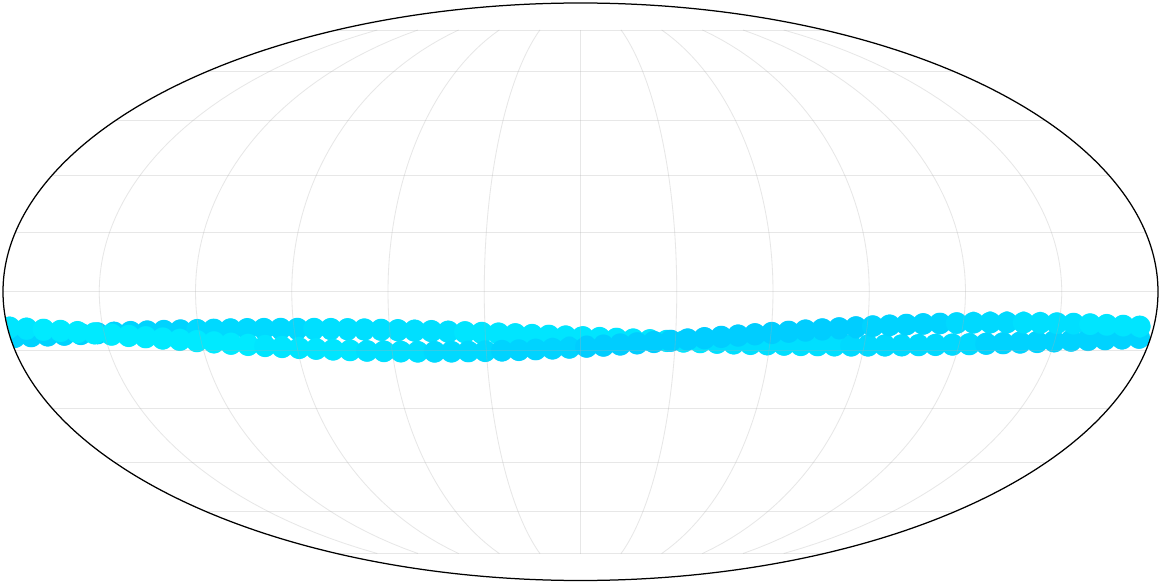} \\
        \bandrowlabel{$L_{\max}=3$} & \bandcell{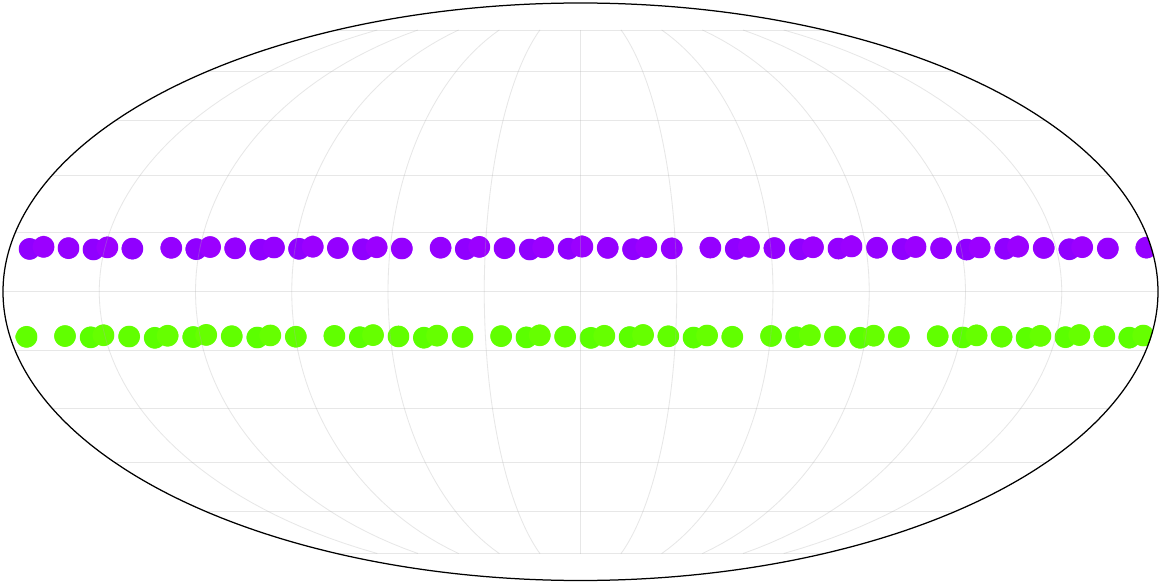} & \bandcell{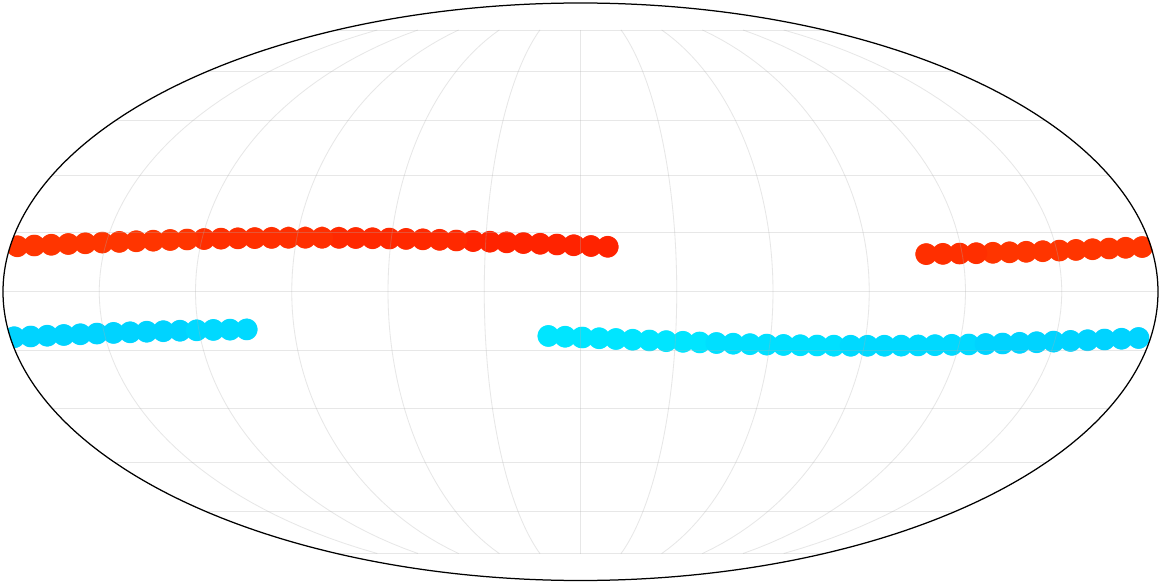} & \bandcell{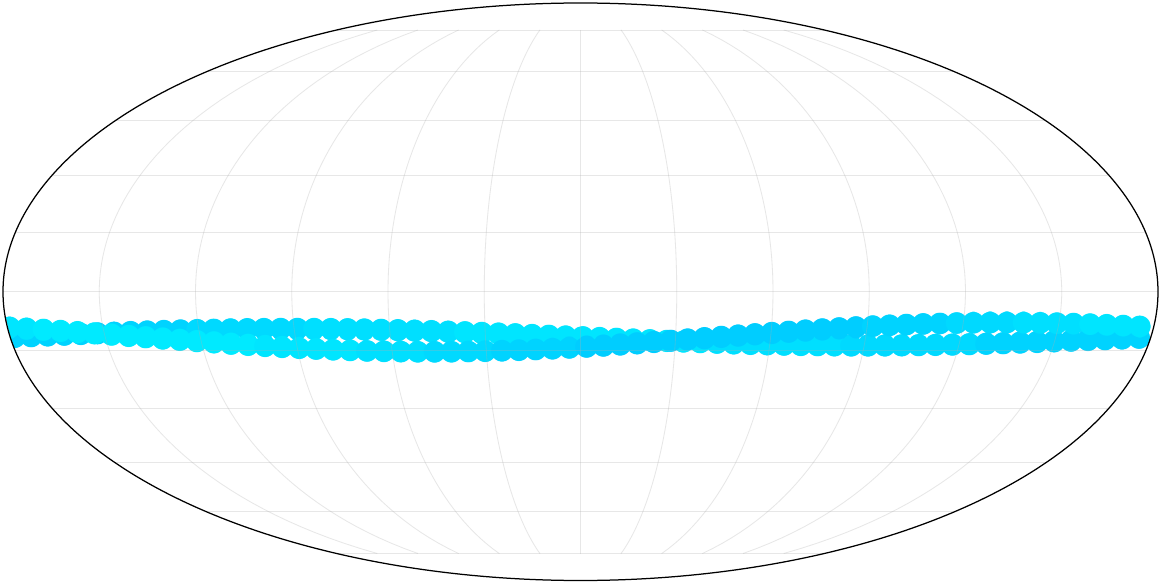} \\
        \bandrowlabel{$L_{\max}=4$} & \bandcell{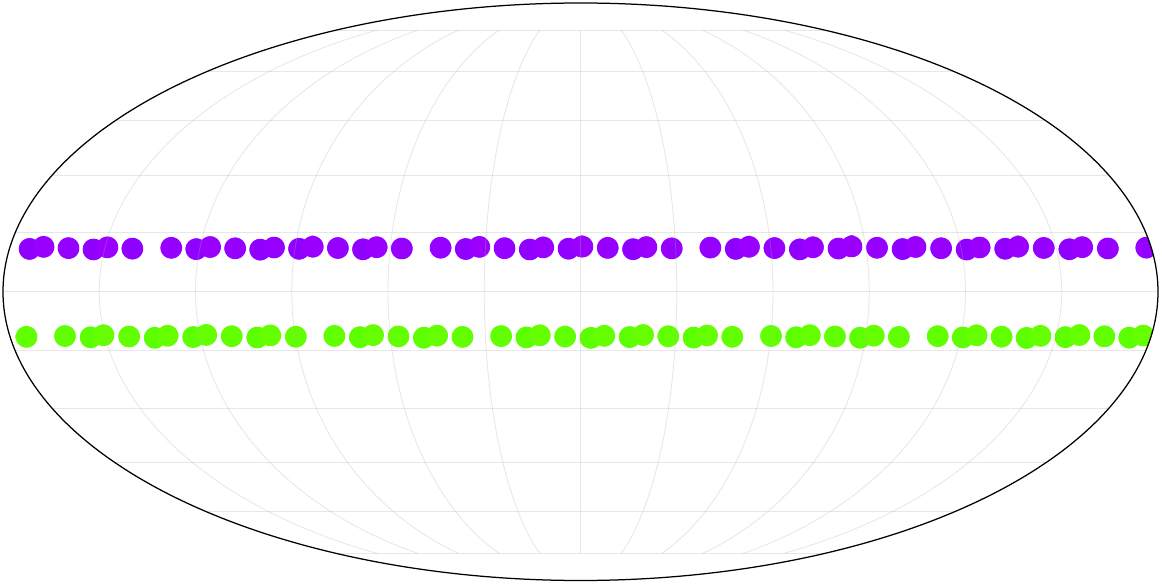} & \bandcell{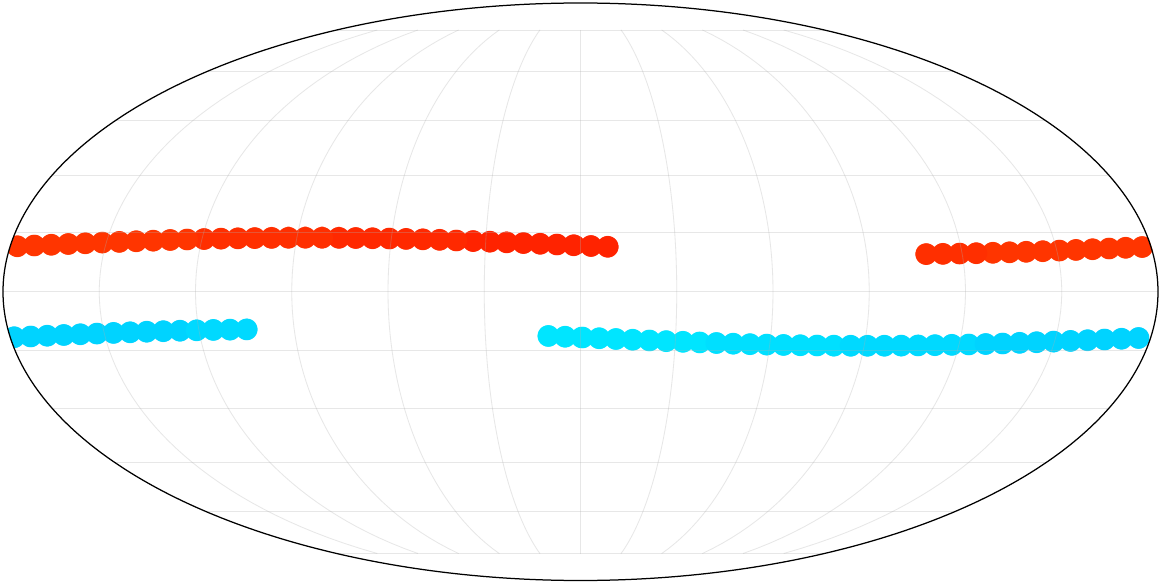} & \bandcell{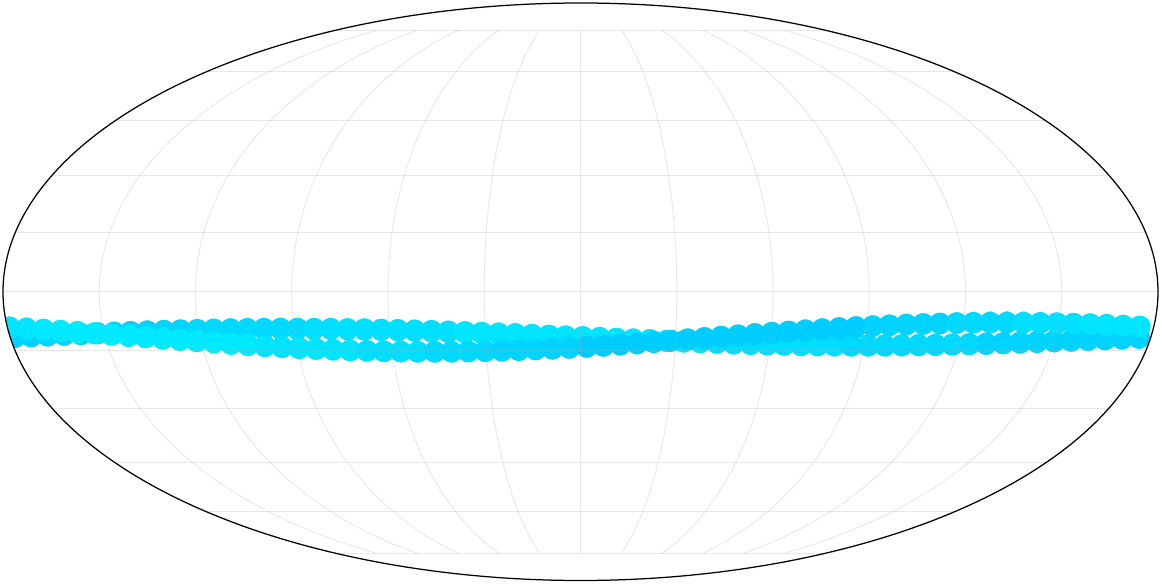} \\
        \bandrowlabel{$L_{\max}=5$} & \bandcell{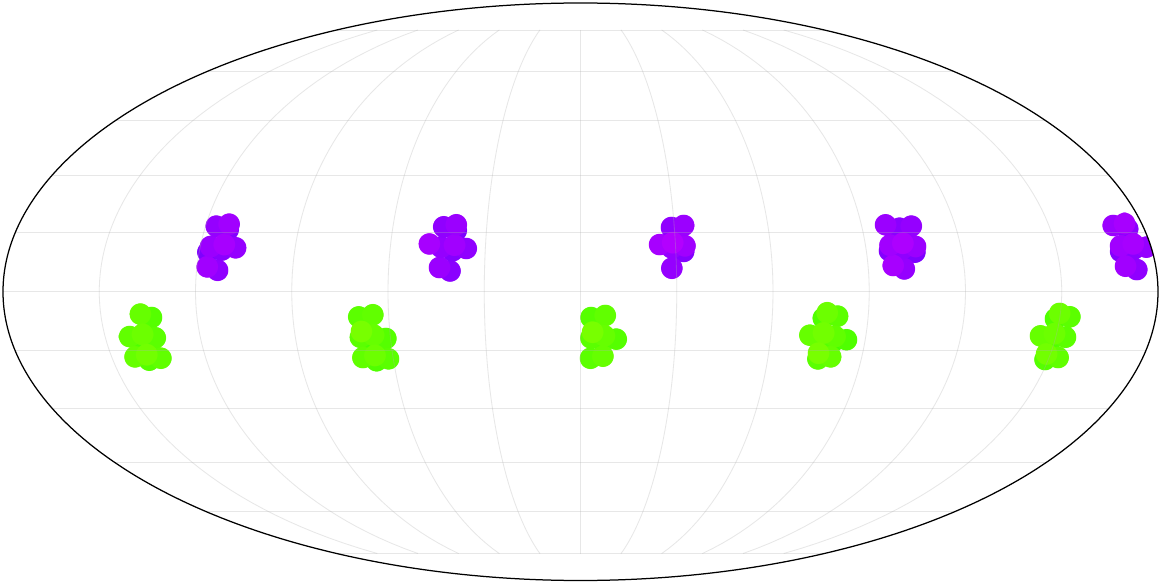} & \bandcell{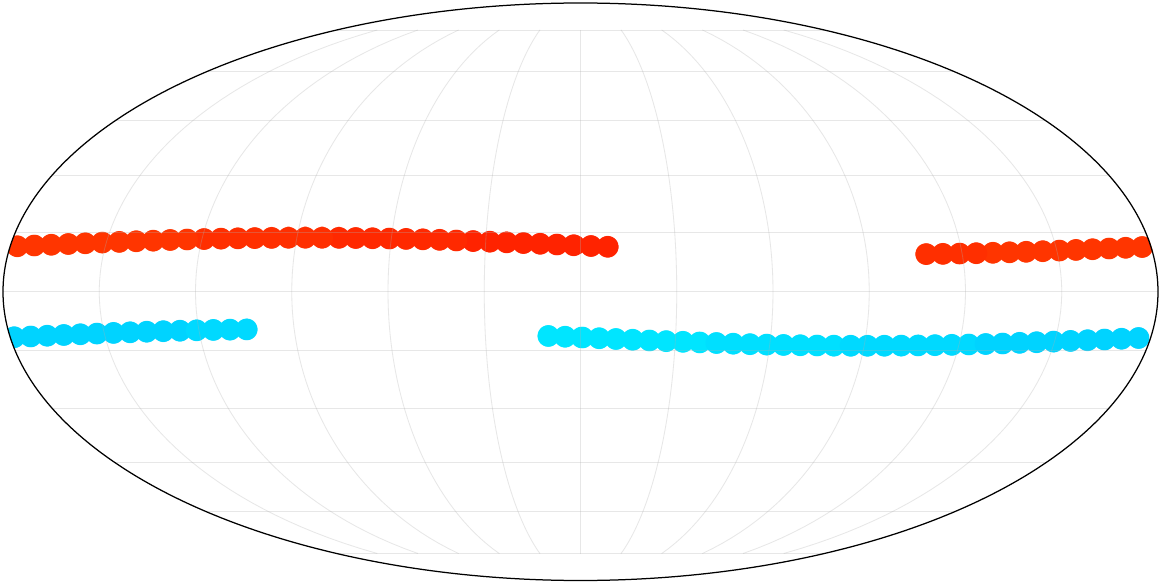} & \bandcell{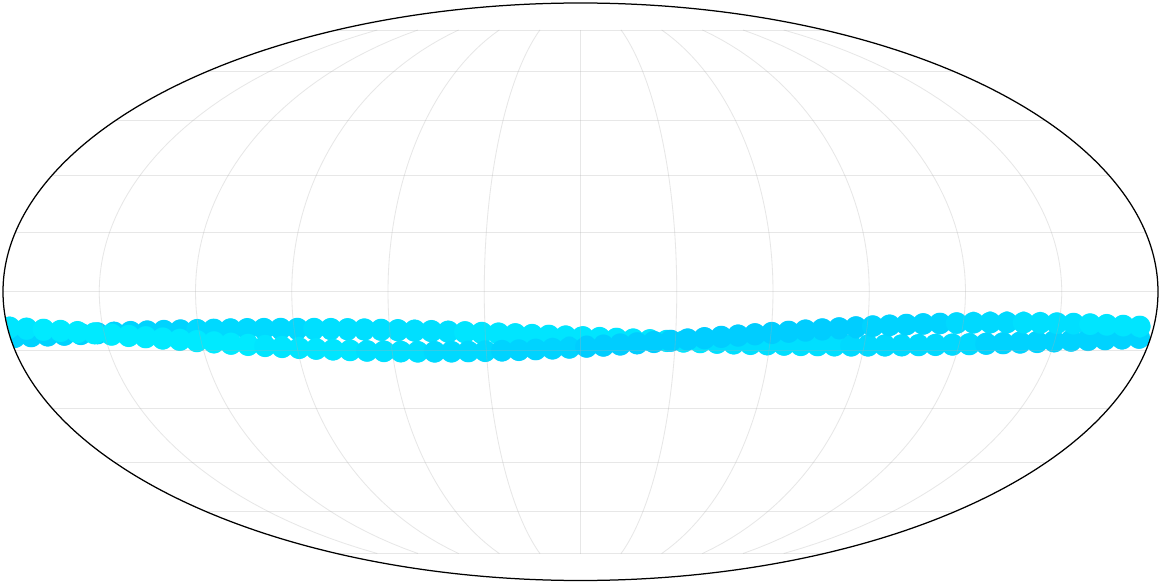} \\
        \bandrowlabel{$L_{\max}=6$} & \bandcell{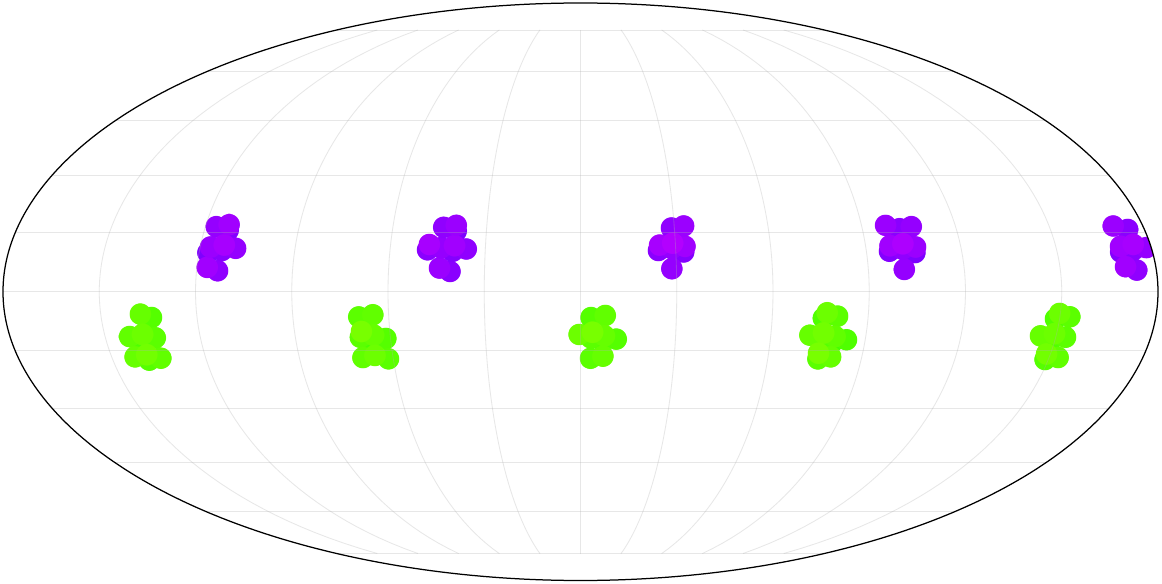} & \bandcell{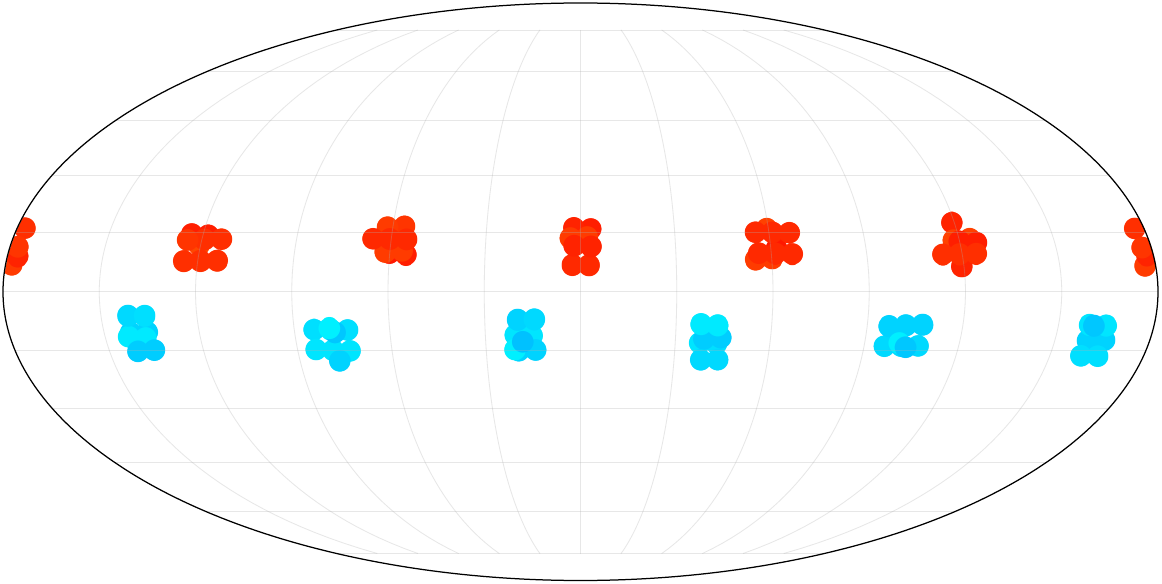} & \bandcell{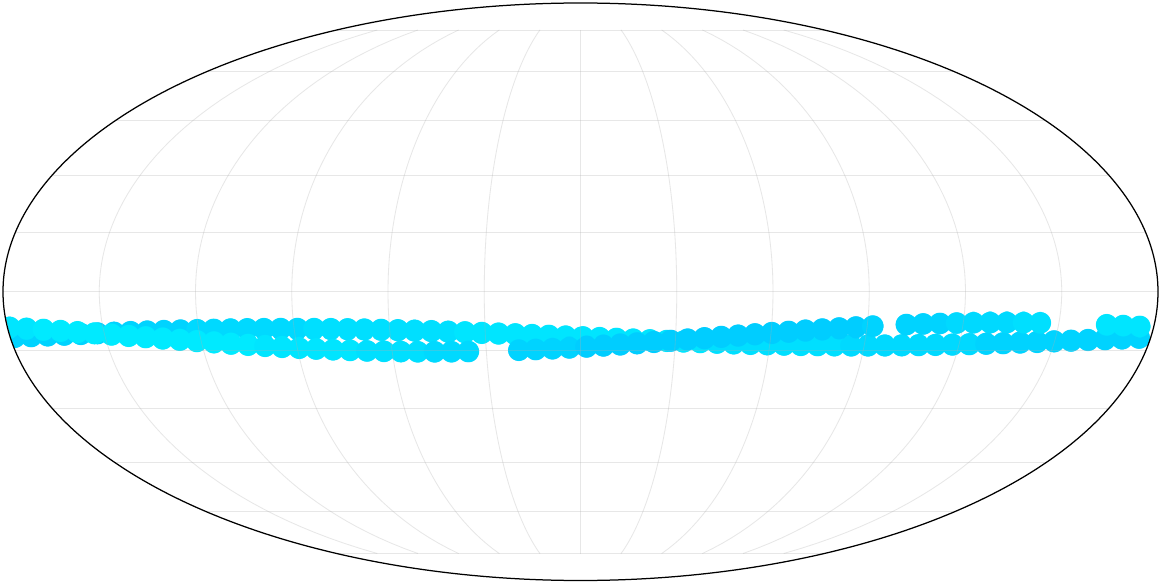} \\
    \end{tabular}
    \caption{\textbf{Band-limit gallery (4/4): $D_5$, $D_6$, and $SO(2)$.} The final column shows the analytic $SO(2)$ target using the round-shade lamp from Fig.~\ref{fig:qualitative}. Our finite vocabulary assigns this shape $C_6$, whose truncated target equals $SO(2)$ below degree~6. More generally, $C_n$ and $D_n$ targets coincide with their continuous counterparts below degree~$n$. At $L_{\max}=1$, the $D_n$ targets are uniform ($m_1=0$; Table~\ref{tab:group_id}); Fig.~\ref{fig:band_truncation_polyhedral} explains the artifacts that arise when rendering these uniform densities.}
    \label{fig:band_truncation_4}
\end{figure}

\FloatBarrier

\FloatBarrier
\subsection{Band-limit gallery of the polyhedral groups}
\label{appendix:polyhedral_gallery}

Although $T$, $O$, and $I$ lie outside the labeling vocabulary and are not exact symmetries of the scanned shapes (Appendix~\ref{appendix:sym_stats}), the representation can express them.
Targets constructed directly from these groups first resolve $T$ at $L_{\max} = 3$, $O$ at $L_{\max} = 4$, and $I$ at $L_{\max} = 6$.

\begin{figure}[!htbp]
    \centering
    \setlength{\tabcolsep}{4pt}
    \renewcommand{\arraystretch}{1.45}
    \begin{tabular}{c *{3}{>{\centering\arraybackslash}m{\bandcellwidth}}}
        \bandwheel  & \footnotesize $T$ & \footnotesize $O$ & \footnotesize $I$ \\
        \bandrowlabel{Input} & \bandpcd{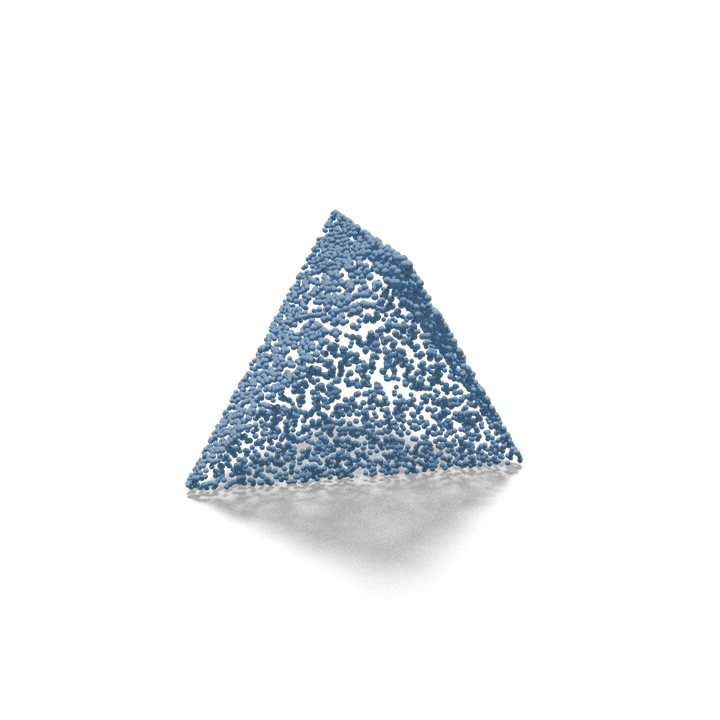} & \bandpcd{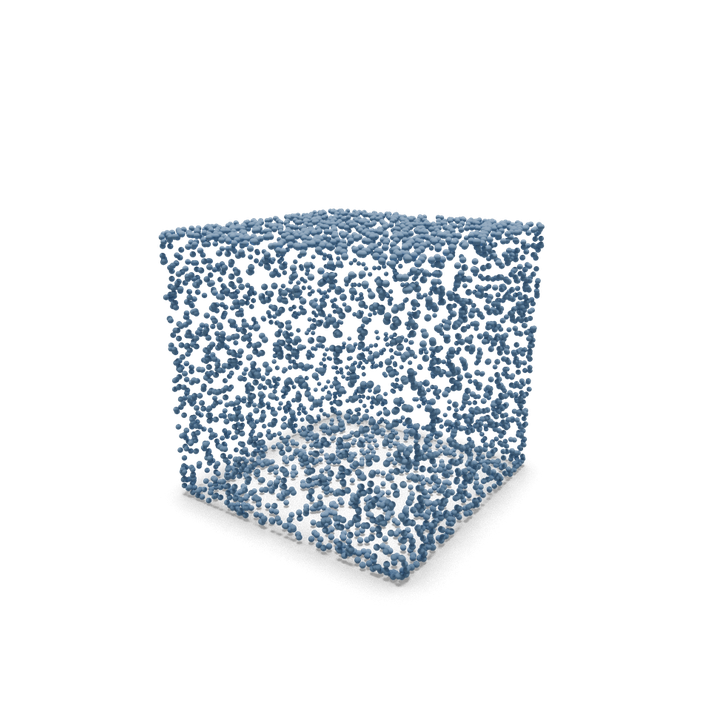} & \bandpcd{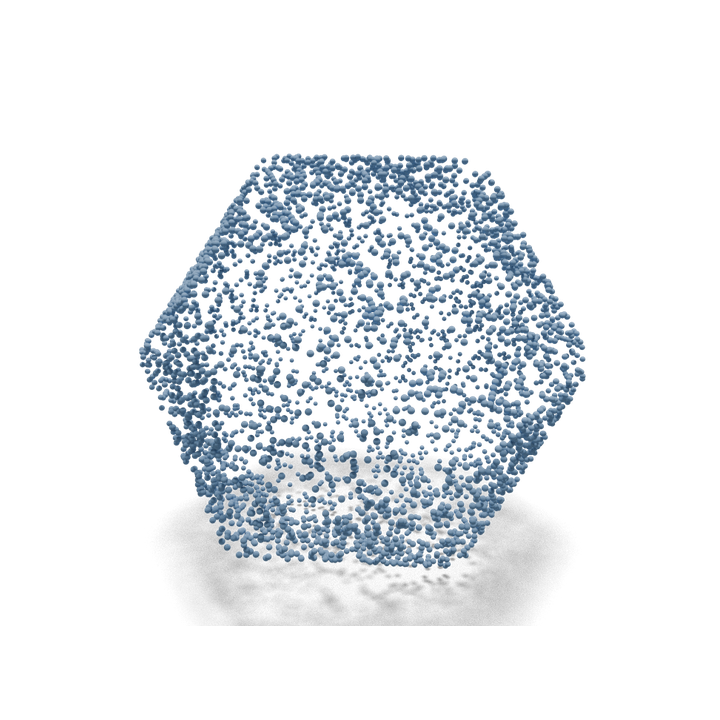} \\
        \bandrowlabel{$L_{\max}=1$} & \bandcell{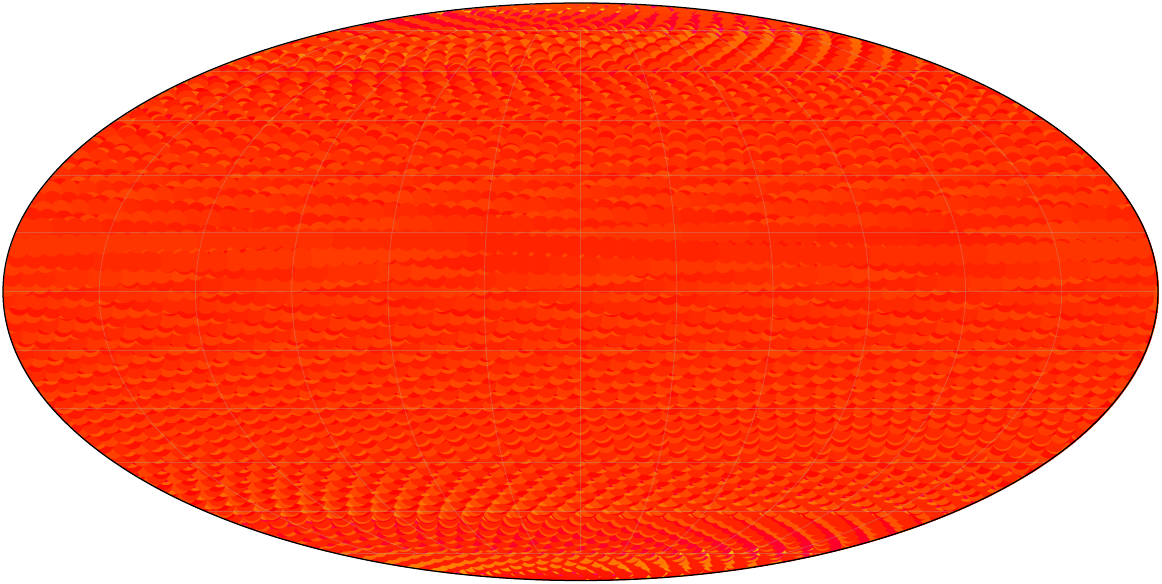} & \bandcell{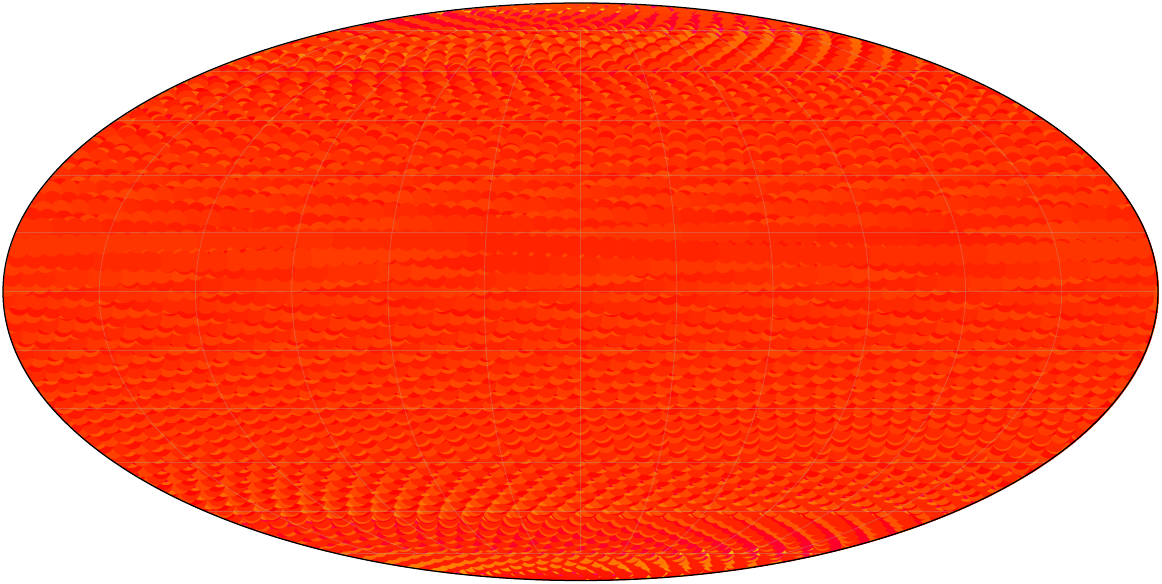} & \bandcell{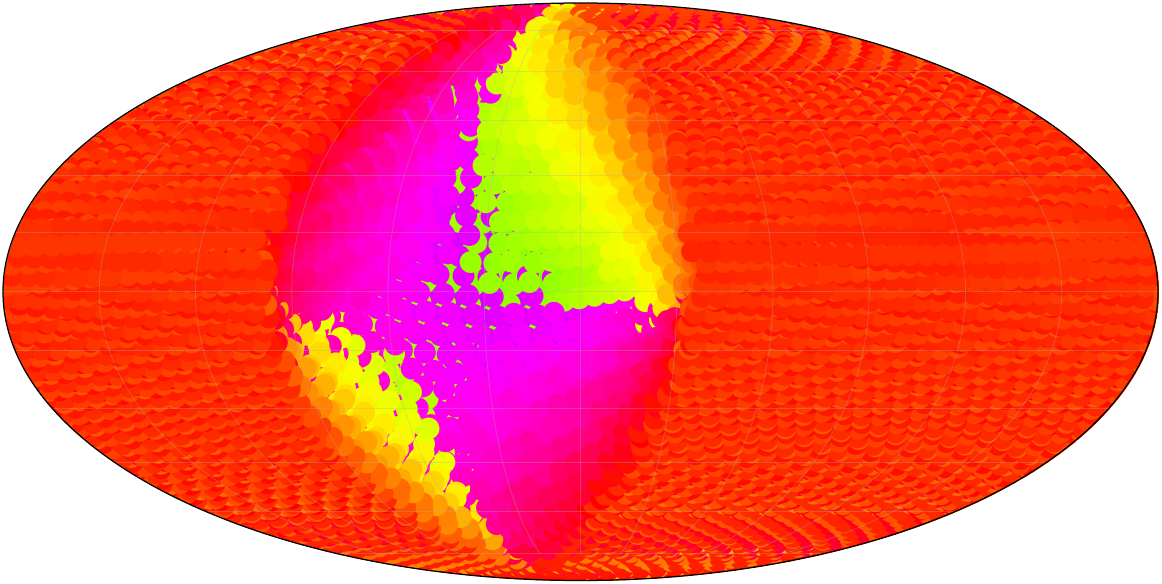} \\
        \bandrowlabel{$L_{\max}=2$} & \bandcell{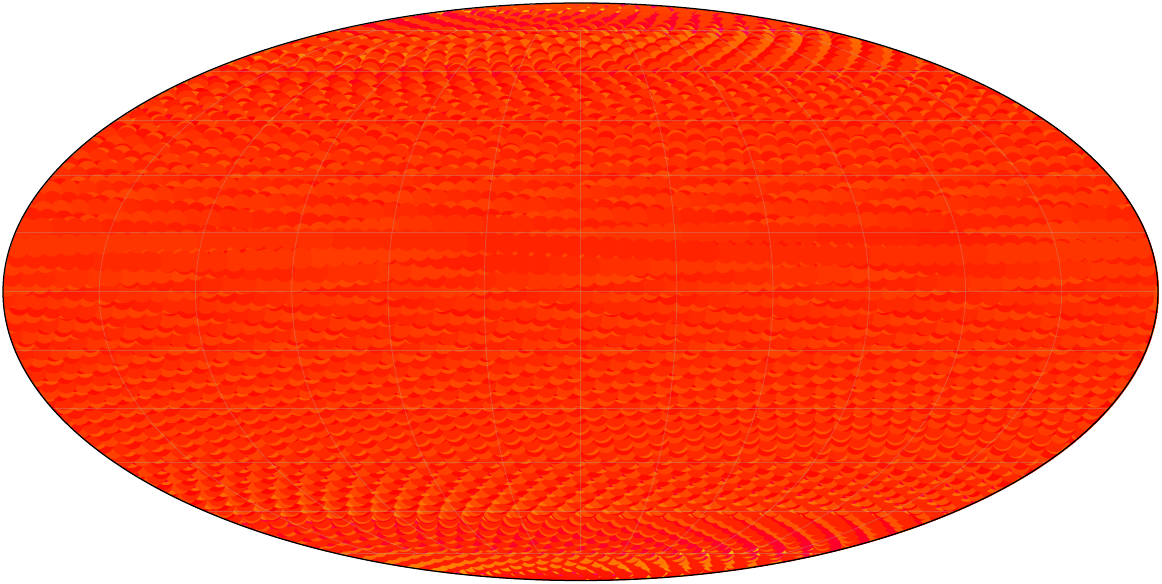} & \bandcell{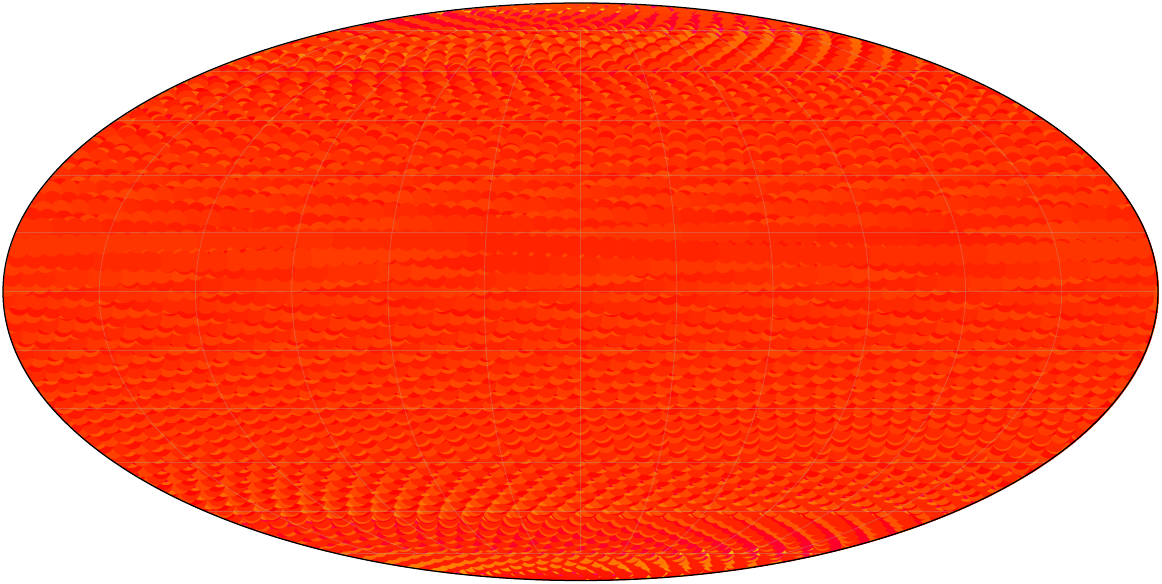} & \bandcell{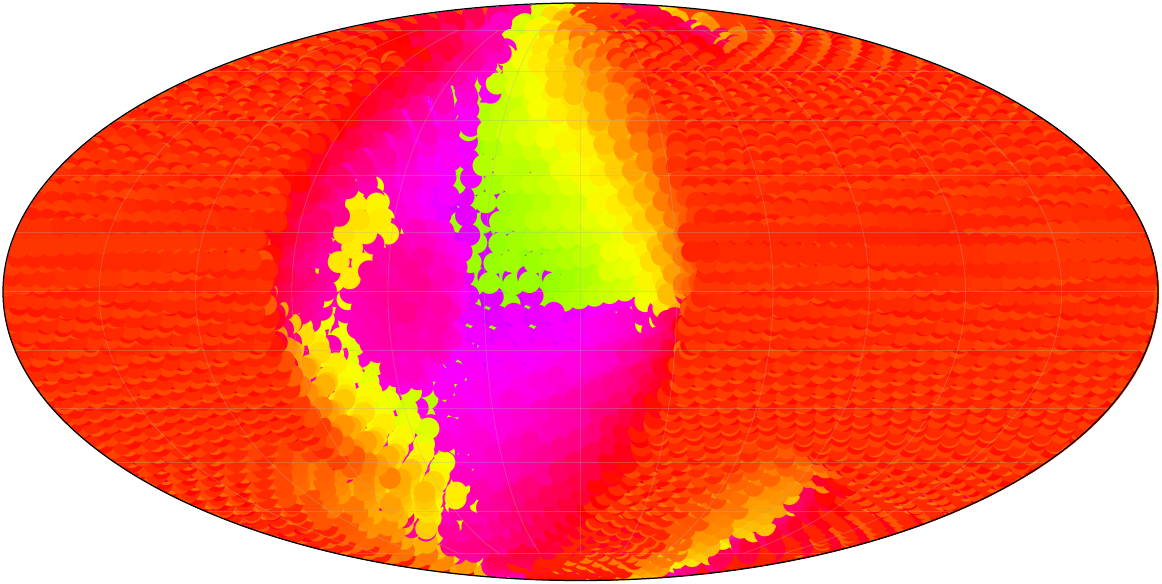} \\
        \bandrowlabel{$L_{\max}=3$} & \bandcell{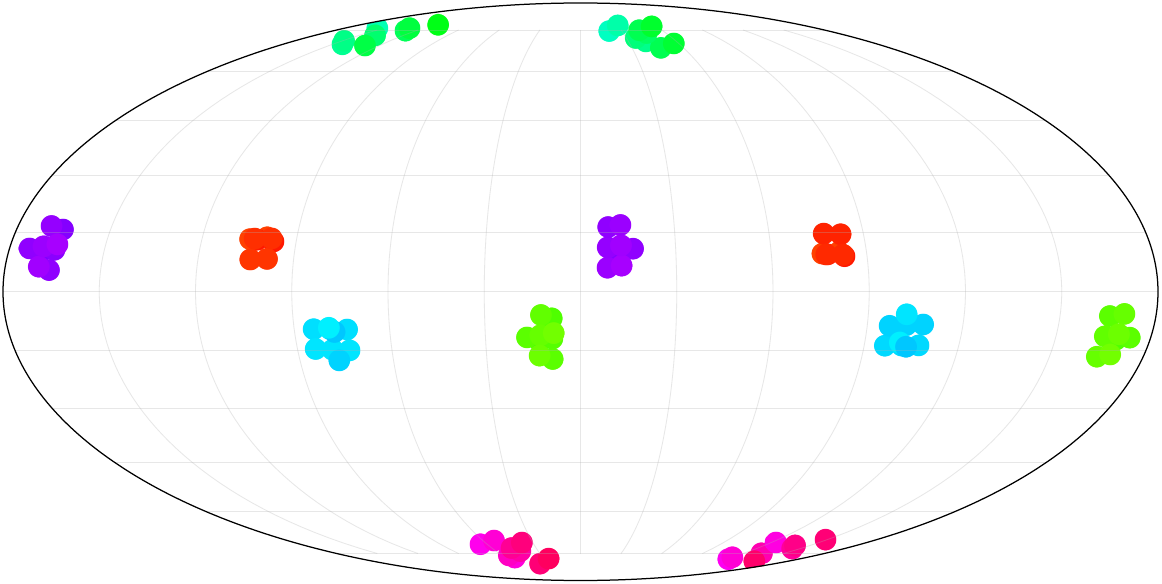} & \bandcell{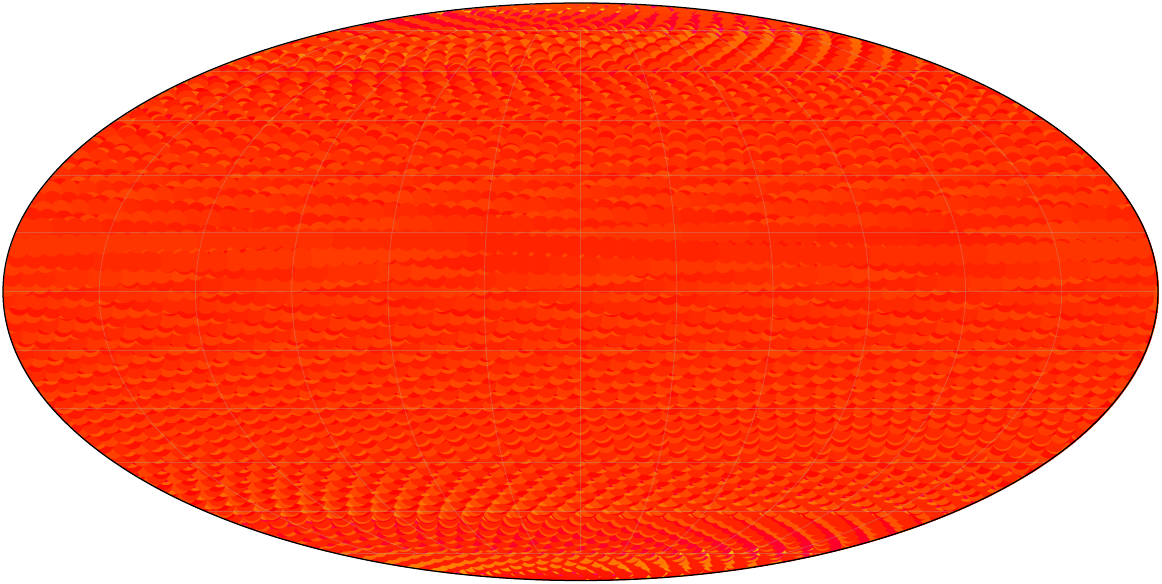} & \bandcell{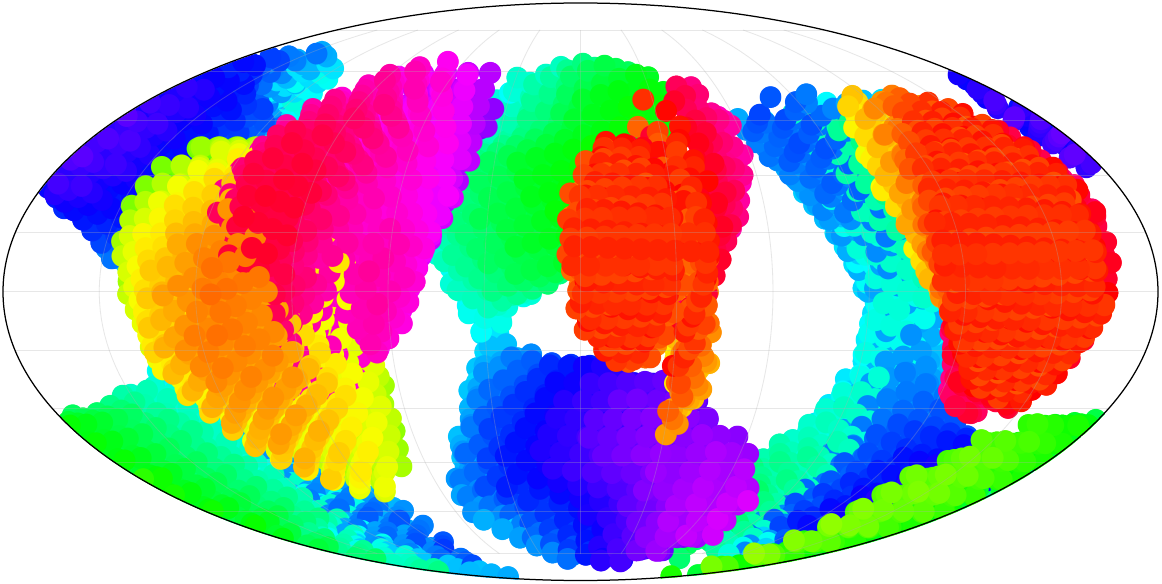} \\
        \bandrowlabel{$L_{\max}=4$} & \bandcell{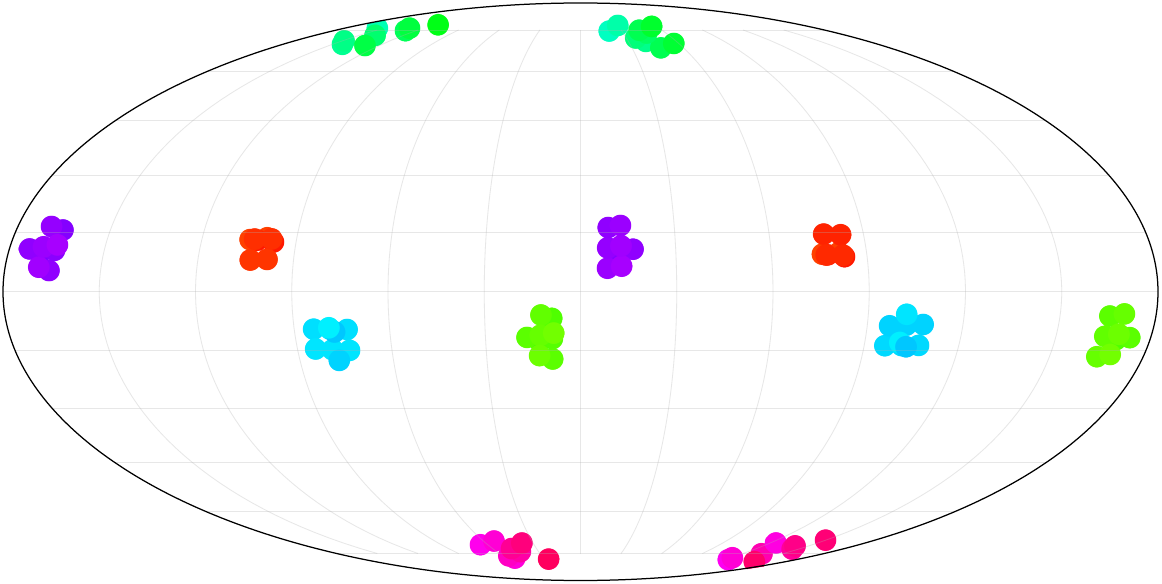} & \bandcell{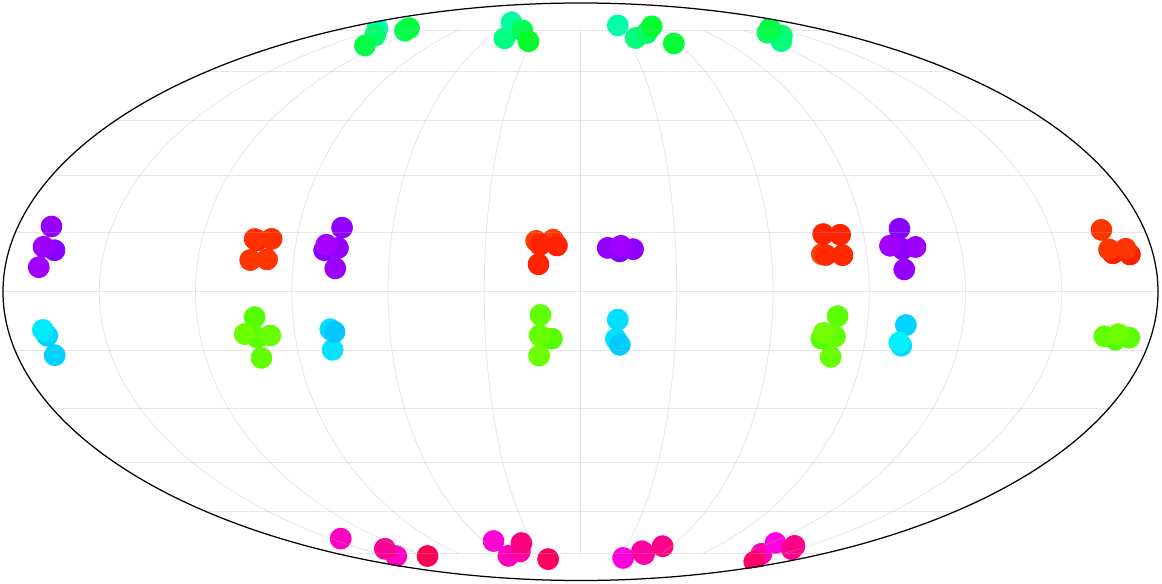} & \bandcell{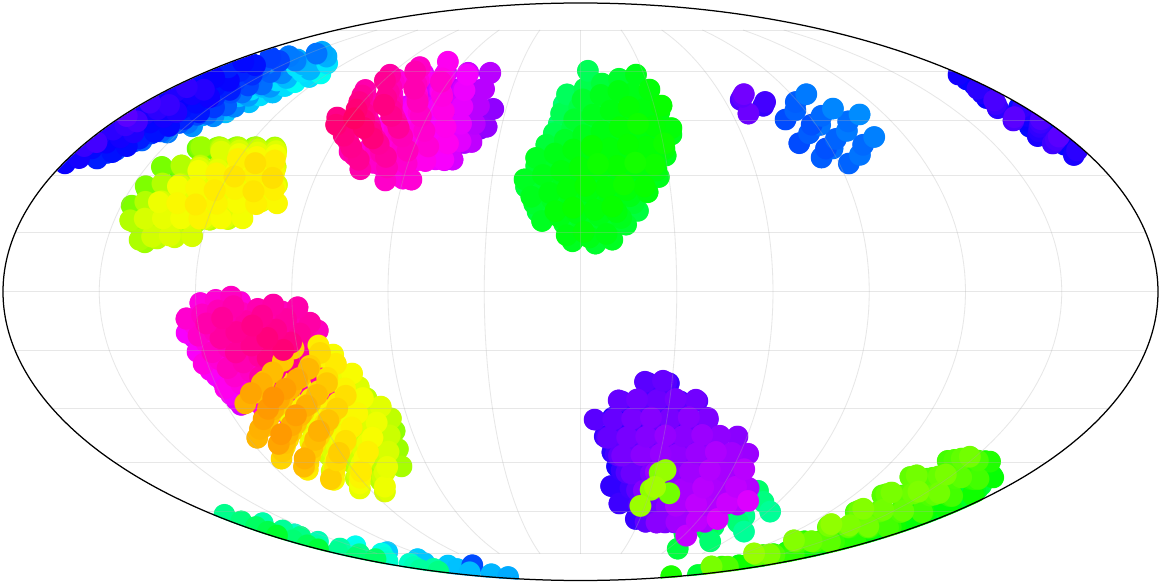} \\
        \bandrowlabel{$L_{\max}=5$} & \bandcell{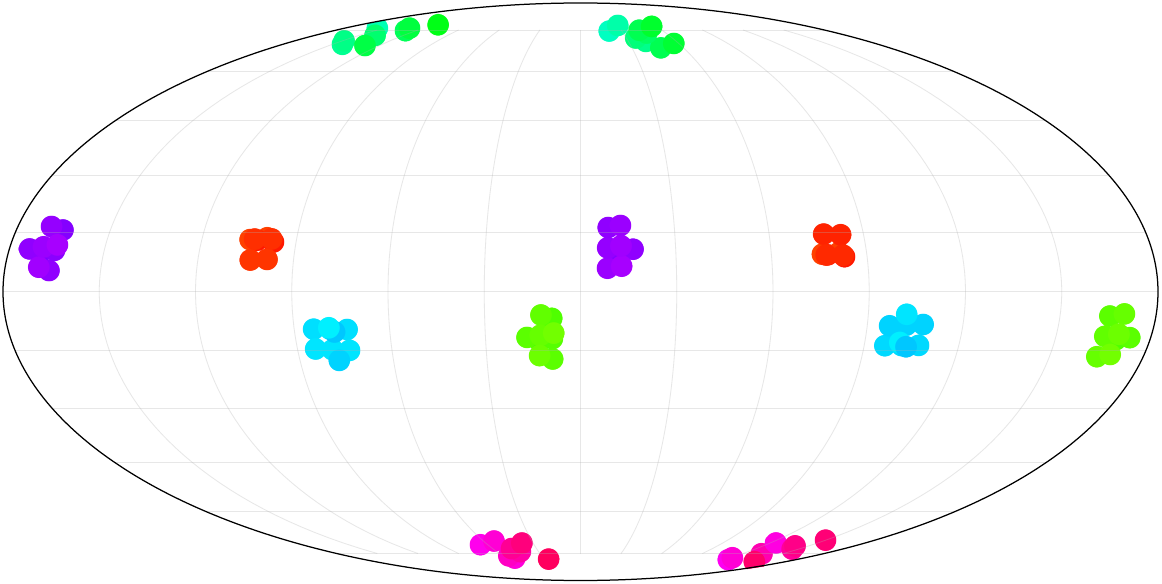} & \bandcell{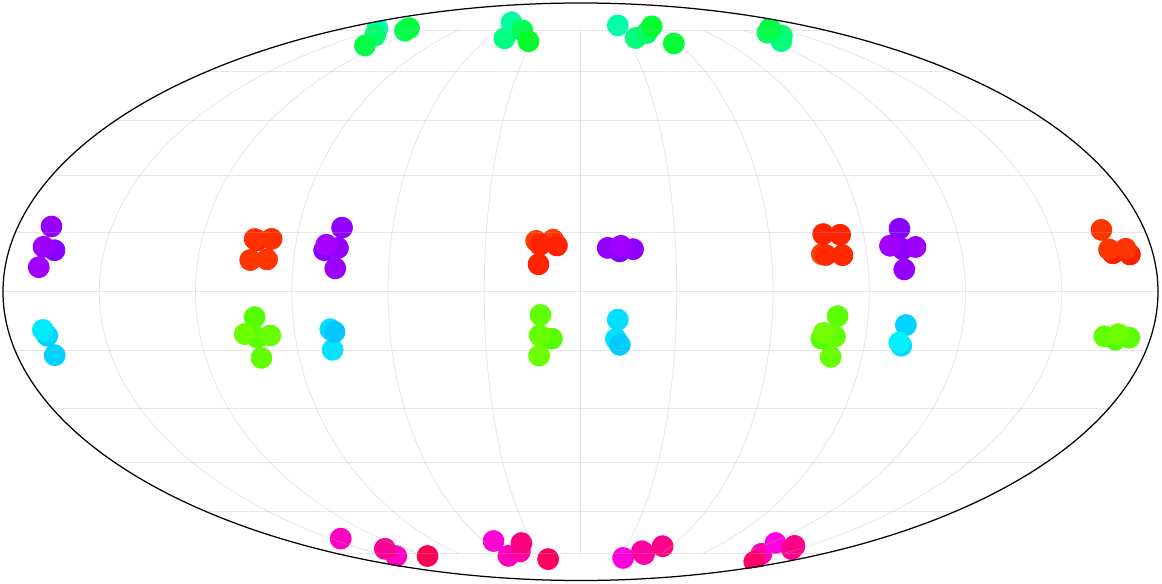} & \bandcell{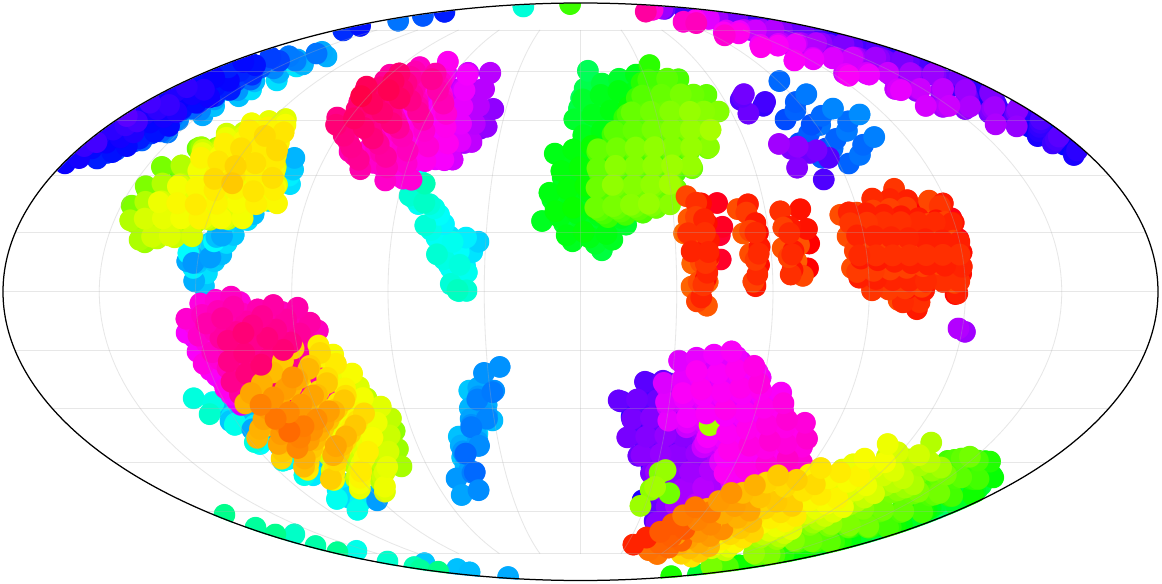} \\
        \bandrowlabel{$L_{\max}=6$} & \bandcell{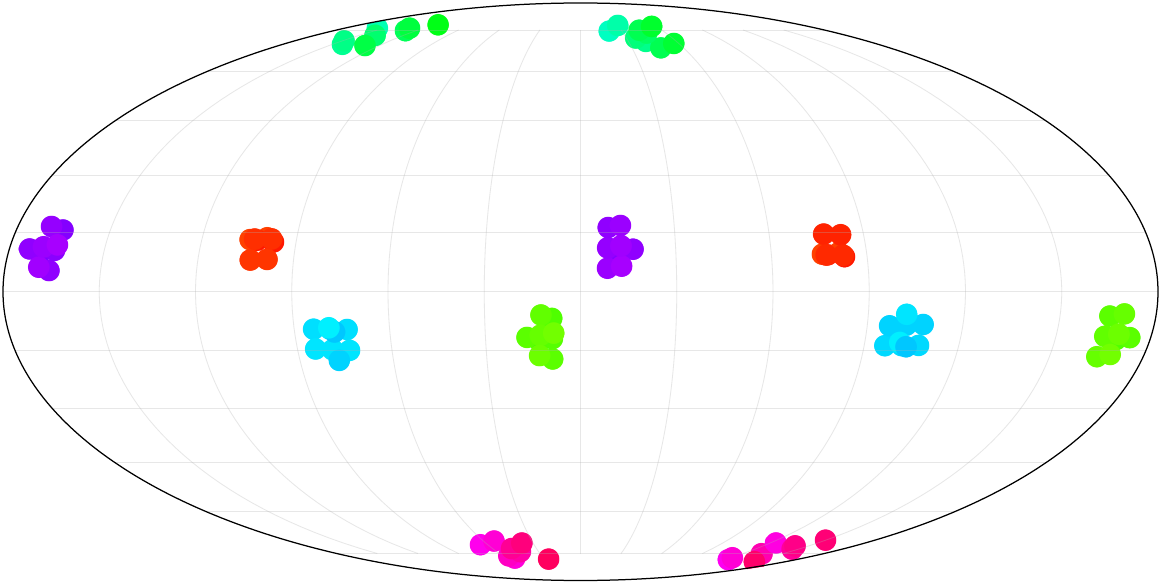} & \bandcell{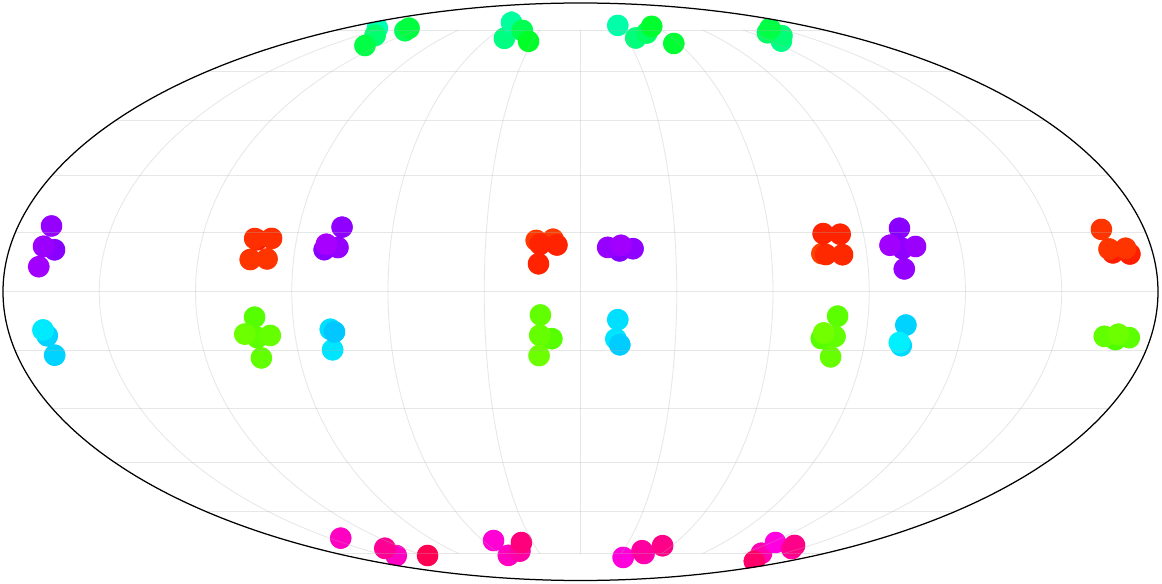} & \bandcell{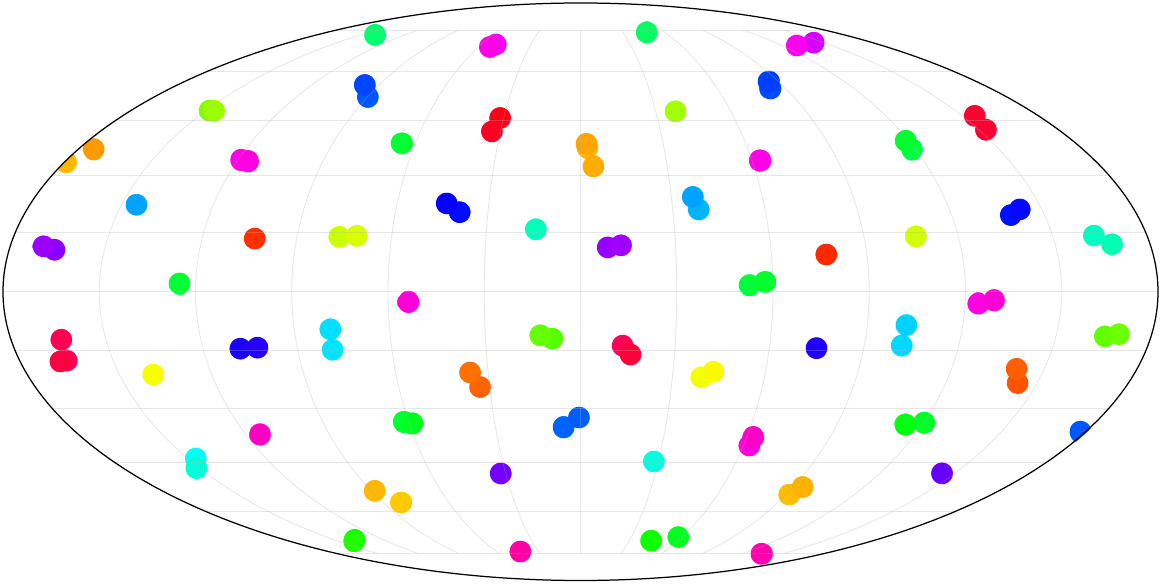} \\
    \end{tabular}
    \caption{\textbf{Polyhedral band-limit gallery: $T$, $O$, and $I$.} Synthetic tetrahedral, cubic, and icosahedral solids use group-derived targets with $\sigma=0.2$, rendered as in Fig.~\ref{fig:qualitative}. Their orbits resolve at $L_{\max}=3$, $4$, and $6$, respectively (Table~\ref{tab:group_id}). Below these degrees, the targets are uniform. The renderer's top-0.1\% cutoff then retains either all overlapping points, showing the last-drawn tilt color, or points selected by numerical noise. The resulting blobs and patches are rendering artifacts, not modes.}
    \label{fig:band_truncation_polyhedral}
\end{figure}

\FloatBarrier

\clearpage
\subsection{Gallery of random test samples}
\label{appendix:samples}

\begin{figure}[!htbp]
    \centering
    \includegraphics[scale=0.977]{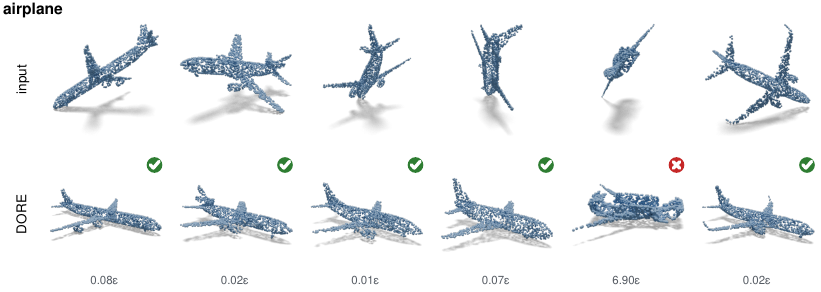}\\[26pt]
    \includegraphics[scale=0.977]{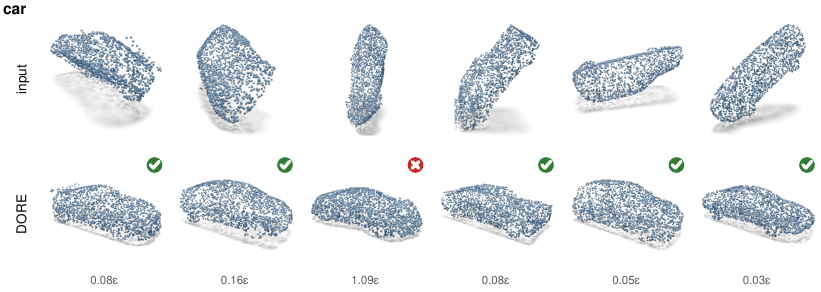}\\[26pt]
    \includegraphics[scale=0.977]{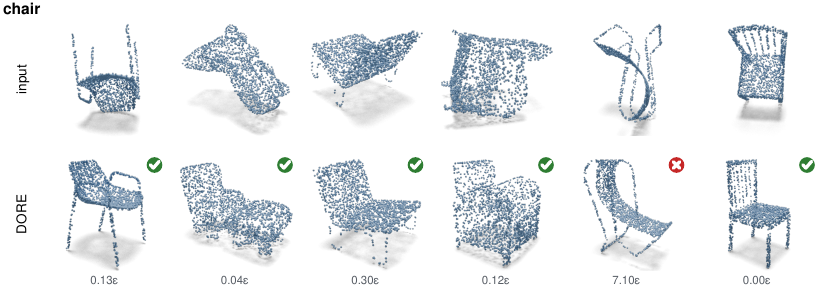}
    \caption{\textbf{Random test-sample gallery (1/2): airplane, car, and chair.} Each block shows the rotated $2{,}000$-point evaluation cloud above its single-pass canonicalization by \methodname{} at $L_{\mathrm{sym}}$. Errors are in units of $\epsilon_{\theta}(\mathbf{P})$, with values at most one marked correct (Table~\ref{tab:success_chamfer}). Successes and failures are sampled randomly in proportion to the category's failure rate, with at least one failure included.}
    \label{fig:samples_1}
\end{figure}

\begin{figure}[!htbp]
    \centering
    \includegraphics[scale=0.94]{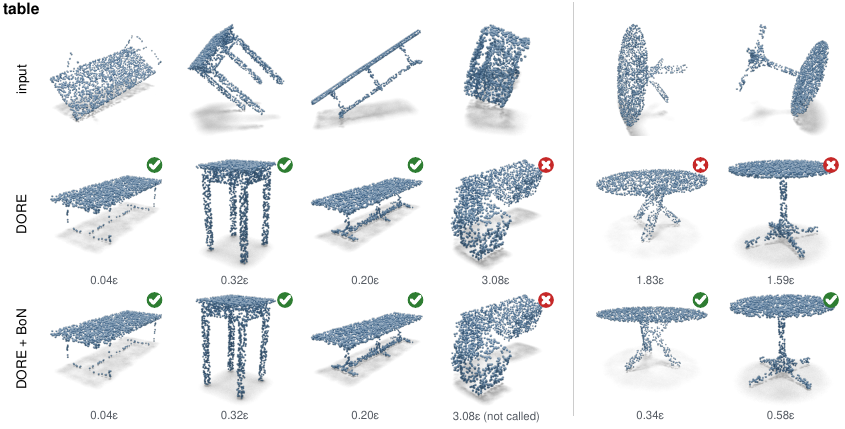}\\[4pt]
    \includegraphics[scale=0.94]{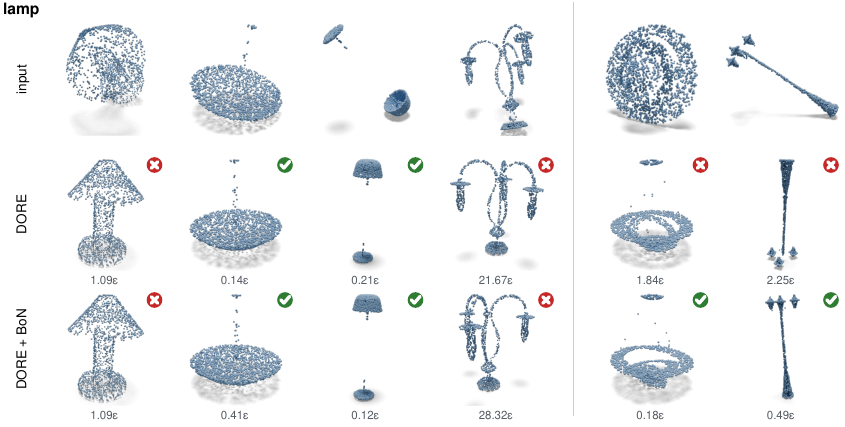}\\[4pt]
    \includegraphics[scale=0.94]{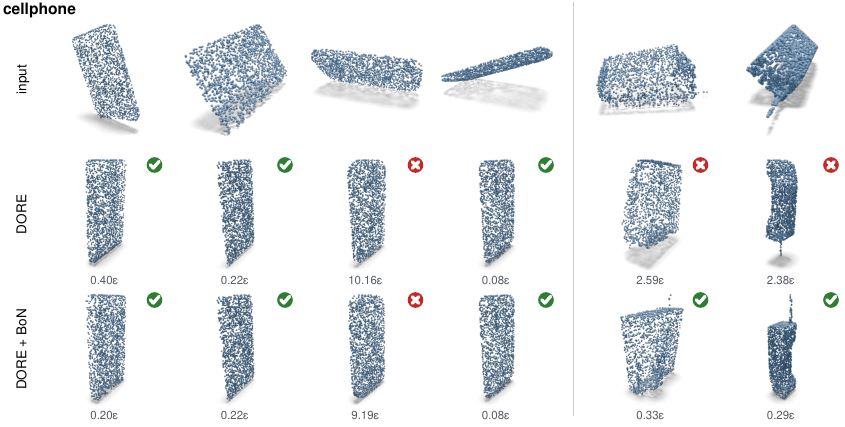}
    \caption{\textbf{Random test-sample gallery (2/2): table, lamp, and cellphone.} Sampling and rendering follow Fig.~\ref{fig:samples_1}. The third row shows best-of-$N$, retaining the top-1 prediction when only one peak qualifies. The last two columns show randomly sampled recoveries in which the verifier corrects a top-1 prediction at least $150^\circ$ from the valid peak (Appendix~\ref{appendix:failure_modes}).}
    \label{fig:samples_2}
\end{figure}

Figures~\ref{fig:samples_1} and~\ref{fig:samples_2} show test samples of
each category: the randomly rotated input and the cloud \methodname{}
canonicalizes from it in a single pass. Within each category, we sample successes and failures randomly, using the observed failure rate to determine their proportions and including at least one failure. For table, lamp, and cellphone, the third row additionally shows best-of-$N$ selection on the same single-pass predictions.
The final two columns randomly sample corrected flips from the verifier's recoveries (Appendix~\ref{appendix:failure_modes}).

\FloatBarrier

\stopcontents[appendix]

\clearpage
\section*{NeurIPS Paper Checklist}

\begin{enumerate}

\item {\bf Claims}
    \item[] Question: Do the main claims made in the abstract and introduction accurately reflect the paper's contributions and scope?
    \item[] Answer: \answerYes{}
    \item[] Justification: The abstract and introduction state the contributions (an $SO(3)$-equivariant estimator that predicts a distribution over orientations as a truncated Wigner-D expansion, trained on symmetry-orbit targets from an automatic labeler that covers the cyclic and dihedral groups $C_n$, $D_n$ with $n \le 6$) and their scope, and are supported by the method (Sec.~\ref{sec:method:network},~\ref{sec:method:formulation}), theory (Appendix), and experiments (Sec.~\ref{sec:experiments}).
    \item[] Guidelines:
    \begin{itemize}
        \item The answer \answerNA{} means that the abstract and introduction do not include the claims made in the paper.
        \item The abstract and/or introduction should clearly state the claims made, including the contributions made in the paper and important assumptions and limitations. A \answerNo{} or \answerNA{} answer to this question will not be perceived well by the reviewers. 
        \item The claims made should match theoretical and experimental results, and reflect how much the results can be expected to generalize to other settings. 
        \item It is fine to include aspirational goals as motivation as long as it is clear that these goals are not attained by the paper. 
    \end{itemize}

\item {\bf Limitations}
    \item[] Question: Does the paper discuss the limitations of the work performed by the authors?
    \item[] Answer: \answerYes{}
    \item[] Justification: Sec.~\ref{sec:limitations} states that the output can have negative side lobes and is used through its modes rather than as a calibrated probability; that supervision covers symmetry ambiguity in complete shapes but not partial observations, appearance ambiguity, or unequally weighted modes; that the labeler covers only $C_n$ and $D_n$ with $n \le 6$, with heuristic $\tau$ and $\sigma$; and that all experiments use per-class models. Appendix~\ref{appendix:properness} analyzes the first; Appendices~\ref{appendix:head_equivariance} and~\ref{appendix:model_training} state the head's limits on exactly symmetric inputs and its rank cap at high degrees; Appendices~\ref{appendix:sym_stats} and~\ref{appendix:polyhedral_gallery} cover the labeler's scope.
    \item[] Guidelines:
    \begin{itemize}
        \item The answer \answerNA{} means that the paper has no limitation while the answer \answerNo{} means that the paper has limitations, but those are not discussed in the paper. 
        \item The authors are encouraged to create a separate ``Limitations'' section in their paper.
        \item The paper should point out any strong assumptions and how robust the results are to violations of these assumptions (e.g., independence assumptions, noiseless settings, model well-specification, asymptotic approximations only holding locally). The authors should reflect on how these assumptions might be violated in practice and what the implications would be.
        \item The authors should reflect on the scope of the claims made, e.g., if the approach was only tested on a few datasets or with a few runs. In general, empirical results often depend on implicit assumptions, which should be articulated.
        \item The authors should reflect on the factors that influence the performance of the approach. For example, a facial recognition algorithm may perform poorly when image resolution is low or images are taken in low lighting. Or a speech-to-text system might not be used reliably to provide closed captions for online lectures because it fails to handle technical jargon.
        \item The authors should discuss the computational efficiency of the proposed algorithms and how they scale with dataset size.
        \item If applicable, the authors should discuss possible limitations of their approach to address problems of privacy and fairness.
        \item While the authors might fear that complete honesty about limitations might be used by reviewers as grounds for rejection, a worse outcome might be that reviewers discover limitations that aren't acknowledged in the paper. The authors should use their best judgment and recognize that individual actions in favor of transparency play an important role in developing norms that preserve the integrity of the community. Reviewers will be specifically instructed to not penalize honesty concerning limitations.
    \end{itemize}

\item {\bf Theory assumptions and proofs}
    \item[] Question: For each theoretical result, does the paper provide the full set of assumptions and a complete (and correct) proof?
    \item[] Answer: \answerYes{}
    \item[] Justification: The theoretical results (Lemma~\ref{lem:group_id}, Proposition~\ref{prop:first_degree}, Propositions~\ref{prop:equivariance} and~\ref{prop:head_equivariance}, Proposition~\ref{prop:sobolev_weights} with Corollary~\ref{cor:s_dictionary}, and Lemma~\ref{lem:one_sided}) are stated with their assumptions and proved in Appendices~A and~C; the mode analysis of Appendix~\ref{appendix:inference} states the conditions under which it holds.
    \item[] Guidelines:
    \begin{itemize}
        \item The answer \answerNA{} means that the paper does not include theoretical results. 
        \item All the theorems, formulas, and proofs in the paper should be numbered and cross-referenced.
        \item All assumptions should be clearly stated or referenced in the statement of any theorems.
        \item The proofs can either appear in the main paper or the supplemental material, but if they appear in the supplemental material, the authors are encouraged to provide a short proof sketch to provide intuition. 
        \item Inversely, any informal proof provided in the core of the paper should be complemented by formal proofs provided in appendix or supplemental material.
        \item Theorems and Lemmas that the proof relies upon should be properly referenced. 
    \end{itemize}

    \item {\bf Experimental result reproducibility}
    \item[] Question: Does the paper fully disclose all the information needed to reproduce the main experimental results of the paper to the extent that it affects the main claims and/or conclusions of the paper (regardless of whether the code and data are provided or not)?
    \item[] Answer: \answerYes{}
    \item[] Justification: The architecture (Sec.~\ref{sec:method:network}), loss (Sec.~\ref{sec:method:loss}), and inference (Sec.~\ref{sec:method:inference}) are described in detail, with hyperparameters and dataset preparation in the appendix; all datasets used are publicly available.
    \item[] Guidelines:
    \begin{itemize}
        \item The answer \answerNA{} means that the paper does not include experiments.
        \item If the paper includes experiments, a \answerNo{} answer to this question will not be perceived well by the reviewers: Making the paper reproducible is important, regardless of whether the code and data are provided or not.
        \item If the contribution is a dataset and\slash or model, the authors should describe the steps taken to make their results reproducible or verifiable. 
        \item Depending on the contribution, reproducibility can be accomplished in various ways. For example, if the contribution is a novel architecture, describing the architecture fully might suffice, or if the contribution is a specific model and empirical evaluation, it may be necessary to either make it possible for others to replicate the model with the same dataset, or provide access to the model. In general. releasing code and data is often one good way to accomplish this, but reproducibility can also be provided via detailed instructions for how to replicate the results, access to a hosted model (e.g., in the case of a large language model), releasing of a model checkpoint, or other means that are appropriate to the research performed.
        \item While NeurIPS does not require releasing code, the conference does require all submissions to provide some reasonable avenue for reproducibility, which may depend on the nature of the contribution. For example
        \begin{enumerate}
            \item If the contribution is primarily a new algorithm, the paper should make it clear how to reproduce that algorithm.
            \item If the contribution is primarily a new model architecture, the paper should describe the architecture clearly and fully.
            \item If the contribution is a new model (e.g., a large language model), then there should either be a way to access this model for reproducing the results or a way to reproduce the model (e.g., with an open-source dataset or instructions for how to construct the dataset).
            \item We recognize that reproducibility may be tricky in some cases, in which case authors are welcome to describe the particular way they provide for reproducibility. In the case of closed-source models, it may be that access to the model is limited in some way (e.g., to registered users), but it should be possible for other researchers to have some path to reproducing or verifying the results.
        \end{enumerate}
    \end{itemize}

\item {\bf Open access to data and code}
    \item[] Question: Does the paper provide open access to the data and code, with sufficient instructions to faithfully reproduce the main experimental results, as described in supplemental material?
    \item[] Answer: \answerNo{}
    \item[] Justification: The code is not yet public. The datasets used (ShapeNet and ModelNet40) are publicly available; the architecture, training procedure, and hyperparameters are described in the main paper and appendix in sufficient detail to reproduce the results, and the code and the frozen evaluation set (Appendix~\ref{appendix:data_eval}) will be made publicly available.
    \item[] Guidelines:
    \begin{itemize}
        \item The answer \answerNA{} means that paper does not include experiments requiring code.
        \item Please see the NeurIPS code and data submission guidelines (\url{https://neurips.cc/public/guides/CodeSubmissionPolicy}) for more details.
        \item While we encourage the release of code and data, we understand that this might not be possible, so \answerNo{} is an acceptable answer. Papers cannot be rejected simply for not including code, unless this is central to the contribution (e.g., for a new open-source benchmark).
        \item The instructions should contain the exact command and environment needed to run to reproduce the results. See the NeurIPS code and data submission guidelines (\url{https://neurips.cc/public/guides/CodeSubmissionPolicy}) for more details.
        \item The authors should provide instructions on data access and preparation, including how to access the raw data, preprocessed data, intermediate data, and generated data, etc.
        \item The authors should provide scripts to reproduce all experimental results for the new proposed method and baselines. If only a subset of experiments are reproducible, they should state which ones are omitted from the script and why.
        \item At submission time, to preserve anonymity, the authors should release anonymized versions (if applicable).
        \item Providing as much information as possible in supplemental material (appended to the paper) is recommended, but including URLs to data and code is permitted.
    \end{itemize}

\item {\bf Experimental setting/details}
    \item[] Question: Does the paper specify all the training and test details (e.g., data splits, hyperparameters, how they were chosen, type of optimizer) necessary to understand the results?
    \item[] Answer: \answerYes{}
    \item[] Justification: Train/test splits, optimizer, learning rate, batch size, $L_{\max}$, smoothing bandwidth, and other hyperparameters are reported in Sec.~\ref{sec:experiments} and the appendix.
    \item[] Guidelines:
    \begin{itemize}
        \item The answer \answerNA{} means that the paper does not include experiments.
        \item The experimental setting should be presented in the core of the paper to a level of detail that is necessary to appreciate the results and make sense of them.
        \item The full details can be provided either with the code, in appendix, or as supplemental material.
    \end{itemize}

\item {\bf Experiment statistical significance}
    \item[] Question: Does the paper report error bars suitably and correctly defined or other appropriate information about the statistical significance of the experiments?
    \item[] Answer: \answerNo{}
    \item[] Justification: Main-text tables report single runs at the final checkpoint of a fixed schedule, without error bars. Appendix~\ref{appendix:phone_seeds} repeats two settings over seeds: the six per-class $L_{\mathrm{sym}}$ configurations of the main results (mean $\pm$ sample standard deviation over three seeds, Table~\ref{tab:lsym_seeds}) and cellphone at $L_{\max}=5$ (five paired seeds, Table~\ref{tab:phone_seeds}).
    \item[] Guidelines:
    \begin{itemize}
        \item The answer \answerNA{} means that the paper does not include experiments.
        \item The authors should answer \answerYes{} if the results are accompanied by error bars, confidence intervals, or statistical significance tests, at least for the experiments that support the main claims of the paper.
        \item The factors of variability that the error bars are capturing should be clearly stated (for example, train/test split, initialization, random drawing of some parameter, or overall run with given experimental conditions).
        \item The method for calculating the error bars should be explained (closed form formula, call to a library function, bootstrap, etc.)
        \item The assumptions made should be given (e.g., Normally distributed errors).
        \item It should be clear whether the error bar is the standard deviation or the standard error of the mean.
        \item It is OK to report 1-sigma error bars, but one should state it. The authors should preferably report a 2-sigma error bar than state that they have a 96\% CI, if the hypothesis of Normality of errors is not verified.
        \item For asymmetric distributions, the authors should be careful not to show in tables or figures symmetric error bars that would yield results that are out of range (e.g., negative error rates).
        \item If error bars are reported in tables or plots, the authors should explain in the text how they were calculated and reference the corresponding figures or tables in the text.
    \end{itemize}

\item {\bf Experiments compute resources}
    \item[] Question: For each experiment, does the paper provide sufficient information on the computer resources (type of compute workers, memory, time of execution) needed to reproduce the experiments?
    \item[] Answer: \answerYes{}
    \item[] Justification: All \methodname{} models are trained on two 24\,GB GPUs (Titan RTX or RTX 3090) for 1,500 epochs, and the baselines on their own schedules (Appendices~\ref{appendix:model_training} and~\ref{appendix:data_eval}); a single-category run takes roughly 5 to 44 hours depending on the category's size and band; the best-of-$N$ verifier trains on one RTX 3090 in 43 to 182 minutes per category. Reproducing the main results (the six per-category models of Table~\ref{tab:success_chamfer} and their verifiers) takes at most about 190 RTX 3090 GPU-hours, including periodic validation. The full project also included preliminary and discarded runs not reported here.
    \item[] Guidelines:
    \begin{itemize}
        \item The answer \answerNA{} means that the paper does not include experiments.
        \item The paper should indicate the type of compute workers CPU or GPU, internal cluster, or cloud provider, including relevant memory and storage.
        \item The paper should provide the amount of compute required for each of the individual experimental runs as well as estimate the total compute. 
        \item The paper should disclose whether the full research project required more compute than the experiments reported in the paper (e.g., preliminary or failed experiments that didn't make it into the paper). 
    \end{itemize}
    
\item {\bf Code of ethics}
    \item[] Question: Does the research conducted in the paper conform, in every respect, with the NeurIPS Code of Ethics \url{https://neurips.cc/public/EthicsGuidelines}?
    \item[] Answer: \answerYes{}
    \item[] Justification: The research uses publicly available 3D shape datasets and involves no human subjects, no scraping, and no deployment with foreseeable harm.
    \item[] Guidelines:
    \begin{itemize}
        \item The answer \answerNA{} means that the authors have not reviewed the NeurIPS Code of Ethics.
        \item If the authors answer \answerNo, they should explain the special circumstances that require a deviation from the Code of Ethics.
        \item The authors should make sure to preserve anonymity (e.g., if there is a special consideration due to laws or regulations in their jurisdiction).
    \end{itemize}

\item {\bf Broader impacts}
    \item[] Question: Does the paper discuss both potential positive societal impacts and negative societal impacts of the work performed?
    \item[] Answer: \answerNA{}
    \item[] Justification: This is foundational research on geometric representation learning over $SO(3)$. We do not foresee a direct path to negative societal impact; potential applications (e.g., robotics, graphics) are general-purpose.
    \item[] Guidelines:
    \begin{itemize}
        \item The answer \answerNA{} means that there is no societal impact of the work performed.
        \item If the authors answer \answerNA{} or \answerNo, they should explain why their work has no societal impact or why the paper does not address societal impact.
        \item Examples of negative societal impacts include potential malicious or unintended uses (e.g., disinformation, generating fake profiles, surveillance), fairness considerations (e.g., deployment of technologies that could make decisions that unfairly impact specific groups), privacy considerations, and security considerations.
        \item The conference expects that many papers will be foundational research and not tied to particular applications, let alone deployments. However, if there is a direct path to any negative applications, the authors should point it out. For example, it is legitimate to point out that an improvement in the quality of generative models could be used to generate Deepfakes for disinformation. On the other hand, it is not needed to point out that a generic algorithm for optimizing neural networks could enable people to train models that generate Deepfakes faster.
        \item The authors should consider possible harms that could arise when the technology is being used as intended and functioning correctly, harms that could arise when the technology is being used as intended but gives incorrect results, and harms following from (intentional or unintentional) misuse of the technology.
        \item If there are negative societal impacts, the authors could also discuss possible mitigation strategies (e.g., gated release of models, providing defenses in addition to attacks, mechanisms for monitoring misuse, mechanisms to monitor how a system learns from feedback over time, improving the efficiency and accessibility of ML).
    \end{itemize}
    
\item {\bf Safeguards}
    \item[] Question: Does the paper describe safeguards that have been put in place for responsible release of data or models that have a high risk for misuse (e.g., pre-trained language models, image generators, or scraped datasets)?
    \item[] Answer: \answerNA{}
    \item[] Justification: The proposed model predicts 3D orientations from point clouds and poses no high-risk misuse profile.
    \item[] Guidelines:
    \begin{itemize}
        \item The answer \answerNA{} means that the paper poses no such risks.
        \item Released models that have a high risk for misuse or dual-use should be released with necessary safeguards to allow for controlled use of the model, for example by requiring that users adhere to usage guidelines or restrictions to access the model or implementing safety filters. 
        \item Datasets that have been scraped from the Internet could pose safety risks. The authors should describe how they avoided releasing unsafe images.
        \item We recognize that providing effective safeguards is challenging, and many papers do not require this, but we encourage authors to take this into account and make a best faith effort.
    \end{itemize}

\item {\bf Licenses for existing assets}
    \item[] Question: Are the creators or original owners of assets (e.g., code, data, models), used in the paper, properly credited and are the license and terms of use explicitly mentioned and properly respected?
    \item[] Answer: \answerYes{}
    \item[] Justification: The dataset and codebases used are cited and used under their respective licenses: ShapeNet under the ShapeNet Terms of Use (non-commercial research; \url{https://shapenet.org/terms}), read through the Cap3D release~\citep{luo2023cap3d} under ODC-By 1.0, Vector Neurons~\citep{deng2021vector} under the MIT License, and e3nn~\citep{geiger2022e3nn} under the MIT License; the public code of \citet{scarvelis2025symmetry}, used to retrain the baseline, is under GPL-3.0. ModelNet40~\citep{wu2015shapenets} is distributed for academic research without an explicit license, and the public CHOIR code~\citep{kim2023choir}, whose authors include two of ours, specifies no license. Our use is consistent with each license and these terms.
    \item[] Guidelines:
    \begin{itemize}
        \item The answer \answerNA{} means that the paper does not use existing assets.
        \item The authors should cite the original paper that produced the code package or dataset.
        \item The authors should state which version of the asset is used and, if possible, include a URL.
        \item The name of the license (e.g., CC-BY 4.0) should be included for each asset.
        \item For scraped data from a particular source (e.g., website), the copyright and terms of service of that source should be provided.
        \item If assets are released, the license, copyright information, and terms of use in the package should be provided. For popular datasets, \url{paperswithcode.com/datasets} has curated licenses for some datasets. Their licensing guide can help determine the license of a dataset.
        \item For existing datasets that are re-packaged, both the original license and the license of the derived asset (if it has changed) should be provided.
        \item If this information is not available online, the authors are encouraged to reach out to the asset's creators.
    \end{itemize}

\item {\bf New assets}
    \item[] Question: Are new assets introduced in the paper well documented and is the documentation provided alongside the assets?
    \item[] Answer: \answerNA{}
    \item[] Justification: No new assets are released with this version; the code and the frozen evaluation set (Appendix~\ref{appendix:data_eval}) will be made publicly available with documentation.
    \item[] Guidelines:
    \begin{itemize}
        \item The answer \answerNA{} means that the paper does not release new assets.
        \item Researchers should communicate the details of the dataset\slash code\slash model as part of their submissions via structured templates. This includes details about training, license, limitations, etc. 
        \item The paper should discuss whether and how consent was obtained from people whose asset is used.
        \item At submission time, remember to anonymize your assets (if applicable). You can either create an anonymized URL or include an anonymized zip file.
    \end{itemize}

\item {\bf Crowdsourcing and research with human subjects}
    \item[] Question: For crowdsourcing experiments and research with human subjects, does the paper include the full text of instructions given to participants and screenshots, if applicable, as well as details about compensation (if any)?
    \item[] Answer: \answerNA{}
    \item[] Justification: The paper does not involve crowdsourcing or human subjects.
    \item[] Guidelines:
    \begin{itemize}
        \item The answer \answerNA{} means that the paper does not involve crowdsourcing nor research with human subjects.
        \item Including this information in the supplemental material is fine, but if the main contribution of the paper involves human subjects, then as much detail as possible should be included in the main paper. 
        \item According to the NeurIPS Code of Ethics, workers involved in data collection, curation, or other labor should be paid at least the minimum wage in the country of the data collector. 
    \end{itemize}

\item {\bf Institutional review board (IRB) approvals or equivalent for research with human subjects}
    \item[] Question: Does the paper describe potential risks incurred by study participants, whether such risks were disclosed to the subjects, and whether Institutional Review Board (IRB) approvals (or an equivalent approval/review based on the requirements of your country or institution) were obtained?
    \item[] Answer: \answerNA{}
    \item[] Justification: The paper does not involve human subjects research; no IRB review is applicable.
    \item[] Guidelines:
    \begin{itemize}
        \item The answer \answerNA{} means that the paper does not involve crowdsourcing nor research with human subjects.
        \item Depending on the country in which research is conducted, IRB approval (or equivalent) may be required for any human subjects research. If you obtained IRB approval, you should clearly state this in the paper. 
        \item We recognize that the procedures for this may vary significantly between institutions and locations, and we expect authors to adhere to the NeurIPS Code of Ethics and the guidelines for their institution. 
        \item For initial submissions, do not include any information that would break anonymity (if applicable), such as the institution conducting the review.
    \end{itemize}

\item {\bf Declaration of LLM usage}
    \item[] Question: Does the paper describe the usage of LLMs if it is an important, original, or non-standard component of the core methods in this research? Note that if the LLM is used only for writing, editing, or formatting purposes and does \emph{not} impact the core methodology, scientific rigor, or originality of the research, declaration is not required.
    \item[] Answer: \answerNA{}
    \item[] Justification: LLMs are not part of the core methodology; any use was limited to writing, editing, and coding assistance, which does not require declaration per the policy.
    \item[] Guidelines:
    \begin{itemize}
        \item The answer \answerNA{} means that the core method development in this research does not involve LLMs as any important, original, or non-standard components.
        \item Please refer to our LLM policy in the NeurIPS handbook for what should or should not be described.
    \end{itemize}

\end{enumerate}

\end{document}